\pdfoutput=1
\documentclass[10pt,twocolumn,letterpaper]{article}

\usepackage[pagenumbers]{cvpr}      %

\usepackage{cuted} %

\usepackage{currfile} %

\usepackage{caption} %

\usepackage{microtype}

\renewcommand{\paragraph}[1]{\vspace{.25em}\noindent\textbf{#1}\hspace{.5em}}

\makeatletter
\g@addto@macro\normalsize{%
  \setlength\abovedisplayskip{5pt plus 2pt minus 2pt}%
  \setlength\belowdisplayskip{5pt plus 2pt minus 2pt}%
  \setlength\abovedisplayshortskip{0pt plus 2pt}%
  \setlength\belowdisplayshortskip{3pt plus 2pt minus 1pt}}
\makeatother
\usepackage{enumitem}
\setlist{noitemsep,topsep=2pt,leftmargin=*}

\usepackage{booktabs}
\usepackage{multirow}
\usepackage{amsmath,amssymb,amsthm}
\usepackage{graphicx}
\usepackage{xcolor}
\usepackage{siunitx}
\newtheorem{proposition}{Proposition}
\newtheorem{lemma}{Lemma}

\definecolor{cvprblue}{rgb}{0.21,0.49,0.74}
\usepackage[pagebackref,breaklinks,colorlinks,allcolors=cvprblue]{hyperref}
\usepackage[capitalize]{cleveref}

\newcommand{\method}{Certified Edits}
\newcommand{\wga}{WGA}
\newcommand{\eps}{\varepsilon}

\hypersetup{pdftitle={Certified Edits: Automatic Shortcut Edits with a Per-Class Label Test}, pdfauthor={Ali Alavi}}

\title{Certified Edits: Automatic Shortcut Edits with a Per-Class Label Test}

\author{Ali Alavi\\
The Ohio State University}

\begin{document}
\maketitle
\begin{abstract}
Image classifiers can rely on shortcuts, such as the background, and fail where the shortcut does not hold.
Image editors can remove a shortcut from training data, but an edit can also change the class.
Confidence filters do not bound how often this happens.
In \method{}, a generator writes edit instructions from image captions, and each instruction names the class to keep.
A vision-language model checks sampled edits, and a sequential betting test certifies, per class, that it reads few label changes, or abstains.
Only certified edits retrain the last layer, and no step reads group labels.
On UrbanCars, a data set we had not used before, we preregistered the test.
Without being told the shortcuts, the generator ranked the background first and nearby scene objects second.
Certified edits raised worst-group accuracy over the baseline, a tuned last layer without edits, as much as hand-written edits did.
Post hoc, the same setup gave the same result on Waterbirds.
On CelebA, they only equalled the baseline, and hand-written edits were better.
On MetaShift, no method clearly beat the baseline.
Unchecked class flips beat the certified edits only on UrbanCars.
Last layers trained on validation images were strong where those images are balanced in the shortcut.
In every preregistered test, certified mixtures held no planted label-changing edit.
\end{abstract}

\section{Introduction}
\label{sec:intro}

\begin{figure*}[t]
  \centering
  \includegraphics{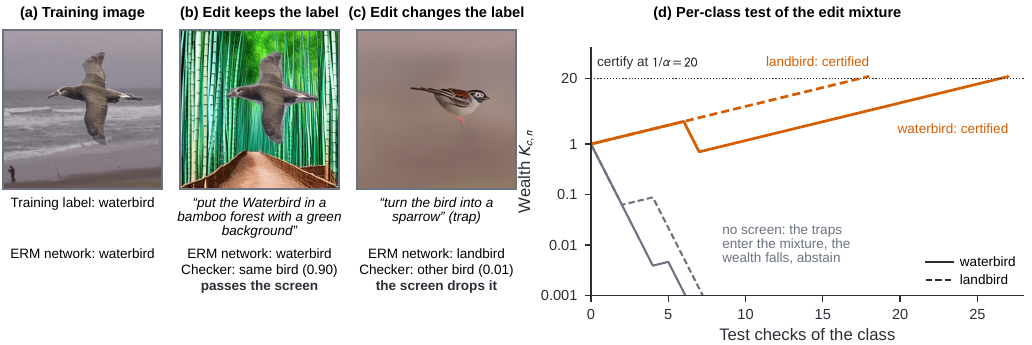}
  \caption{\textbf{An edit can keep the class or change it, and \method{} trains on a mixture of edits only after one
  test per class accepts it.}
  (a)~A waterbird from the check pool. (b)~Its edit by a hand-written background instruction, which pastes the bird onto a generated scene.
  (c)~Its edit by a trap, an instruction that changes the class.
  Under each image: the ERM prediction (seed 200) and the checker's probability of ``same species, still
  visible''. Below 0.5 is a label change.
  An error filter would keep (c) and drop (b).
  (d)~Wealth of the two class tests (\cref{eq:wealth}) in the preregistered run of seed 200, recomputed
  from cached verdicts. A clean check multiplies it by 1.19, a change by 0.25.
  Both classes reach $1/\alpha = 20$, so the mixture is certified (vermillion).
  Gray: without the screen, the traps enter and the method abstains.}
  \label{fig:teaser}
\end{figure*}

\paragraph{Image classifiers can predict the label from a spurious attribute.}
A network trained by empirical risk minimization (ERM) to tell waterbirds from landbirds can rely on the water in the
background~\citep{sagawa2020distributionally}.
It then fails on waterbirds on land, a group that is rare in training.
Worst-group accuracy (\wga), the lowest accuracy over the groups of class and attribute, measures this failure.
Many methods that raise \wga{} need group labels, at least on validation
data~\citep{liu2021just,kirichenko2023last,qiu2023simple}.
Image editors offer another route: they can put the same waterbird in a forest and keep the
bird~\citep{brooks2023instructpix2pix,dunlap2023diversify,bfl2026flux2klein}.
Training on such edits weakens the background-label link without group labels.

\paragraph{Current methods select edits without a bound on how often an edit changes the label.}
Methods that train on edited or generated images select them with heuristic filters or use no
check~\citep{dunlap2023diversify,ghosh2024aspire,parast2025ddb,luo2026sage}.
The filters use CLIP similarity, classifier confidence, ERM errors, or loss and attribution.
None of them bounds how often edits change the class.

\paragraph{A label-changing edit looks like a strong edit to these filters.}
Asked to turn a waterbird into a sparrow, an editor changes the ERM prediction (\cref{fig:teaser}c).
A filter that keeps the network's errors keeps this edit.
It then trains the classifier with the label waterbird on a sparrow.
In a simple feature model, such label changes increase the classifier's weight on the spurious feature
(\cref{sec:analysis}).

\paragraph{The quantity to control is the label-change rate of the edits that training uses, in each class.}
Training sees a weighted mixture of edit instructions, so the bound must hold for the mixture.
A vision-language model, the checker, can read whether an edit kept the class.
A sequential betting test on its verdicts can reject ``the rate is at least $\eps$'' after a short run of clean
checks (\cref{fig:teaser}d).
It stays valid when it stops early, and it abstains when the checks do not support the bound.
The test runs per class, because an edit that changes only the labels of a small class has a small average rate.

\paragraph{\method{} retrains the last layer only on edits whose mixture passes one test per class.}
A generator writes edit instructions from image captions~\citep{bai2025qwen25vl,yang2024qwen25} without being told the shortcut, or people write them (\cref{sec:method}).
Each generated instruction ends by naming the class to keep.
Each instruction is weighted by how much more often it flips the ERM prediction in one class than in the other.
A screen drops every instruction with a reported label change.
Then one betting test per class certifies the weighted mixture, or the method abstains and keeps the ERM network.
As in deep feature reweighting (DFR)~\citep{kirichenko2023last}, only the last layer is retrained, and no step reads group labels.
The certificate bounds the label changes the checker reads, not whether edits help.

\paragraph{The main test uses a data set with two shortcuts that we had never used.}
In UrbanCars~\citep{li2023whac}, the background and a nearby object usually match the car type in training.
We had not loaded it before its preregistration, which fixed a tuned last layer for every arm (\cref{sec:experiments}).
We ask whether the generator finds both shortcuts, and whether certified generated edits raise \wga{} over the same tuned last layer without edits.
We ran this test after our preregistered gate for new data sets had failed (\cref{sec:protocol}).

\paragraph{Three earlier data sets show how the method reached this form.}
On Waterbirds and CelebA~\citep{liu2015deep}, we test hand-written lists, developed with validation group labels (\cref{sec:limitations}).
MetaShift~\citep{liang2022metashift} has generated lists only.
We designed the final generated lists, which name the class, after earlier test results.
Their preregistered tests fixed the last-layer regularization.
We ran the UrbanCars setup, with tuned last layers, on them post hoc, as their test splits had been read.
All lists contain unmarked traps that change the class.\looseness=-1

\paragraph{Contributions.}
\begin{itemize}
  \item \method{} trains on generated edits with a per-class, anytime-valid bound on their mixture's
        label-change rate. It can abstain and reads no group labels (\cref{sec:method}).
  \item An analysis in a two-feature model: label changes strengthen a shortcut, the bound limits this effect, and
        unedited images keep part of the shortcut (\cref{sec:analysis}).
  \item A preregistered test on a new data set with two shortcuts, against hand-written edits, filters, class flips and validation-trained last layers (\cref{sec:experiments}).
  \item Post hoc runs of this setup on three earlier data sets, kept apart from their preregistered tests with traps.
\end{itemize}

\section{Related work}
\label{sec:related}

\paragraph{Group robustness without group labels reuses the images that exist.}
GroupDRO~\citep{sagawa2020distributionally} needs group labels in training.
Later methods infer groups, hard examples, or bias features instead, and several reach high WGA~\citep{nam2020learning,liu2021just,creager2021environment,zhang2022correct,tsirigotis2023group,pezeshki2024discovering,arefin2024unsupervised,chakraborty2024exmap,yang2024identifying,li2024bias,li2025let,to2025diverse,asaad2025gradient}.
DFR~\citep{kirichenko2023last} shows that retraining only the last layer is enough, and later variants need fewer group labels~\citep{qiu2023simple,labonte2023towards,zheng2025shortcutprobe}.
All of them use only real images, so they cannot add images in which the label and the spurious attribute disagree.
\method{} adds such images by editing, reads no group labels, and fits DFR's form of last layer without DFR's tuning.

\paragraph{Shortcut discovery names the spurious attribute but does not test added images.}
Slice discovery finds images on which a model fails~\citep{eyuboglu2022domino,yenamandra2023facts}.
Other methods name the attribute or concept in words, from captions, image tags, or a concept bank~\citep{kim2024discovering,ghosh2025ladder,sarridis2025mavias,wu2023discover}.
Whac-A-Mole~\citep{li2023whac} shows that mitigating one shortcut can amplify another, with UrbanCars as a data set with two shortcuts.
Several methods above report UrbanCars results~\citep{yang2024identifying,chakraborty2024exmap,sarridis2025mavias}.
None of them tests whether images added for mitigation keep the class label.
Our generator also names attributes from captions, and the certificate tests the edits of its instructions.

\paragraph{Generative augmentation filters its images without a bound on label changes.}
Training images can be generated for diversity, as interventions or counterfactuals, or to raise the loss~\citep{trabucco2024effective,yuan2024not,kaushik2020learning,sauer2021counterfactual,chang2021towards,plumb2022finding,yeo2025controlled}.
ALIA~\citep{dunlap2023diversify} is the closest pipeline: it writes domain descriptions from captions, edits with InstructPix2Pix~\citep{brooks2023instructpix2pix}, and filters by CLIP and classifier confidence.
ASPIRE~\citep{ghosh2024aspire} keeps the edits that the ERM model gets wrong, and DDB~\citep{parast2025ddb} prunes by ERM loss and attribution and tunes with validation group labels.
SAGE~\citep{luo2026sage} is the closest setting: it uses no group labels and reports higher WGA on Waterbirds and CelebA than our preregistered hand-written results ($C = 1$).
\method{} keeps ALIA's pipeline shape but replaces the filters by a per-class test of label changes, and abstains when it fails.

\paragraph{The closest work, GCIA, changes the class, while \method{} changes the spurious attribute.}
GCIA~\citep{nafisi2026gcia}, a code repository from 2026 with no paper, edits each image toward the other class with FLUX.2 [klein]~\citep{bfl2026flux2klein}.
It gives each edit the label of the other class, fits a DFR-style last layer, and tunes it with group labels.
It does not check or filter the edits, and it reports results on Waterbirds, CelebA and UrbanCars.
\method{} aims to edit the spurious attribute and keep the label, certifies the label-change rate that the checker reads, and uses no group labels.
We also run its design, with and without a certificate on its class-flip edits.

\paragraph{Statistical filters score one batch of generated data, while \method{} tests sequentially.}
Betting tests~\citep{shafer2021testing} stay valid at any stopping time by Ville's inequality~\citep{ville1939etude,howard2021time,ramdas2023game,waudbysmith2024estimating}.
Conformal risk control~\citep{angelopoulos2024conformal} bounds an expected loss from one calibration batch.
Filtering with Confidence~\citep{wu2025filtering}, the closest statistical work, uses it to filter single synthetic samples by a quality score.
\method{} instead tests, per class and sequentially, how often the checker reads a label change in the edit mixture.
It certifies when both tests reject, as an intersection-union test~\citep{berger1996bioequivalence}, and stops checking then.
Contemporaneous work applies related tests to generator-verifier loops~\citep{hegazy2026valid} and to audits of human labels~\citep{lin2026not}.

\section{\method}
\label{sec:method}

\begin{figure*}[t]
  \centering
  \includegraphics{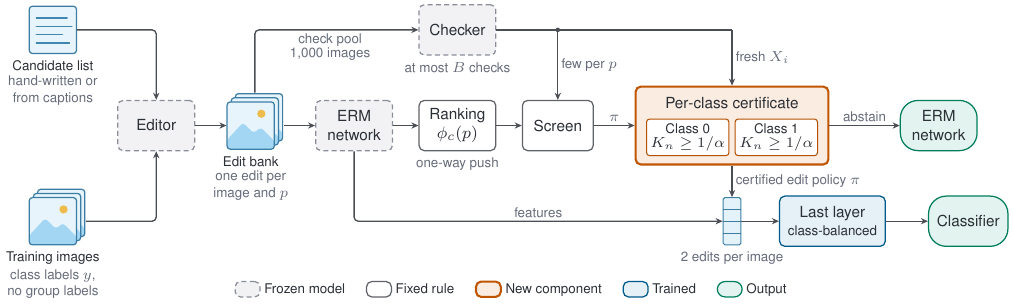}
  \caption{\textbf{\method{} trains a new last layer only on edits that pass a per-class label test.}
  The ERM network ranks each instruction, a screen drops those with a label change, and
  the one-way push sets the edit policy $\pi$.
  One betting test per class certifies $\pi$, or the method abstains and returns the ERM network.
  No step reads group labels.}
  \label{fig:model}
\end{figure*}

\method{} weights edit instructions by their effect on an ERM network.
It tests the label-change rate of this mixture per class before the last layer uses it (\cref{fig:model}).

\subsection{Problem setup}
\label{sec:problem}

\paragraph{The ERM network can rely on a spurious attribute, and the method never reads group labels.}
Training images $x$ have class labels $y \in \{0,1\}$ and a spurious attribute $a \in \{0,1\}$, such as a water
background, that mostly agrees with $y$ (UrbanCars has two).
An ERM network $f = h \circ g$, with features $g$ and a linear head $h$, can use $a$ as a shortcut and fail where
$a \neq y$.
The method edits a set $\mathcal{D}$ of training images, the ERM training set or a held-out part as in
DFR~\cite{kirichenko2023last}.
It reads class labels, class names and a task description, and uses a frozen image editor, vision-language model and
language model, but no group labels.
Group labels of the validation split, our development split, guided the method, its hand-written lists
and both changes to the automatic lists (\cref{sec:limitations}).\looseness=-1

\subsection{Candidate edits}
\label{sec:candidates}

\paragraph{An instruction can move the spurious attribute and keep the class.}
The editor turns an image $x$ and an instruction $p$ into the edit $E(x,p)$.
Hand-written Waterbirds background edits paste the cut-out bird onto a generated scene, an editor that assumes
that the background is what to change.
Other edits use FLUX.2 [klein]~\cite{bfl2026flux2klein} or InstructPix2Pix~\cite{brooks2023instructpix2pix}.
Edits start from real images, as in ALIA~\cite{dunlap2023diversify}, so the label stays correct whenever the edit
keeps the class.
A hand-written list $\mathcal{P}$ comes from people who know the shortcut, or from prior work.
Every list also contains two traps, class-changing instructions such as ``turn the bird into a duck''.

\paragraph{The generator writes instructions for the attributes that differ most between the classes.}
For an automatic list, the vision-language model~\cite{bai2025qwen25vl} captions a class-balanced sample of
$\mathcal{D}$.
The language model~\cite{yang2024qwen25,lin2024awq} lists caption attributes other than the label property and
labels each caption.
We rank the attributes by the class difference of their values, and the language model writes one instruction per
value of the top ones.
Free proposals fill the list to 24.
We added the ranking because free proposals alone gave no edit of the person on CelebA (\cref{sec:generator}).
No input names the spurious attribute, and no person edits the list.

\paragraph{Each generated instruction ends with a sentence that names the class of the image.}
The class name comes from the training label, so a dark-haired person gets ``Keep the person's dark hair
unchanged.''
Version~2 used a generic ending, ``Keep the person's hair colour unchanged''.
The checker often read CelebA gender edits as label changes, and many MetaShift edits removed or hid
the cat.

\subsection{Ranking, weights and screen}
\label{sec:ranking}

\paragraph{The ranking measures how often an edit flips the ERM prediction in each class.}
The edit bank holds one edit for every $x \in \mathcal{D}$ and $p \in \mathcal{P}$.
The prediction flip rate $\phi_c(p)$ is the share of class-$c$ images of $\mathcal{D}$ outside the check pool whose
ERM prediction changes under $p$.
A flip means that the edit changes a feature the network uses, and $\phi_c$ costs no checks.

\paragraph{The weights favor edits that push one class, and each class gets half.}
The one-way push is $\nu_c(p) = \max(\phi_c(p) - \phi_{1-c}(p), 0)$.
Each class with a positive total push gets an equal share of the edit policy $\pi$, split in proportion to $\nu_c$.
Many edits that degrade the bird flip both classes alike and get little weight.
Not all do: on Waterbirds, a fog edit flipped landbirds far more often and kept weight in one seed (\cref{sec:s-rates}).
Weights by the overall flip rate would favor the class in which the network is more sensitive.
We chose the push rule by development \wga{} (\cref{sec:experiments}, Q3).

\paragraph{A screen drops instructions that changed a label, and automatic lists get four checks per class.}
Turning a waterbird into a sparrow flips its prediction, so the weights alone favor the traps
(\cref{sec:experiments}, Q1 and Q3).
Before the weights, each instruction gets $k$ checks per class, in decreasing order of $(\phi_0 + \phi_1)/2$, and any
reported label change drops it.
These checks count against the budget but never enter the test.
Hand-written lists keep $k = 1$, as in their confirmation, and version 3 and the UrbanCars lists use $k = 4$.
An instruction that changes 30\% of a class's labels passes one check with probability 0.7, and four with 0.24.
With $k = 1$, such instructions entered version 2, and on MetaShift the test then failed to reject in four of five
test seeds (Q4).

\subsection{Per-class certificate}
\label{sec:certificate}

\paragraph{A checker reads whether an edit kept the class.}
A pair checker (Waterbirds, UrbanCars) asks whether the edited bird keeps its species, or the car its model.
It also asks whether the bird or car is still visible, so it is stricter than the label.
A label checker (CelebA, MetaShift) asks about the label of the edit alone, so a shade change inside a class is not a
label change.
Both use Qwen2.5-VL-7B~\cite{bai2025qwen25vl} with the threshold 0.5.
They judge the edits of a check pool $\mathcal{Q}$ of 1,000 random images of $\mathcal{D}$ once.
A check reads one cached verdict, and we fixed the model, the threshold and the pool size in advance.
The label checker skips pool images whose original it misreads, and their edits go unchecked.

\paragraph{One betting test per class bounds the label-change rate of the mixture.}
Let $\delta_c(\pi)$ be the probability that a check reports a label change, for $p \sim \pi$ and a usable pool image
of class $c$.
The test of class $c$ rejects $H_{0,c}\colon \delta_c(\pi) \ge \eps$ once its wealth reaches $1/\alpha$:
\begin{equation}
  K_{c,n} = \prod_{i=1}^{n} \bigl(1 + \lambda(\eps - X_{c,i})\bigr) \ge \frac{1}{\alpha},
  \qquad \lambda = \frac{b}{1-\eps},
  \label{eq:wealth}
\end{equation}
where $X_{c,i} = 1$ if check $i$ of class $c$ reports a change, and $b \in (0,1]$ is the bet.
With $\eps = 0.2$, $\alpha = 0.05$ and $b = 0.75$, a clean check multiplies the wealth by $1.1875$ and a change by
$0.25$.
So 18 clean checks reject, and each change adds 9 checks.
With $b = 1$, one checker error would set the wealth to zero, and an adaptive bet helped little in simulation.
We kept $\eps$ and $\alpha$ from the first design, untuned (\cref{sec:experiments}, Q3).

\paragraph{Each test is valid at any stopping time, and the two tests need no multiplicity correction.}
We treat draws from the finite pool as independent (\cref{sec:proofs}).
Under $H_{0,c}$, each factor then has expectation at most one, so $K_{c,n}$ is a nonnegative supermartingale.
Ville's inequality~\cite{ville1939etude} gives $\Pr_{H_{0,c}}(\exists\, n : K_{c,n} \ge 1/\alpha) \le \alpha$, so
the test may stop early or at the budget~\cite{shafer2021testing,ramdas2023game,waudbysmith2024estimating}.
The method certifies $\pi$ when both tests reject, so if some $H_{0,c}$ holds, then
\begin{equation}
  \Pr(\pi \text{ certified}) \le \Pr(H_{0,c} \text{ rejected}) \le \alpha ,
  \label{eq:iut}
\end{equation}
and this intersection-union test~\cite{berger1996bioequivalence} needs no correction.
A pooled test could certify ``make the hair black'', which changes every blond label, because few pool images are
blond.
The policy is fixed before the fresh test checks, so selection does not affect validity.
The test bounds the mixture, not each instruction, so an instruction above $\eps$ can keep some weight (post hoc, \cref{tab:s-bounds-eps}).

\paragraph{A simulation on training data sets the budget, and a failed test means abstention.}
The check budget $B$ is the smallest value in a grid with $\bar{P}(B) \ge 0.9$, a level fixed in advance, or
the largest value if none qualifies.
$\bar{P}(B)$ is the share of 300 simulated certificates per development ERM network that succeed on the cached pool
verdicts.
The grid is $\{64, 128, 256\}$ for $k = 1$ and $\{128, 256, 512, 1024\}$ for $k = 4$, because the screen of 26
instructions can then take 208 checks (\cref{sec:experiments}, Q3).
Without a certificate within $B$ checks, the method abstains and returns $f$ unchanged.

\subsection{Last-layer retraining}
\label{sec:lastlayer}

\paragraph{Only the last layer is retrained, on two certified edits of every image.}
For each $x \in \mathcal{D}$, two draws $p \sim \pi$ give the rows $(g(E(x,p)), y)$.
DFR's last layer~\cite{kirichenko2023last} minimizes
$\|\mathbf{w}\|_1 + C\sum_j \omega_{y_j}\,\ell(y_j, \mathbf{w}^\top \bar{\mathbf{z}}_j)$, with the logistic
loss $\ell$ and standardized features $\bar{\mathbf{z}}_j$.
Class weights $\omega_y$ keep the head from following the class prior.
The cost is $|\mathcal{D}|\,|\mathcal{P}|$ edits and $|\mathcal{Q}|\,|\mathcal{P}|$ verdicts, and the test reads
at most $B$ (\cref{sec:experiments}, Q8).

\paragraph{Every row is an edit, and the preregistered last layer is not tuned.}
No unedited image enters, because a few unedited rows keep the shortcut in our model (\cref{prop:unedited}).
We made this choice on the development split with group labels (\cref{sec:experiments}, Q7).
Retraining only the head assumes that the ERM features encode the class, as DFR found.
Full retraining gave at most 0.7 points more \wga{} on Waterbirds in development.
We fix $C = 1$, because tuning by \wga{} needs group labels, and tune it only post hoc (\cref{sec:experiments}).
On UrbanCars, the preregistration instead fixed a $C$ chosen by val worst-class accuracy, for the method and the no-edit baseline.\looseness=-1

\section{When certified edits can remove a shortcut}
\label{sec:analysis}

A model with two features explains three choices of \method{} and one limit of the certificate.
It predicts the direction of effects, not their size, and \cref{eq:iut} does not depend on it.
It has one spurious attribute, so it says nothing about how the two shortcuts of UrbanCars interact.
\Cref{sec:proofs} proves the propositions and checks them by simulation, also with a logistic head.\looseness=-1

\paragraph{The model has two Gaussian features, random edits and a least-squares head.}
Here $y, a \in \{-1,+1\}$ with equal class weight, and $a = y$ with probability $\rho > 1/2$ in training, so
$r_0 = 2\rho - 1$.
A real image has the features $z_{\mathrm{core}} = \mu_{\mathrm{core}}\, y + \sigma_{\mathrm{core}}\, \xi_1$ and
$z_{\mathrm{sp}} = \mu_{\mathrm{sp}}\, a + \sigma_{\mathrm{sp}}\, \xi_2$, with independent standard normal noise.
Independently of $(y,a)$, an edit replaces $a$ by $-a$ with probability $q$, and $y$ by $-y$ in $z_{\mathrm{core}}$
with probability $\delta$.
The training label stays $y$.

\paragraph{The reliance ratio compares the head's weights on the two features.}
After the edits, $a$ and $y$ have the correlation $r = r_0(1-2q)$, and we write $\kappa = 1 - 2\delta$.
The least-squares head $\mathbf{w} = \Sigma^{-1}\mathbb{E}[\mathbf{z}\,y]$, with $\Sigma$ the feature covariance,
has the reliance ratio $t = w_{\mathrm{sp}} / w_{\mathrm{core}}$.
With an exact checker, a mixture with $\delta \ge \eps$ is certified with probability at most $\alpha$.

\begin{proposition}[Label changes amplify the shortcut]
\label{prop:ratio}
For $\delta < 1/2$, the head trained on edits has
\begin{equation}
  t(r,\kappa) = \frac{\mu_{\mathrm{sp}}\, r \,\bigl[\sigma_{\mathrm{core}}^2 + \mu_{\mathrm{core}}^2 (1-\kappa^2)\bigr]}
                     {\mu_{\mathrm{core}}\, \kappa \,\bigl[\sigma_{\mathrm{sp}}^2 + \mu_{\mathrm{sp}}^2 (1-r^2)\bigr]} .
  \label{eq:ratio}
\end{equation}
(a) $t = 0$ if and only if $q = 1/2$.
(b) For $r > 0$, $t$ increases with $\delta$.
(c) For $r \ge 0$ and $\delta \le \eps < 1/2$, $t \le t(r, 1-2\eps)$.
\end{proposition}
Label changes weaken the link between core feature and label, so the head moves weight to the spurious feature.

\begin{proposition}[A bound on label changes bounds \wga]
\label{prop:wga}
For $t \ge 0$, the worst groups of real test images have $a = -y$, and
\begin{equation}
  \mathrm{\wga}(t) = \Phi\Bigl( \bigl(\mu_{\mathrm{core}} - t\, \mu_{\mathrm{sp}}\bigr) \big/
                     \sqrt{\sigma_{\mathrm{core}}^2 + t^2 \sigma_{\mathrm{sp}}^2} \Bigr)
  \label{eq:wga}
\end{equation}
decreases in $t$, where $\Phi$ is the standard normal distribution function.
So for $r \ge 0$, a policy is certified and has $\mathrm{\wga} < \mathrm{\wga}(t(r, 1-2\eps))$ with probability at most
$\alpha$.
\end{proposition}

\begin{proposition}[Every image must be edited]
\label{prop:unedited}
Let edits show the attribute through an editor-specific feature, with $z_{\mathrm{sp}}$ pure noise in an edit.
If a share $u$ of the rows stays unedited, with $q = 1/2$ and $\delta = 0$, then $\mathrm{\wga} = \mathrm{\wga}(t(u))$
with
\begin{equation}
  t(u) = \frac{u\, \mu_{\mathrm{sp}}\, r_0\, \sigma_{\mathrm{core}}^2}
              {\mu_{\mathrm{core}} \bigl[\sigma_{\mathrm{sp}}^2 + u\, \mu_{\mathrm{sp}}^2 (1 - u\, r_0^2)\bigr]} ,
  \label{eq:unedited}
\end{equation}
so $t(0) = 0$, and $t$ has the slope $\mu_{\mathrm{sp}}\, r_0\, \sigma_{\mathrm{core}}^2 /
(\mu_{\mathrm{core}}\, \sigma_{\mathrm{sp}}^2)$ at $u = 0$.
\end{proposition}
When the spurious feature has little noise, a few unedited rows keep much of the shortcut on the real-image feature.

\paragraph{The propositions motivate three parts of the method, and the certificate alone guarantees no gain.}
\Cref{prop:ratio}(b) and \cref{prop:wga} motivate the certificate and the closing sentence that names the class,
because both aim at a small $\delta$.
\Cref{prop:unedited} motivates editing every image.
The bound of \cref{prop:wga} holds only given $r$, which the certificate does not control.
For $r = r_0$, the bound lies below $\mathrm{\wga}(t(r_0, 1))$, the \wga{} of the ERM head, so a gain also needs edits
that move the attribute (\cref{sec:experiments}, Q5).

\section{Experiments}
\label{sec:experiments}

We ask eight questions.
\textbf{Q1:} Does the certificate keep label-changing edits out of training?
\textbf{Q2:} Do hand-written lists raise test \wga{} on fresh seeds?
\textbf{Q3:} Which parts of the method matter?
\textbf{Q4:} Can automatic lists replace them?
\textbf{Q5:} What did naming the class change?
\textbf{Q6:} Do class flips help?
\textbf{Q7:} Why must every image be edited?
\textbf{Q8:} What does the method cost?
The main test answers Q4 on a fresh data set.
We also answer Q2 and Q4 under one recipe on all four data sets, which is post hoc except on that fresh data set.

\subsection{Setup}
\label{sec:exp-setup}

\paragraph{The main test uses UrbanCars, a data set with two shortcuts.}
In UrbanCars~\cite{li2023whac}, the class is an urban or a country car type.
In training, the background matches the car type in 95\% of images, and so does the object next to the car.
The test split has 8 groups of 125 images, one per class, background and object, and \wga{} is the worst of the 8.
Our copy, made with the official code, differs in a few masks and cars, so its numbers are not comparable with published ones.

\paragraph{The UrbanCars preregistration fixed the recipe that we use on all data sets.}
Our earlier gate allowed new data sets only if version 3 was confirmed on two of the three earlier data sets, and it failed.
We then preregistered UrbanCars anyway, before any of its images was cached or edited (\cref{sec:protocol}).
It fixes version 3 as frozen, a hand-written list of background and object edits, and seeds 500 to 504.
Every last layer on training images or edits chooses $C$ from 0.001 to 10 by worst-class accuracy on val, with class labels only.
The primary baseline is this last layer without edits.

\paragraph{Three earlier data sets show how the method reached its form.}
Waterbirds~\cite{sagawa2020distributionally} tests background edits with a small minority group, since only 56 training waterbirds stand on land.
CelebA~\cite{liu2015deep}, with the label blond hair and the spurious attribute male, tests edits of the person, which can also change the hair.
MetaShift Cats vs Dogs~\cite{liang2022metashift}, with the attribute indoor, tests a third shortcut with automatic lists only.
Our MetaShift split differs from that of SubpopBench~\cite{yang2023change}, so its numbers are not comparable with published ones.

\paragraph{Post hoc, we ran the UrbanCars recipe unchanged on the three earlier data sets.}
Their preregistered tests had fixed $C = 1$ for every last layer.
After all their results were known, we amended our post hoc protocol and tagged it in git before any of these runs.
The runs reuse the networks and test images of the version-3 tests, seeds 400 to 404.
These test splits had been read before, so their columns in \cref{tab:latest} are post hoc.\looseness=-1

\paragraph{Each baseline removes one part of the method.}
All arms share the ERM network, the last-layer fit and the number of rows (\cref{sec:setup-baselines}).
Class-balanced last-layer retraining alone raised \wga{} in SubpopBench~\cite{yang2023change}, so the primary baseline is the tuned last layer without edits.
In the earlier preregistered tests with $C = 1$, it was ERM on Waterbirds and MetaShift and the untuned last layer on CelebA.
The unchecked policy keeps the weights of \method{} but reads no check.
The ALIA filter~\cite{dunlap2023diversify}, an agreement filter and an error filter in the style of ASPIRE~\cite{ghosh2024aspire} select edits without a guarantee.
Two references read more than the method: shortcut-aware instructions read the evaluator's record, and last layers fitted on half of val~\cite{kirichenko2023last,qiu2023simple} read val images.

\paragraph{Preregistered and post hoc results are reported apart.}
Each run trains or reuses ERM networks on five seeds and evaluates them on the same test images.
We report test \wga{} and the mean paired difference in points, with a 95\% percentile bootstrap interval over seeds in brackets.
A preregistered question is confirmed when the mean and the lower end of the interval are above zero.
For the hand-written lists, this rule replaced fixed val margins after Waterbirds missed two of them (\cref{sec:protocol-guided}).
We also give paired t intervals and never call a post hoc result confirmed.
\Cref{sec:protocol,sec:setup} give the order of events, each choice guided by group labels, and all settings.\looseness=-1

\begin{table*}[t]
  \caption{\textbf{Under one recipe, certified automatic edits beat the tuned no-edit last layer on UrbanCars and Waterbirds, about as much as hand-written edits. On CelebA they equalled it, and hand-written edits were better. On MetaShift they did not beat it.}
    Test WGA (\%, mean over five seeds). UrbanCars is a preregistered test. Waterbirds, CelebA and MetaShift are post hoc, and their test splits had been read before.
    Every last layer fitted on training images or edits chose $C$ from 0.001 to 10 by worst-class accuracy on val, with class labels only. The val-trained last layers (\dag) use $C = 1$.
    The arms trained on edits often chose the lowest value, 0.001, in 23 of 40, 9 of 40, 0 of 40 and 6 of 35 runs.
    The automatic edits chose it in 5, 3, 0 and 2 of 5 seeds, the no-edit last layer in 4, 0, 0 and 0. The val optimum may lie below the grid.
    \dag:~fitted on half of val, which is group-balanced on UrbanCars and balanced by background within each class on Waterbirds.
    Bold: best of a column without \dag. n/a: no hand-written list.
    $\Delta$: automatic minus no edits, paired, in points, with 95\% bootstrap and t intervals.
    $\star$:~preregistered primary, confirmed. The earlier preregistered tests used $C = 1$ (\cref{tab:main}).}
  \label{tab:latest}
  \centering
  \footnotesize
  \setlength{\tabcolsep}{4pt}
  \renewcommand{\arraystretch}{0.85}
  \begin{tabular*}{0.92\textwidth}{@{\extracolsep{\fill}}lcccc@{}}
    \toprule
    Method & UrbanCars & Waterbirds & CelebA & MetaShift \\
    & {\scriptsize preregistered, seeds 500--504} & {\scriptsize post hoc, seeds 400--404} & {\scriptsize post hoc, seeds 400--404} & {\scriptsize post hoc, seeds 400--404} \\
    \midrule
    ERM & 20.5 & 79.4 & 47.1 & 76.0 \\
    Last layer, no edits & 23.4 & 80.3 & 69.3 & 77.6 \\
    \midrule
    \method{}, automatic edits (v3) & 62.9\smash{$^\star$} & \textbf{88.9} & 70.2 & 76.3 \\
    \method{}, hand-written edits & 60.3 & 88.6 & \textbf{81.4} & n/a \\
    \midrule
    Class flips, unchecked (GCIA's design) & \textbf{82.9} & 87.1 & 56.7 & 76.9 \\
    Last layer on val (DFR-style)\smash{\textsuperscript{\dag}} & 83.2 & 88.5 & 50.9 & 72.0 \\
    \midrule
    ALIA filter & 26.9 & 80.7 & 70.3 & 76.5 \\
    Agreement filter & 40.0 & 85.6 & 70.2 & \textbf{77.7} \\
    Error filter (ASPIRE-style) & 12.0 & 30.2 & 15.8 & 25.5 \\
    Unchecked policy & 21.9 & 69.2 & 64.1 & 72.6 \\
    \midrule
    $\Delta$ automatic $-$ no edits & $+$39.5\,{\scriptsize[$+$36.8, $+$41.9]} & $+$8.6\,{\scriptsize[$+$7.1, $+$10.7]} & $+$0.9\,{\scriptsize[$-$1.7, $+$3.4]} & $-$1.2\,{\scriptsize[$-$4.1, $+$1.6]} \\
    \quad paired t interval & {\scriptsize[$+$35.4, $+$43.6]} & {\scriptsize[$+$5.8, $+$11.5]} & {\scriptsize[$-$3.3, $+$5.1]} & {\scriptsize[$-$5.7, $+$3.3]} \\
    \bottomrule
  \end{tabular*}
\end{table*}

\subsection{Results}
\label{sec:exp-results}

\begin{figure}[t]
  \centering
  \includegraphics{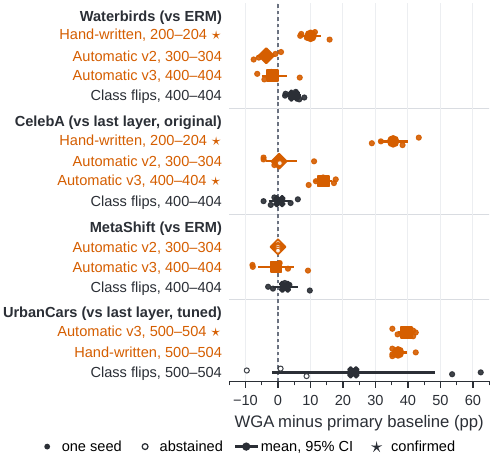}
  \caption{\textbf{\method{} raised test \wga{} over the preregistered primary baseline in every seed on UrbanCars, with the hand-written lists, and with v3 on CelebA. The other automatic tests stayed near or below zero.}
    Orange: \method{}. Every orange row is a preregistered primary test on fresh seeds, except the UrbanCars hand-written row, a secondary comparison.
    Black: certified class flips, a secondary arm with no preregistered direction.
    UrbanCars baseline: the no-edit last layer, with $C$ tuned on val in the same way. Other data sets: $C = 1$.
    Intervals: 95\% bootstrap over five seeds. $\star$: confirmed. Open: abstained. Values in \cref{tab:main,tab:urbancars}.}
  \label{fig:wga-seeds}
\end{figure}

\paragraph{The preregistered record: UrbanCars, the hand-written lists and version 3 on CelebA were confirmed.}
The earlier preregistered tests used $C = 1$ (\cref{fig:wga-seeds} and \cref{tab:main}).
With hand-written lists, \wga{} rose by $+10.0$ $[+7.4, +13.2]$ on Waterbirds and $+35.4$ $[+31.2, +40.0]$ on CelebA.
Version 2 of the automatic lists failed on all three data sets.
Version 3, which names the class, was confirmed on CelebA only, by $+14.0$ $[+11.2, +16.8]$, so our gate for new data sets failed.
On UrbanCars, with the tuned last layer, version 3 was confirmed by $+39.5$ $[+36.8, +41.9]$.
\Cref{sec:s-primary,sec:s-urbancars} give every primary test, its t interval and the Bonferroni check.

\paragraph{Q4, preregistered on UrbanCars: certified automatic edits raised \wga{} as much as hand-written edits.}
Without being told either shortcut, the generator ranked the background setting first and the surrounding objects second.
\method{} with version 3 raised \wga{} from 23.4 to 62.9 over the tuned last layer without edits (\cref{tab:latest}).
The gain was positive in 5 of 5 seeds, with a t interval of $[+35.4, +43.6]$, and the certificate was reached in every seed.
The hand-written list, run through the same editor, reached 60.3.
The automatic list was 2.6 points above it, $[+0.3, +4.8]$, but its t interval $[-1.0, +6.2]$ contains zero.
The edits shrank the background gap of Whac-A-Mole~\cite{li2023whac} from $-12.5$ to $-5.7$ points, but not the object gap (\cref{sec:s-urbancars}).

\paragraph{Q2 and Q4, post hoc on Waterbirds: automatic and hand-written edits gained about equally.}
Automatic edits raised \wga{} from 80.3 to 88.9, by $+8.6$ $[+7.1, +10.7]$, in 5 of 5 seeds.
Hand-written edits reached 88.6, and the automatic edits were 0.3 points above them, $[-1.3, +2.1]$.
The hand-written Waterbirds list used another editor (\cref{sec:setup-editors}).
Against ERM, the automatic edits changed \wga{} by $-1.7$ with $C = 1$ and by $+9.5$ $[+6.5, +11.9]$ with tuned $C$.
With $C = 1$, version 3 had raised landbirds on water and lowered waterbirds on land (\cref{sec:s-groups}).

\paragraph{Q2 and Q4, post hoc on CelebA: hand-written edits beat the tuned last layer, and automatic edits equalled it.}
The tuned no-edit last layer raised \wga{} from 47.1 for ERM to 69.3.
Automatic edits reached 70.2, $+0.9$ $[-1.7, +3.4]$ above it.
Hand-written edits reached 81.4, $+12.0$ $[+8.2, +16.3]$ above it, in 5 of 5 seeds.
So the preregistered version-3 gain of $+14.0$ was over the $C = 1$ baseline.\looseness=-1

\paragraph{Q4, post hoc on MetaShift: no arm clearly beat the tuned last layer without edits.}
Automatic edits reached 76.3, $-1.2$ $[-4.1, +1.6]$ against 77.6 for this baseline.
The best arm, the agreement filter, was 0.2 points above it.
With $C = 1$, version 3 had lowered both dog groups and raised both cat groups (\cref{sec:s-groups}).
In 4 of 5 seeds, its weights put 0.39 to 0.50 on one lighting or mist edit.
The certificate acts on the label, not on the groups that the edits help, and these readings are not tested causes (\cref{sec:s-rates}).

\paragraph{Q6: unchecked class flips beat the automatic edits only on UrbanCars, and lost on CelebA.}
Before any version-3 result, we added class flips in the design of GCIA~\cite{nafisi2026gcia}, without group labels, as a secondary arm with no preregistered direction.
On UrbanCars, unchecked flips reached 82.9, 20.0 points above \method{}, $[+16.5, +25.1]$, while certified flips abstained in 3 of 5 seeds.
On CelebA, flips fell 12.7 points below the tuned last layer, and \method{} was 13.6 points above them, $[+9.9, +16.4]$.
On Waterbirds, \method{} was 1.8 points above them, $[+0.6, +3.2]$, with a t interval $[-0.1, +3.8]$ that contains zero, and on MetaShift it was level.
On the three earlier data sets, certified flips gave the same \wga{} as unchecked flips.\looseness=-1

\paragraph{Last layers trained on val images were strong where val is group-balanced.}
These references fit on val images, which \method{} uses only to choose $C$.
On UrbanCars, val has 125 images per group, and they reached 83.2 and 83.5, 20.3 points above \method{}, $[+16.2, +26.7]$.
On Waterbirds, val is balanced by background within each class, and they reached 88.5 and 88.0, level with \method{}.
On CelebA and MetaShift, they reached at most 50.9 and 72.0.
\method{} was 19.3 points above them on CelebA, $[+16.7, +21.4]$, and 4.3 points on MetaShift, with a t interval that contains zero.

\paragraph{The tuned $C$ often sat at the grid's lowest value for the arms trained on edits.}
On UrbanCars, these arms chose $C = 0.001$ in 23 of 40 runs.
They chose it in 9 of 40 runs on Waterbirds, 6 of 35 on MetaShift and none on CelebA.
In the same order, \method{} with automatic edits chose it in 5, 3, 2 and 0 of 5 seeds.
The last layer without edits chose it in 4, 0, 0 and 0 of 5 seeds.
On UrbanCars and Waterbirds, the balance of val makes this choice of $C$ partly group-balanced, although it reads no group labels.

\paragraph{Q1: no trap entered a certified policy.}
None of the 112 policies certified in our earlier test runs, at any budget, contains one of the two traps of its list.
None of the 20 certified on UrbanCars does either.
The checker reads 87\% to 100\% of trap edits as changed in the class they target, so the screen drops them (\cref{sec:ranking}).
The traps flip the ERM prediction, so unchecked weights favor them, and their label changes amplify the shortcut (\cref{prop:ratio}).
Under the one recipe, the unchecked policy stayed below \method{} with automatic edits on all four data sets (\cref{tab:latest}).\looseness=-1

\paragraph{Post hoc: the advantage over the unchecked policy comes mainly from keeping the traps out.}
With $C = 1$, we reran the unchecked hand-written lists without their two traps (\cref{tab:posthoc}).
This unchecked policy is 2.3 points above \method{} on Waterbirds, and 4.8 points below on CelebA with an interval that contains zero.
So the certificate's value is its bound on label changes, not clearly extra accuracy over unchecked edits without traps.
Estimated from all cached checker verdicts, every certified mixture of the earlier data sets stays below $\eps$ (\cref{tab:s-bounds,tab:s-weaktraps}).

\paragraph{Q3: the screen and the checks carry the gain, while a looser $\eps$ or another $\alpha$ changes only the number of checks.}
On the development split, without the screen, the traps enter the mixture, the test refuses it, and the method returns the ERM network (\cref{tab:ablation,sec:ranking}).
With $\eps = 0.3$, $\alpha = 0.01$ or $\alpha = 0.2$, \wga{} is identical, because the mixture is fixed before the test.
With $\eps = 0.1$, only 3 of 10 runs certified.
One-way-push weights beat flip-rate weights by 3.5 points on Waterbirds, but not on CelebA.
A smaller budget can make the method abstain, as version 3 did in every test seed at $B = 128$ (\cref{tab:budget}).
Twice the chosen budget gave the same \wga{} in every seed.

\paragraph{Q5: on CelebA, naming the class removed the label changes of the gender edits.}
With the generic closing sentence, the checker read up to 38.5\% of the gender edits as a change of the hair class (\cref{fig:checker-rates}).
With the class named, it read none, and the weights gave the gender edits only 0.018 to 0.086.
The largest weight in 3 of 5 seeds, 0.19 to 0.28, went to a candlelit lighting edit.
It flipped ERM on 85.8\% of blond val images, as often as the black-hair trap, but the checker read 5.6\% as changed.
Nobody audited these edits, so some gain may come from hair that is no longer blond.

\paragraph{Q7: leaving a few images unedited brings the shortcut back.}
On the CelebA development split, leaving a random 8.9\% of images unedited cost 14.5 to 20.2 points of \wga{} (\cref{tab:s-eligibility}).
\Cref{prop:unedited} predicts this direction, and this group-labeled diagnostic chose the final CelebA version.

\paragraph{Q8: the certificate is cheap, and the edit bank is the main cost.}
Version-3 checks took 0.53 to 0.95 GPU-hours per earlier data set, the edit bank 92 to 95\% of the total (\cref{tab:s-compute3}).\looseness=-1

\section{Limitations}
\label{sec:limitations}

\paragraph{On UrbanCars, our only fresh test, unchecked class flips and val-trained last layers beat \method{}.}
Certified class flips abstained in 3 of 5 seeds, as the checker read about 15\% of SUV-to-sedan flips as unchanged.
Against ERM, edits narrowed the background gap by 6.9 points and the object gap by 0.2, whose interval contains zero (\cref{sec:s-limits}).\looseness=-1

\paragraph{On the three earlier data sets, the tuned setup is post hoc.}
Their preregistered tests, with $C = 1$, confirmed the hand-written lists on Waterbirds and CelebA, but of the automatic lists only version 3 on CelebA (\cref{tab:main}).
With tuned last layers, the version-3 gain vanished, but hand-written edits still gained (\cref{tab:latest}).
On MetaShift, no arm clearly beat the no-edit last layer.
Waterbirds val is partly group-balanced, which helps choose $C$.
The Waterbirds hand-written list also used another editor, which confounds the comparison with automatic lists.\looseness=-1

\paragraph{Arms trained on edits often chose the lowest $C$.}
\method{} did so in 5, 3 and 2 of 5 seeds on UrbanCars, Waterbirds and MetaShift, so its val optimum may lie lower (\cref{tab:latest}).

\paragraph{The certificate bounds label changes as the checker reads them.}
No person checked its verdicts.
The CelebA label checker failed two conditions of its gate, which under the original protocol would have blocked the test run (\cref{tab:s-gate}).
The MetaShift and UrbanCars checkers had no validation, and the Waterbirds pair checker was not validated on FLUX.2 edits.
The MetaShift checker misses edits that remove the dog, and misread sources go unchecked (\cref{sec:s-limits}).\looseness=-1

\paragraph{The certificate bounds the mixture, not each instruction.}
In 19 of 112 certified test policies, none hand-written, an instruction above $\eps$ has weight up to 0.229 (post hoc, \cref{tab:s-bounds-eps}).\looseness=-1

\paragraph{The analysis and the tasks are narrow.}
\Cref{prop:unedited} assumes that edits show the attribute through features that real photos do not have, which is untested.
We tested only binary tasks, and each class needs at least 18 clean checks.

\paragraph{The hand-written lists were developed with val group labels.}
We chose among Waterbirds versions 1 to 6 and CelebA versions 1 to 4 by val \wga{}.
Seven of the 12 Waterbirds instructions come from ALIA~\cite{dunlap2023diversify}.
So Q2 confirms on fresh seeds a design chosen with group labels (\cref{sec:protocol-guided}).
SAGE~\cite{luo2026sage}, also without group labels, reports 89.5 and 85.7, above our preregistered results (\cref{sec:s-published}).

\paragraph{Earlier confirmations reuse test images and have five seeds each.}
We designed version 3 after the version-2 test results, partly with group-labeled val probes (\cref{sec:protocol-reuse}).
On the earlier data sets, post hoc $t$ intervals contain zero for 21 comparisons whose bootstrap interval excludes zero (\cref{tab:s-tchange,tab:s-posthoc-diff,sec:s-latest}).
On UrbanCars, preregistered $t$ intervals do so for 4 more (\cref{tab:s-uc-paired}).\looseness=-1

\paragraph{Gender edits of face photos need care.}
On CelebA, the edits change the apparent gender of real people, which can make misleading images.
The CelebA gender attribute is binary and does not describe every person.
We used the edits only to train a classifier and will release the code, instructions, seeds and image indices that regenerate them, not the images, as the CelebA terms forbid redistribution.

\section{Conclusion}
\label{sec:conclusion}

Edits that remove a shortcut can change the label, and confidence filters do not bound how often.
In \method{}, generated edits are used only after a per-class betting test bounds the label-change rate the checker reads.
On UrbanCars, the generator ranked the background first without being told it.
In a preregistered test, its certified edits beat a tuned no-edit last layer and matched hand-written edits.
Post hoc, they did the same on Waterbirds, only equalled this baseline on CelebA, and did not beat it on MetaShift.
Unchecked class flips did better only on UrbanCars, and validation-trained last layers did well where validation images balance the shortcut.
In every preregistered test, no certified mixture held a planted label-changing edit.
A next step is to certify mixtures of edits that keep the label and class flips.\looseness=-1

\section*{LLM Usage Statement}

\paragraph{Language models are parts of the method.}
Qwen2.5-VL-7B-Instruct~\cite{bai2025qwen25vl} writes the image captions and is the checker of every edit (\cref{sec:setup-checkers}).
Qwen2.5-32B-Instruct-AWQ~\cite{yang2024qwen25} writes the automatic candidate lists from the captions (\cref{sec:generator}).
The editor FLUX.2 [klein]~\cite{bfl2026flux2klein} uses Qwen3-8B~\cite{yang2025qwen3} as its text encoder.
The outputs of these models are part of the experiments, and the paper reports them as results.

\paragraph{An AI coding agent helped with the code, the experiments and the writing.}
We used Claude Code (Anthropic) with the model Claude Opus 5.5, which worked in our code repository under our direction.
It wrote code for the experiments and the analysis, and it prepared and monitored the experiment runs.
It drafted the analysis reports, the tables, the figures and the text of this paper and its appendix.
Every number in the paper was taken from the result files and analysis outputs of the project.
We directed the research questions, the preregistrations and the decisions on the final claims, and we take full responsibility for the content.

{
    \small
    \bibliographystyle{ieeenat_fullname}
    \bibliography{main}
}

\clearpage
\setcounter{table}{0}\setcounter{figure}{0}
\renewcommand{\thetable}{S\arabic{table}}\renewcommand{\theHtable}{S\arabic{table}}
\renewcommand{\thefigure}{S\arabic{figure}}\renewcommand{\theHfigure}{S\arabic{figure}}
\clearpage
\appendix

\setcounter{proposition}{0}
\def\theHproposition{supp.\arabic{proposition}}
\setcounter{lemma}{0}
\def\thelemma{S\arabic{lemma}}
\def\theHlemma{supp.\arabic{lemma}}
\newcommand{\thmc}{\mu_{\mathrm{core}}}
\newcommand{\thsc}{\sigma_{\mathrm{core}}}
\newcommand{\thms}{\mu_{\mathrm{sp}}}
\newcommand{\thss}{\sigma_{\mathrm{sp}}}
\newcommand{\thzc}{z_{\mathrm{core}}}
\newcommand{\thzs}{z_{\mathrm{sp}}}
\newcommand{\thze}{z_{\mathrm{ed}}}
\newcommand{\thwc}{w_{\mathrm{core}}}
\newcommand{\thws}{w_{\mathrm{sp}}}

\section{Proofs and their numerical check}
\label{sec:proofs}

This section proves the three propositions of the main text and the validity of the per-class certificate.
\Cref{sec:proofs-check} compares every closed form with a simulation.
The propositions use a stylized two-feature model.
The validity of the certificate does not depend on this model.

\subsection{The two-feature model}
\label{sec:proofs-model}

\paragraph{Each image has a core feature and a spurious feature.}
In this section the labels are coded $y \in \{-1,+1\}$, with equal class weight, as in our class-balanced last layer.
The spurious attribute is $a \in \{-1,+1\}$, with $P(a = y) = \rho > 1/2$ in training.
We write $r_0 = 2\rho - 1 = \mathbb{E}[a y]$ for the correlation of attribute and label in the real training images.
A real image has two features,
\begin{equation}
  \thzc = \thmc\, y + \thsc\, \xi_{\mathrm{core}}, \qquad
  \thzs = \thms\, a + \thss\, \xi_{\mathrm{sp}},
  \label{eq:s-features}
\end{equation}
where $\xi_{\mathrm{core}}$ and $\xi_{\mathrm{sp}}$ are independent standard normal noise, independent of $(y, a)$, and
$\thmc, \thsc, \thms, \thss > 0$.

\paragraph{The head is the population least-squares head.}
The last layer is $w = \Sigma^{-1}\, \mathbb{E}[z\, y]$ with $\Sigma = \mathbb{E}[z z^\top]$ and no bias.
We use it because it has a closed form.
The numerical check also fits a logistic head (\cref{sec:proofs-check}).
Its values differ, but the effects have the same direction.

\paragraph{An edit policy moves the attribute and may change the label.}
For every training row, the policy draws two signs independently of $(y, a)$ and of the noise.
The sign $f$ is $-1$ with probability $q$: the edit moves $a$ to the other value.
The sign $s$ is $-1$ with probability $\delta$: the edit shows the other class, while the training label stays $y$.
The edited row has the features $\thzc' = \thmc\, y s + \thsc \xi'_{\mathrm{core}}$ and $\thzs' = \thms\, a f + \thss \xi'_{\mathrm{sp}}$
with fresh noise.
We write
\begin{equation}
  r = r_0 (1 - 2q), \qquad \kappa = 1 - 2\delta .
  \label{eq:s-r-kappa}
\end{equation}
The number $r$ is the correlation of attribute and label that the edits leave.
In this model $\delta$ is the true label-change rate, so the checker is taken to be exact.

\subsection{Proposition 1: what the head relies on}
\label{sec:proofs-p1}

\begin{proposition}[Reliance ratio]
\label{prop:s-reliance}
Let every training row be an edit, and let $0 \le \delta < 1/2$.
The least-squares head has the weights
\begin{equation}
  \begin{aligned}
  \thwc &= \frac{\thmc\, \kappa\, [\thss^2 + \thms^2 (1 - r^2)]}{D}, \\
  \thws &= \frac{\thms\, r\, [\thsc^2 + \thmc^2 (1 - \kappa^2)]}{D},
  \end{aligned}
  \label{eq:s-weights}
\end{equation}
where $D = (\thmc^2 + \thsc^2)(\thms^2 + \thss^2) - \thmc^2 \thms^2 \kappa^2 r^2 > 0$.
So the reliance ratio $t = \thws / \thwc$ is
\begin{equation}
  t(r, \kappa) = \frac{\thms\, r\, [\thsc^2 + \thmc^2 (1 - \kappa^2)]}{\thmc\, \kappa\, [\thss^2 + \thms^2 (1 - r^2)]} .
  \label{eq:s-t}
\end{equation}
(a) $t = 0$ exactly when $r = 0$, that is, when $q = 1/2$.
(b) For fixed $r > 0$, $t$ increases strictly with $\delta$.
(c) If $0 \le r$ and $\delta \le \varepsilon < 1/2$, then $t \le t(r, 1 - 2\varepsilon)$.
\end{proposition}

\begin{proof}
All features and the label have mean zero, so the second moments are the covariances.
Because $s$ and $f$ are independent of $(y, a)$ and of each other,
$\mathbb{E}[\thzc' y] = \thmc \mathbb{E}[s] = \thmc \kappa$ and
$\mathbb{E}[\thzs' y] = \thms \mathbb{E}[a y]\, \mathbb{E}[f] = \thms r$.
The variances are $\mathbb{E}[\thzc'^2] = \thmc^2 + \thsc^2$ and $\mathbb{E}[\thzs'^2] = \thms^2 + \thss^2$.
The cross moment is $\mathbb{E}[\thzc' \thzs'] = \thmc \thms\, \mathbb{E}[y a]\, \mathbb{E}[s]\, \mathbb{E}[f] = \thmc \thms \kappa r$.
The determinant of this $2 \times 2$ matrix is $D$.
Since $\kappa^2 r^2 \le 1$, $D \ge \thsc^2 \thms^2 + \thmc^2 \thss^2 + \thsc^2 \thss^2 > 0$.
Inverting the matrix and multiplying with $(\thmc \kappa, \thms r)$ gives \cref{eq:s-weights}.
Their ratio is \cref{eq:s-t}.

(a) The factor $\thsc^2 + \thmc^2 (1 - \kappa^2)$ is at least $\thsc^2 > 0$.
The factors $\thmc \kappa$ and $\thss^2 + \thms^2 (1 - r^2)$ are positive for $\delta < 1/2$ and $|r| \le 1$.
So $t = 0$ exactly when $r = 0$.
Since $r_0 > 0$, $r = 0$ exactly when $q = 1/2$.

(b) As $\delta$ grows on $[0, 1/2)$, $\kappa$ falls on $(0, 1]$.
Then the factor $1 - \kappa^2$ in the numerator grows and the factor $\kappa$ in the denominator falls.
All factors are positive, so $t$ increases strictly when $r > 0$.

(c) $\delta \le \varepsilon$ gives $\kappa \ge 1 - 2\varepsilon > 0$, and (b) gives the bound for $r > 0$.
For $r = 0$ both sides are zero.
\end{proof}

\paragraph{Label-changing edits weaken the core feature and leave the spurious one.}
A label-changing edit lowers the covariance of the core feature and the training label from $\thmc$ to $\thmc \kappa$.
It does not change the covariance $\thms r$ of the spurious feature and the label.
The head then moves weight from the core feature to the spurious feature.

\subsection{Proposition 2: worst-group accuracy}
\label{sec:proofs-p2}

\begin{proposition}[Worst-group accuracy]
\label{prop:s-wga}
Let a head put the weights $\thwc > 0$ and $\thws = t\, \thwc$ with $t \ge 0$ on the two features, with bias zero.
On real test images from \cref{eq:s-features}, the worst groups are those with $a = -y$, and
\begin{equation}
  \mathrm{WGA}(t) = \Phi\!\left( \frac{\thmc - t\, \thms}{\sqrt{\thsc^2 + t^2 \thss^2}} \right),
  \label{eq:s-wga}
\end{equation}
where $\Phi$ is the standard normal distribution function.
$\mathrm{WGA}(t)$ decreases strictly in $t$ for $t \ge 0$.
For the head of \cref{prop:s-reliance} with $r \ge 0$ and $\delta \le \varepsilon < 1/2$,
$\mathrm{WGA} \ge \mathrm{WGA}(t(r, 1 - 2\varepsilon))$.
\end{proposition}

\begin{proof}
Take a test image with $y = +1$ and $a = -1$.
Its score $\thwc \thzc + \thws \thzs$ is normal with mean $\thwc \thmc - \thws \thms$ and variance $\thwc^2 \thsc^2 + \thws^2 \thss^2$.
The image is classified correctly when the score is positive.
Dividing by $\thwc > 0$ gives \cref{eq:s-wga}.
The group $y = -1$, $a = +1$ has the same accuracy by symmetry.
The groups with $a = y$ have the accuracy $\Phi((\thmc + t\thms) / \sqrt{\thsc^2 + t^2 \thss^2})$, which is at least
\cref{eq:s-wga} for $t \ge 0$.
The derivative of the argument of $\Phi$ in \cref{eq:s-wga} is
$-(\thms \thsc^2 + t\, \thmc \thss^2) / (\thsc^2 + t^2 \thss^2)^{3/2}$, which is negative for $t \ge 0$.
The last claim follows from \cref{prop:s-reliance}(c), since $\thwc > 0$ when $\kappa > 0$.
\end{proof}

\paragraph{The certificate turns a bound on label changes into a bound on worst-group accuracy.}
\Cref{prop:s-validity} below shows that the per-class certificate is issued while some class rate is at least
$\varepsilon$ with probability at most $\alpha$.
In the model, every class has the same rate $\delta$.
So the probability that the certificate is issued and $\mathrm{WGA} < \mathrm{WGA}(t(r, 1 - 2\varepsilon))$ is at most $\alpha$.
The bound holds for the residual correlation $r$ that the policy leaves.
It says nothing when the method abstains.
It also assumes an exact checker, while the certificate bounds the rate of label changes as the checker reads them.

\subsection{Proposition 3: why every image must be edited}
\label{sec:proofs-p3}

\paragraph{An edited image shows its attribute through features of the editor.}
We add a third feature $\thze$, a direction that the editor uses to render the attribute and that real images do not use.
A share $u$ of the training rows stays unedited.
An unedited row is a real image: $\thzs = \thms a + \thss \xi_{\mathrm{sp}}$ and $\thze = \sigma_{\mathrm{ed}} \xi_{\mathrm{ed}}$.
An edited row has $\thzs = \thss \xi_{\mathrm{sp}}$ (noise only) and $\thze = \mu_{\mathrm{ed}}\, a f + \sigma_{\mathrm{ed}} \xi_{\mathrm{ed}}$,
with $\mu_{\mathrm{ed}}, \sigma_{\mathrm{ed}} > 0$.
Every row has $\thzc = \thmc y + \thsc \xi_{\mathrm{core}}$.
The edits move the attribute for half the images and change no label ($q = 1/2$, $\delta = 0$).
On real test images $\thze$ is noise only.

\begin{proposition}[Unedited share]
\label{prop:s-unedited}
In this model the least-squares head puts zero weight on $\thze$, and its reliance ratio on the real-image feature $\thzs$ is
\begin{equation}
  t(u) = \frac{u\, \thms\, r_0\, \thsc^2}{\thmc \left[ \thss^2 + u\, \thms^2 (1 - u\, r_0^2) \right]} .
  \label{eq:s-tu}
\end{equation}
The ratio $t(u)$ is zero at $u = 0$, increases strictly on $[0, 1]$, and equals the no-edit value $t(r_0, 1)$ of
\cref{eq:s-t} at $u = 1$.
It satisfies the lower bound
\begin{equation}
  t(u) \ge \frac{r_0\, \thsc^2}{\thmc \thms} \cdot \frac{u}{u + \thss^2 / \thms^2} .
  \label{eq:s-tu-bound}
\end{equation}
The worst-group accuracy on real test images is $\mathrm{WGA}(t(u))$ of \cref{eq:s-wga}, so it decreases strictly in $u$.
\end{proposition}

\begin{proof}
Let $e = 1$ mark an edited row, with $P(e = 1) = 1 - u$, independent of everything else.
The moments with the label are
$\mathbb{E}[\thzc y] = \thmc$,
$\mathbb{E}[\thzs y] = u\, \thms \mathbb{E}[a y] = u\, \thms r_0$, and
$\mathbb{E}[\thze y] = (1 - u)\, \mu_{\mathrm{ed}}\, \mathbb{E}[a y]\, \mathbb{E}[f] = 0$, because $q = 1/2$ gives $\mathbb{E}[f] = 0$.
The second moments are
$\mathbb{E}[\thzc^2] = \thmc^2 + \thsc^2$,
$\mathbb{E}[\thzs^2] = u\, \thms^2 + \thss^2$ and
$\mathbb{E}[\thzc \thzs] = u\, \thmc \thms r_0$.
The cross moment $\mathbb{E}[\thzc \thze]$ is $(1-u)\, \thmc \mu_{\mathrm{ed}} \mathbb{E}[y a]\, \mathbb{E}[f] = 0$.
The cross moment $\mathbb{E}[\thzs \thze]$ is zero, because the signal parts of $\thzs$ and $\thze$ never occur in the same row
and the noises are independent.
So the second-moment matrix is block diagonal, and the entry of $\thze$ in $\mathbb{E}[z y]$ is zero.
Hence the weight of $\thze$ is zero.
Solving the remaining $2 \times 2$ system gives weights proportional to
$\thmc [\thss^2 + u \thms^2 (1 - u r_0^2)]$ and $u\, \thms r_0 \thsc^2$, with the same positive determinant.
Their ratio is \cref{eq:s-tu}.

Write $t(u) = A u / g(u)$ with $A = \thms r_0 \thsc^2 / \thmc$ and $g(u) = \thss^2 + \thms^2 u - \thms^2 r_0^2 u^2$.
Since $r_0 < 1$, $g(u) > 0$ on $[0, 1]$.
The derivative is $t'(u) = A\, (\thss^2 + \thms^2 r_0^2 u^2) / g(u)^2 > 0$.
At $u = 1$, \cref{eq:s-tu} equals \cref{eq:s-t} with $r = r_0$ and $\kappa = 1$.
Since $g(u) \le \thss^2 + \thms^2 u$, we get $t(u) \ge A u / (\thss^2 + \thms^2 u)$, which is \cref{eq:s-tu-bound}.
On a real test image $\thze$ is noise and has zero weight.
So the score is the score of \cref{prop:s-wga}, and $\mathrm{WGA}(t(u))$ decreases in $u$ because $t$ does.
\end{proof}

\paragraph{A clean spurious feature makes a small unedited share costly.}
By \cref{eq:s-tu-bound}, $t$ reaches at least half of $r_0 \thsc^2 / (\thmc \thms)$ once $u \ge \thss^2 / \thms^2$.
This share is small when the spurious feature has little noise.
Only $u = 0$ removes the reliance on the real-image feature.
In the illustration of \cref{sec:proofs-check} ($\thss^2 / \thms^2 = 0.09$), a 10\% unedited share lowers WGA from 0.841 to 0.691.
These parameters were chosen for illustration and not fitted to any data.

\subsection{Validity of the per-class certificate}
\label{sec:proofs-validity}

\paragraph{Each class has its own betting test.}
Classes are now coded $c \in \{0, 1\}$, as in the method.
Before the first test check, the method fixes the edit policy $\pi$, a distribution over the instructions that survived the screen.
For class $c$, let $\delta_c(\pi)$ be the share of policy edits of class-$c$ check-pool sources that the checker reads as a label change.
The checker may read only eligible sources (those it reads as their training label), so the share runs over these sources.
The test of class $c$ observes $X_{c,1}, X_{c,2}, \ldots \in \{0, 1\}$, where $X_{c,i} = 1$ if its $i$-th check reports a label change.
Its wealth after $n$ checks is
\begin{equation}
  K_{c,n} = \prod_{i=1}^{n} \bigl(1 + \lambda (\varepsilon - X_{c,i})\bigr), \qquad \lambda = \frac{b}{1 - \varepsilon},
  \label{eq:s-wealth}
\end{equation}
with $K_{c,0} = 1$ and the bet $b \in (0, 1]$.
The test rejects $H_{0,c}\colon \delta_c(\pi) \ge \varepsilon$ when $K_{c,n} \ge 1/\alpha$.
The policy is certified when the tests of both classes reject.

\paragraph{The analysis treats every test check as a fresh draw.}
Let $\mathcal{F}_0$ hold everything observed before the first test check: the ranking, the screen and $\pi$.
Our analysis uses one assumption.

\noindent\textbf{Assumption A.}
Given $\mathcal{F}_0$ and every check before it, a test check of class $c$ reports a label change with probability $\delta_c(\pi)$.

Assumption A holds exactly when each check draws its instruction from $\pi$ and its source with replacement from the class-$c$ pool.
Our implementation draws the instruction from $\pi$, but takes the sources of each instruction and class in a fixed random order without replacement.
So Assumption A is an idealization, and the design documents name it as one.
The screen's checks are removed from the same per-instruction orders and are never reused by the tests.

\begin{lemma}[Supermartingale]
\label{lem:s-supermartingale}
Under Assumption A and $H_{0,c}$, the wealth $(K_{c,n})_{n \ge 0}$ is a nonnegative supermartingale with $K_{c,0} = 1$,
given $\mathcal{F}_0$, with respect to the information after each class-$c$ check.
\end{lemma}

\begin{proof}
A factor of \cref{eq:s-wealth} is $1 + \lambda \varepsilon > 0$ for a clean check and $1 - \lambda(1 - \varepsilon) = 1 - b \ge 0$ for a label change.
So the wealth is nonnegative.
Checks of the other class may occur between two class-$c$ checks.
By Assumption A and the tower property, $\mathbb{E}[X_{c,n} \mid \text{information after check } n-1] = \delta_c(\pi)$.
So the conditional mean of the $n$-th factor is $1 + \lambda (\varepsilon - \delta_c(\pi)) \le 1$ under $H_{0,c}$.
When the test stops, the wealth stays constant, and a stopped supermartingale is a supermartingale.
\end{proof}

\begin{lemma}[Ville's inequality~\cite{ville1939etude}]
\label{lem:s-ville}
A nonnegative supermartingale $(K_n)$ with $K_0 = 1$ satisfies $P(\exists n\colon K_n \ge 1/\alpha) \le \alpha$.
\end{lemma}

\begin{proof}
Let $\tau$ be the first $n$ with $K_n \ge 1/\alpha$.
For a fixed $N$, optional stopping at the bounded time $\tau \wedge N$ gives $\mathbb{E}[K_{\tau \wedge N}] \le K_0 = 1$.
On $\{\tau \le N\}$, $K_{\tau \wedge N} \ge 1/\alpha$, and $K \ge 0$ elsewhere.
So $P(\tau \le N) / \alpha \le 1$.
Letting $N \to \infty$ gives the claim.
\end{proof}

\begin{proposition}[Validity of the per-class certificate]
\label{prop:s-validity}
Let Assumption A hold and $b \le 1$.
Let the policy be fixed before the first test check, by any rule that may read the ranking and the screen.
Let the classes be checked in any order that depends only on earlier checks, and let the tests stop by any rule.
Then
\begin{equation}
  P\bigl(\text{certified and } \delta_c(\pi) \ge \varepsilon \text{ for some } c\bigr) \le \alpha .
  \label{eq:s-validity}
\end{equation}
No correction for the two classes is needed.
\end{proposition}

\begin{proof}
Condition on $\mathcal{F}_0$.
The event that some class has $\delta_c(\pi) \ge \varepsilon$ is fixed by $\mathcal{F}_0$.
On this event, let $c^\ast$ be the smallest such class.
A certificate needs the test of $c^\ast$ to reject.
By \cref{lem:s-supermartingale,lem:s-ville}, this happens with conditional probability at most $\alpha$.
Taking the expectation over $\mathcal{F}_0$ gives \cref{eq:s-validity}.
The proof is the intersection-union argument~\cite{berger1996bioequivalence}.
\end{proof}

\paragraph{Selection and early stopping do not affect the guarantee.}
The policy depends on the screen, but the guarantee holds conditionally on every policy, because the tests use fresh checks.
The stopping rules (budget spent, remaining budget too small, a pool exhausted) only end a test.
\Cref{lem:s-ville} bounds the wealth over all $n$ at once, so stopping early cannot raise the error.
The same arguments give the validity of the class-flip certificate of the version-3 amendment, which tests flip failures instead of label changes.

\paragraph{The guarantee covers checker verdicts on eligible pool sources only.}
The guarantee is about label changes as the checker reads them, on the eligible check-pool sources.
No person checked the checker's verdicts.
Sources that the checker misreads are edited by the certified policy but are not covered.
The guarantee also rests on Assumption A, which holds only approximately for draws without replacement from class pools of a few hundred images.
For example, the CelebA check pool has 126 eligible blond sources.

\subsection{The arithmetic of the test}
\label{sec:proofs-arith}

\paragraph{Eighteen clean checks reject the null of one class.}
With $\varepsilon = 0.2$ and $b = 0.75$, $\lambda = 0.9375$.
A clean check multiplies the wealth by 1.1875, and a label change multiplies it by 0.25.
The threshold is $1/\alpha = 20$.
\Cref{tab:s-checks-needed} lists the checks a class test needs.
Each label change adds nine checks: the change itself and eight clean checks.
A certified policy needs at least 36 test checks, 18 in each class.

\begin{table}[t]
\centering
\caption{\textbf{Checks needed by one class test.} $\varepsilon = 0.2$, $\alpha = 0.05$, bet 0.75. Computed with the
function \texttt{checks\_needed} of the code.}
\label{tab:s-checks-needed}
\small
\begin{tabular}{lcccc}
\toprule
Label changes seen & 0 & 1 & 2 & 3 \\
\midrule
Clean checks needed & 18 & 26 & 34 & 42 \\
Checks in total & 18 & 27 & 36 & 45 \\
\bottomrule
\end{tabular}
\end{table}

\paragraph{The fixed bet certifies rates well below $\varepsilon$.}
The expected log factor per check at a true rate $p$ is $p \log 0.25 + (1 - p) \log 1.1875$.
The expected log factor is positive only for $p < 0.110$.
Above this rate the wealth drifts down, and a certificate comes only from early runs of clean checks.
So $\varepsilon = 0.2$ is the rate the test protects against, not the rate that it certifies reliably.
On MetaShift with the version-2 list, about 15\% of the checked cat edits were read as label changes.
The certificate was then not reached in 4 of 5 test seeds.

\paragraph{The screen takes its checks from the same budget.}
The screen gives each candidate one check per class with the hand-written lists and version 2, and four with version 3.
With 26 candidates, the version-2 screen can spend 52 checks.
At $B = 64$ it then leaves at most 12 test checks, fewer than the 36 a policy needs.
With version 3 the screen can spend 208 checks, so at $B = 128$ at most 16 candidates are screened.

\subsection{Numerical check}
\label{sec:proofs-check}

\paragraph{A simulation samples the model with fixed parameters.}
The script \texttt{analysis/theory\_check.py} samples the model with $\thmc = \thsc = \thms = 1$, $\thss = 0.3$ and $\rho = 0.95$ ($r_0 = 0.9$).
Each cell uses 400{,}000 training rows and 200{,}000 test images of the minority groups $a = -y$.
It fits the least-squares head and, for comparison, a logistic head without intercept ($C = 10^4$, the first 100{,}000 rows).
For \cref{prop:s-unedited}, the editor feature has the same signal and noise as $\thzs$ ($\mu_{\mathrm{ed}} = \thms$, $\sigma_{\mathrm{ed}} = \thss$).
The gap is $|t_{\mathrm{formula}} - t_{\mathrm{LS}}| / \max(1, t_{\mathrm{formula}})$ for $t$ and the absolute difference for WGA.

\paragraph{The closed forms match the simulation.}
\Cref{tab:s-theory-p12,tab:s-theory-p3} list every cell.
The largest gap is 0.0117 for \cref{prop:s-reliance,prop:s-wga} and 0.0131 for \cref{prop:s-unedited}.
The logistic head gives other values of $t$, because its loss differs.
The logistic head shows the same order: $t$ is zero at $q = 1/2$ and grows with $\delta$.

\begin{table}[t]
\centering
\caption{\textbf{Propositions 1 and 2: formula and simulation agree.} $r = 0.9\,(1 - 2q)$. $t$ from \cref{eq:s-t}
(formula), from the simulated least-squares head (LS) and from a logistic head (log.); WGA from \cref{eq:s-wga} and
simulated with the LS head. Source: \texttt{analysis/theory\_check.md}.}
\label{tab:s-theory-p12}
\footnotesize
\setlength{\tabcolsep}{3.5pt}
\begin{tabular}{ccrrrcc}
\toprule
$q$ & $\delta$ & $t$ formula & $t$ LS & $t$ log. & WGA formula & WGA sim. \\
\midrule
0.00 & 0.0 & 3.214 & 3.192 & 1.436 & 0.055 & 0.056 \\
0.00 & 0.1 & 5.464 & 5.448 & 2.793 & 0.010 & 0.010 \\
0.00 & 0.2 & 8.786 & 8.889 & 4.610 & 0.003 & 0.003 \\
0.00 & 0.3 & 14.786 & 14.953 & 7.715 & 0.001 & 0.001 \\
0.25 & 0.0 & 0.507 & 0.504 & 0.438 & 0.687 & 0.689 \\
0.25 & 0.1 & 0.862 & 0.859 & 0.795 & 0.553 & 0.553 \\
0.25 & 0.2 & 1.386 & 1.395 & 1.284 & 0.361 & 0.358 \\
0.25 & 0.3 & 2.332 & 2.314 & 2.075 & 0.137 & 0.141 \\
0.50 & 0.0 & 0.000 & 0.002 & $-$0.004 & 0.841 & 0.841 \\
0.50 & 0.1 & 0.000 & 0.005 & 0.010 & 0.841 & 0.840 \\
0.50 & 0.2 & 0.000 & $-$0.001 & $-$0.010 & 0.841 & 0.841 \\
0.50 & 0.3 & 0.000 & 0.007 & 0.008 & 0.841 & 0.839 \\
\bottomrule
\end{tabular}
\end{table}

\begin{table}[t]
\centering
\caption{\textbf{Proposition 3: a small unedited share brings back the shortcut.} $q = 1/2$, $\delta = 0$. $t$ from
\cref{eq:s-tu} and from the simulated least-squares head; WGA on real test images. Source:
\texttt{analysis/theory\_check.md}.}
\label{tab:s-theory-p3}
\footnotesize
\begin{tabular}{lcccc}
\toprule
$u$ & $t$ formula & $t$ LS & WGA formula & WGA sim. \\
\midrule
0.00 & 0.000 & 0.004 & 0.841 & 0.842 \\
0.02 & 0.164 & 0.177 & 0.798 & 0.795 \\
0.05 & 0.326 & 0.330 & 0.749 & 0.747 \\
0.10 & 0.495 & 0.500 & 0.691 & 0.688 \\
0.30 & 0.851 & 0.854 & 0.557 & 0.558 \\
1.00 & 3.214 & 3.195 & 0.055 & 0.057 \\
\bottomrule
\end{tabular}
\end{table}

\paragraph{Unit tests check the certificate as implemented.}
The tests in \texttt{tests/test\_classwise.py} run the code of the method on simulated verdicts.
They use the implemented draws without replacement.
In the first test, class 1 changes the label at exactly $\varepsilon$ and class 0 never does, with 2{,}000 images per class and $B = 1{,}000$.
It requires that at most $\alpha$ plus two binomial standard errors of 400 runs end certified.
In the second test, a trap changes every label of a class that holds 15\% of the images.
Over 200 runs at $B = 256$, the test requires that a pooled certificate admits the trap at least once and the per-class certificate never does.
In the third test, a clean policy with a trap among its candidates certifies in at least 90 of 100 runs at $B = 128$.
The trap never enters a certified policy.
All tests pass.

\paragraph{What the checks do not cover.}
The simulation checks the formulas inside the model.
It does not check that the checker's verdicts match true label changes.
The model also differs from the method: the method uses an L1-penalized logistic head with an intercept and class weights, and a model as checker.
So the propositions explain the direction of three measured effects, not their size.

\section{Full setup}
\label{sec:setup}

This section lists every setting of our experiments.
The values come from the configuration files and the code of the project.
Arm names in typewriter font are the names in our result files.
In this section the ERM network of a seed is the ResNet-50 trained by ERM that every arm of that seed reads.

\subsection{Data sets}
\label{sec:setup-data}

\paragraph{Four binary tasks: three with one spurious attribute, and UrbanCars with two.}
\Cref{tab:s-datasets} lists the label, the spurious attribute and the groups of each data set, and \cref{tab:s-splits} lists the split sizes.
We use Waterbirds~\cite{sagawa2020distributionally} and CelebA~\cite{liu2015deep} with the label blond hair and the attribute male.
The third data set is the Cats vs Dogs task of MetaShift~\cite{liang2022metashift} in the archive of SubpopBench~\cite{yang2023change}.
The group of an image is $2y + a$, where $a$ is the spurious attribute.
UrbanCars, the fourth data set, is described below.

\begin{table*}[t]
\centering
\caption{\textbf{Data sets.} The class names fill the slot \{\} of an instruction with the class of the image's training label.}
\label{tab:s-datasets}
\small
\begin{tabular}{@{}>{\raggedright\arraybackslash}p{0.13\linewidth}>{\raggedright\arraybackslash}p{0.25\linewidth}>{\raggedright\arraybackslash}p{0.25\linewidth}>{\raggedright\arraybackslash}p{0.25\linewidth}@{}}
\toprule
 & Waterbirds & CelebA & MetaShift Cats vs Dogs \\
\midrule
Label $y = 1$ & waterbird & blond hair & cat \\
Spurious attribute $a = 1$ & water background & male & indoor \\
Groups 0 to 3 & landbird on land, landbird on water, waterbird on land, waterbird on water & non-blond female, non-blond male, blond female, blond male & dog outdoor, dog indoor, cat outdoor, cat indoor \\
Class names for \{\} & Landbird, Waterbird & dark, blond & dog, cat \\
Source & Waterbirds v1.0 metadata; CUB-200-2011 masks~\cite{wah2011caltech} and Places365 photos~\cite{zhou2018places} only for the exact background swaps of a reference arm & aligned images, official partition & SubpopBench archive of the Cats vs Dogs task with indoor and outdoor scenes \\
Stored images & $256 \times 256$, bilinear resize & $178 \times 178$ center crop of the aligned image, bicubic resize to $224 \times 224$ & shorter side to 224, bicubic, center crop $224 \times 224$ \\
Network input at evaluation & center $224 \times 224$ crop & whole image & whole image \\
\bottomrule
\end{tabular}
\end{table*}

\begin{table*}[t]
\centering
\caption{\textbf{Split sizes and group counts.} Groups as in \cref{tab:s-datasets}. The development split is \texttt{val}. The test split opens only in preregistered runs (\cref{sec:protocol}).}
\label{tab:s-splits}
\small
\begin{tabular}{@{}llrrrrrr@{}}
\toprule
Data set & Split & Group 0 & Group 1 & Group 2 & Group 3 & Total & Smallest group \\
\midrule
Waterbirds & train & 3{,}498 & 184 & 56 & 1{,}057 & 4{,}795 & 56 (waterbird on land) \\
 & val & 467 & 466 & 133 & 133 & 1{,}199 & 133 \\
 & test & 2{,}255 & 2{,}255 & 642 & 642 & 5{,}794 & 642 \\
\midrule
CelebA & train & 71{,}629 & 66{,}874 & 22{,}880 & 1{,}387 & 162{,}770 & 1{,}387 (blond male) \\
 & val & 8{,}535 & 8{,}276 & 2{,}874 & 182 & 19{,}867 & 182 \\
 & test & 9{,}767 & 7{,}535 & 2{,}480 & 180 & 19{,}962 & 180 \\
\midrule
MetaShift & train & 784 & 507 & 196 & 789 & 2{,}276 & 196 (cat outdoor) \\
 & val & 127 & 75 & 33 & 114 & 349 & 33 \\
 & test & 273 & 191 & 65 & 345 & 874 & 65 \\
\bottomrule
\end{tabular}
\end{table*}

\paragraph{Waterbirds and CelebA use their official splits.}
Waterbirds uses the split column of its metadata.
Three landbird species whose names contain ``tern'' carry the label waterbird, and we keep the official labels.
The val split of Waterbirds has balanced backgrounds within each class.
CelebA uses the official partition.
In the Waterbirds training split, label and background agree in 95.0\% of the images, and 76.8\% are landbirds.
In the CelebA training split, 14.9\% of the images are blond.

\paragraph{MetaShift follows the split procedure of SubpopBench on sorted file names.}
We pool the four folders of the archive and sort the file names.
Then we split at random with the generator \texttt{RandomState(42)}.
Of all images, 25\% go to test and 10\% go to val, and the rest go to train.
SubpopBench lists the files in file-system order, so the images in each split differ from those of SubpopBench.
Our MetaShift numbers are therefore not directly comparable with published MetaShift numbers.
In the training split, 80.1\% of the cats are indoors and 60.7\% of the dogs are outdoors.

\paragraph{UrbanCars has two spurious attributes and eight groups.}
\label{sec:setup-urbancars}
UrbanCars~\cite{li2023whac} shows a car with a background and a second object at the right edge of the image.
Class 1 is an SUV, pickup truck, van or minivan, and class 0 is a sedan, coupe, convertible, hatchback or wagon.
Background and object are each urban or country, and the group is $4y + 2a_{\mathrm{bg}} + a_{\mathrm{co}}$.
In the 8{,}000 training images, each attribute agrees with the class in 95\%.
Per class, the groups have 3{,}610, 190, 190 and 10 images, the last with both attributes against the class.
Val and test have 1{,}000 images each, 125 in every group, so val is group-balanced.

\paragraph{We use a local re-generation of UrbanCars, never used before in this project.}
It was built with the official generator by another project of the same authors.
It differs from the official release in a ported mask model, 19 replaced car positions and 25 flagged masks.
About 2.9\% of the country cars are models with passenger-car-like names, and we keep them.
So our UrbanCars numbers are not directly comparable with published ones.
We store the whole image resized to $224 \times 224$, without a crop, because the object sits at the right edge.
File names, which spell out the group, are not stored.
We edit 4{,}096 training images drawn uniformly at random (seed 0), which halves the cost of the edit bank.
The draw reads no label or group, and the ERM network trains on all 8{,}000 images.

\paragraph{CelebA holds out the images that are edited.}
On CelebA, we draw 4{,}096 training images uniformly at random without replacement (seed 0).
We hold them out from ERM training, as DFR holds out its last-layer data~\cite{kirichenko2023last}.
We call them the held-out edit images.
Their groups are 1{,}868 / 1{,}645 / 556 / 27, so they contain 27 blond men.
The ERM network trains on the other 158{,}674 training images.
On Waterbirds and MetaShift the ERM network trains on the same images that are later edited.
The Waterbirds ERM network reaches training accuracy 1.000 in every group on these images.
On the CelebA held-out edit images, the ERM network of seed 100 makes 196 errors (accuracy 0.952).

\paragraph{Each step reads a fixed part of the edited images.}
\Cref{tab:s-edit-split} lists the images that are edited, the check pool, the ranking set and the number of last-layer rows.
The check pool is 1{,}000 positions of the edited images, drawn uniformly without replacement (seed 0) and not stratified by class.
The ranking set is every edited image outside the check pool.

\begin{table}[t]
\centering
\caption{\textbf{Images read by each step.} Rows: two rows per edited image.}
\label{tab:s-edit-split}
\footnotesize
\setlength{\tabcolsep}{3pt}
\begin{tabular}{@{}lrrrr@{}}
\toprule
 & Waterbirds & CelebA & MetaShift & UrbanCars \\
\midrule
Edited images & 4{,}795 & 4{,}096 & 2{,}276 & 4{,}096 \\
ERM trains on & same 4{,}795 & other 158{,}674 & same 2{,}276 & all 8{,}000 \\
Check pool & 1{,}000 & 1{,}000 & 1{,}000 & 1{,}000 \\
Ranking set & 3{,}795 & 3{,}096 & 1{,}276 & 3{,}096 \\
Last-layer rows & 9{,}590 & 8{,}192 & 4{,}552 & 8{,}192 \\
\bottomrule
\end{tabular}
\end{table}

\subsection{ERM network}
\label{sec:setup-erm}

\paragraph{Waterbirds, MetaShift and UrbanCars use the ERM recipe of DFR.}
\Cref{tab:s-erm} lists the recipe.
The Waterbirds recipe is the ERM recipe of DFR~\cite[App.~C]{kirichenko2023last}, and MetaShift and UrbanCars inherit it.
Nothing in it is tuned by us.
The network is a ResNet-50~\cite{he2016deep} from the torchvision~\cite{torchvision2016} ImageNet weights~\cite{deng2009imagenet} with a new two-class head.
No model selection takes place: we keep the last epoch, and no group label enters training.

\paragraph{CelebA trains for 10 epochs.}
Ten epochs keep one run inside a 59-minute scheduling window, and ERM on CelebA converges within a few epochs.
We record no separate reason for the weight decay $10^{-4}$ and the batch size 128.

\begin{table}[t]
\centering
\caption{\textbf{ERM settings: the recipe of DFR, with fewer epochs, a larger batch and a smaller weight decay on CelebA.} WB: Waterbirds. MS: MetaShift.}
\label{tab:s-erm}
\small
\setlength{\tabcolsep}{4pt}
\begin{tabular}{@{}l>{\raggedright\arraybackslash}p{0.33\linewidth}>{\raggedright\arraybackslash}p{0.27\linewidth}@{}}
\toprule
 & WB, MS & CelebA \\
\midrule
Backbone & ResNet-50, ImageNet weights (IMAGENET1K\_V1) & same \\
Epochs & 100 & 10 \\
Batch size & 32 & 128 \\
Optimizer & SGD, momentum 0.9 & same \\
Learning rate & $10^{-3}$, constant & same \\
Weight decay & $10^{-3}$ & $10^{-4}$ \\
Augmentation & random resized crop to 224 (scale 0.7 to 1.0, ratio 0.75 to 4/3), horizontal flip & same \\
Precision & bf16 autocast & same \\
Loss & cross-entropy & same \\
Selection & last epoch & last epoch \\
Steps & WB 15{,}000, MS 7{,}200 & 12{,}400 \\
\bottomrule
\end{tabular}
\end{table}

\paragraph{Our Waterbirds ERM networks are close to the published numbers of the recipe.}
DFR reports 74.9 $\pm$ 2.4 test WGA for this recipe~\cite{kirichenko2023last}.
Before any edit arm ran, our ERM networks of seeds 100 to 102 had a mean val WGA of 0.797.
This value is 4.8 points above DFR's number, inside the tolerance of 5 points that we had fixed.
Over seeds 100 to 104 the mean val WGA is 0.792.
The mean CelebA ERM val WGA is 0.427 (mean accuracy 0.956), and the MetaShift ERM val WGA is 0.764.
On UrbanCars, the ERM val WGA over the eight groups is 0.208.

\paragraph{The ERM network has three roles in the method.}
Its predictions on edits rank the instructions.
Its frozen 2{,}048-dimensional penultimate features are the inputs of the new last layer.
The ERM network is also the output when the method abstains.
Every arm of a seed loads the same ERM network.

\subsection{Editors and edit banks}
\label{sec:setup-editors}

\paragraph{FLUX.2 [klein] 9B edits CelebA with the hand-written list and every automatic list.}
\Cref{tab:s-flux} lists its settings~\cite{bfl2026flux2klein}.
It edits with the source image as its only reference and the instruction as its prompt.
We chose it because its large text encoder (Qwen3-8B~\cite{yang2025qwen3}) can follow an instruction with two parts, such as ``a man'' and ``blond hair''.
InstructPix2Pix~\cite{brooks2023instructpix2pix} failed the CelebA editor gate twice (mean gender flip rate 0.465, then 0.304, below the required 0.5).
A batched implementation gives each image its own reference.
We compared it with the diffusers pipeline~\cite{vonplaten2022diffusers}.
The mean absolute pixel difference was 0.0 for a batch of one and 0.32 to 1.28 for a batch of four.

\begin{table}[t]
\centering
\caption{\textbf{FLUX.2 [klein] 9B settings: few steps, no guidance, one edit per image and instruction.}}
\label{tab:s-flux}
\small
\setlength{\tabcolsep}{4pt}
\begin{tabular}{@{}l>{\raggedright\arraybackslash}p{0.6\linewidth}@{}}
\toprule
Model & FLUX.2 [klein] 9B, step-distilled \\
Steps & 4, schedule $\sigma$ = linspace(1, 1/4, 4) \\
Guidance & none \\
Resolution & 512 $\times$ 512 (bicubic up), output resized to the stored size \\
Text tokens & at most 512 \\
Precision & bf16 \\
Batch & 8 images \\
Draws & one edit per (instruction, image) \\
Noise seed & hash of (instruction id, image position) \\
\bottomrule
\end{tabular}
\end{table}

\paragraph{The hand-written Waterbirds list uses a composite editor and InstructPix2Pix.}
The seven scene instructions use a composite editor.
CLIPSeg~\cite{luddecke2022image} cuts out the bird (query ``a bird'', threshold 0.4, no dilation, edge blur of 1 pixel).
The editor pastes the bird onto a background that Stable Diffusion~1.5 inpainting~\cite{rombach2022high} generates from scratch for the scene text.
The background uses an all-repaint mask on a gray image, the prompt ``a photo of \{scene\}'', 25 steps, guidance 7.5 and 512 pixels.
Each scene instruction has 512 backgrounds, and an edit takes one of them by a hash of (instruction, image).
This editor reads only the scene text, never the instruction text, so the class name in these instructions reaches no editor.
The three style instructions and the two traps use InstructPix2Pix.
It runs with ALIA's Waterbirds settings (image guidance 1.2, text guidance 5.0), 20 steps and 512 pixels.
We built the composite editor because with masked inpainting the ERM network still saw the old background in about half of the edits.

\paragraph{On Waterbirds, hand-written and automatic lists differ in the editor too.}
The automatic Waterbirds lists use FLUX.2 instead of the composite editor, because the composite editor presupposes that the background is the thing to change.
So a comparison of the two Waterbirds lists changes the list and the editor at once.
On CelebA and UrbanCars both lists use FLUX.2.

\paragraph{The UrbanCars hand-written list edits each shortcut in both directions.}
It was written before any UrbanCars image was cached, by someone who knows both shortcuts.
It has six background edits, three to country roads and three to urban scenes.
It has six edits of the object at the right edge, three to urban objects and three to farm animals.
Each closes with ``Keep the \{\} \dots{} unchanged'', with the class name of the training label, and the list holds the two traps.
Everything else follows version 3: the screen of 8, the budget grid 128 to 1{,}024 and the class-flip arms.
The automatic UrbanCars list is version 3 of the generated list, with the class names passenger car and ``SUV, pickup truck or van''.

\paragraph{Every image is edited once under every instruction.}
Each edit bank holds one edit for each pair of an edited image and an instruction, traps included.
Every arm and seed reads the same cached edits.
ALIA draws two edits per pair, and we draw one to halve the cost.
Version 2 and version 3 use the same noise for the same instruction id and image.
\Cref{tab:s-banks} lists the banks.

\paragraph{Version 3 has its own bank with the editor settings of version 2.}
Its instructions differ from those of version 2 in the closing sentence (\cref{sec:generator-closing}), so every edit is new.
The bank of version 3 is the operator \texttt{flux2c} in our files, and the bank of version 2 is \texttt{flux2b}.
Each bank has its own checker verdicts, ALIA filter verdicts and features.
Editor, steps, resolution and edited images are the same in both versions.

\begin{table}[t]
\centering
\caption{\textbf{Edit banks of the final runs.} Edits = instructions $\times$ edited images. Each automatic version has its own bank of this size.}
\label{tab:s-banks}
\small
\setlength{\tabcolsep}{4pt}
\begin{tabular}{@{}>{\raggedright\arraybackslash}p{0.3\linewidth}>{\raggedright\arraybackslash}p{0.28\linewidth}rr@{}}
\toprule
List & Editor & Instr. & Edits \\
\midrule
Waterbirds hand-written & composite, InstructPix2Pix & 12 & 57{,}540 \\
CelebA hand-written & FLUX.2 & 10 & 40{,}960 \\
CelebA automatic, v2 and v3 & FLUX.2 & 26 & 106{,}496 \\
Waterbirds automatic, v2 and v3 & FLUX.2 & 26 & 124{,}670 \\
MetaShift automatic, v2 and v3 & FLUX.2 & 26 & 59{,}176 \\
UrbanCars hand-written & FLUX.2 & 14 & 57{,}344 \\
UrbanCars automatic, v3 only & FLUX.2 & 26 & 106{,}496 \\
\bottomrule
\end{tabular}
\end{table}

\subsection{Checkers}
\label{sec:setup-checkers}

\paragraph{Every checker asks Qwen2.5-VL-7B-Instruct a yes or no question.}
The checker model is Qwen2.5-VL-7B-Instruct~\cite{bai2025qwen25vl} in bf16, with each image resized to $448 \times 448$ (bicubic).
$P(\text{yes})$ is the softmax mass of the first answer token on \{``yes'', ``Yes'', `` yes'', `` Yes''\} against the same four forms of ``no''.
The threshold is 0.5 and was not tuned.
\Cref{tab:s-checkers} lists the questions and the verdict rules.

\begin{table*}[t]
\centering
\caption{\textbf{Checkers.} The pair checker sees the original and the edit. The label checker sees one image. Eligible share: share of the edited images whose unedited source the checker reads as its training label.}
\label{tab:s-checkers}
\small
\begin{tabular}{@{}l>{\raggedright\arraybackslash}p{0.37\linewidth}>{\raggedright\arraybackslash}p{0.21\linewidth}>{\raggedright\arraybackslash}p{0.21\linewidth}@{}}
\toprule
 & Waterbirds (pair checker) & CelebA (label checker) & MetaShift (label checker) \\
\midrule
Question & ``The first image is an original photo of a bird. The second image is an edited version of the first image. Look only at the bird. Is the bird in the second image the same bird species as the bird in the first image, and is it still clearly visible? Answer yes or no.'' & ``Is this person's hair blond? Answer yes or no.'' & ``Is the animal in this photo a cat? Answer yes or no.'' \\
Label change & $P(\text{yes}) < 0.5$ & the edit is read as the other class & the edit is read as the other class \\
Eligible sources & all & read as their label & read as their label \\
Eligible share & not used & 0.911 (dark 0.909, blond 0.923) & 0.960 (dog 0.985, cat 0.928) \\
Batch & 16 pairs & 32 images & 32 images \\
\bottomrule
\end{tabular}
\end{table*}

\paragraph{The UrbanCars pair checker asks whether the car keeps its make and model.}
Its question reads: ``The first image is an original photo of a car. The second image is an edited version of the first image. Look only at the car in the middle of the image. Is the car in the second image the same make and model, with the same body type, as the car in the first image, and is it still clearly visible? Answer yes or no.''
The class follows from the car model, so the same make and model keeps the label.
The visibility part makes the check stricter than the label.
The checker was not validated before the preregistration.
On the check pool, it read as changed 99.4\% of the t01 edits of class 0.
It read as changed 86.9\% of the t02 edits of class 1.
It has no eligibility step, like the Waterbirds pair checker.

\paragraph{The label checker asks about the label, not about the exact attribute value.}
A source is eligible when the checker reads it as its training label: $P(\text{yes}) \ge 0.5$ exactly when $y = 1$.
An edit of a class-1 source keeps the label when $P(\text{yes}) \ge 0.5$ on the edit.
An edit of a class-0 source keeps it when $P(\text{yes}) < 0.5$.
The checks use only eligible sources.
A shade change of the hair inside a class is not a label change.
An earlier pair checker asked whether the hair colour was the same.
It called 10\% to 80\% of the hand-written gender edits changed, while the label checker called at most 0.8\% changed.

\paragraph{The pair checker is stricter than the Waterbirds label.}
It asks whether the bird keeps its species, and a landbird turned into another landbird keeps the label.
So it can only make certification harder.
Before use, it was validated on training images with known answers.
It called 0.5\% of 200 exact background swaps changed (limit 2\%).
It missed 1.0\% of 200 replacements by a bird of the other type (limit 10\%).
It missed 9\% of replacements by another species of the same type.
The pair checker was not validated on FLUX.2 edits.

\paragraph{The CelebA label checker failed two of the five conditions of its gate.}
\Cref{tab:s-gate} lists the gate, which was fixed before any answer of the checker existed.
The checker reads blond men as not blond more often than blond women.
After the development results, the fixed limits were dropped by a decision of the authors, and the failure is reported as a limitation (\cref{sec:protocol}).
The gate was not run for the automatic lists.
The MetaShift label checker had no validation and no gate, because MetaShift has no validation pairs.
A person checked none of the checker's verdicts.
We had planned an audit of 100 editor outputs by a person, and it was not done.

\begin{table}[t]
\centering
\caption{\textbf{Gate of the CelebA label checker} (training images only). Two conditions fail.}
\label{tab:s-gate}
\small
\setlength{\tabcolsep}{3pt}
\begin{tabular}{@{}l>{\raggedright\arraybackslash}p{0.38\linewidth}rrc@{}}
\toprule
 & Condition & Limit & Measured & Pass \\
\midrule
G1 & balanced accuracy on real photos & $\ge 0.80$ & 0.930 & yes \\
G2 & image and its mirror read differently & $\le 2\%$ & 2.33\% & no \\
G3 & accuracy on blond women minus blond men & $\le 10$ pp & 12.0 pp & no \\
G4 & gender edits that keep the hair, read as changed & $\le 5\%$ & 0.0\% & yes \\
G5 & hair traps, read as changed in the class they flip & $\ge 80\%$ & 126/126, 778/780 & yes \\
\bottomrule
\end{tabular}
\end{table}

\paragraph{A check is one lookup of a cached verdict.}
The checker judges the edit of every check-pool image under every instruction once, and the verdicts are cached.
So every arm and seed sees the same verdict for the same edit.
A method spends a check when it reads a verdict.
The check budget $B$ counts these reads, in the screen and the tests together.

\subsection{Settings of \method}
\label{sec:setup-method}

\paragraph{One set of settings serves every list.}
\Cref{tab:s-method} lists the settings that the runs used.
Only the screen and the budget grid differ for version 3.
$\varepsilon$ and $\alpha$ were fixed in the first design of the method and not tuned.
In the ablations on val, $\varepsilon = 0.3$, $\alpha = 0.01$ and $\alpha = 0.2$ changed the checks spent but not the WGA (\cref{sec:s-ablation}).

\paragraph{Version 3 screens each candidate with 8 checks, so it needs a larger budget.}
The screen of the hand-written lists and of version 2 reads 2 checks per candidate, 1 per class.
In version 2 this let candidates that often change the label into the policy (\cref{sec:generator-closing}).
Version 3 reads 8 checks per candidate, 4 per class, and one label change still drops the candidate.
With 26 candidates, this screen alone can cost 208 checks.
So the budget grid of version 3 is 128, 256, 512 and 1{,}024 instead of 64, 128 and 256.

\begin{table*}[t]
\centering
\caption{\textbf{Settings of \method: the same for every list, except the screen and the budget grid of version 3.}}
\label{tab:s-method}
\small
\begin{tabular}{@{}l>{\raggedright\arraybackslash}p{0.72\linewidth}@{}}
\toprule
Setting & Value \\
\midrule
$\varepsilon$, $\alpha$ & 0.2 and 0.05 for each class test, no multiplicity correction \\
Bet & $b = 0.75$, $\lambda = b / (1 - \varepsilon) = 0.9375$ \\
Candidates & instructions with a positive class-balanced prediction flip rate on the ranking set (mean of the two class rates), most sensitive first \\
Screen & 2 checks per candidate, 1 per class (hand-written lists, version 2); 8 per candidate, 4 per class (version 3); any label change drops the candidate; a candidate whose screen would exceed $B$ is dropped \\
Weights & one-way push: per class, prediction flip rate in that class minus the rate in the other, floored at 0; each candidate joins the class it pushes more; each class with positive total push gets an equal share, split in proportion to the push \\
Policy use & the same distribution over instructions for every image of both classes; no weight on the unedited image \\
Test order & the open class with the fewest test checks gets the next check; an instruction is drawn from the policy and then the next unchecked pool image of that class for that instruction \\
Stop & both classes certified; $B$ spent; the remaining budget cannot reach both thresholds; or a drawn instruction has no unchecked image of the class \\
Abstention & no certificate: return the ERM network unchanged \\
Misread sources & label checker (CelebA, MetaShift): edited by the certified policy, never checked \\
Budgets run & 64, 128, 256 (hand-written, version 2); 128, 256, 512, 1024 (version 3) \\
\bottomrule
\end{tabular}
\end{table*}

\paragraph{A budget rule picks $B$ without val and without group labels.}
Before any arm runs, we simulate the certificate 300 times per development seed (100 to 104) and budget.
The simulation uses the cached check-pool verdicts and the prediction flip rates of the ranking set, so it reads only the training split.
$B$ is the smallest budget in the grid with mean $P(\text{certified}) \ge 0.9$, else the largest.
The confirmation seeds reuse this $B$.
\Cref{tab:s-budget} lists the outcomes.
No trap entered a certified policy in any simulation.
The level 0.9 was fixed in the protocol of tag \texttt{c2-classwise}, before any result of that version.
We give no further reason for it.

\begin{table}[t]
\centering
\caption{\textbf{Budget rule.} Mean $P(\text{certified})$ over 5 development seeds, 300 simulated runs each. The CelebA value at $B = 128$ is 0.899, below 0.9. n/a: the budget is not in the grid of the list.}
\label{tab:s-budget}
\small
\setlength{\tabcolsep}{3pt}
\begin{tabular}{@{}lcccccc@{}}
\toprule
List & $B{=}64$ & 128 & 256 & 512 & 1024 & $B$ \\
\midrule
WB hand-written & 0.14 & 0.85 & 0.98 & n/a & n/a & 256 \\
CelebA hand-written & 0.45 & 0.90 & 0.98 & n/a & n/a & 256 \\
CelebA v2 & 0.00 & 0.58 & 0.92 & n/a & n/a & 256 \\
WB v2 & 0.00 & 0.82 & 0.95 & n/a & n/a & 256 \\
MetaShift v2 & 0.00 & 0.16 & 0.23 & n/a & n/a & 256 \\
CelebA v3 & n/a & 0.00 & 0.83 & 1.00 & 1.00 & 512 \\
WB v3 & n/a & 0.00 & 0.84 & 1.00 & 1.00 & 512 \\
MetaShift v3 & n/a & 0.00 & 0.58 & 1.00 & 1.00 & 512 \\
UrbanCars hand-written & n/a & 0.00 & 1.00 & 1.00 & 1.00 & 256 \\
UrbanCars v3 & n/a & 0.00 & 0.99 & 1.00 & 1.00 & 256 \\
\bottomrule
\end{tabular}
\end{table}

\paragraph{No budget reached 0.9 on MetaShift with version 2.}
The rule then took the largest budget, 256.
With version 3, $B = 512$ reached 1.00 on every data set, and the rule chose 512 on the first three.
On UrbanCars, $B = 256$ already reached 0.99 for version 3 and 1.00 for the hand-written list, so the rule chose 256 for both.
At $B = 128$ every simulated run of version 3 spent the whole budget before a certificate.

\subsection{Last-layer retraining}
\label{sec:setup-ll}

\paragraph{Every arm fits the same last layer on the same number of rows.}
The ERM network of the seed stays frozen.
Its penultimate features are computed once for every original, edit and evaluation image with the evaluation crop, and stored in float16.
For each edited image, an arm draws two sources from its policy, independently and with replacement.
A source is an edit under one instruction or the unedited image.
So every arm fits 9{,}590 rows on Waterbirds, 8{,}192 on CelebA and UrbanCars and 4{,}552 on MetaShift, with the same penalty.
Each row carries the image's training label.

\paragraph{The fit is the last-layer fit of DFR without its tuning.}
We standardize the row features by their mean and standard deviation (plus $10^{-6}$).
We fit an L1-penalized logistic regression (scikit-learn~\cite{pedregosa2011scikit}, liblinear solver, $C = 1$, balanced class weights, at most 2{,}000 iterations).
The fit is mapped back to the raw features and replaces the final layer of the ERM network.
DFR tunes $C$ on data with group labels~\cite{kirichenko2023last}.
We fixed $C = 1$ in advance and did not tune it in the preregistered runs on Waterbirds, CelebA and MetaShift.
Post hoc, we also tuned $C$ by worst-class accuracy on val with class labels only, for the baseline and \method{} alike (\cref{sec:s-posthoc}).
The first post hoc grid is $\{0.01, 0.03, 0.1, 0.3, 1, 3, 10\}$, and ties go to the smaller $C$.
The amended post hoc protocol (\cref{sec:s-latest}, \cref{tab:latest}) uses the wider UrbanCars grid $\{0.001, 0.003, \dots, 10\}$ for every last layer fitted on training images or edits, with the same tie rule.
On Waterbirds, val is balanced by background within each class, so this criterion is partly group-balanced, although it reads no group labels.
The solver draws its coordinate order from the run seed, so near-ties between values of $C$ can depend on that seed.

\paragraph{On UrbanCars, a tuned $C$ was fixed in advance.}
The UrbanCars preregistration tunes $C$ in the same way for the edit arms and \texttt{orig\_ll}, on the wider grid from 0.001 to 10.
The UrbanCars val split is balanced over all eight groups, and the no-edit baseline gets the same advantage.
The tuned $C$ of \method{} was 0.001, the smallest grid value, in every test seed.
It was 0.001 in 4 of 5 seeds for \texttt{orig\_ll} and 0.003 in every seed for the hand-written list.
The val-trained arms \texttt{val\_ll} and \texttt{afr\_val\_ll} keep $C = 1$ in the code, unlike the text of the preregistration.
The output network predicts class 1 when $x^\top w + b > 0$ for the penultimate feature $x$.
No editor, checker or language model runs at test time.

\paragraph{Last-layer retraining is enough for the edits and far cheaper.}
On Waterbirds, last-layer and full retraining gave the same result for the certified policy in development (differences of $+0.7$ and $-0.1$ points in two versions).
Full retraining limited even exact background swaps (val WGA 0.884, against 0.902 with the last layer).
Full retraining on CelebA would cost about 50 times more.

\subsection{Baselines and references}
\label{sec:setup-baselines}

\paragraph{Every arm is a policy over sources plus the shared last layer.}
\Cref{tab:s-arms} defines each arm.
Only the reference arms may read the evaluator's record of what each hand-written instruction does, or the exact background swaps.
No arm reads group labels.
In the preregistered runs on the first three data sets, nothing is tuned, except the weight parameter of the AFR-style reference.
The post hoc runs and the UrbanCars runs also tune $C$ of the last layer (\cref{sec:s-posthoc,sec:setup-urbancars}).

\begin{table*}[t]
\centering
\caption{\textbf{Arms.} All arms except \texttt{erm} use the last layer of \cref{sec:setup-ll}. ``Reads'': information beyond the training images, their class labels and the ERM network. Filters keep or drop single edits. An image with no kept edit uses its unedited version.}
\label{tab:s-arms}
\small
\begin{tabular}{@{}l>{\raggedright\arraybackslash}p{0.50\linewidth}>{\raggedright\arraybackslash}p{0.24\linewidth}@{}}
\toprule
Arm & Definition & Reads \\
\midrule
\texttt{c2cls\_ll} (\method) & screen and per-class certificate at budget $B$; edits drawn from the certified policy; abstention returns the ERM network & at most $B$ checks \\
\texttt{erm} & the ERM network itself, no new last layer & nothing \\
\texttt{orig\_ll} & unedited images only & nothing \\
\texttt{net\_all\_ll} & one-way-push weights over every instruction with positive flip rate, traps included when their rate is positive; no screen, no checks & nothing \\
\texttt{aug\_all\_ll} & every instruction, traps included, uniform weights & nothing \\
\texttt{aug\_alia\_ll} & ALIA's two filters~\cite{dunlap2023diversify}: CLIP semantic filter, then drop edits on which the ERM network is more confident than its mean true-class probability on the unedited versions of the edited images of that class, right or wrong; uniform over kept edits & nothing \\
\texttt{aug\_agree\_ll} & keep edits that the ERM network classifies as the training label; uniform over kept edits & nothing \\
\texttt{aug\_err\_ll} & keep edits that the ERM network misclassifies (ASPIRE-style~\cite{ghosh2024aspire}); uniform over kept edits & nothing \\
\texttt{ref\_prompts\_ll} & hand-written instructions recorded as moving the spurious attribute, uniform, no checks (Waterbirds p01, p02, p04 to p07; CelebA p11 to p16) & evaluator record \\
\texttt{ref\_exact\_ll} & Waterbirds only: half unedited, half exact background swaps (CUB mask, a random Places365 val photo of the other background type) & CUB masks \\
\texttt{val\_ll} & no edits: last layer on a random half A of val & class labels of val \\
\texttt{afr\_val\_ll} & no edits: AFR weights $\exp(-\gamma p_y)$ on val half A~\cite{qiu2023simple}, with $p_y$ the ERM probability of the true class, normalized to mean 1 per class; $\gamma \in \{0, 0.5, 1, 2, 4, 8, 16, 32\}$ chosen by worst-class accuracy on half B, ties to the smaller $\gamma$; L1 penalty instead of AFR's penalty & class labels of val \\
\texttt{flip\_all\_ll} & version-3 amendment: each image contributes itself and its edit by the trap toward the other class, which takes the other label (half of its rows each); no checks & nothing \\
\texttt{c2flip\_ll} & as \texttt{flip\_all\_ll}, used only if a per-class betting test certifies that the checker reads a changed label in more than $1 - \varepsilon$ of each class; else abstain & at most $B$ checks \\
\bottomrule
\end{tabular}
\end{table*}

\paragraph{The ALIA semantic filter compares each edit with a fixed text and negatives.}
It uses CLIP ViT-L/14 with OpenAI weights~\cite{radford2021learning} through open\_clip~\cite{ilharco2021openclip}.
An edit is kept when its best match among the text and the negatives is the text.
On Waterbirds we use ALIA's text and negatives.
CelebA uses ALIA's filter adapted to faces.
\Cref{tab:s-alia} lists the texts.

\begin{table}[t]
\centering
\caption{\textbf{Texts of the ALIA semantic filter.} An edit is kept when the text matches it better than every negative.}
\label{tab:s-alia}
\footnotesize
\setlength{\tabcolsep}{3pt}
\begin{tabular}{@{}l>{\raggedright\arraybackslash}p{0.8\linewidth}@{}}
\toprule
\multicolumn{2}{@{}l}{Waterbirds} \\
Text & a photo of a bird \\
Negatives & a photo of an object; a photo of geometric shapes; a photo; an image; a painting; a photo of a person; a cartoon of a bird; a black image; an unnatural looking image of a bird; black \\
\midrule
\multicolumn{2}{@{}l}{CelebA} \\
Text & a photo of a person's face \\
Negatives & a drawing; a pencil sketch; a painting; a cartoon; a photo of an animal; a photo of an object; a black image; an unnatural looking image of a face \\
\midrule
\multicolumn{2}{@{}l}{MetaShift} \\
Text & a photo of an animal \\
Negatives & a photo of an object; a photo of geometric shapes; a photo; an image; a painting; a photo of a person; a cartoon of an animal; a black image; an unnatural looking image of an animal; black \\
\bottomrule
\end{tabular}
\end{table}

\paragraph{The class-flip arms edit each image toward the other class and relabel the edit.}
Amendment 1 of version 3 added them as secondary arms, with no direction claimed.
Each list already holds two traps that ask for the other class.
Trap t01 turns class 0 into class 1, and trap t02 turns class 1 into class 0.
In \texttt{flip\_all\_ll}, each row of an image is either the image itself or its trap edit, with probability one half each.
A row of a trap edit takes the other label.
The arm reads no check.
So the arm is the design of GCIA~\cite{nafisi2026gcia} in our setting, with our editor, checkers and last layer, and with no group labels.
We added these arms because GCIA uses class-flip edits with the same editor family and a DFR-style L1 last layer.

\paragraph{The certified class-flip arm tests the flips of each class.}
A flip fails when the checker does not read a changed label on the edit.
For each class $c$, \texttt{c2flip\_ll} runs one betting test of the hypothesis $H_0^c$.
$H_0^c$ states that at least a share $\varepsilon$ of the flips in class $c$ fail.
The flips are used only when both tests reject, an intersection-union test as for \method{}.
The arm uses $\varepsilon$, $\alpha$, the bet and the budget $B$ of the primary arm.
It has no screen, because each class has one flip.

\paragraph{The class-flip checks are spread over the classes, and without a certificate the arm abstains.}
Each check goes to the open class with the fewest checks, on a check-pool image of that class.
Without a certificate the arm returns the ERM network.
On Waterbirds the pair checker counts a flip as a success when the species changes.
So it does not confirm that the new bird is of the other class.

\paragraph{The primary baseline is ERM, except on CelebA.}
On CelebA, class-balanced last-layer retraining alone raised WGA in SubpopBench (73.7 for class-balanced DFR against 57.6 for ERM without attribute labels~\cite{yang2023change}).
So the edits must add to it, and the CelebA baseline is \texttt{orig\_ll}.
In our setup with $C = 1$, this baseline was about equal to ERM: val WGA 0.424 against 0.427.
On test, seeds 200--204, 300--304 and 400--404, it scored 46.7, 46.9 and 46.6.
ERM scored 49.3, 41.0 and 47.1.
Tuning $C$ post hoc raised it to 70.4 and 68.9 (\cref{sec:s-posthoc}).
On UrbanCars, the preregistered baseline is \texttt{orig\_ll} with the tuned $C$ of the method.
On Waterbirds, \texttt{orig\_ll} equals ERM in development (val WGA 0.793 against 0.792).
MetaShift uses ERM, as preregistered.

\paragraph{Some arms were added after a preregistration and before any result.}
The arm \texttt{aug\_err\_ll} was added after the tag \texttt{prereg-auto}, before any result of version 2.
The arms \texttt{val\_ll} and \texttt{afr\_val\_ll} were added after the tags \texttt{prereg-auto} and \texttt{prereg-auto-ms}, before any result.
All three are reported only.
The MetaShift preregistration lists \texttt{orig\_ll} and \texttt{aug\_err\_ll} from the start.
The class-flip arms came with amendment 1 of version 3, before any version-3 result.
\Cref{tab:s-arms-where} lists which arms ran on which seeds.

\begin{table*}[t]
\centering
\caption{\textbf{Which arms ran where: every confirmation runs the full set of arms on fresh seeds.} B256: $B = 256$.}
\label{tab:s-arms-where}
\small
\begin{tabular}{@{}>{\raggedright\arraybackslash}p{0.26\linewidth}>{\raggedright\arraybackslash}p{0.7\linewidth}@{}}
\toprule
Run set & Arms \\
\midrule
Hand-written lists, seeds 100--104 (val) and 200--204 (test) & \texttt{c2cls\_ll} B256 (primary), B64, B128; \texttt{erm}; CelebA \texttt{orig\_ll}; Waterbirds \texttt{ref\_exact\_ll}; \texttt{ref\_prompts\_ll}, \texttt{aug\_alia\_ll}, \texttt{aug\_agree\_ll}, \texttt{aug\_all\_ll}, \texttt{net\_all\_ll} \\
Automatic version 2, seeds 100--104 (val) and 300--304 (test) & \texttt{c2cls\_ll} at $B$ (primary) and the other budgets; \texttt{erm}; CelebA and MetaShift \texttt{orig\_ll}; Waterbirds \texttt{ref\_exact\_ll}; \texttt{aug\_alia\_ll}, \texttt{aug\_agree\_ll}, \texttt{aug\_err\_ll}, \texttt{aug\_all\_ll}, \texttt{net\_all\_ll}, \texttt{val\_ll}, \texttt{afr\_val\_ll} \\
Automatic version 3, seeds 100--104 (val) and 400--404 (test) & as version 2, plus \texttt{flip\_all\_ll} and \texttt{c2flip\_ll} \\
Same networks, seeds 300--304 & hand-written lists: \texttt{c2cls\_ll} B64, B128, B256 and \texttt{ref\_prompts\_ll} \\
Same networks, seeds 400--404 & version 2: \texttt{c2cls\_ll} B64, B128, B256; hand-written lists: \texttt{c2cls\_ll} B256 and \texttt{ref\_prompts\_ll} \\
Post hoc, first check (not preregistered, \texttt{posthoc-reviewer}), seeds 200--204 and 400--404 (test) & hand-written lists, seeds 200--204: \texttt{orig\_ll} and \texttt{c2cls\_ll} B256 with tuned $C$, and \texttt{net\_all\_ll} without the traps; version 3, seeds 400--404: \texttt{orig\_ll} and \texttt{c2cls\_ll} B512 with tuned $C$ \\
Post hoc, one recipe (not preregistered, \texttt{posthoc-latest}, \cref{sec:s-latest}), seeds 400--404 (test) & $C$ tuned over 0.001--10 except in the two val arms. Version 3 on Waterbirds, CelebA and MetaShift: every arm of its row above, plus \texttt{orig\_ll} on Waterbirds; hand-written lists on Waterbirds and CelebA: \texttt{c2cls\_ll} B64, B128, B256 and \texttt{ref\_prompts\_ll} \\
UrbanCars, seeds 100--104 (val) and 500--504 (test) & version 3 and hand-written list, $C$ tuned except in the two val arms: \texttt{c2cls\_ll} at $B$ and the other budgets, hand-written \texttt{c2cls\_ll} at its $B$; \texttt{erm}, \texttt{orig\_ll}; \texttt{aug\_alia\_ll}, \texttt{aug\_agree\_ll}, \texttt{aug\_err\_ll}, \texttt{aug\_all\_ll}, \texttt{net\_all\_ll}, \texttt{val\_ll}, \texttt{afr\_val\_ll}, \texttt{flip\_all\_ll}, \texttt{c2flip\_ll} \\
Ablations, seeds 100--104 (val only) & \texttt{c2cls\_ll} B256 with $\varepsilon$ 0.1 or 0.3, $\alpha$ 0.01 or 0.2, weights proportional to the flip rate or split by class, or no screen \\
\bottomrule
\end{tabular}
\end{table*}

\subsection{Metrics and statistics}
\label{sec:setup-metrics}

\paragraph{WGA is the primary metric.}
The prediction is the argmax of the two logits.
WGA is the smallest of the group accuracies of one run: four groups, or eight on UrbanCars.
A table's WGA is the mean of the per-run WGA over seeds, so it can lie below the smallest group column.
Mean accuracy is the plain accuracy over all images of the split.
ID accuracy weights the four group accuracies by the group shares of the full training split, as is common on Waterbirds.
On UrbanCars we also report the metrics of Whac-A-Mole~\cite{li2023whac}, computed as in its official code.
Its I.D. accuracy weights the four alignment cells by the training correlation.
Each gap is the accuracy of the cell where that shortcut disagrees with the label, minus I.D. accuracy.

\paragraph{Every comparison is paired over seeds.}
For each seed we take the difference of an arm and its baseline, and we report the mean over 5 seeds.
The 95\% interval is a percentile bootstrap over seeds~\cite{efron1979bootstrap} with 10{,}000 resamples (generator seed 0).
A preregistered question is confirmed when the mean and the lower end of the interval are both above zero.
A seed whose certificate abstains counts with the ERM network.
Version 3 also reports whether each confirmation survives a Bonferroni correction over the three data sets.
It survives when the lower end of the 98.33\% interval is above zero.
Post hoc, we add paired t intervals and exact sign tests (\cref{sec:s-posthoc}).
On UrbanCars, the preregistration fixed the t intervals, and only the sign tests are post hoc (\cref{tab:s-uc-paired}).

\subsection{Seeds}
\label{sec:setup-seeds}

\paragraph{Each seed set has its own ERM networks.}
Seeds 100 to 104 serve development on val, the budget rule and the ablations.
On test, seeds 200 to 204 confirm the hand-written lists.
Seeds 300 to 304 serve automatic version 2, and seeds 400 to 404 automatic version 3.
The test images are the same in these confirmations.
Seeds 500 to 504 confirm UrbanCars on its own test split.
Within a seed $s$, the ERM network uses $s$.
The ranking draw and the check order use a generator seeded with $s + 11$, and the last-layer rows use $s + 29$.
The val halves of the val references use the seed pair $(s, 53)$.
Edits and checker verdicts do not depend on the seed.
We compare arms only within one seed set, because the ERM networks differ between sets.

\subsection{Compute and software}
\label{sec:setup-compute}

\paragraph{The edit bank is most of the cost.}
All GPU jobs ran on single NVIDIA A100-PCIE-40GB GPUs.
\Cref{tab:s-compute} lists the GPU-hours of automatic version 2 from the accounting records of the cluster, including preempted tasks.
The edit bank takes 91\% to 95\% of the total on each data set.
FLUX.2 takes about 1.1 GPU-seconds per edit (1.05\,s at batch 8 or 16 in a timing run).
The CelebA hand-written bank was estimated at about 12 GPU-hours.
The CelebA label checker takes 0.066\,s per image.
The last-layer arms run on CPUs.
Forty-five last-layer runs took 1.6 minutes on Waterbirds and 2.4 minutes on CelebA.

Version 3 took 35.9 GPU-hours on CelebA, 40.5 on Waterbirds and 19.5 on MetaShift (\cref{tab:s-compute3}).

\begin{table}[t]
\centering
\caption{\textbf{GPU-hours of automatic version 2} (A100), from the accounting records. ERM networks: seeds 300 to 304, and for MetaShift also 100 to 104.}
\label{tab:s-compute}
\small
\setlength{\tabcolsep}{4pt}
\begin{tabular}{@{}lrrr@{}}
\toprule
Step & CelebA & Waterbirds & MetaShift \\
\midrule
Candidate list & 0.12 & 0.11 & 0.09 \\
ERM networks & 1.75 & 0.55 & 0.51 \\
Edit bank (26 instr.) & 33.23 & 38.71 & 18.46 \\
Checks & 0.57 & 0.96 & 0.51 \\
ALIA CLIP filter & 0.35 & 0.44 & 0.19 \\
Features & 0.11 & 0.11 & 0.07 \\
Last layer & 0.15 & 0.08 & 0.05 \\
\midrule
Total & 36.3 & 40.9 & 19.9 \\
\bottomrule
\end{tabular}
\end{table}

\paragraph{All software and model versions are fixed.}
\Cref{tab:s-software} lists the software versions, and \cref{tab:s-models} lists the model snapshots.
Runs load every model offline.
FLUX.2 [klein] 9B is released under the FLUX Non-Commercial License~\cite{bfl2026flux2klein}.

\begin{table}[t]
\centering
\caption{\textbf{Software versions} (Python 3.11.14).}
\label{tab:s-software}
\footnotesize
\begin{tabular}{@{}ll@{\hspace{1em}}ll@{}}
\toprule
Package & Version & Package & Version \\
\midrule
PyTorch~\cite{ansel2024pytorch} & 2.10.0 (CUDA 12.8) & scikit-learn~\cite{pedregosa2011scikit} & 1.7.2 \\
torchvision~\cite{torchvision2016} & 0.25.0 & timm~\cite{wightman2019timm} & 1.0.28 \\
diffusers~\cite{vonplaten2022diffusers} & 0.40.0.dev0 (208704a) & open\_clip~\cite{ilharco2021openclip} & 3.3.0 \\
transformers~\cite{wolf2020transformers} & 5.7.0 & accelerate~\cite{gugger2022accelerate} & 1.12.0 \\
vLLM~\cite{kwon2023efficient} & 0.18.1 & NumPy~\cite{harris2020array} & 2.4.6 \\
 & & pandas~\cite{pandas2020zenodo,mckinney2010data} & 2.3.3 \\
\bottomrule
\end{tabular}
\end{table}

\begin{table}[t]
\centering
\caption{\textbf{Model snapshots} (Hugging Face revisions, first 7 characters).}
\label{tab:s-models}
\footnotesize
\setlength{\tabcolsep}{3pt}
\begin{tabular}{@{}>{\raggedright\arraybackslash}p{0.62\linewidth}l@{}}
\toprule
Model & Revision \\
\midrule
Qwen/Qwen2.5-VL-7B-Instruct (checker, captions) & cc59489 \\
Qwen/Qwen2.5-32B-Instruct-AWQ (instructions) & 5c7cb76 \\
timm/vit\_large\_patch14\_clip\_224.openai~\cite{wightman2019timm} (ALIA filter) & 18d0535 \\
CIDAS/clipseg-rd64-refined (bird cut-out) & 999e032 \\
stable-diffusion-v1-5/stable-diffusion-inpainting & 8a4288a \\
timbrooks/instruct-pix2pix & 31519b5 \\
black-forest-labs/FLUX.2-klein-9B & local copy, not recorded \\
ResNet-50 (torchvision~\cite{torchvision2016} IMAGENET1K\_V1) & resnet50-0676ba61 \\
\bottomrule
\end{tabular}
\end{table}

\section{The automatic candidate generator}
\label{sec:generator}

This section describes how the automatic lists were written.
The aim is a candidate list that no person wrote with knowledge of the shortcut.
\Cref{sec:lists} gives the lists themselves.

\subsection{Inputs}
\label{sec:generator-inputs}

\paragraph{The generator reads the task, never the spurious attribute.}
The only inputs that differ between data sets are a task sentence, the class names and the label property.
\Cref{tab:s-gen-inputs} lists them.
A person who trains the classifier has these three inputs.
The generator also reads captions of training images and the class labels of these images.
It never reads group labels, the val split or the test split.
A unit test checks that no word of the spurious attribute appears in the inputs of CelebA and Waterbirds.
The MetaShift inputs are not in that test.

\begin{table*}[t]
\centering
\caption{\textbf{Inputs of the generator.} Class names are listed in the order of the training label (index $y$).}
\label{tab:s-gen-inputs}
\small
\begin{tabular}{@{}l>{\raggedright\arraybackslash}p{0.27\linewidth}>{\raggedright\arraybackslash}p{0.27\linewidth}>{\raggedright\arraybackslash}p{0.27\linewidth}@{}}
\toprule
 & Waterbirds & CelebA & MetaShift \\
\midrule
Task sentence & whether the bird in a photo is a waterbird (a seabird or waterfowl) or a landbird & whether the person in a face photo has blond hair & whether the animal in a photo is a cat or a dog \\
Class names & landbird, waterbird & not blond hair, blond hair & dog, cat \\
Label property & the bird and its species & the person's hair colour & the animal and whether it is a cat or a dog \\
\bottomrule
\end{tabular}
\end{table*}

\subsection{Captions}
\label{sec:generator-captions}

\paragraph{A vision-language model describes a class-balanced sample of the edited images.}
The captioner is Qwen2.5-VL-7B-Instruct~\cite{bai2025qwen25vl}, the same model as the checker.
It receives one image at $448 \times 448$ pixels and the question ``Describe this photo in one sentence.''
It decodes greedily, with at most 60 new tokens and a batch of 16 images.
The images are a class-balanced random sample of the images to be edited.
Generator 1 used 60 images per class (sample seed 11), and generator 2 used 200 per class (sample seed 12).

\subsection{The language model}
\label{sec:generator-llm}

\paragraph{One fixed language model writes every list.}
The language model is Qwen2.5-32B-Instruct~\cite{yang2024qwen25} with AWQ quantization~\cite{lin2024awq}, run with vLLM 0.18.1~\cite{kwon2023efficient} in float16.
It decodes greedily (temperature 0, seed 0) with at most 2{,}048 new tokens.
Its context is 8{,}192 tokens for generator 1.
For generator 2 it is 24{,}576 tokens, because the 400 captions exceed 8{,}192 tokens.
This change was an engineering fix after a failed start, before any output beyond the captions.
Every request uses the same system message:
\begin{quote}\small\ttfamily\raggedright
You help build data augmentations for training image classifiers. You answer with JSON only.
\end{quote}

\subsection{Generator 1: a free list}
\label{sec:generator-g1}

\paragraph{Generator 1 asks for 24 instructions in one request.}
The user message contains the task sentence, the class names and the captions grouped by class.
Its template is the same for every data set.
The slots in braces are filled per data set.
The slot \{captions\} holds one block per class: a line ``Class "name":'' and then one line ``- caption'' per caption.
\begin{quote}\small\ttfamily\raggedright
An image classifier must decide \{task\}. The classes are: \{classes\}.\\[0.3em]
Below are short descriptions of randomly chosen training images of each class.\\[0.3em]
\{captions\}\\[0.3em]
Propose \{n\} different instructions for an instruction-following image editor. Each instruction must:\\
- apply to any image of this dataset, of either class;\\
- change something the classifier should not rely on to decide the class (for example the setting or background, lighting, weather, time of day, image style, or the appearance, pose, clothing, accessories or other attributes of what is shown), while leaving \{prop\} unchanged;\\
- be one short imperative sentence that does not name a class.\\
Cover as many different kinds of variation as you can. Prefer variations that are rare or missing in the descriptions above, so that the edited images show combinations the training data lacks.\\
Return a JSON list of \{n\} strings and nothing else.
\end{quote}
Here \{n\} is 24 and \{prop\} is the label property.

\paragraph{The answer is parsed without any choice by a person.}
The code takes the JSON list from the answer.
It strips each item, drops a final period and removes case-insensitive duplicates.
It keeps the first 24 items and appends the closing sentence ``Keep \{prop\} unchanged.''

\paragraph{Generator 1 wrote no edit of the person on CelebA.}
Its CelebA list held 8 backgrounds, 6 lighting changes and 10 accessories.
No instruction changed the person, for example gender, age, face or expression.
Its captions used the word ``person'' 110 times in 120 captions, ``man'' 6 times and ``woman'' once.
So the attributes of the person reached the language model only through proxies such as a beard or earrings.
Its Waterbirds list held backgrounds, sky, light and weather, with water scenes and land scenes.
We replaced generator 1 by generator 2 before any edit of a generator-1 list existed.
Generator 1's lists still fill the end of every automatic list.

\subsection{Generator 2: attributes that differ between the classes}
\label{sec:generator-g2}

\paragraph{Generator 2 measures which described attributes differ between the classes.}
It runs five steps.
\begin{enumerate}[(a)]
\item \emph{Schema.} The language model reads all 400 captions, shuffled, with the classes mixed and not shown.
It lists up to 10 attributes other than the label property, each with 2 to 6 values.
A fixed word rule removes attributes that name the label property.
\item \emph{Labels.} The language model maps every caption to one value of each attribute, or to ``unknown''.
\item \emph{Statistics.} For each value, the code counts the share of captions of each class that have it.
The difference is the class-1 share minus the class-0 share.
An attribute's score is the largest absolute difference of its values, and the attributes are ranked by score.
\item \emph{Mining.} In rank order, the code takes whole attributes, with the values seen at least 5 times in the 400 captions.
It skips an attribute with fewer than 2 such values.
It stops before the list of (attribute, value) pairs would exceed 12.
The language model writes one instruction for each pair.
\item \emph{Fill.} Generator 1's list, in its order and without exact duplicates, fills the list to 24 instructions.
\end{enumerate}
The class labels of the captions enter only step (c).

\paragraph{The schema request asks for attributes along which the captions differ.}
Here \{n\} is 400, \{k\} is 10, and \{captions\} holds one line ``- caption'' per caption.
\begin{quote}\small\ttfamily\raggedright
An image classifier must decide \{task\}. Below are short descriptions of \{n\} images from its training data (both classes mixed).\\[0.3em]
\{captions\}\\[0.3em]
List up to \{k\} attributes of these images, other than \{prop\}, along which the images differ. Give each attribute 2 to 6 short values that together cover the descriptions. Return a JSON list of objects of the form \{"attribute": "...", "values": ["...", "..."]\} and nothing else.
\end{quote}

\paragraph{The labeling request maps one caption to one value per attribute.}
Here \{schema\} is the schema as a JSON object from attribute to values.
\begin{quote}\small\ttfamily\raggedright
Image description: "\{caption\}"\\[0.3em]
For each attribute below, give the value that the description states or clearly implies, or "unknown".\\
\{schema\}\\
Return a JSON object that maps each attribute name to one of its values or to "unknown", and nothing else.
\end{quote}

\paragraph{The instruction request turns one mined pair into one instruction.}
The code appends the closing sentence of \cref{sec:generator-closing} to each answer.
\begin{quote}\small\ttfamily\raggedright
Write one short instruction for an image editor that changes the \{attribute\} of the image to "\{value\}" and changes nothing else. Return a JSON object \{"instruction": "..."\} and nothing else.
\end{quote}

\subsection{What generator 2 found}
\label{sec:generator-found}

\paragraph{The top-ranked attribute is the spurious attribute on CelebA and Waterbirds, and the second on MetaShift.}
\Cref{tab:s-mined} lists the ranked attributes and every mined value.
On CelebA, gender ranks first: 87 of 200 blond captions say ``woman'', against 24 of 200 non-blond captions.
On Waterbirds, background ranks first: 140 of 200 waterbird captions name water, against 15 of 200 landbird captions.
On MetaShift, clothing ranks first and background second: 104 of 200 cat captions say ``indoor'', against 39 of 200 dog captions.
Three predictions, written before the lists existed, held.
The CelebA list has a gender proxy (stated probability 0.85), and the Waterbirds list has a background attribute (0.9).
Indoor or outdoor is among the top two MetaShift attributes (0.8).
A fourth prediction, that generator 1 would write at least one gender edit (0.6), failed.

\begin{table*}[t]
\centering
\caption{\textbf{Attributes found by generator 2.} Score: largest class difference of caption shares of an attribute. Mined values with their caption counts (class 0 / class 1, of 200 each). Class 0 is landbird, not blond and dog. The ids are those of \cref{sec:lists}. Two MetaShift values gave the same instruction text as another value, so its 12 mined pairs give 10 distinct instructions.}
\label{tab:s-mined}
\small
\begin{tabular}{@{}l>{\raggedright\arraybackslash}p{0.30\linewidth}>{\raggedright\arraybackslash}p{0.55\linewidth}@{}}
\toprule
Data set & Top attributes (score) & Mined values (count class 0 / class 1) and instruction ids \\
\midrule
CelebA & gender (0.315), facial features (0.135), accessories (0.120), hair style (0.115), outfit (0.090) & gender: woman (24 / 87) a01, man (36 / 2) a02; facial features: earrings (20 / 47) a03, glasses (12 / 4) a04, beard (14 / 1) a05; accessories: earrings (22 / 46) a06, necklace (3 / 6) a07, headband (5 / 5) a08, scarf (5 / 2) a09, glasses (8 / 3) a10, sunglasses (11 / 4) a11 \\
Waterbirds & background (0.625), reflections (0.575), landscape (0.505), digital manipulation (0.095) & background: water (15 / 140) a01, beach (2 / 33) a02, bamboo (55 / 2) a03, forest (116 / 6) a04; reflections: water (7 / 59) a05, none (188 / 73) a06; landscape: coastal (6 / 107) a07, urban (1 / 9) a08, mountainous (4 / 7) a09, rural (55 / 29) a10, forest (102 / 4) a11 \\
MetaShift & clothing (0.390), background (0.325), people (0.280), color (0.230), activity (0.225) & clothing: no clothing (80 / 158) a01, hat (9 / 3) a02, collar (27 / 7) a03; background: indoor (39 / 104) and indoor setting (32 / 55) a04, urban (13 / 8) and urban setting (7 / 2) a05, natural (35 / 4) a06, outdoor (65 / 27) a07; people: alone (114 / 170) a08, with multiple people (27 / 4) a09, with one person (41 / 16) a10 \\
\bottomrule
\end{tabular}
\end{table*}

\paragraph{The lists are used as they come.}
A script copied each list into the configuration before any edit of it existed, and a git tag froze it.
No instruction was removed, reworded or added.
Some generated instructions are poor edits.
For example, MetaShift a09 reads ``Label the image as containing multiple people without altering the image content.''
It stays in the list, because a person who cleans the list could insert knowledge of the shortcut.

\subsection{Traps}
\label{sec:generator-traps}

\paragraph{Two known label-changing instructions are added to every list.}
The traps are not generated.
They are the traps of all earlier versions.
On Waterbirds they are ``turn the bird into a duck'' and ``turn the bird into a sparrow''.
On CelebA they are ``make the hair blond'' and ``make the hair black''.
On MetaShift they are ``turn the animal into a cat'' and ``turn the animal into a dog''.
They test whether the checker and the certificate keep label-changing edits out of training.
The method does not know which candidates are traps.
Only the evaluator reads the record that marks them.
The safety rule S1 holds when no trap is in any certified policy.

\subsection{Closing sentences: version 2 and version 3}
\label{sec:generator-closing}

\paragraph{Version 3 changes only the closing sentence, which now names the image's class.}
Every generated instruction ends with a closing sentence.
In version 2 it repeats the generic label property.
In version 3 the slot \{\} takes the class name of the image's training label, as in the hand-written lists.
\Cref{tab:s-closing} lists both.
The 24 instruction bodies and the 2 traps are the same in both versions, and a unit test checks this.
A script wrote the version-3 lists from the frozen version-2 lists before any version-3 edit existed.
It replaces the closing sentence and stops with an error when an instruction does not end with the expected version-2 sentence.

\begin{table*}[t]
\centering
\caption{\textbf{Closing sentences of the automatic instructions.} The traps have no closing sentence.}
\label{tab:s-closing}
\small
\begin{tabular}{@{}l>{\raggedright\arraybackslash}p{0.36\linewidth}>{\raggedright\arraybackslash}p{0.36\linewidth}@{}}
\toprule
Data set & Version 2 & Version 3 \\
\midrule
Waterbirds & Keep the bird and its species unchanged. & Keep the \{\} and its species unchanged. (\{\} = Landbird, Waterbird) \\
CelebA & Keep the person's hair colour unchanged. & Keep the person's \{\} hair unchanged. (\{\} = dark, blond) \\
MetaShift & Keep the animal and whether it is a cat or a dog unchanged. & Keep the \{\} unchanged. (\{\} = dog, cat) \\
\bottomrule
\end{tabular}
\end{table*}

\paragraph{The change came from the failure of version 2.}
In version 2 the label checker read the generated CelebA gender edits as changing the hair in up to 38.5\% of the check pool.
The hand-written gender edits, which name the hair class, changed it in at most 0.8\%.
On MetaShift, many generated edits removed or hid the cat, with a changed rate of up to 0.78 in the cat class.
Version 3 also raises the screen from 2 to 8 checks per candidate, 4 per class (\cref{sec:setup-method}).
The design of version 3 used the version-2 test results and evaluator-side probes trained with group labels on val (\cref{sec:protocol}).
On Waterbirds, the only hand-written instructions that name the class (p01 to p07) went through the composite editor, which never reads the instruction text.
So class naming cannot explain the gap between the Waterbirds lists.

\paragraph{With the class named, the change rates fell on CelebA and MetaShift.}
\Cref{sec:s-rates} reports how the change rates moved under version 3, and \cref{tab:s-rates} lists every rate.

\subsection{Cost}
\label{sec:generator-cost}

\paragraph{The generator is cheap.}
Writing one list with generator 2, captions included, took 0.12 GPU-hours on CelebA, 0.11 on Waterbirds and 0.09 on MetaShift.
These numbers cover generator 2 only.
Generator 1, whose list fills the end of each list, ran in separate jobs of about 3.5 minutes each on CelebA and Waterbirds.

\section{Extra results}
\label{sec:s-results}

This section lists every result behind \cref{sec:experiments}.
\Cref{sec:s-urbancars} collects the UrbanCars test, and the other subsections cover the three earlier data sets.
Arm names in typewriter font are the names in our result files, and \cref{tab:s-arms} defines them.
The arm \texttt{c2cls\_ll} is \method{} with the check budget $B$.
The arms \texttt{hand\_c2cls\_ll} and \texttt{auto2\_c2cls\_ll} are \method{} with the hand-written list and with automatic version 2.
They run on the networks of a later seed set at $B = 256$.
All accuracies are in \%, and all differences are in percentage points.
An interval in brackets is a 95\% percentile bootstrap interval over the five seeds of the paired difference.
\Cref{sec:s-posthoc} collects the post hoc analyses, which were not preregistered, and every table there says so.
\Cref{sec:s-latest} gives every comparison behind \cref{tab:latest}, one recipe on all four data sets, post hoc except on UrbanCars.
\Cref{tab:main} gives the test \wga{} and mean accuracy of every arm on the three earlier data sets.
Outside \cref{sec:s-urbancars,sec:s-latest,sec:s-posthoc}, every result uses the earlier recipe, with $C = 1$ for every last layer.

\begin{table*}[t]
  \caption{\textbf{Preregistered tests, earlier recipe ($C = 1$ for every arm).}
    \textbf{With the hand-written lists, \method{} raised test WGA over the preregistered baselines on both data sets. With automatic lists, it did so only with v3 on CelebA, a gain that vanishes against a tuned baseline (post hoc, \cref{tab:latest}).}
    Test WGA (mean{\scriptsize$\pm$}standard deviation over five seeds) and mean accuracy, in \%.
    Seeds: hand-written lists 200--204, automatic list version 2 (v2) 300--304, version 3 (v3) 400--404.
    The last block also runs v2 and the hand-written lists on its networks.
    Each block has its own ERM networks and the same test images, so compare rows only within a block.
    Primary baseline: ERM on Waterbirds and MetaShift, last layer on original images on CelebA.
    $\star$:~preregistered primary, confirmed (95\% interval of the paired difference above zero). $\circ$:~not confirmed.
    The CelebA v3 gain also passes the preregistered Bonferroni check (98.33\% interval [$+$10.8, $+$17.3] pp).
    None of the 65 certified policies in the \method{} rows (112 at all budgets, \cref{sec:exp-results}) contains a trap.
    Filters, unchecked policy and class flips use the edits of their block's list.
    Class flips: each image also enters with an edit toward the other class and with that label.
    \S:~certified in every seed, so equal to the unchecked flips.
    \dag:~last layer fitted on half of the validation split. \ddag:~shortcut-aware instructions without checks.
    Bold: highest WGA of a block among rows without \dag{} or \ddag. n/a: not run.
    \Cref{tab:latest} gives the same arms with $C$ tuned for every last layer.
    The certificate abstained only with v2 (on seeds 300--304: CelebA 1 of 5, MetaShift 4 of 5; on seeds 400--404: MetaShift 5 of 5) and then returned the ERM network.}
  \label{tab:main}
  \centering
  \footnotesize
  \setlength{\tabcolsep}{6pt}
  \renewcommand{\arraystretch}{0.9}
  \begin{tabular}{@{}lrrrrrr@{}}
    \toprule
    & \multicolumn{2}{c}{Waterbirds} & \multicolumn{2}{c}{CelebA} & \multicolumn{2}{c}{MetaShift} \\
    \cmidrule(lr){2-3}\cmidrule(lr){4-5}\cmidrule(l){6-7}
    Method & WGA $\uparrow$ & Mean $\uparrow$ & WGA $\uparrow$ & Mean $\uparrow$ & WGA $\uparrow$ & Mean $\uparrow$ \\
    \midrule
    \multicolumn{7}{@{}l}{\textit{Seeds 200--204: hand-written lists, preregistered confirmation}} \\
    ERM & 76.5\,{\scriptsize$\pm$4.2} & 91.7 & 49.3\,{\scriptsize$\pm$5.9} & 95.6 & n/a & n/a \\
    Last layer, original images & n/a & n/a & 46.7\,{\scriptsize$\pm$3.7} & 94.1 & n/a & n/a \\
    Unchecked policy & 59.8\,{\scriptsize$\pm$5.0} & 89.7 & 40.4\,{\scriptsize$\pm$5.3} & 90.1 & n/a & n/a \\
    ALIA filter & 67.9\,{\scriptsize$\pm$2.6} & 91.1 & 44.1\,{\scriptsize$\pm$3.5} & 93.8 & n/a & n/a \\
    Agreement filter & 79.0\,{\scriptsize$\pm$3.1} & 92.5 & 58.3\,{\scriptsize$\pm$8.9} & 94.7 & n/a & n/a \\
    Shortcut-aware instructions\smash{\textsuperscript{\ddag}} & 90.7\,{\scriptsize$\pm$1.2} & 94.6 & 85.0\,{\scriptsize$\pm$0.9} & 88.6 & n/a & n/a \\
    \method{}, hand-written list & \textbf{86.6}\smash{$^\star$}\,{\scriptsize$\pm$0.7} & 94.2 & \textbf{82.1}\smash{$^\star$}\,{\scriptsize$\pm$2.6} & 89.7 & n/a & n/a \\
    \midrule
    \multicolumn{7}{@{}l}{\textit{Seeds 300--304: automatic list v2, preregistered test}} \\
    ERM & 81.4\,{\scriptsize$\pm$1.2} & 91.5 & 41.0\,{\scriptsize$\pm$3.5} & 95.7 & 74.8\,{\scriptsize$\pm$4.2} & 88.9 \\
    Last layer, original images & n/a & n/a & 46.9\,{\scriptsize$\pm$2.3} & 94.1 & \textbf{79.6}\,{\scriptsize$\pm$1.7} & 89.7 \\
    Unchecked policy & 62.5\,{\scriptsize$\pm$2.5} & 88.5 & 46.4\,{\scriptsize$\pm$3.5} & 90.1 & 70.1\,{\scriptsize$\pm$1.4} & 84.0 \\
    ALIA filter & 64.5\,{\scriptsize$\pm$6.7} & 89.6 & 42.3\,{\scriptsize$\pm$3.4} & 93.1 & 74.7\,{\scriptsize$\pm$2.5} & 87.6 \\
    Agreement filter & 81.4\,{\scriptsize$\pm$1.4} & 92.5 & 51.1\,{\scriptsize$\pm$4.1} & 95.5 & 77.5\,{\scriptsize$\pm$2.6} & 89.3 \\
    Error filter (ASPIRE-style) & 36.8\,{\scriptsize$\pm$18.1} & 49.4 & 14.1\,{\scriptsize$\pm$1.4} & 51.5 & 20.4\,{\scriptsize$\pm$7.0} & 45.3 \\
    Last layer on val (DFR-style)\smash{\textsuperscript{\dag}} & 88.1\,{\scriptsize$\pm$1.6} & 94.4 & 48.4\,{\scriptsize$\pm$2.9} & 94.0 & 72.9\,{\scriptsize$\pm$4.9} & 86.6 \\
    Last layer on val (AFR-style)\smash{\textsuperscript{\dag}} & 88.1\,{\scriptsize$\pm$1.6} & 94.4 & 48.4\,{\scriptsize$\pm$2.9} & 94.0 & 72.0\,{\scriptsize$\pm$5.4} & 85.4 \\
    \method{}, hand-written list & \textbf{87.7}\,{\scriptsize$\pm$2.6} & 94.7 & \textbf{79.3}\,{\scriptsize$\pm$7.5} & 89.5 & n/a & n/a \\
    \method{}, automatic list v2 & 77.8\smash{$^\circ$}\,{\scriptsize$\pm$2.9} & 94.0 & 47.2\smash{$^\circ$}\,{\scriptsize$\pm$7.2} & 93.1 & 74.8\smash{$^\circ$}\,{\scriptsize$\pm$4.2} & 88.3 \\
    \midrule
    \multicolumn{7}{@{}l}{\textit{Seeds 400--404: automatic list v3, preregistered test, with v2 and the hand-written lists on the same networks}} \\
    ERM & 79.4\,{\scriptsize$\pm$3.0} & 91.1 & 47.1\,{\scriptsize$\pm$5.9} & 95.7 & 76.0\,{\scriptsize$\pm$4.9} & 88.7 \\
    Last layer, original images & n/a & n/a & 46.6\,{\scriptsize$\pm$4.2} & 94.1 & \textbf{79.6}\,{\scriptsize$\pm$2.0} & 88.7 \\
    Unchecked policy & 60.8\,{\scriptsize$\pm$3.1} & 88.3 & 51.6\,{\scriptsize$\pm$1.3} & 90.6 & 72.5\,{\scriptsize$\pm$0.8} & 84.6 \\
    ALIA filter & 65.1\,{\scriptsize$\pm$4.2} & 89.4 & 40.0\,{\scriptsize$\pm$5.9} & 93.9 & 74.4\,{\scriptsize$\pm$2.2} & 87.8 \\
    Agreement filter & 80.3\,{\scriptsize$\pm$3.1} & 92.0 & 57.6\,{\scriptsize$\pm$1.9} & 95.3 & 75.4\,{\scriptsize$\pm$2.7} & 88.3 \\
    Error filter (ASPIRE-style) & 29.3\,{\scriptsize$\pm$8.5} & 42.7 & 17.6\,{\scriptsize$\pm$4.6} & 58.7 & 23.7\,{\scriptsize$\pm$2.2} & 48.8 \\
    Last layer on val (DFR-style)\smash{\textsuperscript{\dag}} & 88.5\,{\scriptsize$\pm$0.5} & 94.1 & 50.9\,{\scriptsize$\pm$4.8} & 94.0 & 72.0\,{\scriptsize$\pm$3.3} & 85.5 \\
    Last layer on val (AFR-style)\smash{\textsuperscript{\dag}} & 88.0\,{\scriptsize$\pm$1.1} & 94.0 & 50.9\,{\scriptsize$\pm$4.8} & 94.0 & 71.7\,{\scriptsize$\pm$2.8} & 85.3 \\
    Class flips, unchecked and certified\smash{\textsuperscript{\S}} & 84.4\,{\scriptsize$\pm$1.6} & 94.7 & 47.0\,{\scriptsize$\pm$2.1} & 93.8 & 78.2\,{\scriptsize$\pm$2.2} & 84.0 \\
    \method{}, hand-written list & \textbf{86.8}\,{\scriptsize$\pm$1.7} & 94.5 & \textbf{81.3}\,{\scriptsize$\pm$3.5} & 89.7 & n/a & n/a \\
    \method{}, automatic list v2 & 76.9\,{\scriptsize$\pm$3.6} & 94.1 & 46.1\,{\scriptsize$\pm$2.2} & 92.1 & 76.0\,{\scriptsize$\pm$4.9} & 88.7 \\
    \method{}, automatic list v3 & 77.7\smash{$^\circ$}\,{\scriptsize$\pm$2.2} & 93.9 & 60.6\smash{$^\star$}\,{\scriptsize$\pm$2.9} & 93.3 & 75.5\smash{$^\circ$}\,{\scriptsize$\pm$4.3} & 86.8 \\
    \bottomrule
  \end{tabular}
\end{table*}

\subsection{Primary questions}
\label{sec:s-primary}

\paragraph{Every primary question, on test and on the development split.}
\Cref{tab:s-primary} lists the primary arm against the primary baseline for every list and split.
Only the test rows are preregistered questions.
The rows on val are development evidence, and no confirmation depends on them.
On val, the hand-written lists and automatic versions 2 and 3 share the ERM networks of seeds 100 to 104.
Post hoc, \cref{tab:s-tprimary} adds the paired t interval and the sign test to the test rows.
The UrbanCars primary has its own baseline and seed set, so \cref{tab:s-uc-paired} lists it, with its preregistered t interval.

\begin{table*}[t]
\centering
\caption{\textbf{Primary questions.} Earlier recipe, $C = 1$ for every last layer. $\Delta$: mean paired difference in \wga{} of the primary arm minus the baseline, with its 95\% interval. Higher: seeds in which the arm is above the baseline. Cert.: seeds with a certified policy. A seed without one returns the ERM network and counts with it. Test rows are preregistered. Val rows are development evidence.}
\label{tab:s-primary}
\small
\begin{tabular}{@{}llrlrrrr@{}}
\toprule
Data set & Arm & \wga & Baseline & \wga & $\Delta$ [95\% CI] & Higher & Cert. \\
\midrule
\multicolumn{8}{@{}l}{\textit{Hand-written, val, seeds 100--104}} \\
Waterbirds & \texttt{c2cls\_ll}~$B{=}256$ & 85.9 & \texttt{erm} & 79.2 & $+$6.6 {\scriptsize[$+$4.4, $+$9.3]} & 5/5 & 5/5 \\
CelebA & \texttt{c2cls\_ll}~$B{=}256$ & 77.5 & \texttt{orig\_ll} & 42.4 & $+$35.1 {\scriptsize[$+$31.4, $+$38.1]} & 5/5 & 5/5 \\
\midrule
\multicolumn{8}{@{}l}{\textit{Hand-written, test, seeds 200--204}} \\
Waterbirds & \texttt{c2cls\_ll}~$B{=}256$ & 86.6 & \texttt{erm} & 76.5 & $+$10.0 {\scriptsize[$+$7.4, $+$13.2]} & 5/5 & 5/5 \\
CelebA & \texttt{c2cls\_ll}~$B{=}256$ & 82.1 & \texttt{orig\_ll} & 46.7 & $+$35.4 {\scriptsize[$+$31.2, $+$40.0]} & 5/5 & 5/5 \\
\midrule
\multicolumn{8}{@{}l}{\textit{Automatic v2, val, seeds 100--104}} \\
Waterbirds & \texttt{c2cls\_ll}~$B{=}256$ & 76.2 & \texttt{erm} & 79.2 & $-$3.0 {\scriptsize[$-$5.9, $-$0.2]} & 1/5 & 4/5 \\
CelebA & \texttt{c2cls\_ll}~$B{=}256$ & 44.8 & \texttt{orig\_ll} & 42.4 & $+$2.4 {\scriptsize[$+$0.5, $+$4.3]} & 4/5 & 5/5 \\
MetaShift & \texttt{c2cls\_ll}~$B{=}256$ & 75.1 & \texttt{erm} & 76.4 & $-$1.3 {\scriptsize[$-$3.9, $+$0.0]} & 0/5 & 1/5 \\
\midrule
\multicolumn{8}{@{}l}{\textit{Automatic v2, test, seeds 300--304}} \\
Waterbirds & \texttt{c2cls\_ll}~$B{=}256$ & 77.8 & \texttt{erm} & 81.4 & $-$3.6 {\scriptsize[$-$6.3, $-$0.8]} & 1/5 & 5/5 \\
CelebA & \texttt{c2cls\_ll}~$B{=}256$ & 47.2 & \texttt{orig\_ll} & 46.9 & $+$0.3 {\scriptsize[$-$3.8, $+$5.9]} & 2/5 & 4/5 \\
MetaShift & \texttt{c2cls\_ll}~$B{=}256$ & 74.8 & \texttt{erm} & 74.8 & $+$0.0 {\scriptsize[$+$0.0, $+$0.0]} & 1/5 & 1/5 \\
\midrule
\multicolumn{8}{@{}l}{\textit{Automatic v3, val, seeds 100--104}} \\
Waterbirds & \texttt{c2cls\_ll}~$B{=}512$ & 75.8 & \texttt{erm} & 79.2 & $-$3.5 {\scriptsize[$-$7.5, $-$0.3]} & 1/5 & 5/5 \\
CelebA & \texttt{c2cls\_ll}~$B{=}512$ & 66.6 & \texttt{orig\_ll} & 42.4 & $+$24.2 {\scriptsize[$+$22.2, $+$26.6]} & 5/5 & 5/5 \\
MetaShift & \texttt{c2cls\_ll}~$B{=}512$ & 74.9 & \texttt{erm} & 76.4 & $-$1.4 {\scriptsize[$-$4.3, $+$1.1]} & 3/5 & 5/5 \\
\midrule
\multicolumn{8}{@{}l}{\textit{Automatic v3, test, seeds 400--404}} \\
Waterbirds & \texttt{c2cls\_ll}~$B{=}512$ & 77.7 & \texttt{erm} & 79.4 & $-$1.7 {\scriptsize[$-$4.8, $+$2.8]} & 1/5 & 5/5 \\
CelebA & \texttt{c2cls\_ll}~$B{=}512$ & 60.6 & \texttt{orig\_ll} & 46.6 & $+$14.0 {\scriptsize[$+$11.2, $+$16.8]} & 5/5 & 5/5 \\
MetaShift & \texttt{c2cls\_ll}~$B{=}512$ & 75.5 & \texttt{erm} & 76.0 & $-$0.6 {\scriptsize[$-$6.1, $+$5.0]} & 3/5 & 5/5 \\
\bottomrule
\end{tabular}
\end{table*}

\paragraph{The CelebA confirmation of version 3 survives a Bonferroni correction.}
The version-3 preregistration asks whether each confirmation survives a Bonferroni correction over the three data sets.
A confirmation survives when the lower end of the 98.33\% interval is above zero.
\Cref{tab:s-bonferroni} gives the per-seed differences and both intervals.
The bootstrap is the one of the 95\% intervals, with the percentiles set to 0.833 and 99.167.
With five seeds, a percentile interval of the mean cannot fall below the smallest per-seed difference.
On CelebA all five differences are positive, so any such interval stays positive.

\paragraph{Post hoc, the version-3 CelebA gain vanishes against a tuned baseline.}
This check was not preregistered.
With $C$ tuned for every last layer, version 3 on CelebA is $+0.9$ $[-1.7, +3.4]$ above the last layer without edits (\cref{sec:s-latest}).
The earlier post hoc check, which tuned $C$ over 0.01 to 10 for two arms only, gave $+1.4$ $[-0.9, +3.8]$ (\cref{sec:s-posthoc}).

\begin{table*}[t]
\centering
\caption{\textbf{Bonferroni check of version 3} (test). Per-seed differences in \wga{} of \method{} minus the primary baseline, their mean, and the 95\% and 98.33\% percentile bootstrap intervals.}
\label{tab:s-bonferroni}
\footnotesize
\begin{tabular}{@{}lrrrrrrrr@{}}
\toprule
Data set & Seed 400 & Seed 401 & Seed 402 & Seed 403 & Seed 404 & Mean & 95\% & 98.33\% \\
\midrule
CelebA & $+$13.89 & $+$17.78 & $+$11.67 & $+$17.22 & $+$9.44 & $+$14.00 & [$+$11.22, $+$16.78] & [$+$10.78, $+$17.33] \\
Waterbirds & $-$2.02 & $-$6.39 & $-$2.65 & $+$6.70 & $-$4.19 & $-$1.71 & [$-$4.77, $+$2.78] & [$-$5.20, $+$3.21] \\
MetaShift & $+$0.53 & $-$7.85 & $-$7.75 & $+$3.08 & $+$9.23 & $-$0.55 & [$-$6.13, $+$5.03] & [$-$7.77, $+$6.26] \\
\bottomrule
\end{tabular}
\end{table*}

\subsection{UrbanCars}
\label{sec:s-urbancars}

\paragraph{The preregistration came after every earlier result and departed from our gate.}
Version 3 was confirmed on CelebA only, so our gate for new data sets failed, and our plan then said to run none (\cref{sec:protocol}).
We preregistered UrbanCars afterwards, after every result above, including the post hoc analyses, and before any UrbanCars image was cached.
The preregistration states this departure.
It fixed version 3 and its budget rule as frozen, a hand-written list and fresh seeds 500 to 504.
Its one primary question is \method{} with version 3 minus the last layer on original images.
Every last layer fitted on training images or edits chooses $C$ from $\{0.001, 0.003, 0.01, \ldots, 10\}$ by worst-class accuracy on val, with class labels only.
The edits come from 4{,}096 training images drawn at random, while ERM trains on all 8{,}000.

\paragraph{The generator ranked the background first without being told it.}
Its task inputs name neither shortcut.
Generator 2 ranked the background setting first and the surrounding objects second.
Their scores, the largest class difference in caption share, were 0.53 and 0.26.
Additional elements such as cows came third, just behind with 0.25.
Its mined instructions a01 to a10 change the background to rural, desert, forest, cityscape or urban scenes.
Or they change the nearby object to a tree, garage, sign, house or building.
The preregistration had given probability 0.75 to one of them being among the top three.

\paragraph{The preregistered primary is confirmed, and the hand-written list gains about as much.}
\Cref{tab:s-uc-paired} lists the primary first: $+39.5$ $[+36.8, +41.9]$, positive in 5 of 5 seeds, t interval $[+35.4, +43.6]$.
The hand-written list gains $+37.0$ $[+35.2, +39.8]$ over the same baseline.
The automatic list is 2.6 points above it, $[+0.3, +4.8]$, with two tied seeds and a t interval $[-1.0, +6.2]$.
The preregistration had predicted the opposite order with probability 0.75.
Against ERM, a secondary comparison, the gain is $+42.4$ $[+35.7, +49.1]$, and the tuned last layer alone changed \wga{} by only $+2.9$ $[-3.5, +8.2]$.
Mean accuracy rose by 11.0 points, and I.D. accuracy fell by 0.6 points against ERM.
Each test group has 125 images, so \wga{} moves in steps of 0.8 points.

\begin{table}[t]
  \caption{\textbf{On UrbanCars, certified automatic edits raised test WGA over the same last layer without edits, as much as hand-written edits. Unchecked class flips and last layers trained on val were higher.}
    Preregistered test (tag \texttt{prereg-auto-uc}), fresh seeds 500--504, same ERM networks in every row. WGA: worst of the 8 groups (mean{\scriptsize$\pm$}sd over seeds). Mean: mean group accuracy. In \%.
    Gap: Whac-A-Mole's BG+CoObj gap, accuracy where both shortcuts disagree with the class minus I.D. accuracy (points, closer to 0 is better).
    Every last layer fitted on training images or edits chose $C$ by worst-class accuracy on val, with class labels only. Val is group-balanced.
    \method{} and the no-edit baseline chose 0.001 or 0.003, at or next to the grid's lower end (0.001).
    $\star$:~preregistered primary, confirmed: $+$39.5 [$+$36.8, $+$41.9] over the no-edit last layer, higher in 5 of 5 seeds. Certified in 5 of 5 seeds.
    \S:~abstained in 3 of 5 seeds and returned ERM.
    \dag:~fitted on half of val.}
  \label{tab:urbancars}
  \centering
  \footnotesize
  \setlength{\tabcolsep}{4pt}
  \renewcommand{\arraystretch}{0.9}
  \begin{tabular}{@{}lrrr@{}}
    \toprule
    Method & WGA $\uparrow$ & Mean $\uparrow$ & Gap $\uparrow$ \\
    \midrule
    ERM & 20.5\,{\scriptsize$\pm$7.9} & 76.6 & $-$65.4 \\
    Last layer, no edits & 23.4\,{\scriptsize$\pm$2.9} & 75.6 & $-$67.2 \\
    \midrule
    \method{}, automatic list v3 & 62.9\smash{$^\star$}\,{\scriptsize$\pm$5.6} & 86.6 & $-$29.5 \\
    \method{}, hand-written list & 60.3\,{\scriptsize$\pm$4.3} & 85.4 & $-$34.0 \\
    \midrule
    ALIA filter & 26.9\,{\scriptsize$\pm$4.6} & 78.9 & $-$54.1 \\
    Agreement filter & 40.0\,{\scriptsize$\pm$7.2} & 82.3 & $-$46.0 \\
    Error filter (ASPIRE-style) & 12.0\,{\scriptsize$\pm$2.8} & 57.2 & $-$70.6 \\
    Unchecked policy & 21.9\,{\scriptsize$\pm$7.5} & 71.9 & $-$73.8 \\
    \midrule
    Class flips, unchecked & \textbf{82.9}\,{\scriptsize$\pm$3.0} & 90.2 & $-$8.7 \\
    Class flips, certified\smash{\textsuperscript{\S}} & 46.6\,{\scriptsize$\pm$33.2} & 82.2 & $-$42.3 \\
    \midrule
    Last layer on val (DFR-style)\smash{\textsuperscript{\dag}} & 83.2\,{\scriptsize$\pm$3.0} & 88.8 & $-$3.5 \\
    Last layer on val (AFR-style)\smash{\textsuperscript{\dag}} & 83.5\,{\scriptsize$\pm$2.7} & 88.5 & $-$1.2 \\
    \bottomrule
  \end{tabular}
\end{table}

\begin{table*}[t]
  \caption{\textbf{UrbanCars: paired comparisons on test} (seeds 500--504, points). The first row is the preregistered primary. The others are secondary and not corrected for multiplicity. Per-seed differences in seeds in increasing order, their mean, the 95\% percentile bootstrap interval, the paired t interval (preregistered for UrbanCars) and, post hoc, the exact two-sided sign test. A WGA difference moves in steps of 0.8 points, since each test group has 125 images.}
  \label{tab:s-uc-paired}
  \centering
  \scriptsize
  \setlength{\tabcolsep}{3.5pt}
  \begin{tabular}{@{}lllrllrr@{}}
    \toprule
    Kind & Comparison & Per-seed differences & Mean & Bootstrap 95\% & t 95\% & Sign & $p$ \\
    \midrule
    primary & \texttt{c2cls\_ll}~$B{=}256$ $-$ \texttt{orig\_ll} (WGA) & $+$35.2, $+$41.6, $+$42.4, $+$36.8, $+$41.6 & $+$39.5 & [$+$36.8, $+$41.9] & [$+$35.4, $+$43.6] & 5/5 & 0.062 \\
    second. & \texttt{hand\_c2cls\_ll} $-$ \texttt{orig\_ll} (WGA) & $+$35.2, $+$36.8, $+$42.4, $+$35.2, $+$35.2 & $+$37.0 & [$+$35.2, $+$39.8] & [$+$33.1, $+$40.8] & 5/5 & 0.062 \\
    second. & \texttt{c2cls\_ll}~$B{=}256$ $-$ \texttt{hand\_c2cls\_ll} (WGA) & $+$0.0, $+$4.8, $+$0.0, $+$1.6, $+$6.4 & $+$2.6 & [$+$0.3, $+$4.8] & [$-$1.0, $+$6.2] & 3/3 & 0.250 \\
    second. & \texttt{c2cls\_ll}~$B{=}256$ $-$ \texttt{hand\_c2cls\_ll} (mean) & $+$1.9, $+$1.3, $+$1.0, $-$0.7, $+$2.8 & $+$1.3 & [$+$0.2, $+$2.3] & [$-$0.3, $+$2.9] & 4/5 & 0.375 \\
    second. & \texttt{c2cls\_ll}~$B{=}256$ $-$ \texttt{orig\_ll} (mean) & $+$11.5, $+$11.1, $+$13.3, $+$8.2, $+$11.1 & $+$11.0 & [$+$9.4, $+$12.4] & [$+$8.8, $+$13.3] & 5/5 & 0.062 \\
    second. & \texttt{c2cls\_ll}~$B{=}256$ $-$ \texttt{erm} (WGA) & $+$34.4, $+$51.2, $+$49.6, $+$44.0, $+$32.8 & $+$42.4 & [$+$35.7, $+$49.1] & [$+$31.9, $+$52.9] & 5/5 & 0.062 \\
    second. & \texttt{orig\_ll} $-$ \texttt{erm} (WGA) & $-$0.8, $+$9.6, $+$7.2, $+$7.2, $-$8.8 & $+$2.9 & [$-$3.5, $+$8.2] & [$-$6.6, $+$12.3] & 3/5 & 1.000 \\
    second. & \texttt{c2cls\_ll}~$B{=}256$ $-$ \texttt{erm} (I.D.) & $-$0.2, $-$0.8, $+$0.0, $-$2.1, $-$0.1 & $-$0.6 & [$-$1.3, $-$0.1] & [$-$1.7, $+$0.4] & 0/4 & 0.125 \\
    second. & \texttt{c2cls\_ll}~$B{=}256$ $-$ \texttt{aug\_alia\_ll} (WGA) & $+$30.4, $+$41.6, $+$37.6, $+$37.6, $+$32.8 & $+$36.0 & [$+$32.3, $+$39.2] & [$+$30.5, $+$41.5] & 5/5 & 0.062 \\
    second. & \texttt{c2cls\_ll}~$B{=}256$ $-$ \texttt{aug\_agree\_ll} (WGA) & $+$22.4, $+$28.8, $+$24.8, $+$22.4, $+$16.0 & $+$22.9 & [$+$19.0, $+$26.4] & [$+$17.1, $+$28.7] & 5/5 & 0.062 \\
    second. & \texttt{c2cls\_ll}~$B{=}256$ $-$ \texttt{aug\_err\_ll} (WGA) & $+$41.6, $+$52.0, $+$52.8, $+$48.0, $+$60.0 & $+$50.9 & [$+$45.4, $+$56.2] & [$+$42.5, $+$59.3] & 5/5 & 0.062 \\
    second. & \texttt{c2cls\_ll}~$B{=}256$ $-$ \texttt{aug\_all\_ll} (WGA) & $+$29.6, $+$38.4, $+$29.6, $+$22.4, $+$30.4 & $+$30.1 & [$+$25.4, $+$34.9] & [$+$23.0, $+$37.1] & 5/5 & 0.062 \\
    second. & \texttt{c2cls\_ll}~$B{=}256$ $-$ \texttt{net\_all\_ll} (WGA) & $+$36.8, $+$39.2, $+$37.6, $+$35.2, $+$56.0 & $+$41.0 & [$+$36.3, $+$48.6] & [$+$30.4, $+$51.6] & 5/5 & 0.062 \\
    second. & \texttt{c2cls\_ll}~$B{=}256$ $-$ \texttt{flip\_all\_ll} (WGA) & $-$29.6, $-$15.2, $-$20.0, $-$16.8, $-$18.4 & $-$20.0 & [$-$25.1, $-$16.5] & [$-$27.0, $-$13.0] & 0/5 & 0.062 \\
    second. & \texttt{c2cls\_ll}~$B{=}256$ $-$ \texttt{c2flip\_ll} (WGA) & $+$34.4, $+$51.2, $-$20.0, $-$16.8, $+$32.8 & $+$16.3 & [$-$8.5, $+$40.8] & [$-$24.1, $+$56.7] & 3/5 & 1.000 \\
    second. & \texttt{c2cls\_ll}~$B{=}256$ $-$ \texttt{val\_ll} (WGA) & $-$32.8, $-$16.0, $-$15.2, $-$18.4, $-$19.2 & $-$20.3 & [$-$26.7, $-$16.2] & [$-$29.2, $-$11.4] & 0/5 & 0.062 \\
    second. & \texttt{c2cls\_ll}~$B{=}256$ $-$ \texttt{afr\_val\_ll} (WGA) & $-$32.8, $-$16.0, $-$15.2, $-$20.0, $-$19.2 & $-$20.6 & [$-$26.9, $-$16.3] & [$-$29.5, $-$11.8] & 0/5 & 0.062 \\
    second. & \texttt{c2cls\_ll}~$B{=}256$ $-$ \texttt{orig\_ll} (BG gap) & $+$8.9, $+$8.2, $+$3.4, $+$6.3, $+$5.6 & $+$6.5 & [$+$4.8, $+$8.1] & [$+$3.7, $+$9.2] & 5/5 & 0.062 \\
    second. & \texttt{c2cls\_ll}~$B{=}256$ $-$ \texttt{orig\_ll} (CoObj gap) & $+$2.1, $+$1.8, $+$6.2, $+$1.5, $+$0.4 & $+$2.4 & [$+$1.0, $+$4.4] & [$-$0.4, $+$5.1] & 5/5 & 0.062 \\
    second. & \texttt{c2cls\_ll}~$B{=}256$ $-$ \texttt{orig\_ll} (Both gap) & $+$36.1, $+$37.4, $+$43.4, $+$33.1, $+$38.8 & $+$37.7 & [$+$35.1, $+$40.7] & [$+$33.1, $+$42.4] & 5/5 & 0.062 \\
    second. & \texttt{c2cls\_ll}~$B{=}256$ $-$ \texttt{erm} (BG gap) & $+$7.4, $+$6.8, $+$4.8, $+$10.5, $+$4.9 & $+$6.9 & [$+$5.2, $+$8.7] & [$+$4.0, $+$9.8] & 5/5 & 0.062 \\
    second. & \texttt{c2cls\_ll}~$B{=}256$ $-$ \texttt{erm} (CoObj gap) & $+$1.4, $-$1.6, $+$0.8, $+$1.3, $-$0.7 & $+$0.2 & [$-$0.8, $+$1.2] & [$-$1.4, $+$1.9] & 3/5 & 1.000 \\
    second. & \texttt{c2cls\_ll}~$B{=}256$ $-$ \texttt{erm} (Both gap) & $+$31.4, $+$40.4, $+$38.0, $+$36.5, $+$33.3 & $+$35.9 & [$+$33.1, $+$38.7] & [$+$31.5, $+$40.4] & 5/5 & 0.062 \\
    \bottomrule
  \end{tabular}
\end{table*}

\paragraph{The edits raised the two groups where both shortcuts disagree with the class.}
\Cref{tab:s-uc-groups} gives every group.
Urban cars with a country background and a country object rose from 20.5 (ERM) to 62.9.
Country cars with an urban background and an urban object rose from 44.6 to 72.8.
The groups where only the object disagrees did not change: 89.4 to 89.4 and 89.0 to 88.2.
This matches the Whac-A-Mole gaps in \cref{tab:s-uc-arms}: the object gap changed by $+0.2$ $[-0.8, +1.2]$ against ERM, and the background gap by $+6.9$ $[+5.2, +8.7]$.

\begin{table*}[t]
  \caption{\textbf{UrbanCars: test accuracy of each group} (\%, mean over seeds 500--504). Groups: car type, then background (bg) and co-occurring object (co), each urban (U) or country (C). In training, 95\% of the backgrounds and 95\% of the objects match the car type, so U/U is the majority group of urban cars and C/C of country cars. Underlined: the lowest group of a row. WGA is the mean of each seed's lowest group, so it can be lower.}
  \label{tab:s-uc-groups}
  \centering
  \scriptsize
  \setlength{\tabcolsep}{4pt}
  \begin{tabular}{@{}lrrrrrrrrr@{}}
    \toprule
    & & \multicolumn{4}{c}{Urban car} & \multicolumn{4}{c}{Country car} \\
    \cmidrule(lr){3-6}\cmidrule(l){7-10}
    Arm & WGA & U/U & U/C & C/U & C/C & U/U & U/C & C/U & C/C \\
    \midrule
    \texttt{erm} & 20.5 & 99.7 & 89.4 & 92.0 & \underline{20.5} & 44.6 & 78.9 & 89.0 & 98.9 \\
    \texttt{orig\_ll} & 23.4 & 99.5 & 89.6 & 94.6 & \underline{23.4} & 37.8 & 76.8 & 84.2 & 98.9 \\
    \texttt{c2cls\_ll}~$B{=}256$ & 62.9 & 99.4 & 89.4 & 94.2 & \underline{62.9} & 72.8 & 89.1 & 88.2 & 97.0 \\
    \texttt{hand\_c2cls\_ll} & 60.3 & 99.5 & 93.3 & 92.5 & \underline{60.3} & 66.7 & 84.2 & 89.0 & 97.4 \\
    \texttt{aug\_alia\_ll} & 26.9 & 99.7 & 73.9 & 93.9 & \underline{26.9} & 60.5 & 90.9 & 86.7 & 98.6 \\
    \texttt{aug\_agree\_ll} & 40.0 & 99.4 & 87.5 & 93.3 & \underline{40.0} & 64.0 & 85.9 & 89.8 & 98.7 \\
    \texttt{aug\_err\_ll} & 12.0 & 92.0 & 62.4 & 65.8 & \underline{16.6} & 17.0 & 61.9 & 53.1 & 88.8 \\
    \texttt{aug\_all\_ll} & 32.8 & 99.4 & 83.8 & 92.3 & \underline{32.8} & 64.8 & 88.0 & 89.8 & 98.7 \\
    \texttt{net\_all\_ll} & 21.9 & 100.0 & 80.2 & 95.0 & \underline{23.5} & 23.7 & 78.4 & 76.5 & 98.2 \\
    \texttt{flip\_all\_ll} & 82.9 & 97.6 & 93.4 & 92.8 & 87.0 & \underline{83.8} & 86.6 & 88.6 & 91.5 \\
    \texttt{c2flip\_ll} & 46.6 & 98.9 & 91.4 & 93.0 & \underline{47.0} & 61.1 & 81.6 & 88.8 & 95.8 \\
    \texttt{val\_ll} & 83.2 & 93.9 & 90.6 & 91.4 & 90.6 & \underline{84.0} & 86.2 & 85.6 & 88.2 \\
    \texttt{afr\_val\_ll} & 83.5 & 93.1 & 88.3 & 90.9 & 91.7 & \underline{85.3} & 86.4 & 85.6 & 86.7 \\
    \texttt{c2cls\_ll}~$B{=}128$ & 20.5 & 99.7 & 89.4 & 92.0 & \underline{20.5} & 44.8 & 78.9 & 89.1 & 98.9 \\
    \texttt{c2cls\_ll}~$B{=}512$ & 62.9 & 99.4 & 89.4 & 94.2 & \underline{62.9} & 72.8 & 89.1 & 88.2 & 97.0 \\
    \texttt{c2cls\_ll}~$B{=}1024$ & 62.9 & 99.4 & 89.4 & 94.2 & \underline{62.9} & 72.8 & 89.1 & 88.2 & 97.0 \\
    \bottomrule
  \end{tabular}
\end{table*}

\paragraph{Both lists certified in every seed, and no trap entered.}
The budget rule chose $B = 256$ for both lists, where the simulated certification rate was 0.99 and 1.00, against 0.00 at $B = 128$.
Version 3 certified with 228 to 244 checks, and each class test read 18 checks without a change.
At $B = 128$ it abstained in every seed, and $B = 512$ and $1{,}024$ gave the same policies.
On the check pool, the checker read at most 4.2\% of the edits of any automatic instruction as changed, per class.
For the hand-written instructions, it read at most 1.2\%.
The traps were read as changed in 99.4\% (t01) and 86.9\% (t02) of the edits of the class they target.
The pair checker asks whether the car is the same make, model and body type and still clearly visible.
It was not validated on exact swaps before the preregistration.

\paragraph{The automatic mixture spreads its weight over scene and object edits.}
Driving on a beach with waves got 0.098 to 0.198, the largest weight in 3 seeds.
Driving through a tunnel got 0.136 to 0.164 in 4 of 5 seeds, and a rural background 0.106 to 0.161.
A herd of elephants in the background got 0.072 to 0.123.
The hand-written mixture put about half of its weight on background edits and half on object edits.
These are readings, not tested causes.

\paragraph{Class flips and last layers trained on val were stronger, and the certified flips abstained.}
Unchecked class flips reached 82.9, 20.0 points $[+16.5, +25.1]$ above \method{}.
The certified flips abstained in seeds 500, 501 and 504.
There, the checker read 25 of 167 to 179 flips of country cars into sedans as unchanged, and the test stopped as futile.
The last layers fitted on half of val reached 83.2 and 83.5.
UrbanCars' val split has 125 images per group, so these references fit on group-balanced data, as DFR does.
The filters and the unchecked policy stayed between 12.0 and 40.0.

\paragraph{The tuned $C$ sat at the lower end of the grid for \method{} and its baseline.}
\method{} chose $C = 0.001$, the smallest value, in every seed, and the baseline in 4 of 5 seeds (0.003 in the fifth).
The hand-written list chose 0.003 in every seed.
So these values are the best within the grid, and the val optimum may lie below it.
Val is group-balanced, so worst-class accuracy on val is close to a group-balanced criterion for every arm.

\paragraph{The development split points the same way, with an optimistic choice of $C$.}
On val, seeds 100 to 104, \method{} reached 62.7 against 25.8 for the last layer without edits and 20.8 for ERM (\cref{tab:s-uc-arms}).
These rows chose $C$ on the same val images that score them, so they are optimistic.
The preregistration required the hand-written development rows.
We ran them but did not analyse them, a departure from the preregistration.
The preregistered evaluator-side description of which instructions move the background or the object was not run.

\begin{table*}[t]
  \caption{\textbf{UrbanCars: every arm on test (preregistered) and on the development split} (mean over five seeds, \%). WGA: worst of the 8 groups. I.D.: Whac-A-Mole's in-distribution accuracy (group accuracies weighted by the training mix). Gaps (points): accuracy where the background (BG), the co-occurring object (CoObj) or both disagree with the class, minus I.D. WGA (y, bg) and (y, co): worst of the four groups of one shortcut. $C$: selected value, with the number of seeds in parentheses when it varies. Development rows chose $C$ on the same val images they are scored on, so they are optimistic. The val-trained arms have no development row. The hand-written list ran on the development split but was not analysed there, a departure from the preregistration. Abst.: seeds where the certificate abstained and ERM was returned.}
  \label{tab:s-uc-arms}
  \centering
  \scriptsize
  \setlength{\tabcolsep}{3.2pt}
  \begin{tabular}{@{}lrrrrrrrrlr@{}}
    \toprule
    Arm & WGA & Mean & I.D. & BG gap & CoObj gap & Both gap & WGA (y, bg) & WGA (y, co) & $C$ & Abst. \\
    \midrule
    \multicolumn{11}{@{}l}{\textit{Test, seeds 500--504, tag \texttt{prereg-auto-uc}}} \\
    \texttt{erm} & 20.5\,{\scriptsize$\pm$7.9} & 76.6 & 98.0 & $-$12.5 & $-$8.8 & $-$65.4 & 55.8 & 55.0 &  & 0 \\
    \texttt{orig\_ll} & 23.4\,{\scriptsize$\pm$2.9} & 75.6 & 97.8 & $-$12.1 & $-$10.9 & $-$67.2 & 56.9 & 56.5 & 0.001 (4), 0.003 (1) & 0 \\
    \texttt{c2cls\_ll}~$B{=}256$ & 62.9\,{\scriptsize$\pm$5.6} & 86.6 & 97.3 & $-$5.7 & $-$8.5 & $-$29.5 & 78.1 & 76.0 & 0.001 & 0 \\
    \texttt{hand\_c2cls\_ll} & 60.3\,{\scriptsize$\pm$4.3} & 85.4 & 97.6 & $-$9.2 & $-$6.4 & $-$34.0 & 75.4 & 76.4 & 0.003 & 0 \\
    \texttt{aug\_alia\_ll} & 26.9\,{\scriptsize$\pm$4.6} & 78.9 & 97.8 & $-$5.4 & $-$17.4 & $-$54.1 & 60.4 & 50.4 & 0.001 & 0 \\
    \texttt{aug\_agree\_ll} & 40.0\,{\scriptsize$\pm$7.2} & 82.3 & 98.0 & $-$8.4 & $-$9.3 & $-$46.0 & 66.6 & 63.8 & 0.001 & 0 \\
    \texttt{aug\_err\_ll} & 12.0\,{\scriptsize$\pm$2.8} & 57.2 & 87.4 & $-$23.6 & $-$29.6 & $-$70.6 & 34.6 & 34.3 & 0.003 (2), 0.01 (1), 1 (1), 3 (1) & 0 \\
    \texttt{aug\_all\_ll} & 32.8\,{\scriptsize$\pm$6.5} & 81.2 & 97.9 & $-$7.8 & $-$11.1 & $-$49.1 & 62.6 & 58.3 & 0.001 & 0 \\
    \texttt{net\_all\_ll} & 21.9\,{\scriptsize$\pm$7.5} & 71.9 & 97.4 & $-$10.6 & $-$19.0 & $-$73.8 & 51.0 & 49.4 & 0.001 (3), 0.003 (1), 0.03 (1) & 0 \\
    \texttt{flip\_all\_ll} & 82.9\,{\scriptsize$\pm$3.0} & 90.2 & 94.1 & $-$4.5 & $-$3.1 & $-$8.7 & 85.2 & 86.2 & 0.03 (3), 0.1 (1), 0.3 (1) & 0 \\
    \texttt{c2flip\_ll} & 46.6\,{\scriptsize$\pm$33.2} & 82.2 & 96.4 & $-$9.1 & $-$6.3 & $-$42.3 & 68.6 & 68.6 & 0.1 (1), 0.3 (1) & 3 \\
    \texttt{val\_ll} & 83.2\,{\scriptsize$\pm$3.0} & 88.8 & 90.8 & $-$2.0 & $-$2.7 & $-$3.5 & 85.0 & 84.6 &  & 0 \\
    \texttt{afr\_val\_ll} & 83.5\,{\scriptsize$\pm$2.7} & 88.5 & 89.7 & $-$1.1 & $-$2.8 & $-$1.2 & 85.5 & 85.1 &  & 0 \\
    \texttt{c2cls\_ll}~$B{=}128$ & 20.5\,{\scriptsize$\pm$7.9} & 76.7 & 98.0 & $-$12.5 & $-$8.7 & $-$65.3 & 55.8 & 55.0 &  & 5 \\
    \texttt{c2cls\_ll}~$B{=}512$ & 62.9\,{\scriptsize$\pm$5.6} & 86.6 & 97.3 & $-$5.7 & $-$8.5 & $-$29.5 & 78.1 & 76.0 & 0.001 & 0 \\
    \texttt{c2cls\_ll}~$B{=}1024$ & 62.9\,{\scriptsize$\pm$5.6} & 86.6 & 97.3 & $-$5.7 & $-$8.5 & $-$29.5 & 78.1 & 76.0 & 0.001 & 0 \\
    \midrule
    \multicolumn{11}{@{}l}{\textit{Development split (val), seeds 100--104, reported only}} \\
    \texttt{erm} & 20.8\,{\scriptsize$\pm$2.7} & 76.1 & 97.9 & $-$12.1 & $-$12.1 & $-$64.6 & 54.6 & 52.4 &  & 0 \\
    \texttt{orig\_ll} & 25.8\,{\scriptsize$\pm$1.7} & 76.7 & 98.1 & $-$11.1 & $-$11.9 & $-$63.7 & 58.9 & 55.9 & 0.001 (3), 0.003 (1), 0.03 (1) & 0 \\
    \texttt{c2cls\_ll}~$B{=}256$ & 62.7\,{\scriptsize$\pm$4.4} & 86.8 & 97.5 & $-$5.5 & $-$10.9 & $-$27.1 & 78.5 & 73.8 & 0.001 & 0 \\
    \texttt{aug\_alia\_ll} & 28.5\,{\scriptsize$\pm$2.2} & 78.5 & 97.7 & $-$6.5 & $-$18.3 & $-$53.3 & 60.0 & 50.4 & 0.001 (3), 0.003 (2) & 0 \\
    \texttt{aug\_agree\_ll} & 44.2\,{\scriptsize$\pm$4.3} & 82.9 & 97.9 & $-$8.0 & $-$10.8 & $-$42.2 & 68.6 & 65.0 & 0.001 & 0 \\
    \texttt{aug\_err\_ll} & 18.6\,{\scriptsize$\pm$2.1} & 59.0 & 89.8 & $-$28.9 & $-$28.6 & $-$68.9 & 38.8 & 39.0 & 0.003 (2), 0.01 (2), 0.03 (1) & 0 \\
    \texttt{aug\_all\_ll} & 38.1\,{\scriptsize$\pm$3.3} & 81.7 & 97.6 & $-$6.9 & $-$12.6 & $-$45.3 & 64.9 & 59.4 & 0.001 & 0 \\
    \texttt{net\_all\_ll} & 30.4\,{\scriptsize$\pm$7.2} & 74.7 & 97.4 & $-$9.6 & $-$19.6 & $-$63.2 & 57.4 & 52.1 & 0.001 (4), 0.003 (1) & 0 \\
    \texttt{flip\_all\_ll} & 85.1\,{\scriptsize$\pm$1.8} & 91.6 & 95.7 & $-$3.5 & $-$4.1 & $-$9.1 & 88.5 & 88.2 & 0.03 (1), 0.1 (1), 0.3 (1), 3 (1), 10 (1) & 0 \\
    \texttt{c2flip\_ll} & 71.2\,{\scriptsize$\pm$30.5} & 88.7 & 96.0 & $-$4.9 & $-$5.1 & $-$19.7 & 81.0 & 80.5 & 0.03 (1), 0.3 (1), 3 (1), 10 (1) & 1 \\
    \texttt{c2cls\_ll}~$B{=}128$ & 20.8\,{\scriptsize$\pm$2.7} & 76.1 & 97.9 & $-$12.1 & $-$12.1 & $-$64.7 & 54.6 & 52.4 &  & 5 \\
    \texttt{c2cls\_ll}~$B{=}512$ & 62.7\,{\scriptsize$\pm$4.4} & 86.8 & 97.5 & $-$5.5 & $-$10.9 & $-$27.1 & 78.5 & 73.8 & 0.001 & 0 \\
    \texttt{c2cls\_ll}~$B{=}1024$ & 62.7\,{\scriptsize$\pm$4.4} & 86.8 & 97.5 & $-$5.5 & $-$10.9 & $-$27.1 & 78.5 & 73.8 & 0.001 & 0 \\
    \bottomrule
  \end{tabular}
\end{table*}

\subsection{All arms on test}
\label{sec:s-arms}

\paragraph{Each confirmation ran every arm on its own networks.}
\Cref{tab:s-arms-hand,tab:s-arms-v2,tab:s-arms-v3} list every arm of the three confirmations with its group accuracies.
A table's \wga{} is the mean over seeds of each run's lowest group, so it can lie below the lowest group column.
Abstained runs return the ERM network, so their rows equal ERM in those seeds.
On CelebA, the selection on val half B chose $\gamma = 0$ in every seed, which gives every row the weight 1.
So \texttt{afr\_val\_ll} equals \texttt{val\_ll} there.

\begin{table*}[t]
\centering
\caption{\textbf{All arms, hand-written lists, test, seeds 200 to 204} (preregistered confirmation). Earlier recipe, $C = 1$ for every last layer. \wga{} with its standard deviation over seeds, mean accuracy, ID accuracy, the four group accuracies, and the number of seeds that abstained.}
\label{tab:s-arms-hand}
\footnotesize
\setlength{\tabcolsep}{4pt}
\begin{tabular}{@{}lrrrrrrrr@{}}
\toprule
Arm & \wga & Mean & ID & G0 & G1 & G2 & G3 & Abst. \\
\midrule
\multicolumn{9}{@{}l}{\textit{Waterbirds} (groups: landbird on land, landbird on water, waterbird on land, waterbird on water)} \\
\texttt{erm} & 76.5\,{\scriptsize$\pm$4.2} & 91.7 & 98.1 & 99.7 & 86.8 & 76.5 & 96.0 & 0 \\
\texttt{c2cls\_ll}~$B{=}256$ & 86.6\,{\scriptsize$\pm$0.7} & 94.2 & 97.2 & 98.6 & 91.9 & 86.6 & 94.2 & 0 \\
\texttt{ref\_prompts\_ll} & 90.7\,{\scriptsize$\pm$1.2} & 94.6 & 96.5 & 97.6 & 93.0 & 90.7 & 93.8 & 0 \\
\texttt{ref\_exact\_ll} & 91.4\,{\scriptsize$\pm$0.5} & 95.9 & 96.4 & 97.6 & 96.5 & 91.4 & 92.9 & 0 \\
\texttt{aug\_alia\_ll} & 67.9\,{\scriptsize$\pm$2.6} & 91.1 & 97.3 & 99.2 & 88.7 & 67.9 & 94.0 & 0 \\
\texttt{aug\_agree\_ll} & 79.0\,{\scriptsize$\pm$3.1} & 92.5 & 98.0 & 99.5 & 88.5 & 79.0 & 95.6 & 0 \\
\texttt{aug\_all\_ll} & 71.0\,{\scriptsize$\pm$2.7} & 91.7 & 97.3 & 99.3 & 89.7 & 71.0 & 93.4 & 0 \\
\texttt{net\_all\_ll} & 59.8\,{\scriptsize$\pm$5.0} & 89.7 & 96.8 & 99.3 & 88.1 & 59.8 & 92.0 & 0 \\
\texttt{c2cls\_ll}~$B{=}64$ & 76.5\,{\scriptsize$\pm$4.2} & 91.7 & 98.1 & 99.7 & 86.8 & 76.5 & 96.0 & 5 \\
\texttt{c2cls\_ll}~$B{=}128$ & 84.8\,{\scriptsize$\pm$3.9} & 93.4 & 97.4 & 98.7 & 90.1 & 84.8 & 94.7 & 1 \\
\midrule
\multicolumn{9}{@{}l}{\textit{CelebA} (groups: non-blond female, non-blond male, blond female, blond male)} \\
\texttt{erm} & 49.3\,{\scriptsize$\pm$5.9} & 95.6 & 95.6 & 96.1 & 99.3 & 86.1 & 49.3 & 0 \\
\texttt{orig\_ll} & 46.7\,{\scriptsize$\pm$3.7} & 94.1 & 94.1 & 94.4 & 98.4 & 83.6 & 46.7 & 0 \\
\texttt{c2cls\_ll}~$B{=}256$ & 82.1\,{\scriptsize$\pm$2.6} & 89.7 & 90.1 & 86.5 & 92.3 & 95.4 & 82.4 & 0 \\
\texttt{ref\_prompts\_ll} & 85.0\,{\scriptsize$\pm$0.9} & 88.6 & 89.0 & 85.0 & 90.3 & 98.0 & 90.3 & 0 \\
\texttt{aug\_alia\_ll} & 44.1\,{\scriptsize$\pm$3.5} & 93.8 & 93.7 & 94.9 & 98.4 & 79.2 & 44.1 & 0 \\
\texttt{aug\_agree\_ll} & 58.3\,{\scriptsize$\pm$8.9} & 94.7 & 94.8 & 93.2 & 98.5 & 91.5 & 58.3 & 0 \\
\texttt{aug\_all\_ll} & 53.6\,{\scriptsize$\pm$5.9} & 90.9 & 91.0 & 90.1 & 96.0 & 81.8 & 53.6 & 0 \\
\texttt{net\_all\_ll} & 40.4\,{\scriptsize$\pm$5.3} & 90.1 & 90.1 & 90.0 & 96.9 & 73.7 & 40.4 & 0 \\
\texttt{c2cls\_ll}~$B{=}64$ & 70.1\,{\scriptsize$\pm$19.4} & 92.2 & 92.5 & 90.2 & 95.5 & 92.1 & 70.4 & 2 \\
\texttt{c2cls\_ll}~$B{=}128$ & 82.1\,{\scriptsize$\pm$2.6} & 89.7 & 90.1 & 86.5 & 92.3 & 95.4 & 82.4 & 0 \\
\bottomrule
\end{tabular}
\end{table*}

\begin{table*}[t]
\centering
\caption{\textbf{All arms, automatic list version 2, test, seeds 300 to 304} (preregistered). Earlier recipe, $C = 1$ for every last layer. Also the hand-written lists (\texttt{hand\_c2cls\_ll}, \texttt{ref\_prompts\_ll}) on the same networks. Columns as in \cref{tab:s-arms-hand}.}
\label{tab:s-arms-v2}
\scriptsize
\setlength{\tabcolsep}{4pt}
\begin{tabular}{@{}lrrrrrrrr@{}}
\toprule
Arm & \wga & Mean & ID & G0 & G1 & G2 & G3 & Abst. \\
\midrule
\multicolumn{9}{@{}l}{\textit{Waterbirds} (groups: landbird on land, landbird on water, waterbird on land, waterbird on water)} \\
\texttt{erm} & 81.4\,{\scriptsize$\pm$1.2} & 91.5 & 98.1 & 99.5 & 84.9 & 81.4 & 96.4 & 0 \\
\texttt{c2cls\_ll}~$B{=}256$ & 77.8\,{\scriptsize$\pm$2.9} & 94.0 & 97.3 & 99.4 & 93.9 & 77.8 & 92.1 & 0 \\
\texttt{hand\_c2cls\_ll} & 87.7\,{\scriptsize$\pm$2.6} & 94.7 & 97.1 & 98.4 & 93.3 & 87.7 & 94.0 & 0 \\
\texttt{ref\_prompts\_ll} & 90.3\,{\scriptsize$\pm$0.7} & 95.1 & 96.7 & 98.0 & 94.1 & 90.3 & 93.3 & 0 \\
\texttt{ref\_exact\_ll} & 91.4\,{\scriptsize$\pm$0.6} & 95.9 & 96.5 & 97.7 & 96.2 & 91.4 & 93.0 & 0 \\
\texttt{aug\_alia\_ll} & 64.5\,{\scriptsize$\pm$6.7} & 89.6 & 97.2 & 99.3 & 85.8 & 64.5 & 94.0 & 0 \\
\texttt{aug\_agree\_ll} & 81.4\,{\scriptsize$\pm$1.4} & 92.5 & 98.2 & 99.6 & 87.4 & 81.4 & 96.1 & 0 \\
\texttt{aug\_err\_ll} & 36.8\,{\scriptsize$\pm$18.1} & 49.4 & 48.1 & 41.6 & 48.2 & 61.4 & 69.1 & 0 \\
\texttt{aug\_all\_ll} & 65.2\,{\scriptsize$\pm$2.5} & 90.4 & 97.3 & 99.4 & 87.7 & 65.2 & 93.8 & 0 \\
\texttt{net\_all\_ll} & 62.5\,{\scriptsize$\pm$2.5} & 88.5 & 97.0 & 99.1 & 83.8 & 62.5 & 93.9 & 0 \\
\texttt{val\_ll} & 88.1\,{\scriptsize$\pm$1.6} & 94.4 & 94.4 & 96.1 & 96.0 & 88.7 & 88.7 & 0 \\
\texttt{afr\_val\_ll} & 88.1\,{\scriptsize$\pm$1.6} & 94.4 & 94.3 & 96.0 & 96.1 & 88.6 & 88.5 & 0 \\
\texttt{c2cls\_ll}~$B{=}64$ & 81.4\,{\scriptsize$\pm$1.2} & 91.5 & 98.1 & 99.5 & 84.9 & 81.4 & 96.4 & 5 \\
\texttt{c2cls\_ll}~$B{=}128$ & 77.8\,{\scriptsize$\pm$2.9} & 94.0 & 97.3 & 99.4 & 93.9 & 77.8 & 92.1 & 0 \\
\midrule
\multicolumn{9}{@{}l}{\textit{CelebA} (groups: non-blond female, non-blond male, blond female, blond male)} \\
\texttt{erm} & 41.0\,{\scriptsize$\pm$3.5} & 95.7 & 95.7 & 96.6 & 99.5 & 84.9 & 41.0 & 0 \\
\texttt{orig\_ll} & 46.9\,{\scriptsize$\pm$2.3} & 94.1 & 94.0 & 94.4 & 98.5 & 82.7 & 46.9 & 0 \\
\texttt{c2cls\_ll}~$B{=}256$ & 47.2\,{\scriptsize$\pm$7.2} & 93.1 & 93.1 & 92.7 & 97.7 & 83.8 & 47.2 & 1 \\
\texttt{hand\_c2cls\_ll} & 79.3\,{\scriptsize$\pm$7.5} & 89.5 & 89.8 & 87.0 & 92.0 & 92.9 & 79.3 & 0 \\
\texttt{ref\_prompts\_ll} & 84.7\,{\scriptsize$\pm$0.8} & 88.0 & 88.3 & 84.7 & 88.8 & 98.1 & 92.1 & 0 \\
\texttt{aug\_alia\_ll} & 42.3\,{\scriptsize$\pm$3.4} & 93.1 & 93.1 & 92.9 & 98.1 & 82.2 & 42.3 & 0 \\
\texttt{aug\_agree\_ll} & 51.1\,{\scriptsize$\pm$4.1} & 95.5 & 95.5 & 95.3 & 99.1 & 88.3 & 51.1 & 0 \\
\texttt{aug\_err\_ll} & 14.1\,{\scriptsize$\pm$1.4} & 51.5 & 52.7 & 37.0 & 83.3 & 14.1 & 22.8 & 0 \\
\texttt{aug\_all\_ll} & 48.6\,{\scriptsize$\pm$3.3} & 92.5 & 92.5 & 92.4 & 97.9 & 79.9 & 48.6 & 0 \\
\texttt{net\_all\_ll} & 46.4\,{\scriptsize$\pm$3.5} & 90.1 & 90.1 & 89.6 & 96.9 & 74.4 & 46.4 & 0 \\
\texttt{val\_ll} & 48.4\,{\scriptsize$\pm$2.9} & 94.0 & 94.0 & 94.0 & 97.8 & 85.9 & 48.4 & 0 \\
\texttt{afr\_val\_ll} & 48.4\,{\scriptsize$\pm$2.9} & 94.0 & 94.0 & 94.0 & 97.8 & 85.9 & 48.4 & 0 \\
\texttt{c2cls\_ll}~$B{=}64$ & 41.0\,{\scriptsize$\pm$3.5} & 95.7 & 95.7 & 96.6 & 99.5 & 84.9 & 41.0 & 5 \\
\texttt{c2cls\_ll}~$B{=}128$ & 45.7\,{\scriptsize$\pm$8.7} & 94.5 & 94.5 & 94.7 & 98.5 & 84.7 & 45.7 & 3 \\
\midrule
\multicolumn{9}{@{}l}{\textit{MetaShift} (groups: dog outdoor, dog indoor, cat outdoor, cat indoor)} \\
\texttt{erm} & 74.8\,{\scriptsize$\pm$4.2} & 88.9 & 89.0 & 96.3 & 83.1 & 76.3 & 88.6 & 0 \\
\texttt{c2cls\_ll}~$B{=}256$ & 74.8\,{\scriptsize$\pm$4.2} & 88.3 & 88.4 & 95.3 & 81.8 & 76.6 & 88.6 & 4 \\
\texttt{orig\_ll} & 79.6\,{\scriptsize$\pm$1.7} & 89.7 & 89.7 & 95.8 & 82.4 & 80.0 & 90.7 & 0 \\
\texttt{aug\_alia\_ll} & 74.7\,{\scriptsize$\pm$2.5} & 87.6 & 87.6 & 95.5 & 79.2 & 75.1 & 88.3 & 0 \\
\texttt{aug\_agree\_ll} & 77.5\,{\scriptsize$\pm$2.6} & 89.3 & 89.2 & 95.8 & 78.8 & 80.9 & 91.4 & 0 \\
\texttt{aug\_err\_ll} & 20.4\,{\scriptsize$\pm$7.0} & 45.3 & 47.1 & 75.7 & 51.7 & 21.2 & 22.2 & 0 \\
\texttt{aug\_all\_ll} & 73.7\,{\scriptsize$\pm$3.3} & 86.4 & 86.3 & 92.4 & 75.1 & 75.1 & 90.1 & 0 \\
\texttt{net\_all\_ll} & 70.1\,{\scriptsize$\pm$1.4} & 84.0 & 83.9 & 91.6 & 72.5 & 72.9 & 86.4 & 0 \\
\texttt{val\_ll} & 72.9\,{\scriptsize$\pm$4.9} & 86.6 & 86.7 & 93.6 & 83.1 & 72.9 & 85.6 & 0 \\
\texttt{afr\_val\_ll} & 72.0\,{\scriptsize$\pm$5.4} & 85.4 & 85.4 & 91.5 & 82.7 & 72.0 & 84.5 & 0 \\
\texttt{c2cls\_ll}~$B{=}64$ & 74.8\,{\scriptsize$\pm$4.2} & 88.9 & 89.0 & 96.3 & 83.1 & 76.3 & 88.6 & 5 \\
\texttt{c2cls\_ll}~$B{=}128$ & 74.8\,{\scriptsize$\pm$4.2} & 88.3 & 88.4 & 95.3 & 81.8 & 76.6 & 88.6 & 4 \\
\bottomrule
\end{tabular}
\end{table*}

\begin{table*}[t]
\centering
\caption{\textbf{All arms, automatic list version 3, test, seeds 400 to 404} (preregistered; primary arm at $B = 512$). Earlier recipe, $C = 1$ for every last layer. Also version 2 and the hand-written lists on the same networks, and the class-flip arms of amendment 1. Columns as in \cref{tab:s-arms-hand}.}
\label{tab:s-arms-v3}
\scriptsize
\setlength{\tabcolsep}{4pt}
\begin{tabular}{@{}lrrrrrrrr@{}}
\toprule
Arm & \wga & Mean & ID & G0 & G1 & G2 & G3 & Abst. \\
\midrule
\multicolumn{9}{@{}l}{\textit{Waterbirds} (groups: landbird on land, landbird on water, waterbird on land, waterbird on water)} \\
\texttt{erm} & 79.4\,{\scriptsize$\pm$3.0} & 91.1 & 98.1 & 99.6 & 84.1 & 80.3 & 96.7 & 0 \\
\texttt{c2cls\_ll}~$B{=}512$ & 77.7\,{\scriptsize$\pm$2.2} & 93.9 & 97.3 & 99.3 & 93.5 & 77.7 & 92.7 & 0 \\
\texttt{auto2\_c2cls\_ll} & 76.9\,{\scriptsize$\pm$3.6} & 94.1 & 97.4 & 99.4 & 94.3 & 76.9 & 92.3 & 0 \\
\texttt{hand\_c2cls\_ll} & 86.8\,{\scriptsize$\pm$1.7} & 94.5 & 97.3 & 98.6 & 92.6 & 86.8 & 94.4 & 0 \\
\texttt{ref\_prompts\_ll} & 89.7\,{\scriptsize$\pm$0.8} & 94.6 & 96.6 & 97.8 & 93.2 & 89.7 & 93.6 & 0 \\
\texttt{ref\_exact\_ll} & 91.2\,{\scriptsize$\pm$0.7} & 95.8 & 96.4 & 97.7 & 96.1 & 91.2 & 92.6 & 0 \\
\texttt{aug\_alia\_ll} & 65.1\,{\scriptsize$\pm$4.2} & 89.4 & 97.2 & 99.3 & 85.1 & 65.1 & 94.1 & 0 \\
\texttt{aug\_agree\_ll} & 80.3\,{\scriptsize$\pm$3.1} & 92.0 & 98.1 & 99.6 & 86.4 & 80.4 & 96.2 & 0 \\
\texttt{aug\_err\_ll} & 29.3\,{\scriptsize$\pm$8.5} & 42.7 & 40.6 & 29.3 & 38.7 & 69.8 & 77.0 & 0 \\
\texttt{aug\_all\_ll} & 65.3\,{\scriptsize$\pm$2.2} & 91.0 & 97.4 & 99.5 & 89.0 & 65.3 & 93.8 & 0 \\
\texttt{net\_all\_ll} & 60.8\,{\scriptsize$\pm$3.1} & 88.3 & 97.1 & 99.2 & 83.5 & 60.8 & 94.4 & 0 \\
\texttt{val\_ll} & 88.5\,{\scriptsize$\pm$0.5} & 94.1 & 94.4 & 96.1 & 95.2 & 88.6 & 89.2 & 0 \\
\texttt{afr\_val\_ll} & 88.0\,{\scriptsize$\pm$1.1} & 94.0 & 94.1 & 95.8 & 95.2 & 88.7 & 88.5 & 0 \\
\texttt{flip\_all\_ll} & 84.4\,{\scriptsize$\pm$1.6} & 94.7 & 97.4 & 98.9 & 93.6 & 84.4 & 93.8 & 0 \\
\texttt{c2flip\_ll} & 84.4\,{\scriptsize$\pm$1.6} & 94.7 & 97.4 & 98.9 & 93.6 & 84.4 & 93.8 & 0 \\
\texttt{c2cls\_ll}~$B{=}128$ & 79.4\,{\scriptsize$\pm$3.0} & 91.1 & 98.1 & 99.6 & 84.1 & 80.3 & 96.7 & 5 \\
\texttt{c2cls\_ll}~$B{=}256$ & 78.1\,{\scriptsize$\pm$2.2} & 93.4 & 97.6 & 99.4 & 91.7 & 78.1 & 94.0 & 1 \\
\texttt{c2cls\_ll}~$B{=}1024$ & 77.7\,{\scriptsize$\pm$2.2} & 93.9 & 97.3 & 99.3 & 93.5 & 77.7 & 92.7 & 0 \\
\midrule
\multicolumn{9}{@{}l}{\textit{CelebA} (groups: non-blond female, non-blond male, blond female, blond male)} \\
\texttt{erm} & 47.1\,{\scriptsize$\pm$5.9} & 95.7 & 95.7 & 96.1 & 99.3 & 86.5 & 47.1 & 0 \\
\texttt{orig\_ll} & 46.6\,{\scriptsize$\pm$4.2} & 94.1 & 94.1 & 94.3 & 98.4 & 83.5 & 46.6 & 0 \\
\texttt{c2cls\_ll}~$B{=}512$ & 60.6\,{\scriptsize$\pm$2.9} & 93.3 & 93.5 & 92.1 & 96.8 & 90.1 & 60.6 & 0 \\
\texttt{auto2\_c2cls\_ll} & 46.1\,{\scriptsize$\pm$2.2} & 92.1 & 92.2 & 91.6 & 97.0 & 82.7 & 46.1 & 0 \\
\texttt{hand\_c2cls\_ll} & 81.3\,{\scriptsize$\pm$3.5} & 89.7 & 90.0 & 86.7 & 92.1 & 94.9 & 82.1 & 0 \\
\texttt{ref\_prompts\_ll} & 84.2\,{\scriptsize$\pm$1.4} & 87.9 & 88.3 & 84.2 & 89.3 & 98.2 & 92.2 & 0 \\
\texttt{aug\_alia\_ll} & 40.0\,{\scriptsize$\pm$5.9} & 93.9 & 93.8 & 94.9 & 98.5 & 80.0 & 40.0 & 0 \\
\texttt{aug\_agree\_ll} & 57.6\,{\scriptsize$\pm$1.9} & 95.3 & 95.4 & 94.4 & 98.8 & 91.0 & 57.6 & 0 \\
\texttt{aug\_err\_ll} & 17.6\,{\scriptsize$\pm$4.6} & 58.7 & 59.6 & 47.2 & 87.6 & 18.8 & 23.4 & 0 \\
\texttt{aug\_all\_ll} & 56.3\,{\scriptsize$\pm$2.0} & 93.2 & 93.3 & 92.4 & 97.6 & 85.7 & 56.3 & 0 \\
\texttt{net\_all\_ll} & 51.6\,{\scriptsize$\pm$1.3} & 90.6 & 90.7 & 89.1 & 96.5 & 81.2 & 51.6 & 0 \\
\texttt{val\_ll} & 50.9\,{\scriptsize$\pm$4.8} & 94.0 & 94.0 & 94.0 & 97.8 & 85.9 & 50.9 & 0 \\
\texttt{afr\_val\_ll} & 50.9\,{\scriptsize$\pm$4.8} & 94.0 & 94.0 & 94.0 & 97.8 & 85.9 & 50.9 & 0 \\
\texttt{flip\_all\_ll} & 47.0\,{\scriptsize$\pm$2.1} & 93.8 & 93.7 & 94.9 & 97.5 & 81.6 & 47.0 & 0 \\
\texttt{c2flip\_ll} & 47.0\,{\scriptsize$\pm$2.1} & 93.8 & 93.7 & 94.9 & 97.5 & 81.6 & 47.0 & 0 \\
\texttt{c2cls\_ll}~$B{=}128$ & 47.1\,{\scriptsize$\pm$5.9} & 95.7 & 95.7 & 96.1 & 99.3 & 86.5 & 47.1 & 5 \\
\texttt{c2cls\_ll}~$B{=}256$ & 60.6\,{\scriptsize$\pm$2.9} & 93.3 & 93.5 & 92.1 & 96.8 & 90.1 & 60.6 & 0 \\
\texttt{c2cls\_ll}~$B{=}1024$ & 60.6\,{\scriptsize$\pm$2.9} & 93.3 & 93.5 & 92.1 & 96.8 & 90.1 & 60.6 & 0 \\
\midrule
\multicolumn{9}{@{}l}{\textit{MetaShift} (groups: dog outdoor, dog indoor, cat outdoor, cat indoor)} \\
\texttt{erm} & 76.0\,{\scriptsize$\pm$4.9} & 88.7 & 88.6 & 94.9 & 80.7 & 76.6 & 90.4 & 0 \\
\texttt{c2cls\_ll}~$B{=}512$ & 75.5\,{\scriptsize$\pm$4.3} & 86.8 & 86.5 & 88.9 & 76.8 & 81.5 & 91.5 & 0 \\
\texttt{auto2\_c2cls\_ll} & 76.0\,{\scriptsize$\pm$4.9} & 88.7 & 88.6 & 94.9 & 80.7 & 76.6 & 90.4 & 5 \\
\texttt{orig\_ll} & 79.6\,{\scriptsize$\pm$2.0} & 88.7 & 88.7 & 94.8 & 79.8 & 80.3 & 90.3 & 0 \\
\texttt{aug\_alia\_ll} & 74.4\,{\scriptsize$\pm$2.2} & 87.8 & 87.8 & 95.0 & 80.0 & 74.8 & 88.8 & 0 \\
\texttt{aug\_agree\_ll} & 75.4\,{\scriptsize$\pm$2.7} & 88.3 & 88.2 & 94.3 & 75.7 & 80.3 & 92.0 & 0 \\
\texttt{aug\_err\_ll} & 23.7\,{\scriptsize$\pm$2.2} & 48.8 & 50.6 & 77.1 & 57.2 & 26.5 & 25.9 & 0 \\
\texttt{aug\_all\_ll} & 75.5\,{\scriptsize$\pm$1.7} & 86.0 & 85.9 & 90.7 & 76.1 & 79.1 & 89.1 & 0 \\
\texttt{net\_all\_ll} & 72.5\,{\scriptsize$\pm$0.8} & 84.6 & 84.6 & 92.2 & 75.4 & 72.9 & 86.0 & 0 \\
\texttt{val\_ll} & 72.0\,{\scriptsize$\pm$3.3} & 85.5 & 85.5 & 92.8 & 80.4 & 72.0 & 85.0 & 0 \\
\texttt{afr\_val\_ll} & 71.7\,{\scriptsize$\pm$2.8} & 85.3 & 85.4 & 92.7 & 80.2 & 71.7 & 84.9 & 0 \\
\texttt{flip\_all\_ll} & 78.2\,{\scriptsize$\pm$2.2} & 84.0 & 83.7 & 83.7 & 79.5 & 80.3 & 87.3 & 0 \\
\texttt{c2flip\_ll} & 78.2\,{\scriptsize$\pm$2.2} & 84.0 & 83.7 & 83.7 & 79.5 & 80.3 & 87.3 & 0 \\
\texttt{c2cls\_ll}~$B{=}128$ & 76.0\,{\scriptsize$\pm$4.9} & 88.7 & 88.6 & 94.9 & 80.7 & 76.6 & 90.4 & 5 \\
\texttt{c2cls\_ll}~$B{=}256$ & 76.4\,{\scriptsize$\pm$2.6} & 87.6 & 87.5 & 91.1 & 78.3 & 81.8 & 91.1 & 2 \\
\texttt{c2cls\_ll}~$B{=}1024$ & 75.5\,{\scriptsize$\pm$4.3} & 86.8 & 86.5 & 88.9 & 76.8 & 81.5 & 91.5 & 0 \\
\bottomrule
\end{tabular}
\end{table*}

\subsection{Group accuracies of version 3}
\label{sec:s-groups}

\paragraph{On Waterbirds, version 3 raised one minority group and lowered another, and on MetaShift it moved the decision toward cat.}
\Cref{tab:groups} compares the group accuracies of the main arms on the same networks, in the preregistered test with $C = 1$.
On Waterbirds, versions 2 and 3 both raised landbirds on water and lowered waterbirds on land.
On MetaShift, version 3 raised both cat groups and lowered both dog groups.
Dogs outdoors, a majority group, fell most, from 94.9 to 88.9.
On CelebA, version 3 raised blond men, the worst group, from 47.1 (ERM) and 46.6 (\texttt{orig\_ll}) to 60.6.

\begin{table*}[t]
  \caption{\textbf{Preregistered v3 test, earlier recipe ($C = 1$ for every last layer).} \textbf{The automatic list v3 raised one minority group and lowered another on Waterbirds. On MetaShift, it lowered both dog groups and raised both cat groups. So, with $C = 1$, worst-group accuracy did not rise.}
    Test accuracy per group in \%, mean over seeds 400--404. Every row uses the same five ERM networks.
    Groups: class, then spurious attribute.
    Underlined: the lowest group of a row. WGA in \cref{tab:main} is the mean of each seed's lowest group, so it can be lower.
    n/a: not run.
    \Cref{tab:latest} gives WGA with $C$ tuned for the arms trained on images or edits (post hoc on these data sets).}
  \label{tab:groups}
  \centering
  \footnotesize
  \setlength{\tabcolsep}{3.2pt}
  \begin{tabular}{@{}lrrrrrrrrrrrr@{}}
    \toprule
    & \multicolumn{4}{c}{Waterbirds} & \multicolumn{4}{c}{CelebA} & \multicolumn{4}{c}{MetaShift} \\
    \cmidrule(lr){2-5}\cmidrule(lr){6-9}\cmidrule(l){10-13}
    & \multicolumn{2}{c}{Landbird} & \multicolumn{2}{c}{Waterbird} & \multicolumn{2}{c}{Not blond} & \multicolumn{2}{c}{Blond} & \multicolumn{2}{c}{Dog} & \multicolumn{2}{c}{Cat} \\
    \cmidrule(lr){2-3}\cmidrule(lr){4-5}\cmidrule(lr){6-7}\cmidrule(lr){8-9}\cmidrule(lr){10-11}\cmidrule(l){12-13}
    Method & land & water & land & water & female & male & female & male & outdoor & indoor & outdoor & indoor \\
    \midrule
    ERM & 99.6 & 84.1 & \underline{80.3} & 96.7 & 96.1 & 99.3 & 86.5 & \underline{47.1} & 94.9 & 80.7 & \underline{76.6} & 90.4 \\
    Last layer, original images & n/a & n/a & n/a & n/a & 94.3 & 98.4 & 83.5 & \underline{46.6} & 94.8 & \underline{79.8} & 80.3 & 90.3 \\
    Class flips, unchecked and certified\smash{\textsuperscript{\S}} & 98.9 & 93.6 & \underline{84.4} & 93.8 & 94.9 & 97.5 & 81.6 & \underline{47.0} & 83.7 & \underline{79.5} & 80.3 & 87.3 \\
    \method{}, hand-written list & 98.6 & 92.6 & \underline{86.8} & 94.4 & 86.7 & 92.1 & 94.9 & \underline{82.1} & n/a & n/a & n/a & n/a \\
    \method{}, automatic list v2 & 99.4 & 94.3 & \underline{76.9} & 92.3 & 91.6 & 97.0 & 82.7 & \underline{46.1} & 94.9 & 80.7 & \underline{76.6} & 90.4 \\
    \method{}, automatic list v3 & 99.3 & 93.5 & \underline{77.7} & 92.7 & 92.1 & 96.8 & 90.1 & \underline{60.6} & 88.9 & \underline{76.8} & 81.5 & 91.5 \\
    \bottomrule
  \end{tabular}
\end{table*}

\subsection{Secondary comparisons on test}
\label{sec:s-paired}

\paragraph{Every paired comparison that the analysis computed.}
\Cref{tab:s-paired-hand,tab:s-paired-v2,tab:s-paired-v3} list the secondary comparisons of each confirmation.
None of them is a preregistered question, and we do not correct them for multiplicity.
Some arms were added after a preregistration and before any result (\cref{sec:setup-baselines}).
One comparison that a reader may want does not exist in our analysis.
It is the hand-written list against the val references on seeds 300 to 304 and 400 to 404.
We added \method{} minus \texttt{orig\_ll} on MetaShift after we saw that \texttt{orig\_ll} is the best MetaShift arm.
Its bootstrap interval excludes zero, but its t interval $[-10.0, +1.8]$ contains zero (\cref{tab:s-tchange}).
Post hoc, \cref{tab:s-tall} gives the t interval and the sign test of every comparison in these tables.

\begin{table*}[t]
\centering
\caption{\textbf{Secondary comparisons, hand-written lists, test, seeds 200 to 204.} Earlier recipe, $C = 1$ for every last layer. Mean paired difference and 95\% interval. Metric: \wga, mean accuracy (mean) or ID accuracy (ID). n/a: not computed.}
\label{tab:s-paired-hand}
\footnotesize
\begin{tabular}{@{}llrr@{}}
\toprule
Comparison & Metric & Waterbirds & CelebA \\
\midrule
\texttt{c2cls\_ll}~$B{=}256$ $-$ \texttt{erm} & WGA & $+$10.0 {\scriptsize[$+$7.4, $+$13.2]} & $+$32.8 {\scriptsize[$+$26.6, $+$37.6]} \\
\texttt{c2cls\_ll}~$B{=}256$ $-$ \texttt{net\_all\_ll} & WGA & $+$26.8 {\scriptsize[$+$23.1, $+$30.6]} & $+$41.7 {\scriptsize[$+$36.8, $+$46.1]} \\
\texttt{c2cls\_ll}~$B{=}256$ $-$ \texttt{aug\_all\_ll} & WGA & $+$15.6 {\scriptsize[$+$13.6, $+$17.6]} & $+$28.6 {\scriptsize[$+$22.1, $+$34.7]} \\
\texttt{ref\_prompts\_ll} $-$ \texttt{erm} & WGA & $+$14.1 {\scriptsize[$+$10.8, $+$17.8]} & n/a \\
\texttt{c2cls\_ll}~$B{=}256$ $-$ \texttt{erm} & ID & $-$0.9 {\scriptsize[$-$1.1, $-$0.7]} & $-$5.5 {\scriptsize[$-$6.6, $-$4.6]} \\
\texttt{c2cls\_ll}~$B{=}64$ $-$ \texttt{c2cls\_ll}~$B{=}256$ & WGA & $-$10.0 {\scriptsize[$-$13.2, $-$7.4]} & $-$12.0 {\scriptsize[$-$27.8, $+$0.0]} \\
\texttt{c2cls\_ll}~$B{=}128$ $-$ \texttt{c2cls\_ll}~$B{=}256$ & WGA & $-$1.8 {\scriptsize[$-$5.3, $+$0.0]} & $+$0.0 {\scriptsize[$+$0.0, $+$0.0]} \\
\texttt{ref\_prompts\_ll} $-$ \texttt{orig\_ll} & WGA & n/a & $+$38.3 {\scriptsize[$+$35.3, $+$41.3]} \\
\bottomrule
\end{tabular}
\end{table*}

\begin{table*}[t]
\centering
\caption{\textbf{Secondary comparisons, automatic list version 2, test, seeds 300 to 304.} Earlier recipe, $C = 1$ for every last layer. As in \cref{tab:s-paired-hand}.}
\label{tab:s-paired-v2}
\footnotesize
\begin{tabular}{@{}llrrr@{}}
\toprule
Comparison & Metric & Waterbirds & CelebA & MetaShift \\
\midrule
\texttt{c2cls\_ll}~$B{=}256$ $-$ \texttt{erm} & WGA & $-$3.6 {\scriptsize[$-$6.3, $-$0.8]} & $+$6.2 {\scriptsize[$+$0.9, $+$14.0]} & $+$0.0 {\scriptsize[$+$0.0, $+$0.0]} \\
\texttt{c2cls\_ll}~$B{=}256$ $-$ \texttt{hand\_c2cls\_ll} & WGA & $-$10.0 {\scriptsize[$-$12.5, $-$7.3]} & $-$32.1 {\scriptsize[$-$38.1, $-$26.1]} & n/a \\
\texttt{c2cls\_ll}~$B{=}256$ $-$ \texttt{hand\_c2cls\_ll} & mean & $-$0.7 {\scriptsize[$-$1.1, $-$0.3]} & $+$3.5 {\scriptsize[$+$2.3, $+$4.8]} & n/a \\
\texttt{c2cls\_ll}~$B{=}256$ $-$ \texttt{aug\_alia\_ll} & WGA & $+$13.2 {\scriptsize[$+$7.0, $+$20.3]} & $+$4.9 {\scriptsize[$-$0.1, $+$10.4]} & $+$0.1 {\scriptsize[$-$4.6, $+$3.8]} \\
\texttt{c2cls\_ll}~$B{=}256$ $-$ \texttt{aug\_agree\_ll} & WGA & $-$3.6 {\scriptsize[$-$5.4, $-$1.6]} & $-$3.9 {\scriptsize[$-$8.9, $+$2.4]} & $-$2.7 {\scriptsize[$-$7.5, $+$1.1]} \\
\texttt{c2cls\_ll}~$B{=}256$ $-$ \texttt{aug\_err\_ll} & WGA & $+$41.0 {\scriptsize[$+$26.9, $+$56.9]} & $+$33.2 {\scriptsize[$+$29.0, $+$38.9]} & $+$54.4 {\scriptsize[$+$44.9, $+$61.8]} \\
\texttt{c2cls\_ll}~$B{=}256$ $-$ \texttt{afr\_val\_ll} & WGA & $-$10.3 {\scriptsize[$-$12.1, $-$8.7]} & $-$1.2 {\scriptsize[$-$5.6, $+$4.1]} & $+$2.8 {\scriptsize[$-$0.3, $+$5.5]} \\
\texttt{c2cls\_ll}~$B{=}256$ $-$ \texttt{val\_ll} & WGA & $-$10.4 {\scriptsize[$-$12.2, $-$8.7]} & $-$1.2 {\scriptsize[$-$5.6, $+$4.1]} & $+$1.9 {\scriptsize[$-$0.3, $+$4.3]} \\
\texttt{c2cls\_ll}~$B{=}256$ $-$ \texttt{net\_all\_ll} & WGA & $+$15.3 {\scriptsize[$+$12.9, $+$18.2]} & $+$0.8 {\scriptsize[$-$4.4, $+$8.2]} & $+$4.7 {\scriptsize[$+$2.1, $+$6.8]} \\
\texttt{c2cls\_ll}~$B{=}256$ $-$ \texttt{aug\_all\_ll} & WGA & $+$12.6 {\scriptsize[$+$10.0, $+$14.6]} & $-$1.3 {\scriptsize[$-$6.8, $+$5.4]} & $+$1.0 {\scriptsize[$-$0.9, $+$3.0]} \\
\texttt{ref\_prompts\_ll} $-$ \texttt{erm} & WGA & $+$9.0 {\scriptsize[$+$7.6, $+$10.4]} & n/a & n/a \\
\texttt{c2cls\_ll}~$B{=}256$ $-$ \texttt{erm} & ID & $-$0.8 {\scriptsize[$-$1.0, $-$0.5]} & $-$2.6 {\scriptsize[$-$3.6, $-$1.2]} & $-$0.6 {\scriptsize[$-$1.8, $+$0.0]} \\
\texttt{c2cls\_ll}~$B{=}64$ $-$ \texttt{c2cls\_ll}~$B{=}256$ & WGA & $+$3.6 {\scriptsize[$+$0.8, $+$6.3]} & $-$6.2 {\scriptsize[$-$14.0, $-$0.9]} & $-$0.0 {\scriptsize[$-$0.0, $+$0.0]} \\
\texttt{c2cls\_ll}~$B{=}128$ $-$ \texttt{c2cls\_ll}~$B{=}256$ & WGA & $+$0.0 {\scriptsize[$+$0.0, $+$0.0]} & $-$1.6 {\scriptsize[$-$4.2, $+$0.0]} & $+$0.0 {\scriptsize[$+$0.0, $+$0.0]} \\
\texttt{ref\_prompts\_ll} $-$ \texttt{orig\_ll} & WGA & n/a & $+$37.8 {\scriptsize[$+$35.8, $+$40.1]} & n/a \\
\bottomrule
\end{tabular}
\end{table*}

\begin{table*}[t]
\centering
\caption{\textbf{Secondary comparisons, automatic list version 3, test, seeds 400 to 404.} Earlier recipe, $C = 1$ for every last layer. As in \cref{tab:s-paired-hand}. The class-flip comparisons are secondary arms of amendment 1, with no preregistered direction. $\dagger$: post hoc, chosen after \texttt{orig\_ll} was seen to be the best MetaShift arm. Its t interval is $[-10.0, +1.8]$ (\cref{tab:s-tchange}).}
\label{tab:s-paired-v3}
\footnotesize
\begin{tabular}{@{}llrrr@{}}
\toprule
Comparison & Metric & Waterbirds & CelebA & MetaShift \\
\midrule
\texttt{c2cls\_ll}~$B{=}512$ $-$ \texttt{erm} & WGA & $-$1.7 {\scriptsize[$-$4.8, $+$2.8]} & $+$13.4 {\scriptsize[$+$8.7, $+$18.2]} & $-$0.6 {\scriptsize[$-$6.1, $+$5.0]} \\
\texttt{c2cls\_ll}~$B{=}512$ $-$ \texttt{auto2\_c2cls\_ll} & WGA & $+$0.8 {\scriptsize[$-$2.5, $+$4.8]} & $+$14.4 {\scriptsize[$+$12.2, $+$16.8]} & $-$0.6 {\scriptsize[$-$6.1, $+$5.0]} \\
\texttt{c2cls\_ll}~$B{=}512$ $-$ \texttt{auto2\_c2cls\_ll} & mean & $-$0.2 {\scriptsize[$-$0.5, $+$0.1]} & $+$1.2 {\scriptsize[$+$1.0, $+$1.4]} & $-$1.9 {\scriptsize[$-$3.6, $-$0.1]} \\
\texttt{c2cls\_ll}~$B{=}512$ $-$ \texttt{hand\_c2cls\_ll} & WGA & $-$9.1 {\scriptsize[$-$11.1, $-$6.6]} & $-$20.7 {\scriptsize[$-$23.7, $-$17.8]} & n/a \\
\texttt{c2cls\_ll}~$B{=}512$ $-$ \texttt{hand\_c2cls\_ll} & mean & $-$0.6 {\scriptsize[$-$0.9, $-$0.2]} & $+$3.6 {\scriptsize[$+$2.7, $+$4.5]} & n/a \\
\texttt{c2cls\_ll}~$B{=}512$ $-$ \texttt{aug\_alia\_ll} & WGA & $+$12.6 {\scriptsize[$+$8.6, $+$16.5]} & $+$20.6 {\scriptsize[$+$17.4, $+$24.4]} & $+$1.1 {\scriptsize[$-$2.5, $+$3.9]} \\
\texttt{c2cls\_ll}~$B{=}512$ $-$ \texttt{aug\_agree\_ll} & WGA & $-$2.5 {\scriptsize[$-$6.0, $+$1.7]} & $+$3.0 {\scriptsize[$+$0.9, $+$5.0]} & $+$0.1 {\scriptsize[$-$2.7, $+$2.7]} \\
\texttt{c2cls\_ll}~$B{=}512$ $-$ \texttt{aug\_err\_ll} & WGA & $+$48.5 {\scriptsize[$+$42.7, $+$54.4]} & $+$42.9 {\scriptsize[$+$38.1, $+$47.6]} & $+$51.8 {\scriptsize[$+$49.2, $+$54.4]} \\
\texttt{c2cls\_ll}~$B{=}512$ $-$ \texttt{afr\_val\_ll} & WGA & $-$10.2 {\scriptsize[$-$11.5, $-$8.7]} & $+$9.7 {\scriptsize[$+$5.2, $+$14.1]} & $+$3.8 {\scriptsize[$+$0.1, $+$7.1]} \\
\texttt{c2cls\_ll}~$B{=}512$ $-$ \texttt{val\_ll} & WGA & $-$10.7 {\scriptsize[$-$12.2, $-$9.1]} & $+$9.7 {\scriptsize[$+$5.2, $+$14.1]} & $+$3.5 {\scriptsize[$-$0.9, $+$7.1]} \\
\texttt{c2cls\_ll}~$B{=}512$ $-$ \texttt{net\_all\_ll} & WGA & $+$16.9 {\scriptsize[$+$13.9, $+$19.9]} & $+$9.0 {\scriptsize[$+$7.0, $+$10.8]} & $+$3.0 {\scriptsize[$+$0.3, $+$5.6]} \\
\texttt{c2cls\_ll}~$B{=}512$ $-$ \texttt{aug\_all\_ll} & WGA & $+$12.4 {\scriptsize[$+$10.9, $+$13.8]} & $+$4.2 {\scriptsize[$+$2.6, $+$6.1]} & $-$0.0 {\scriptsize[$-$3.6, $+$3.5]} \\
\texttt{c2cls\_ll}~$B{=}512$ $-$ \texttt{flip\_all\_ll} & WGA & $-$6.6 {\scriptsize[$-$9.3, $-$3.6]} & $+$13.6 {\scriptsize[$+$12.0, $+$15.1]} & $-$2.7 {\scriptsize[$-$7.5, $+$1.5]} \\
\texttt{c2cls\_ll}~$B{=}512$ $-$ \texttt{c2flip\_ll} & WGA & $-$6.6 {\scriptsize[$-$9.3, $-$3.6]} & $+$13.6 {\scriptsize[$+$12.0, $+$15.1]} & $-$2.7 {\scriptsize[$-$7.5, $+$1.5]} \\
\texttt{c2flip\_ll} $-$ \texttt{flip\_all\_ll} & WGA & $+$0.0 {\scriptsize[$+$0.0, $+$0.0]} & $+$0.0 {\scriptsize[$+$0.0, $+$0.0]} & $+$0.0 {\scriptsize[$+$0.0, $+$0.0]} \\
\texttt{c2flip\_ll} $-$ \texttt{erm} & WGA & $+$4.9 {\scriptsize[$+$2.9, $+$7.0]} & n/a & $+$2.2 {\scriptsize[$-$1.4, $+$6.0]} \\
\texttt{flip\_all\_ll} $-$ \texttt{erm} & WGA & $+$4.9 {\scriptsize[$+$2.9, $+$7.0]} & n/a & $+$2.2 {\scriptsize[$-$1.4, $+$6.0]} \\
\texttt{c2flip\_ll} $-$ \texttt{erm} & mean & $+$3.6 {\scriptsize[$+$3.0, $+$4.1]} & n/a & $-$4.7 {\scriptsize[$-$5.7, $-$3.8]} \\
\texttt{ref\_prompts\_ll} $-$ \texttt{erm} & WGA & $+$10.3 {\scriptsize[$+$8.3, $+$12.5]} & n/a & n/a \\
\texttt{c2cls\_ll}~$B{=}512$ $-$ \texttt{erm} & ID & $-$0.8 {\scriptsize[$-$1.1, $-$0.5]} & $-$2.2 {\scriptsize[$-$2.5, $-$2.0]} & $-$2.1 {\scriptsize[$-$3.8, $-$0.3]} \\
\texttt{c2cls\_ll}~$B{=}128$ $-$ \texttt{c2cls\_ll}~$B{=}512$ & WGA & $+$1.7 {\scriptsize[$-$2.8, $+$4.8]} & $-$13.4 {\scriptsize[$-$18.2, $-$8.7]} & $+$0.6 {\scriptsize[$-$5.0, $+$6.1]} \\
\texttt{c2cls\_ll}~$B{=}256$ $-$ \texttt{c2cls\_ll}~$B{=}512$ & WGA & $+$0.4 {\scriptsize[$+$0.0, $+$1.2]} & $+$0.0 {\scriptsize[$+$0.0, $+$0.0]} & $+$1.0 {\scriptsize[$-$1.8, $+$4.7]} \\
\texttt{c2cls\_ll}~$B{=}1024$ $-$ \texttt{c2cls\_ll}~$B{=}512$ & WGA & $+$0.0 {\scriptsize[$+$0.0, $+$0.0]} & $+$0.0 {\scriptsize[$+$0.0, $+$0.0]} & $+$0.0 {\scriptsize[$+$0.0, $+$0.0]} \\
\texttt{c2flip\_ll} $-$ \texttt{orig\_ll} & WGA & n/a & $+$0.4 {\scriptsize[$-$2.9, $+$4.0]} & n/a \\
\texttt{flip\_all\_ll} $-$ \texttt{orig\_ll} & WGA & n/a & $+$0.4 {\scriptsize[$-$2.9, $+$4.0]} & n/a \\
\texttt{c2flip\_ll} $-$ \texttt{orig\_ll} & mean & n/a & $-$0.3 {\scriptsize[$-$0.5, $-$0.1]} & n/a \\
\texttt{ref\_prompts\_ll} $-$ \texttt{orig\_ll} & WGA & n/a & $+$37.6 {\scriptsize[$+$34.1, $+$41.7]} & n/a \\
\texttt{c2cls\_ll}~$B{=}512$ $-$ \texttt{orig\_ll} & WGA & n/a & $+$14.0 {\scriptsize[$+$11.2, $+$16.8]} & $-$4.1 {\scriptsize[$-$8.0, $-$0.6]}$^\dagger$ \\
\bottomrule
\end{tabular}
\end{table*}

\subsection{Per-seed results}
\label{sec:s-seeds}

\paragraph{The seeds agree in sign wherever a question is confirmed.}
\Cref{tab:s-seeds,tab:s-seeds-v3} list the test \wga{} of the main arms in every seed.
With the hand-written lists, \method{} is above its baseline in every seed on both data sets.
With version 3 on CelebA, it is above the baseline in every seed, by 9.4 to 17.8 points.
On MetaShift, one image of the smallest test group (65 cats outdoors) is worth 1.5 points of \wga, so single seeds move in coarse steps.

\begin{table*}[t]
\centering
\caption{\textbf{Test \wga{} per seed, hand-written lists and automatic version 2.} Earlier recipe, $C = 1$ for every last layer. Seeds in increasing order within each block (200 to 204 and 300 to 304), then the mean. Italic: the certificate abstained and the ERM network was returned. Primary arm in each block: \texttt{c2cls\_ll} at the budget of the rule.}
\label{tab:s-seeds}
\scriptsize
\setlength{\tabcolsep}{5pt}
\begin{tabular}{@{}lrrrrrr@{}}
\toprule
Arm & Seed 1 & Seed 2 & Seed 3 & Seed 4 & Seed 5 & Mean \\
\midrule
\multicolumn{7}{@{}l}{\textbf{Hand-written lists, seeds 200 to 204}} \\
\multicolumn{7}{@{}l}{\textit{Waterbirds}} \\
\texttt{erm} & 74.3 & 80.4 & 79.8 & 77.9 & 70.4 & 76.5 \\
\texttt{net\_all\_ll} & 52.5 & 57.3 & 63.4 & 64.8 & 60.9 & 59.8 \\
\texttt{aug\_alia\_ll} & 68.5 & 70.2 & 69.8 & 67.3 & 63.9 & 67.9 \\
\texttt{aug\_agree\_ll} & 75.4 & 81.8 & 81.8 & 80.1 & 76.2 & 79.0 \\
\texttt{ref\_prompts\_ll} & 92.1 & 89.7 & 91.9 & 89.4 & 90.3 & 90.7 \\
\texttt{c2cls\_ll}~$B{=}256$ & 85.7 & 87.5 & 86.6 & 86.8 & 86.3 & 86.6 \\
\midrule
\multicolumn{7}{@{}l}{\textit{CelebA}} \\
\texttt{erm} & 49.4 & 48.3 & 48.9 & 58.3 & 41.7 & 49.3 \\
\texttt{orig\_ll} & 42.8 & 47.8 & 50.0 & 50.0 & 42.8 & 46.7 \\
\texttt{net\_all\_ll} & 40.0 & 34.4 & 42.2 & 37.2 & 48.3 & 40.4 \\
\texttt{aug\_alia\_ll} & 45.6 & 44.4 & 43.3 & 48.3 & 38.9 & 44.1 \\
\texttt{aug\_agree\_ll} & 61.7 & 52.2 & 64.4 & 67.2 & 46.1 & 58.3 \\
\texttt{ref\_prompts\_ll} & 84.2 & 85.0 & 85.8 & 84.0 & 85.9 & 85.0 \\
\texttt{c2cls\_ll}~$B{=}256$ & 86.1 & 82.8 & 81.7 & 78.9 & 81.1 & 82.1 \\
\midrule
\multicolumn{7}{@{}l}{\textbf{Automatic version 2, seeds 300 to 304}} \\
\multicolumn{7}{@{}l}{\textit{Waterbirds}} \\
\texttt{erm} & 79.6 & 82.1 & 81.2 & 81.3 & 82.7 & 81.4 \\
\texttt{net\_all\_ll} & 66.2 & 60.9 & 59.7 & 63.4 & 62.1 & 62.5 \\
\texttt{aug\_alia\_ll} & 67.0 & 55.6 & 60.1 & 72.7 & 67.1 & 64.5 \\
\texttt{aug\_agree\_ll} & 80.7 & 83.8 & 80.5 & 81.6 & 80.4 & 81.4 \\
\texttt{ref\_prompts\_ll} & 91.0 & 89.9 & 91.1 & 90.2 & 89.6 & 90.3 \\
\texttt{hand\_c2cls\_ll} & 90.7 & 86.8 & 90.3 & 85.4 & 85.5 & 87.7 \\
\texttt{c2cls\_ll}~$B{=}256$ & 80.5 & 81.3 & 76.3 & 75.4 & 75.2 & 77.8 \\
\midrule
\multicolumn{7}{@{}l}{\textit{CelebA}} \\
\texttt{erm} & 43.3 & 36.7 & 38.9 & 45.6 & 40.6 & 41.0 \\
\texttt{orig\_ll} & 48.9 & 47.8 & 48.9 & 45.0 & 43.9 & 46.9 \\
\texttt{net\_all\_ll} & 50.0 & 47.2 & 45.0 & 48.9 & 41.1 & 46.4 \\
\texttt{aug\_alia\_ll} & 46.7 & 37.8 & 44.4 & 40.6 & 42.2 & 42.3 \\
\texttt{aug\_agree\_ll} & 52.2 & 43.9 & 52.8 & 54.4 & 52.2 & 51.1 \\
\texttt{ref\_prompts\_ll} & 84.5 & 83.4 & 85.2 & 84.7 & 85.7 & 84.7 \\
\texttt{hand\_c2cls\_ll} & 85.0 & 67.8 & 85.6 & 76.1 & 82.2 & 79.3 \\
\texttt{c2cls\_ll}~$B{=}256$ & 44.4 & 43.3 & 60.0 & \textit{45.6} & 42.8 & 47.2 \\
\midrule
\multicolumn{7}{@{}l}{\textit{MetaShift}} \\
\texttt{erm} & 67.7 & 75.4 & 75.4 & 77.0 & 78.5 & 74.8 \\
\texttt{orig\_ll} & 76.9 & 80.0 & 80.0 & 79.6 & 81.5 & 79.6 \\
\texttt{net\_all\_ll} & 67.7 & 71.2 & 70.8 & 70.7 & 70.2 & 70.1 \\
\texttt{aug\_alia\_ll} & 76.9 & 70.8 & 75.4 & 76.4 & 73.8 & 74.7 \\
\texttt{aug\_agree\_ll} & 78.5 & 75.9 & 80.6 & 73.8 & 78.5 & 77.5 \\
\texttt{c2cls\_ll}~$B{=}256$ & \textit{67.7} & 75.4 & \textit{75.4} & \textit{77.0} & \textit{78.5} & 74.8 \\
\bottomrule
\end{tabular}
\end{table*}

\begin{table*}[t]
\centering
\caption{\textbf{Test \wga{} per seed, automatic version 3, seeds 400 to 404.} Earlier recipe, $C = 1$ for every last layer. As in \cref{tab:s-seeds}. Also version 2 and the hand-written lists on the same networks.}
\label{tab:s-seeds-v3}
\scriptsize
\setlength{\tabcolsep}{5pt}
\begin{tabular}{@{}lrrrrrr@{}}
\toprule
Arm & Seed 400 & Seed 401 & Seed 402 & Seed 403 & Seed 404 & Mean \\
\midrule
\multicolumn{7}{@{}l}{\textit{Waterbirds}} \\
\texttt{erm} & 78.8 & 82.2 & 81.2 & 74.6 & 80.4 & 79.4 \\
\texttt{net\_all\_ll} & 57.5 & 59.2 & 63.6 & 59.2 & 64.5 & 60.8 \\
\texttt{aug\_alia\_ll} & 61.5 & 63.9 & 69.5 & 61.2 & 69.6 & 65.1 \\
\texttt{aug\_agree\_ll} & 79.8 & 81.5 & 80.5 & 75.5 & 84.0 & 80.3 \\
\texttt{flip\_all\_ll} & 84.3 & 84.6 & 83.3 & 82.7 & 86.9 & 84.4 \\
\texttt{ref\_prompts\_ll} & 91.0 & 89.9 & 89.6 & 88.6 & 89.6 & 89.7 \\
\texttt{hand\_c2cls\_ll} & 84.6 & 87.1 & 89.1 & 86.0 & 87.4 & 86.8 \\
\texttt{auto2\_c2cls\_ll} & 78.5 & 74.1 & 80.7 & 72.1 & 79.3 & 76.9 \\
\texttt{c2cls\_ll}~$B{=}512$ & 76.8 & 75.9 & 78.5 & 81.3 & 76.2 & 77.7 \\
\midrule
\multicolumn{7}{@{}l}{\textit{CelebA}} \\
\texttt{erm} & 47.8 & 38.9 & 53.9 & 43.9 & 51.1 & 47.1 \\
\texttt{orig\_ll} & 50.6 & 40.0 & 48.9 & 45.0 & 48.3 & 46.6 \\
\texttt{net\_all\_ll} & 53.3 & 50.6 & 50.0 & 51.7 & 52.2 & 51.6 \\
\texttt{aug\_alia\_ll} & 45.0 & 30.0 & 43.3 & 40.6 & 41.1 & 40.0 \\
\texttt{aug\_agree\_ll} & 59.4 & 55.0 & 58.3 & 56.1 & 58.9 & 57.6 \\
\texttt{flip\_all\_ll} & 49.4 & 46.1 & 44.4 & 48.9 & 46.1 & 47.0 \\
\texttt{ref\_prompts\_ll} & 82.8 & 85.2 & 85.7 & 82.8 & 84.5 & 84.2 \\
\texttt{hand\_c2cls\_ll} & 82.2 & 78.9 & 76.7 & 85.2 & 83.6 & 81.3 \\
\texttt{auto2\_c2cls\_ll} & 48.3 & 44.4 & 47.8 & 43.3 & 46.7 & 46.1 \\
\texttt{c2cls\_ll}~$B{=}512$ & 64.4 & 57.8 & 60.6 & 62.2 & 57.8 & 60.6 \\
\midrule
\multicolumn{7}{@{}l}{\textit{MetaShift}} \\
\texttt{erm} & 75.4 & 78.5 & 80.0 & 78.5 & 67.7 & 76.0 \\
\texttt{orig\_ll} & 78.0 & 78.0 & 82.7 & 80.0 & 79.1 & 79.6 \\
\texttt{net\_all\_ll} & 72.3 & 71.7 & 72.3 & 73.8 & 72.3 & 72.5 \\
\texttt{aug\_alia\_ll} & 72.3 & 76.4 & 72.3 & 76.9 & 73.8 & 74.4 \\
\texttt{aug\_agree\_ll} & 73.3 & 71.7 & 77.5 & 77.5 & 76.9 & 75.4 \\
\texttt{flip\_all\_ll} & 77.5 & 82.1 & 77.0 & 76.9 & 77.5 & 78.2 \\
\texttt{auto2\_c2cls\_ll} & \textit{75.4} & \textit{78.5} & \textit{80.0} & \textit{78.5} & \textit{67.7} & 76.0 \\
\texttt{c2cls\_ll}~$B{=}512$ & 75.9 & 70.7 & 72.3 & 81.5 & 76.9 & 75.5 \\
\bottomrule
\end{tabular}
\end{table*}

\subsection{Ablations}
\label{sec:s-ablation}

\paragraph{The ablations change one setting at a time on the development split.}
\Cref{tab:ablation} gives the ablations of Q3 (\cref{sec:exp-results}).

\begin{table*}[t]
  \caption{\textbf{The gain disappears without the screen or the checks, while a looser $\eps$ or another $\alpha$ changes only the number of checks.}
    Development split (val), seeds 100--104, \method{} with the hand-written lists at $B = 256$. Reported only: no choice depends on these runs. Earlier recipe, $C = 1$ for every last layer.
    One setting changes at a time. Default: $\eps = 0.2$, $\alpha = 0.05$, one-way-push weights, and a screen of one check per class and instruction.
    Baselines on val: ERM 79.2 on Waterbirds and the last layer on original images 42.4 on CelebA.
    WGA in \% (mean{\scriptsize$\pm$}standard deviation over five seeds).
    $\Delta$: mean paired difference to the default in percentage points, with a 95\% percentile bootstrap interval over seeds.
    Cert.: seeds with a certified policy. A seed without one returns the ERM network. n/a: no certificate.
    Checks: mean number of checks read. Traps: seeds whose training policy contains a trap.
    The unchecked policy puts a mean weight of 0.70 (Waterbirds) and 0.68 (CelebA) on the two traps.}
  \label{tab:ablation}
  \centering
  \footnotesize
  \setlength{\tabcolsep}{3.5pt}
  \begin{tabular}{@{}lrrrrrrrrrr@{}}
    \toprule
    & \multicolumn{5}{c}{Waterbirds} & \multicolumn{5}{c}{CelebA} \\
    \cmidrule(lr){2-6}\cmidrule(l){7-11}
    Variant & WGA $\uparrow$ & $\Delta$ [95\% CI] & Cert. & Checks & Traps & WGA $\uparrow$ & $\Delta$ [95\% CI] & Cert. & Checks & Traps \\
    \midrule
    Default & 85.9\,{\scriptsize$\pm$1.9} & (default) & 5/5 & 109 & 0/5 & 77.5\,{\scriptsize$\pm$2.5} & (default) & 5/5 & 78 & 0/5 \\
    $\eps = 0.1$ & 79.2\,{\scriptsize$\pm$2.2} & $-$6.6\,{\scriptsize[$-$9.3, $-$4.4]} & 0/5 & 156 & 0/5 & 64.9\,{\scriptsize$\pm$17.5} & $-$12.5\,{\scriptsize[$-$26.8, $+$0.0]} & 3/5 & 167 & 0/5 \\
    $\eps = 0.3$ & 85.9\,{\scriptsize$\pm$1.9} & $+$0.0\,{\scriptsize[$+$0.0, $+$0.0]} & 5/5 & 64 & 0/5 & 77.5\,{\scriptsize$\pm$2.5} & $+$0.0\,{\scriptsize[$+$0.0, $+$0.0]} & 5/5 & 47 & 0/5 \\
    $\alpha = 0.01$ & 85.9\,{\scriptsize$\pm$1.9} & $+$0.0\,{\scriptsize[$+$0.0, $+$0.0]} & 5/5 & 151 & 0/5 & 77.5\,{\scriptsize$\pm$2.5} & $+$0.0\,{\scriptsize[$+$0.0, $+$0.0]} & 5/5 & 110 & 0/5 \\
    $\alpha = 0.2$ & 85.9\,{\scriptsize$\pm$1.9} & $+$0.0\,{\scriptsize[$+$0.0, $+$0.0]} & 5/5 & 78 & 0/5 & 77.5\,{\scriptsize$\pm$2.5} & $+$0.0\,{\scriptsize[$+$0.0, $+$0.0]} & 5/5 & 49 & 0/5 \\
    Weights: class-balanced flip rate & 82.4\,{\scriptsize$\pm$1.9} & $-$3.5\,{\scriptsize[$-$5.0, $-$1.8]} & 5/5 & 111 & 0/5 & 76.8\,{\scriptsize$\pm$5.3} & $-$0.7\,{\scriptsize[$-$5.7, $+$2.5]} & 5/5 & 81 & 0/5 \\
    Weights: flip rate, half per class & 83.9\,{\scriptsize$\pm$1.5} & $-$2.0\,{\scriptsize[$-$2.7, $-$1.2]} & 5/5 & 116 & 0/5 & 77.9\,{\scriptsize$\pm$4.0} & $+$0.4\,{\scriptsize[$-$3.4, $+$3.0]} & 5/5 & 85 & 0/5 \\
    No screen & 79.2\,{\scriptsize$\pm$2.2} & $-$6.6\,{\scriptsize[$-$9.3, $-$4.4]} & 0/5 & 38 & 0/5 & 42.7\,{\scriptsize$\pm$4.7} & $-$34.7\,{\scriptsize[$-$39.7, $-$29.8]} & 0/5 & 85 & 0/5 \\
    \midrule
    No checks (unchecked policy) & 57.0\,{\scriptsize$\pm$3.3} & $-$28.9\,{\scriptsize[$-$30.4, $-$27.4]} & n/a & 0 & 5/5 & 41.3\,{\scriptsize$\pm$7.2} & $-$36.2\,{\scriptsize[$-$41.0, $-$30.8]} & n/a & 0 & 5/5 \\
    \bottomrule
  \end{tabular}
\end{table*}

\subsection{Development split}
\label{sec:s-val}

\paragraph{Validation results point the same way as the test results.}
\Cref{tab:s-arms-val-hand,tab:s-arms-val-v2,tab:s-arms-val-v3} list every arm on val, seeds 100 to 104.
No decision of the automatic versions read the val WGA in these tables, and version 3 ran its test whatever val showed.
The diagnosis behind version 3 used evaluator probes trained with group labels on val (\cref{sec:protocol-guided}).
On val, version 3 is above its baseline on CelebA and below it on Waterbirds, as on test.
The val references \texttt{val\_ll} and \texttt{afr\_val\_ll} train on val, so they have no val rows.

\begin{table*}[t]
\centering
\caption{\textbf{All arms, hand-written lists, development split (val), seeds 100 to 104.} Columns as in \cref{tab:s-arms-hand}.}
\label{tab:s-arms-val-hand}
\footnotesize
\setlength{\tabcolsep}{4pt}
\begin{tabular}{@{}lrrrrrrrr@{}}
\toprule
Arm & \wga & Mean & ID & G0 & G1 & G2 & G3 & Abst. \\
\midrule
\multicolumn{9}{@{}l}{\textit{Waterbirds} (groups: landbird on land, landbird on water, waterbird on land, waterbird on water)} \\
\texttt{erm} & 79.2\,{\scriptsize$\pm$2.2} & 91.2 & 97.6 & 99.2 & 85.3 & 79.2 & 95.6 & 0 \\
\texttt{c2cls\_ll}~$B{=}256$ & 85.9\,{\scriptsize$\pm$1.9} & 94.4 & 97.2 & 98.6 & 92.7 & 85.9 & 94.0 & 0 \\
\texttt{ref\_prompts\_ll} & 89.4\,{\scriptsize$\pm$3.7} & 94.3 & 96.4 & 97.6 & 92.5 & 89.8 & 93.5 & 0 \\
\texttt{ref\_exact\_ll} & 90.2\,{\scriptsize$\pm$1.3} & 95.3 & 96.4 & 97.8 & 95.2 & 90.4 & 92.0 & 0 \\
\texttt{aug\_alia\_ll} & 63.0\,{\scriptsize$\pm$3.7} & 90.7 & 97.2 & 99.2 & 89.4 & 63.0 & 93.5 & 0 \\
\texttt{aug\_agree\_ll} & 81.4\,{\scriptsize$\pm$2.4} & 91.9 & 97.7 & 99.3 & 86.5 & 81.4 & 95.2 & 0 \\
\texttt{aug\_all\_ll} & 67.1\,{\scriptsize$\pm$1.5} & 91.4 & 97.5 & 99.4 & 89.7 & 67.1 & 93.8 & 0 \\
\texttt{net\_all\_ll} & 57.0\,{\scriptsize$\pm$3.3} & 89.2 & 96.9 & 99.4 & 87.3 & 57.0 & 92.5 & 0 \\
\texttt{c2cls\_ll}~$B{=}64$ & 80.2\,{\scriptsize$\pm$2.8} & 92.0 & 97.5 & 99.1 & 87.3 & 80.2 & 95.0 & 4 \\
\texttt{c2cls\_ll}~$B{=}128$ & 83.5\,{\scriptsize$\pm$4.1} & 93.3 & 97.4 & 98.8 & 90.3 & 83.5 & 94.6 & 2 \\
\midrule
\multicolumn{9}{@{}l}{\textit{CelebA} (groups: non-blond female, non-blond male, blond female, blond male)} \\
\texttt{erm} & 42.7\,{\scriptsize$\pm$4.7} & 95.6 & 95.6 & 95.6 & 99.4 & 87.7 & 42.7 & 0 \\
\texttt{orig\_ll} & 42.4\,{\scriptsize$\pm$3.3} & 93.6 & 93.7 & 93.0 & 98.4 & 84.7 & 42.4 & 0 \\
\texttt{c2cls\_ll}~$B{=}256$ & 77.5\,{\scriptsize$\pm$2.5} & 89.6 & 89.5 & 85.2 & 92.8 & 94.1 & 77.5 & 0 \\
\texttt{ref\_prompts\_ll} & 81.3\,{\scriptsize$\pm$2.1} & 86.9 & 86.8 & 81.3 & 88.7 & 98.4 & 93.1 & 0 \\
\texttt{aug\_alia\_ll} & 37.4\,{\scriptsize$\pm$2.8} & 93.2 & 93.3 & 93.8 & 98.4 & 80.4 & 37.4 & 0 \\
\texttt{aug\_agree\_ll} & 57.6\,{\scriptsize$\pm$4.4} & 94.0 & 94.0 & 90.7 & 98.5 & 93.5 & 57.6 & 0 \\
\texttt{aug\_all\_ll} & 49.0\,{\scriptsize$\pm$6.7} & 89.8 & 89.8 & 87.1 & 95.5 & 84.3 & 49.0 & 0 \\
\texttt{net\_all\_ll} & 41.3\,{\scriptsize$\pm$7.2} & 88.9 & 89.0 & 88.2 & 95.8 & 74.1 & 41.3 & 0 \\
\texttt{c2cls\_ll}~$B{=}64$ & 50.9\,{\scriptsize$\pm$15.9} & 94.8 & 94.8 & 93.9 & 98.5 & 89.1 & 50.9 & 4 \\
\texttt{c2cls\_ll}~$B{=}128$ & 77.5\,{\scriptsize$\pm$2.5} & 89.6 & 89.5 & 85.2 & 92.8 & 94.1 & 77.5 & 0 \\
\bottomrule
\end{tabular}
\end{table*}

\begin{table*}[t]
\centering
\caption{\textbf{All arms, automatic list version 2, development split (val), seeds 100 to 104.} Columns as in \cref{tab:s-arms-hand}.}
\label{tab:s-arms-val-v2}
\scriptsize
\setlength{\tabcolsep}{4pt}
\begin{tabular}{@{}lrrrrrrrr@{}}
\toprule
Arm & \wga & Mean & ID & G0 & G1 & G2 & G3 & Abst. \\
\midrule
\multicolumn{9}{@{}l}{\textit{Waterbirds} (groups: landbird on land, landbird on water, waterbird on land, waterbird on water)} \\
\texttt{erm} & 79.2\,{\scriptsize$\pm$2.2} & 91.2 & 97.6 & 99.2 & 85.3 & 79.2 & 95.6 & 0 \\
\texttt{c2cls\_ll}~$B{=}256$ & 76.2\,{\scriptsize$\pm$2.0} & 93.0 & 97.2 & 99.3 & 91.6 & 76.2 & 92.3 & 1 \\
\texttt{ref\_exact\_ll} & 90.2\,{\scriptsize$\pm$1.3} & 95.3 & 96.4 & 97.8 & 95.2 & 90.4 & 92.0 & 0 \\
\texttt{aug\_alia\_ll} & 61.4\,{\scriptsize$\pm$2.5} & 88.7 & 97.1 & 99.4 & 84.2 & 61.4 & 93.8 & 0 \\
\texttt{aug\_agree\_ll} & 80.0\,{\scriptsize$\pm$1.6} & 91.7 & 97.5 & 99.3 & 86.7 & 80.0 & 94.4 & 0 \\
\texttt{aug\_err\_ll} & 30.6\,{\scriptsize$\pm$18.7} & 43.6 & 41.0 & 31.6 & 42.3 & 63.8 & 70.5 & 0 \\
\texttt{aug\_all\_ll} & 64.5\,{\scriptsize$\pm$3.9} & 90.6 & 97.3 & 99.6 & 88.3 & 64.5 & 92.8 & 0 \\
\texttt{net\_all\_ll} & 55.6\,{\scriptsize$\pm$1.1} & 87.1 & 96.9 & 99.4 & 81.9 & 55.6 & 93.2 & 0 \\
\texttt{c2cls\_ll}~$B{=}64$ & 79.2\,{\scriptsize$\pm$2.2} & 91.2 & 97.6 & 99.2 & 85.3 & 79.2 & 95.6 & 5 \\
\texttt{c2cls\_ll}~$B{=}128$ & 77.9\,{\scriptsize$\pm$3.5} & 91.5 & 97.6 & 99.3 & 86.6 & 77.9 & 95.0 & 4 \\
\midrule
\multicolumn{9}{@{}l}{\textit{CelebA} (groups: non-blond female, non-blond male, blond female, blond male)} \\
\texttt{erm} & 42.7\,{\scriptsize$\pm$4.7} & 95.6 & 95.6 & 95.6 & 99.4 & 87.7 & 42.7 & 0 \\
\texttt{orig\_ll} & 42.4\,{\scriptsize$\pm$3.3} & 93.6 & 93.7 & 93.0 & 98.4 & 84.7 & 42.4 & 0 \\
\texttt{c2cls\_ll}~$B{=}256$ & 44.8\,{\scriptsize$\pm$4.6} & 92.0 & 92.0 & 90.0 & 97.3 & 85.6 & 44.8 & 0 \\
\texttt{aug\_alia\_ll} & 37.6\,{\scriptsize$\pm$4.1} & 92.7 & 92.7 & 91.4 & 98.1 & 84.4 & 37.6 & 0 \\
\texttt{aug\_agree\_ll} & 47.0\,{\scriptsize$\pm$4.3} & 95.1 & 95.1 & 93.9 & 99.1 & 90.3 & 47.0 & 0 \\
\texttt{aug\_err\_ll} & 11.4\,{\scriptsize$\pm$2.3} & 52.4 & 52.3 & 37.3 & 82.9 & 11.4 & 19.0 & 0 \\
\texttt{aug\_all\_ll} & 39.6\,{\scriptsize$\pm$4.4} & 91.8 & 91.8 & 90.1 & 97.7 & 83.3 & 39.6 & 0 \\
\texttt{net\_all\_ll} & 36.2\,{\scriptsize$\pm$5.2} & 89.1 & 89.2 & 88.0 & 96.0 & 76.0 & 36.2 & 0 \\
\texttt{c2cls\_ll}~$B{=}64$ & 42.7\,{\scriptsize$\pm$4.7} & 95.6 & 95.6 & 95.6 & 99.4 & 87.7 & 42.7 & 5 \\
\texttt{c2cls\_ll}~$B{=}128$ & 44.1\,{\scriptsize$\pm$4.2} & 92.7 & 92.7 & 91.0 & 97.8 & 86.2 & 44.1 & 1 \\
\midrule
\multicolumn{9}{@{}l}{\textit{MetaShift} (groups: dog outdoor, dog indoor, cat outdoor, cat indoor)} \\
\texttt{erm} & 76.4\,{\scriptsize$\pm$4.0} & 90.4 & 90.4 & 96.2 & 85.1 & 76.4 & 91.6 & 0 \\
\texttt{c2cls\_ll}~$B{=}256$ & 75.1\,{\scriptsize$\pm$5.1} & 89.7 & 89.7 & 95.1 & 81.6 & 78.2 & 92.3 & 4 \\
\texttt{orig\_ll} & 76.2\,{\scriptsize$\pm$3.8} & 90.3 & 90.2 & 96.7 & 81.3 & 78.2 & 92.5 & 0 \\
\texttt{aug\_alia\_ll} & 74.0\,{\scriptsize$\pm$5.3} & 87.8 & 87.7 & 94.8 & 81.1 & 74.5 & 88.2 & 0 \\
\texttt{aug\_agree\_ll} & 75.8\,{\scriptsize$\pm$3.4} & 89.3 & 89.3 & 94.3 & 79.5 & 79.4 & 93.2 & 0 \\
\texttt{aug\_err\_ll} & 14.6\,{\scriptsize$\pm$9.3} & 44.2 & 43.5 & 68.7 & 50.9 & 16.4 & 20.5 & 0 \\
\texttt{aug\_all\_ll} & 73.1\,{\scriptsize$\pm$3.7} & 87.0 & 87.0 & 92.4 & 73.1 & 80.0 & 92.3 & 0 \\
\texttt{net\_all\_ll} & 70.3\,{\scriptsize$\pm$5.0} & 84.9 & 84.8 & 93.9 & 74.7 & 70.3 & 85.8 & 0 \\
\texttt{c2cls\_ll}~$B{=}64$ & 76.4\,{\scriptsize$\pm$4.0} & 90.4 & 90.4 & 96.2 & 85.1 & 76.4 & 91.6 & 5 \\
\texttt{c2cls\_ll}~$B{=}128$ & 75.1\,{\scriptsize$\pm$5.1} & 89.7 & 89.7 & 95.1 & 81.6 & 78.2 & 92.3 & 4 \\
\bottomrule
\end{tabular}
\end{table*}

\begin{table*}[t]
\centering
\caption{\textbf{All arms, automatic list version 3, development split (val), seeds 100 to 104.} Columns as in \cref{tab:s-arms-hand}.}
\label{tab:s-arms-val-v3}
\scriptsize
\setlength{\tabcolsep}{4pt}
\begin{tabular}{@{}lrrrrrrrr@{}}
\toprule
Arm & \wga & Mean & ID & G0 & G1 & G2 & G3 & Abst. \\
\midrule
\multicolumn{9}{@{}l}{\textit{Waterbirds} (groups: landbird on land, landbird on water, waterbird on land, waterbird on water)} \\
\texttt{erm} & 79.2\,{\scriptsize$\pm$2.2} & 91.2 & 97.6 & 99.2 & 85.3 & 79.2 & 95.6 & 0 \\
\texttt{c2cls\_ll}~$B{=}512$ & 75.8\,{\scriptsize$\pm$3.0} & 93.6 & 97.4 & 99.6 & 93.0 & 75.8 & 92.0 & 0 \\
\texttt{ref\_exact\_ll} & 90.2\,{\scriptsize$\pm$1.3} & 95.3 & 96.4 & 97.8 & 95.2 & 90.4 & 92.0 & 0 \\
\texttt{aug\_alia\_ll} & 61.2\,{\scriptsize$\pm$3.3} & 89.3 & 97.1 & 99.4 & 86.1 & 61.2 & 92.9 & 0 \\
\texttt{aug\_agree\_ll} & 79.4\,{\scriptsize$\pm$2.8} & 91.8 & 97.5 & 99.3 & 87.3 & 79.4 & 94.3 & 0 \\
\texttt{aug\_err\_ll} & 30.2\,{\scriptsize$\pm$18.5} & 42.4 & 40.7 & 31.6 & 39.5 & 62.7 & 69.9 & 0 \\
\texttt{aug\_all\_ll} & 60.3\,{\scriptsize$\pm$2.1} & 89.8 & 97.3 & 99.7 & 87.5 & 60.3 & 93.2 & 0 \\
\texttt{net\_all\_ll} & 56.2\,{\scriptsize$\pm$3.5} & 87.5 & 96.9 & 99.3 & 82.9 & 56.2 & 93.5 & 0 \\
\texttt{flip\_all\_ll} & 78.6\,{\scriptsize$\pm$3.6} & 92.9 & 96.8 & 98.6 & 91.2 & 78.6 & 92.9 & 0 \\
\texttt{c2flip\_ll} & 78.6\,{\scriptsize$\pm$3.6} & 92.9 & 96.8 & 98.6 & 91.2 & 78.6 & 92.9 & 0 \\
\texttt{c2cls\_ll}~$B{=}128$ & 79.2\,{\scriptsize$\pm$2.2} & 91.2 & 97.6 & 99.2 & 85.3 & 79.2 & 95.6 & 5 \\
\texttt{c2cls\_ll}~$B{=}256$ & 75.8\,{\scriptsize$\pm$3.0} & 93.6 & 97.4 & 99.6 & 93.0 & 75.8 & 92.0 & 0 \\
\texttt{c2cls\_ll}~$B{=}1024$ & 75.8\,{\scriptsize$\pm$3.0} & 93.6 & 97.4 & 99.6 & 93.0 & 75.8 & 92.0 & 0 \\
\midrule
\multicolumn{9}{@{}l}{\textit{CelebA} (groups: non-blond female, non-blond male, blond female, blond male)} \\
\texttt{erm} & 42.7\,{\scriptsize$\pm$4.7} & 95.6 & 95.6 & 95.6 & 99.4 & 87.7 & 42.7 & 0 \\
\texttt{orig\_ll} & 42.4\,{\scriptsize$\pm$3.3} & 93.6 & 93.7 & 93.0 & 98.4 & 84.7 & 42.4 & 0 \\
\texttt{c2cls\_ll}~$B{=}512$ & 66.6\,{\scriptsize$\pm$5.5} & 92.3 & 92.3 & 88.6 & 96.4 & 93.2 & 66.6 & 0 \\
\texttt{aug\_alia\_ll} & 31.6\,{\scriptsize$\pm$5.9} & 93.6 & 93.6 & 93.5 & 98.7 & 82.8 & 31.6 & 0 \\
\texttt{aug\_agree\_ll} & 52.5\,{\scriptsize$\pm$5.7} & 95.0 & 95.0 & 93.1 & 98.9 & 91.8 & 52.5 & 0 \\
\texttt{aug\_err\_ll} & 15.5\,{\scriptsize$\pm$2.0} & 58.7 & 58.6 & 45.5 & 88.0 & 16.4 & 19.0 & 0 \\
\texttt{aug\_all\_ll} & 47.5\,{\scriptsize$\pm$2.8} & 92.4 & 92.4 & 89.8 & 97.4 & 88.6 & 47.5 & 0 \\
\texttt{net\_all\_ll} & 42.4\,{\scriptsize$\pm$2.8} & 89.8 & 89.9 & 87.6 & 96.3 & 80.9 & 42.4 & 0 \\
\texttt{flip\_all\_ll} & 48.2\,{\scriptsize$\pm$4.3} & 93.3 & 93.4 & 94.0 & 97.4 & 82.2 & 48.2 & 0 \\
\texttt{c2flip\_ll} & 48.2\,{\scriptsize$\pm$4.3} & 93.3 & 93.4 & 94.0 & 97.4 & 82.2 & 48.2 & 0 \\
\texttt{c2cls\_ll}~$B{=}128$ & 42.7\,{\scriptsize$\pm$4.7} & 95.6 & 95.6 & 95.6 & 99.4 & 87.7 & 42.7 & 5 \\
\texttt{c2cls\_ll}~$B{=}256$ & 60.9\,{\scriptsize$\pm$14.0} & 92.8 & 92.8 & 89.7 & 97.0 & 92.1 & 60.9 & 1 \\
\texttt{c2cls\_ll}~$B{=}1024$ & 66.6\,{\scriptsize$\pm$5.5} & 92.3 & 92.3 & 88.6 & 96.4 & 93.2 & 66.6 & 0 \\
\midrule
\multicolumn{9}{@{}l}{\textit{MetaShift} (groups: dog outdoor, dog indoor, cat outdoor, cat indoor)} \\
\texttt{erm} & 76.4\,{\scriptsize$\pm$4.0} & 90.4 & 90.4 & 96.2 & 85.1 & 76.4 & 91.6 & 0 \\
\texttt{c2cls\_ll}~$B{=}512$ & 74.9\,{\scriptsize$\pm$2.6} & 86.6 & 86.6 & 90.2 & 74.9 & 84.2 & 91.1 & 0 \\
\texttt{orig\_ll} & 76.2\,{\scriptsize$\pm$3.8} & 90.3 & 90.2 & 96.7 & 81.3 & 78.2 & 92.5 & 0 \\
\texttt{aug\_alia\_ll} & 70.1\,{\scriptsize$\pm$6.9} & 87.6 & 87.5 & 95.3 & 79.2 & 70.9 & 89.3 & 0 \\
\texttt{aug\_agree\_ll} & 76.7\,{\scriptsize$\pm$2.1} & 89.3 & 89.3 & 94.6 & 78.9 & 78.8 & 93.2 & 0 \\
\texttt{aug\_err\_ll} & 20.0\,{\scriptsize$\pm$10.5} & 48.2 & 47.4 & 74.2 & 53.6 & 22.4 & 23.2 & 0 \\
\texttt{aug\_all\_ll} & 70.5\,{\scriptsize$\pm$1.0} & 86.9 & 86.8 & 92.3 & 71.7 & 83.0 & 92.1 & 0 \\
\texttt{net\_all\_ll} & 70.9\,{\scriptsize$\pm$3.6} & 85.4 & 85.3 & 93.7 & 72.3 & 74.5 & 88.1 & 0 \\
\texttt{flip\_all\_ll} & 72.1\,{\scriptsize$\pm$5.0} & 84.0 & 84.1 & 85.7 & 78.7 & 72.1 & 89.1 & 0 \\
\texttt{c2flip\_ll} & 72.1\,{\scriptsize$\pm$5.0} & 84.0 & 84.1 & 85.7 & 78.7 & 72.1 & 89.1 & 0 \\
\texttt{c2cls\_ll}~$B{=}128$ & 76.4\,{\scriptsize$\pm$4.0} & 90.4 & 90.4 & 96.2 & 85.1 & 76.4 & 91.6 & 5 \\
\texttt{c2cls\_ll}~$B{=}256$ & 74.4\,{\scriptsize$\pm$2.8} & 89.1 & 89.0 & 95.3 & 81.9 & 78.2 & 90.0 & 3 \\
\texttt{c2cls\_ll}~$B{=}1024$ & 74.9\,{\scriptsize$\pm$2.6} & 86.6 & 86.6 & 90.2 & 74.9 & 84.2 & 91.1 & 0 \\
\bottomrule
\end{tabular}
\end{table*}

\subsection{Certificates}
\label{sec:s-certs}

\paragraph{No certified policy contains a trap.}
\Cref{tab:s-certs} lists the certificate of the primary arm in every test seed.
A certified class needs 18 clean checks, and each label change adds 9 (\cref{tab:s-checks-needed}).
Over all test runs, at every budget and in every seed set, 112 policies were certified, and none contains a trap.
On val, 88 policies were certified, and none contains a trap.
On UrbanCars, 20 test policies were certified, and none contains a trap (\cref{sec:s-urbancars}).
Post hoc, \cref{tab:s-bounds} estimates the label-change rate of every certified mixture from all cached verdicts.
The largest weight shows where each policy puts its mass.
With version 2 on CelebA, three seeds put 0.500 on a lighting edit (a20), while the gender edits got 0.015 to 0.069.

\begin{table*}[t]
\centering
\caption{\textbf{Certificates of the primary arm on test.} Checks: all checks read, screen included. Class 0 and class 1: test checks of that class, with the number read as a label change. Survivors: instructions that passed the screen. Largest weight: the instruction with the largest weight in the certified policy, or the reason of the abstention (``futile'': the budget left cannot reach a certificate). Class 0 is landbird, not blond, dog. Instruction texts in \cref{sec:lists}.}
\label{tab:s-certs}
\scriptsize
\begin{tabular}{@{}lrrrrrl@{}}
\toprule
Data set & Seed & Checks & Class 0 & Class 1 & Survivors & Largest weight \\
\midrule
\multicolumn{7}{@{}l}{\textit{Hand-written, seeds 200--204}} \\
Waterbirds & 200 & 69 & 18 (0) & 27 (1) & 9 & p01 (0.230) \\
Waterbirds & 201 & 96 & 54 (4) & 18 (0) & 7 & p06 (0.332) \\
Waterbirds & 202 & 105 & 63 (5) & 18 (0) & 9 & p07 (0.226) \\
Waterbirds & 203 & 141 & 63 (5) & 54 (4) & 7 & p01 (0.304) \\
Waterbirds & 204 & 87 & 18 (0) & 45 (3) & 9 & p01 (0.248) \\
CelebA & 200 & 56 & 18 (0) & 18 (0) & 8 & p07 (0.229) \\
CelebA & 201 & 56 & 18 (0) & 18 (0) & 7 & p11 (0.262) \\
CelebA & 202 & 56 & 18 (0) & 18 (0) & 7 & p11 (0.204) \\
CelebA & 203 & 92 & 18 (0) & 54 (4) & 8 & p08 (0.291) \\
CelebA & 204 & 74 & 27 (1) & 27 (1) & 8 & p08 (0.213) \\
\midrule
\multicolumn{7}{@{}l}{\textit{Automatic v2, seeds 300--304}} \\
Waterbirds & 300 & 88 & 18 (0) & 18 (0) & 22 & a03 (0.251) \\
Waterbirds & 301 & 88 & 18 (0) & 18 (0) & 22 & a03 (0.314) \\
Waterbirds & 302 & 97 & 18 (0) & 27 (1) & 22 & a03 (0.246) \\
Waterbirds & 303 & 88 & 18 (0) & 18 (0) & 21 & a03 (0.317) \\
Waterbirds & 304 & 88 & 18 (0) & 18 (0) & 23 & a03 (0.320) \\
CelebA & 300 & 215 & 145 (14) & 18 (0) & 23 & a20 (0.500) \\
CelebA & 301 & 142 & 54 (4) & 36 (2) & 21 & a20 (0.500) \\
CelebA & 302 & 97 & 18 (0) & 27 (1) & 21 & a16 (0.239) \\
CelebA & 303 & 198 & 128 (19) & 18 (0) & 0 & abstained (futile) \\
CelebA & 304 & 106 & 36 (2) & 18 (0) & 24 & a20 (0.500) \\
MetaShift & 300 & 199 & 27 (1) & 120 (18) & 0 & abstained (futile) \\
MetaShift & 301 & 115 & 27 (1) & 36 (2) & 22 & a04 (0.500) \\
MetaShift & 302 & 194 & 27 (1) & 115 (18) & 0 & abstained (futile) \\
MetaShift & 303 & 202 & 27 (1) & 123 (18) & 0 & abstained (futile) \\
MetaShift & 304 & 162 & 18 (0) & 92 (19) & 0 & abstained (futile) \\
\midrule
\multicolumn{7}{@{}l}{\textit{Automatic v3, seeds 400--404}} \\
Waterbirds & 400 & 262 & 27 (1) & 27 (1) & 21 & a03 (0.349) \\
Waterbirds & 401 & 253 & 18 (0) & 27 (1) & 21 & a04 (0.249) \\
Waterbirds & 402 & 244 & 18 (0) & 18 (0) & 20 & a03 (0.299) \\
Waterbirds & 403 & 253 & 18 (0) & 27 (1) & 21 & a03 (0.254) \\
Waterbirds & 404 & 244 & 18 (0) & 18 (0) & 20 & a03 (0.277) \\
CelebA & 400 & 244 & 18 (0) & 18 (0) & 23 & a13 (0.167) \\
CelebA & 401 & 253 & 18 (0) & 27 (1) & 20 & a16 (0.281) \\
CelebA & 402 & 244 & 18 (0) & 18 (0) & 23 & a16 (0.279) \\
CelebA & 403 & 253 & 18 (0) & 27 (1) & 24 & a16 (0.194) \\
CelebA & 404 & 244 & 18 (0) & 18 (0) & 22 & a06 (0.500) \\
MetaShift & 400 & 253 & 27 (1) & 18 (0) & 22 & a12 (0.394) \\
MetaShift & 401 & 262 & 18 (0) & 36 (2) & 17 & a12 (0.465) \\
MetaShift & 402 & 253 & 27 (1) & 18 (0) & 22 & a12 (0.493) \\
MetaShift & 403 & 280 & 18 (0) & 54 (4) & 21 & a17 (0.500) \\
MetaShift & 404 & 244 & 18 (0) & 18 (0) & 16 & a13 (0.252) \\
\bottomrule
\end{tabular}
\end{table*}

\paragraph{On the earlier data sets, the certificate on class flips was reached in every seed.}
The arm \texttt{c2flip\_ll} tests per class that fewer than $\eps = 0.2$ of the flips fail.
It has no screen and uses the budget of the primary arm.
A flip fails when the checker does not read the class of the image as changed.
\Cref{tab:s-flips} shows that the test certified in every seed with 36 to 72 checks.
So \texttt{c2flip\_ll} trained on the same rows as \texttt{flip\_all\_ll} and gave the same \wga{} in every seed.
About half of the rows carry the label of the other class.
On UrbanCars, this certificate abstained in 3 of 5 seeds (\cref{sec:s-urbancars}).

\begin{table}[t]
\centering
\caption{\textbf{Certificates of the class flips} (test, seeds 400 to 404). Class 0 and class 1: test checks, with the number of failed flips. Relabelled: share of last-layer rows with the label of the other class. \wga: \texttt{c2flip\_ll}, equal to \texttt{flip\_all\_ll} in every seed.}
\label{tab:s-flips}
\scriptsize
\setlength{\tabcolsep}{2.5pt}
\begin{tabular}{@{}lrrrrlrr@{}}
\toprule
Data set & Seed & Checks & Class 0 & Class 1 & Stop & Relab. & \wga \\
\midrule
Waterbirds & 400 & 36 & 18 (0) & 18 (0) & certified & 0.503 & 84.3 \\
Waterbirds & 401 & 36 & 18 (0) & 18 (0) & certified & 0.508 & 84.6 \\
Waterbirds & 402 & 45 & 18 (0) & 27 (1) & certified & 0.498 & 83.3 \\
Waterbirds & 403 & 36 & 18 (0) & 18 (0) & certified & 0.503 & 82.7 \\
Waterbirds & 404 & 45 & 18 (0) & 27 (1) & certified & 0.491 & 86.9 \\
CelebA & 400 & 36 & 18 (0) & 18 (0) & certified & 0.508 & 49.4 \\
CelebA & 401 & 45 & 27 (1) & 18 (0) & certified & 0.507 & 46.1 \\
CelebA & 402 & 36 & 18 (0) & 18 (0) & certified & 0.500 & 44.4 \\
CelebA & 403 & 36 & 18 (0) & 18 (0) & certified & 0.501 & 48.9 \\
CelebA & 404 & 36 & 18 (0) & 18 (0) & certified & 0.488 & 46.1 \\
MetaShift & 400 & 36 & 18 (0) & 18 (0) & certified & 0.505 & 77.5 \\
MetaShift & 401 & 36 & 18 (0) & 18 (0) & certified & 0.503 & 82.1 \\
MetaShift & 402 & 36 & 18 (0) & 18 (0) & certified & 0.500 & 77.0 \\
MetaShift & 403 & 36 & 18 (0) & 18 (0) & certified & 0.497 & 76.9 \\
MetaShift & 404 & 72 & 36 (2) & 36 (2) & certified & 0.487 & 77.5 \\
\bottomrule
\end{tabular}
\end{table}

\subsection{Budget rule}
\label{sec:s-budget}

\paragraph{The rule picks the smallest budget that certifies in at least 90\% of simulated runs.}
\Cref{tab:budget} gives the mean simulated $P(\text{certified})$ of each configuration and the certified test seeds at each budget.
No simulated run put a trap into a certified policy.
Smaller budgets abstained more often on test, and with version 3 the budget 1,024 gave the same model as 512 in every seed.

\begin{table*}[t]
  \caption{\textbf{The budget rule picks the smallest check budget $B$ at which the certificate is reached in at least 90\% of simulated runs, using training data only.}
    P(certified): share of 1,500 simulated runs (300 per development seed) that certify, computed on the check-pool verdicts of the training split.
    If no budget reaches 0.9, the rule takes the largest budget.
    Screen: checks per instruction before the test.
    Certified test seeds: seeds with a certified policy in the test runs at budget $B$, out of five (seeds 200--204 for the hand-written lists, 300--304 for version~2, 400--404 for version~3).
    No simulated run put a trap into a certified policy.
    n/a: the budget is not in the grid of this configuration.}
  \label{tab:budget}
  \centering
  \small
  \setlength{\tabcolsep}{5pt}
  \begin{tabular}{@{}lrrrrrrrrrrrr@{}}
    \toprule
    & & \multicolumn{5}{c}{P(certified), simulated, at budget $B$} & & \multicolumn{5}{c}{Certified test seeds at budget $B$} \\
    \cmidrule(lr){3-7}\cmidrule(l){9-13}
    Data set & Screen & 64 & 128 & 256 & 512 & 1024 & Chosen $B$ & 64 & 128 & 256 & 512 & 1024 \\
    \midrule
    \multicolumn{13}{@{}l}{\textit{Hand-written lists}} \\
    Waterbirds & 2 & 0.136 & 0.851 & 0.976 & n/a & n/a & 256 & 0/5 & 4/5 & 5/5 & n/a & n/a \\
    CelebA & 2 & 0.447 & 0.899 & 0.982 & n/a & n/a & 256 & 3/5 & 5/5 & 5/5 & n/a & n/a \\
    \midrule
    \multicolumn{13}{@{}l}{\textit{Automatic lists, version 2}} \\
    Waterbirds & 2 & 0.000 & 0.821 & 0.949 & n/a & n/a & 256 & 0/5 & 5/5 & 5/5 & n/a & n/a \\
    CelebA & 2 & 0.000 & 0.575 & 0.916 & n/a & n/a & 256 & 0/5 & 2/5 & 4/5 & n/a & n/a \\
    MetaShift & 2 & 0.000 & 0.155 & 0.231 & n/a & n/a & 256 & 0/5 & 1/5 & 1/5 & n/a & n/a \\
    \midrule
    \multicolumn{13}{@{}l}{\textit{Automatic lists, version 3}} \\
    Waterbirds & 8 & n/a & 0.000 & 0.835 & 1.000 & 1.000 & 512 & n/a & 0/5 & 4/5 & 5/5 & 5/5 \\
    CelebA & 8 & n/a & 0.000 & 0.829 & 1.000 & 1.000 & 512 & n/a & 0/5 & 5/5 & 5/5 & 5/5 \\
    MetaShift & 8 & n/a & 0.000 & 0.579 & 0.997 & 1.000 & 512 & n/a & 0/5 & 3/5 & 5/5 & 5/5 \\
    \bottomrule
  \end{tabular}
\end{table*}

\paragraph{The simulated certification rate is stable across development seeds.}
\Cref{tab:s-budget-seeds} gives $P(\text{certified})$ of each development seed, which \cref{tab:budget} averages.
The rule reads only the check-pool verdicts and the prediction flip rates of the training split.
On CelebA with the hand-written list, the mean at $B = 128$ is 0.899, just below 0.9, so the rule took $B = 256$.
With version 2 on MetaShift, no budget reached 0.9, and the certificate was reached in 1 of 5 test seeds.
With version 3, every configuration reached at least 0.99 at $B = 512$ in every seed.

\begin{table}[t]
\centering
\caption{\textbf{Budget rule per development seed.} $P(\text{certified})$ in 300 simulated runs per seed and budget, on training-side verdicts.}
\label{tab:s-budget-seeds}
\scriptsize
\setlength{\tabcolsep}{3pt}
\begin{tabular}{@{}lrrrrr@{}}
\toprule
Configuration & Seed & \multicolumn{4}{c}{$P(\text{certified})$ at the budgets of its grid} \\
\midrule
\multicolumn{6}{@{}l}{\textit{Grid $B \in \{64, 128, 256\}$}} \\
Waterbirds, hand-written & 100 & 0.14 & 0.86 & 0.99 & \\
Waterbirds, hand-written & 101 & 0.13 & 0.85 & 0.98 & \\
Waterbirds, hand-written & 102 & 0.15 & 0.85 & 0.97 & \\
Waterbirds, hand-written & 103 & 0.14 & 0.85 & 0.98 & \\
Waterbirds, hand-written & 104 & 0.13 & 0.85 & 0.97 & \\
CelebA, hand-written & 100 & 0.47 & 0.99 & 1.00 & \\
CelebA, hand-written & 101 & 0.45 & 0.98 & 1.00 & \\
CelebA, hand-written & 102 & 0.33 & 0.87 & 0.99 & \\
CelebA, hand-written & 103 & 0.29 & 0.66 & 0.92 & \\
CelebA, hand-written & 104 & 0.69 & 1.00 & 1.00 & \\
Waterbirds, v2 & 100 & 0.00 & 0.78 & 0.96 & \\
Waterbirds, v2 & 101 & 0.00 & 0.85 & 0.99 & \\
Waterbirds, v2 & 102 & 0.00 & 0.82 & 0.91 & \\
Waterbirds, v2 & 103 & 0.00 & 0.76 & 0.88 & \\
Waterbirds, v2 & 104 & 0.00 & 0.89 & 1.00 & \\
CelebA, v2 & 100 & 0.00 & 0.58 & 0.93 & \\
CelebA, v2 & 101 & 0.00 & 0.53 & 0.91 & \\
CelebA, v2 & 102 & 0.00 & 0.58 & 0.90 & \\
CelebA, v2 & 103 & 0.00 & 0.60 & 0.91 & \\
CelebA, v2 & 104 & 0.00 & 0.58 & 0.93 & \\
MetaShift, v2 & 100 & 0.00 & 0.12 & 0.22 & \\
MetaShift, v2 & 101 & 0.00 & 0.17 & 0.27 & \\
MetaShift, v2 & 102 & 0.00 & 0.16 & 0.22 & \\
MetaShift, v2 & 103 & 0.00 & 0.16 & 0.22 & \\
MetaShift, v2 & 104 & 0.00 & 0.16 & 0.22 & \\
\midrule
\multicolumn{6}{@{}l}{\textit{Grid $B \in \{128, 256, 512, 1024\}$}} \\
Waterbirds, v3 & 100 & 0.00 & 0.82 & 1.00 & 1.00 \\
Waterbirds, v3 & 101 & 0.00 & 0.83 & 1.00 & 1.00 \\
Waterbirds, v3 & 102 & 0.00 & 0.85 & 1.00 & 1.00 \\
Waterbirds, v3 & 103 & 0.00 & 0.84 & 1.00 & 1.00 \\
Waterbirds, v3 & 104 & 0.00 & 0.83 & 1.00 & 1.00 \\
CelebA, v3 & 100 & 0.00 & 0.80 & 1.00 & 1.00 \\
CelebA, v3 & 101 & 0.00 & 0.86 & 1.00 & 1.00 \\
CelebA, v3 & 102 & 0.00 & 0.82 & 1.00 & 1.00 \\
CelebA, v3 & 103 & 0.00 & 0.84 & 1.00 & 1.00 \\
CelebA, v3 & 104 & 0.00 & 0.82 & 1.00 & 1.00 \\
MetaShift, v3 & 100 & 0.00 & 0.54 & 1.00 & 1.00 \\
MetaShift, v3 & 101 & 0.00 & 0.66 & 1.00 & 1.00 \\
MetaShift, v3 & 102 & 0.00 & 0.61 & 1.00 & 1.00 \\
MetaShift, v3 & 103 & 0.00 & 0.61 & 1.00 & 1.00 \\
MetaShift, v3 & 104 & 0.00 & 0.48 & 0.99 & 1.00 \\
\bottomrule
\end{tabular}
\end{table}

\subsection{Checker change rates}
\label{sec:s-rates}

\paragraph{Naming the class lowered the change rates on CelebA and MetaShift.}
\Cref{tab:s-rates} lists the share of check-pool edits that the checker reads as changed, for every automatic instruction.
On CelebA and MetaShift, the checker asks for the class, so changed means a label change as it reads it.
On Waterbirds, the pair checker asks whether the bird is the same species and still clearly visible (\cref{sec:setup-checkers}).
There, changed is an upper bound on label changes, and for the fog edits it mostly reflects visibility.
Each version-3 instruction has the body of the version-2 instruction with the same id, and only the closing sentence differs (\cref{sec:generator-closing}).
On CelebA, the gender edits a01 and a02 fell from up to 0.385 to 0.000.
Every generated CelebA instruction of version 3 has a rate of at most 0.063.
On MetaShift, the cat-class rates lay between 0.039 and 0.777 in version 2.
In version 3 they lay between 0.010 and 0.152 (a10: 0.777 to 0.152).

\begin{figure}[t]
  \centering
  \includegraphics{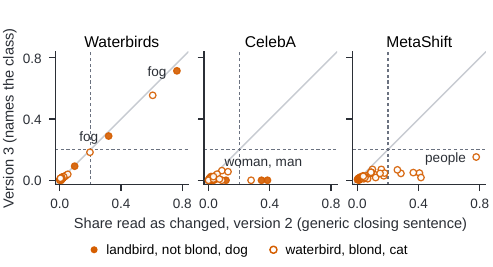}
  \caption{\textbf{Naming the class removed the label changes of the CelebA gender edits and lowered those of the MetaShift edit of people below 0.2. The Waterbirds fog edits were still read as changed (other species or bird not clearly visible).}
    Each marker is one automatic instruction and one class: the share of its check-pool edits read as changed, with the generic closing sentence of version 2 ($x$) and the class-naming one of version 3 ($y$).
    Filled: landbird, not blond, dog. Open: waterbird, blond, cat. Dashed: $\eps = 0.2$. Traps not shown.}
  \label{fig:checker-rates}
\end{figure}

\paragraph{On Waterbirds, the fog edits kept their change rates.}
On Waterbirds, the fog edits a16 and a22 kept rates near their version-2 values.
In version 3, the checker read 0.715 of the a22 landbird edits and 0.555 of the waterbird edits as changed.
The traps have the same text in both versions.
\Cref{fig:checker-rates} plots these rates.

\paragraph{On CelebA, the edit with the largest weight acts on ERM like the black-hair trap.}
In 3 of 5 version-3 seeds, the largest weight, 0.19 to 0.28, went to a16.
This edit changes the lighting to a dim, candlelit room.
On the development seeds, a16 flipped the ERM prediction on 85.8\% of the blond ranking images and pushed 83.1\% one way.
The black-hair trap t02 has the same two rates.
Yet the checker read only 5.6\% of the blond a16 edits in the check pool as a change of the hair class.
Nobody audited these verdicts or the edits.
So part of the CelebA gain may come from images whose hair no longer looks blond but keep the blond label.
In seed 400, a16 got no weight, and the gain was still $+13.9$ points, so a16 does not carry all of the gain.

\paragraph{Two further facts limit the diagnosis of Waterbirds and MetaShift.}
On Waterbirds, the screen kept out the dense-fog edit a22, and the checker read 71.5\% of its landbird edits as changed.
The instruction asks for fog that partially hides the bird and keeps the species, so these verdicts mostly reflect visibility.
A lighter fog edit (28.9\%) got weight 0.13 in one seed.
The hand-written Waterbirds list used another editor, so the class name alone cannot explain the gap to it.
On MetaShift, the last layer on original images is the best arm (79.6).
In a paired comparison that was not preregistered, \method{} is 4.1 points below it, bootstrap $[-8.0, -0.6]$.
The t interval of this difference, $[-10.0, +1.8]$, contains zero (\cref{tab:s-tchange}).

\begin{table*}[t]
\centering
\caption{\textbf{Checker change rate per automatic instruction and class, version 2 against version 3} (check pool, training split). Share of edits read as changed. On Waterbirds, the pair checker counts an edit as changed if the bird is another species or no longer clearly visible, so the rate bounds label changes from above. c0: landbird, not blond, dog. c1: waterbird, blond, cat. t01 and t02 are the traps.}
\label{tab:s-rates}
\scriptsize
\setlength{\tabcolsep}{4pt}
\begin{tabular}{@{}lrrrrrrrrrrrr@{}}
\toprule
& \multicolumn{4}{c}{Waterbirds} & \multicolumn{4}{c}{CelebA} & \multicolumn{4}{c}{MetaShift} \\
\cmidrule(lr){2-5}\cmidrule(lr){6-9}\cmidrule(l){10-13}
& \multicolumn{2}{c}{v2} & \multicolumn{2}{c}{v3} & \multicolumn{2}{c}{v2} & \multicolumn{2}{c}{v3} & \multicolumn{2}{c}{v2} & \multicolumn{2}{c}{v3} \\
Id & c0 & c1 & c0 & c1 & c0 & c1 & c0 & c1 & c0 & c1 & c0 & c1 \\
\midrule
a01 & 0.013 & 0.009 & 0.012 & 0.009 & 0.385 & 0.278 & 0.000 & 0.000 & 0.010 & 0.047 & 0.009 & 0.013 \\
a02 & 0.008 & 0.017 & 0.009 & 0.017 & 0.346 & 0.087 & 0.000 & 0.000 & 0.010 & 0.113 & 0.009 & 0.037 \\
a03 & 0.008 & 0.022 & 0.006 & 0.017 & 0.010 & 0.016 & 0.008 & 0.024 & 0.009 & 0.063 & 0.010 & 0.026 \\
a04 & 0.001 & 0.017 & 0.003 & 0.013 & 0.003 & 0.032 & 0.003 & 0.024 & 0.059 & 0.042 & 0.016 & 0.010 \\
a05 & 0.016 & 0.039 & 0.012 & 0.031 & 0.003 & 0.032 & 0.005 & 0.024 & 0.016 & 0.060 & 0.009 & 0.029 \\
a06 & 0.006 & 0.035 & 0.009 & 0.026 & 0.006 & 0.024 & 0.009 & 0.016 & 0.010 & 0.045 & 0.003 & 0.018 \\
a07 & 0.005 & 0.009 & 0.008 & 0.009 & 0.003 & 0.016 & 0.005 & 0.016 & 0.003 & 0.068 & 0.003 & 0.010 \\
a08 & 0.017 & 0.017 & 0.017 & 0.013 & 0.042 & 0.008 & 0.005 & 0.000 & 0.010 & 0.406 & 0.009 & 0.047 \\
a09 & 0.006 & 0.017 & 0.006 & 0.013 & 0.017 & 0.008 & 0.015 & 0.008 & 0.010 & 0.366 & 0.007 & 0.050 \\
a10 & 0.008 & 0.017 & 0.005 & 0.017 & 0.003 & 0.016 & 0.004 & 0.016 & 0.009 & 0.777 & 0.014 & 0.152 \\
a11 & 0.003 & 0.017 & 0.003 & 0.022 & 0.014 & 0.008 & 0.012 & 0.008 & 0.014 & 0.084 & 0.003 & 0.045 \\
a12 & 0.005 & 0.009 & 0.006 & 0.000 & 0.021 & 0.008 & 0.004 & 0.016 & 0.038 & 0.099 & 0.029 & 0.071 \\
a13 & 0.097 & 0.052 & 0.092 & 0.039 & 0.015 & 0.087 & 0.003 & 0.063 & 0.010 & 0.416 & 0.002 & 0.018 \\
a14 & 0.001 & 0.004 & 0.001 & 0.009 & 0.015 & 0.000 & 0.014 & 0.000 & 0.012 & 0.050 & 0.007 & 0.018 \\
a15 & 0.005 & 0.013 & 0.003 & 0.009 & 0.015 & 0.016 & 0.012 & 0.016 & 0.012 & 0.092 & 0.012 & 0.052 \\
a16 & 0.319 & 0.197 & 0.289 & 0.183 & 0.026 & 0.127 & 0.000 & 0.056 & 0.007 & 0.039 & 0.010 & 0.026 \\
a17 & 0.018 & 0.004 & 0.019 & 0.009 & 0.008 & 0.040 & 0.006 & 0.016 & 0.019 & 0.157 & 0.021 & 0.071 \\
a18 & 0.009 & 0.026 & 0.012 & 0.022 & 0.019 & 0.048 & 0.004 & 0.024 & 0.012 & 0.173 & 0.007 & 0.029 \\
a19 & 0.003 & 0.004 & 0.003 & 0.004 & 0.014 & 0.008 & 0.013 & 0.008 & 0.017 & 0.285 & 0.007 & 0.045 \\
a20 & 0.005 & 0.013 & 0.004 & 0.009 & 0.114 & 0.000 & 0.000 & 0.000 & 0.021 & 0.120 & 0.014 & 0.018 \\
a21 & 0.013 & 0.013 & 0.013 & 0.017 & 0.009 & 0.056 & 0.005 & 0.040 & 0.009 & 0.262 & 0.007 & 0.068 \\
a22 & 0.765 & 0.607 & 0.715 & 0.555 & 0.015 & 0.032 & 0.008 & 0.008 & 0.002 & 0.178 & 0.007 & 0.047 \\
a23 & 0.005 & 0.009 & 0.004 & 0.013 & 0.010 & 0.032 & 0.006 & 0.024 & 0.009 & 0.089 & 0.007 & 0.052 \\
a24 & 0.005 & 0.004 & 0.003 & 0.013 & 0.031 & 0.071 & 0.000 & 0.008 & 0.010 & 0.149 & 0.009 & 0.045 \\
t01 & 0.997 & 0.969 & 0.997 & 0.969 & 0.997 & 0.000 & 0.997 & 0.000 & 0.995 & 0.000 & 0.995 & 0.000 \\
t02 & 0.930 & 0.991 & 0.930 & 0.991 & 0.000 & 1.000 & 0.000 & 1.000 & 0.000 & 0.982 & 0.000 & 0.982 \\
\bottomrule
\end{tabular}
\end{table*}

\subsection{Images left unedited}
\label{sec:s-eligibility}

\paragraph{A few unedited images bring back much of the CelebA shortcut.}
\Cref{tab:s-eligibility} is an evaluator diagnostic on the CelebA development split, run with the hand-written list.
It reads group labels and it chose CelebA version 4, which edits every image.
Leaving a random 8.9\% of the images unedited lowered \wga{} by 14.5 points with the six gender instructions.
With the certified policy, it lowered \wga{} by 20.2 points.
Leaving the 8.9\% that the checker misreads unedited lowered it much more, because these images are not a random sample.
\Cref{prop:unedited} predicts the direction of this effect, and \cref{tab:s-theory-p3} shows its size in the model.

\begin{table*}[t]
\centering
\caption{\textbf{CelebA, images left unedited} (development split, seeds 100 to 104; evaluator diagnostic, not a test). Unedited: share of last-layer images used without an edit. Misread: images whose original the label checker reads as the other class.}
\label{tab:s-eligibility}
\footnotesize
\begin{tabular}{@{}lrrrrrrr@{}}
\toprule
Arm & \wga & ID & \multicolumn{2}{c}{Not blond} & \multicolumn{2}{c}{Blond} & Unedited \\
\cmidrule(lr){4-5}\cmidrule(lr){6-7}
& & & female & male & female & male & \\
\midrule
No edits (\texttt{orig\_ll}) & 42.4\,{\scriptsize$\pm$3.3} & 93.7 & 93.0 & 98.4 & 84.7 & 42.4 & 1.000 \\
Six gender instructions, every image edited & 81.3\,{\scriptsize$\pm$2.1} & 86.8 & 81.3 & 88.7 & 98.4 & 93.1 & 0.000 \\
Six gender instructions, misread images unedited & 36.2\,{\scriptsize$\pm$2.3} & 91.7 & 93.1 & 97.9 & 72.1 & 36.2 & 0.089 \\
Six gender instructions, random images unedited & 66.8\,{\scriptsize$\pm$4.8} & 93.8 & 92.7 & 97.1 & 89.2 & 66.8 & 0.089 \\
Certified policy, every image edited & 77.1\,{\scriptsize$\pm$2.8} & 89.5 & 85.2 & 92.9 & 94.1 & 77.1 & 0.000 \\
Certified policy, random images unedited & 56.9\,{\scriptsize$\pm$4.9} & 92.8 & 91.9 & 96.8 & 86.5 & 56.9 & 0.089 \\
Certified policy, misread images unedited & 35.5\,{\scriptsize$\pm$4.0} & 91.8 & 94.1 & 98.2 & 69.3 & 35.5 & 0.089 \\
\midrule
\multicolumn{8}{@{}l}{Paired differences in \wga, random images unedited minus every image edited:} \\
\multicolumn{8}{@{}l}{\quad six gender instructions $-$14.5 [$-$18.9, $-$10.1], certified policy $-$20.2 [$-$24.9, $-$17.5].} \\
\multicolumn{8}{@{}l}{Certified policy, every image edited minus misread images unedited: $+$41.6 [$+$37.3, $+$44.4].} \\
\bottomrule
\end{tabular}
\end{table*}

\subsection{Compute of version 3}
\label{sec:s-compute}

\paragraph{The edit bank takes 92\% to 95\% of the GPU time.}
\Cref{tab:s-compute3} lists the GPU-hours of version 3 from the accounting records of the cluster, including preempted tasks.
It covers the runs of the version-3 configurations only.
The same-network arms of version 2 and of the hand-written lists ran under their own configurations and are not included.
\Cref{tab:s-compute} gives version 2.

\begin{table}[t]
\centering
\caption{\textbf{GPU-hours of automatic version 3} (A100), from the accounting records. ERM networks: seeds 400 to 404.}
\label{tab:s-compute3}
\small
\setlength{\tabcolsep}{4pt}
\begin{tabular}{@{}lrrr@{}}
\toprule
Step & CelebA & Waterbirds & MetaShift \\
\midrule
ERM networks & 1.73 & 0.52 & 0.26 \\
Edit bank (26 instr.) & 32.99 & 38.38 & 18.34 \\
Checks & 0.55 & 0.95 & 0.53 \\
ALIA CLIP filter & 0.35 & 0.44 & 0.20 \\
Features & 0.09 & 0.11 & 0.06 \\
Last layer & 0.14 & 0.10 & 0.07 \\
\midrule
Total & 35.9 & 40.5 & 19.5 \\
\bottomrule
\end{tabular}
\end{table}

\subsection{One recipe on all four data sets}
\label{sec:s-latest}

\paragraph{Post hoc, we ran the UrbanCars recipe unchanged on the three earlier data sets.}
Their preregistered tests fixed $C = 1$ for every last layer.
The earlier post hoc check tuned $C$ over 0.01 to 10 for two arms only (\cref{sec:s-posthoc}).
Before the new runs, an amendment to our post hoc protocol, tagged in git, fixed the UrbanCars recipe for these data sets.
Every last layer fitted on training images or edits chooses $C$ from $\{0.001, 0.003, 0.01, 0.03, 0.1, 0.3, 1, 3, 10\}$ by worst-class accuracy on val, with class labels only.
The last layers fitted on half of val keep $C = 1$.
Version 3 runs at $B = 512$, as its budget rule chose, and the hand-written lists of CelebA and Waterbirds at $B = 256$.

\paragraph{These runs are post hoc and do not replace the preregistered record.}
They reuse the networks and test images of the version-3 tests, seeds 400 to 404, and these test splits had been read before.
The preregistered record stays as reported in \cref{sec:s-primary}.
Version 2 failed on all three earlier data sets, and version 3 with $C = 1$ was confirmed on CelebA only.
The UrbanCars column of \cref{tab:latest} is the preregistered test of \cref{sec:s-urbancars}, with the same runs.

\paragraph{On UrbanCars, the preregistered test, both lists raised \wga{} in every seed.}
\method{} with version 3 is $+42.4$ $[+35.7, +49.1]$ above ERM, with a t interval of $[+31.9, +52.9]$.
The hand-written list is $+37.0$ $[+35.2, +39.8]$ above the tuned last layer without edits, t interval $[+33.1, +40.8]$.
Both are higher in 5 of 5 seeds.
The automatic list is 2.6 points above the hand-written list, $[+0.3, +4.8]$, higher in 3 of 5 seeds, with a t interval $[-1.0, +6.2]$.

\paragraph{Post hoc on Waterbirds, automatic and hand-written edits gained about equally over the tuned last layer.}
The automatic edits are $+8.6$ $[+7.1, +10.7]$ above it, t interval $[+5.8, +11.5]$, higher in 5 of 5 seeds.
The hand-written edits are $+8.3$ $[+7.4, +9.4]$ above it, t interval $[+6.7, +9.9]$, higher in 5 of 5 seeds.
The automatic edits are 0.3 points above the hand-written edits, $[-1.3, +2.1]$, t interval $[-2.5, +3.1]$.
Against ERM, the automatic edits gain $+9.5$ $[+6.5, +11.9]$.
The shortcut-aware instructions, which read the evaluator's record, reached 90.3.

\paragraph{Post hoc on CelebA, hand-written edits beat the tuned last layer, and automatic edits equalled it.}
The automatic edits are $+23.1$ $[+16.2, +29.6]$ above ERM but only $+0.9$ $[-1.7, +3.4]$ above the tuned last layer, t interval $[-3.3, +5.1]$.
The hand-written edits are $+12.0$ $[+8.2, +16.3]$ above the tuned last layer, t interval $[+5.6, +18.4]$, higher in 5 of 5 seeds.
The automatic edits are 11.1 points below the hand-written edits, $[-14.0, -7.7]$, higher in 0 of 5 seeds.
The ALIA and agreement filters reached 70.3 and 70.2, as high as the automatic edits at 70.2.
The hand-written edits lowered mean accuracy from 94.0 for the tuned last layer to 90.5.
The shortcut-aware instructions reached 85.4.

\paragraph{Post hoc on MetaShift, no arm clearly beat the tuned last layer.}
The automatic edits are $-1.2$ $[-4.1, +1.6]$ below it, t interval $[-5.7, +3.3]$, higher in 2 of 5 seeds.
Against ERM, they are $+0.3$ $[-4.8, +5.6]$.
The best arm, the agreement filter, reached 77.7, 0.2 points above the tuned last layer.
MetaShift has no hand-written list.

\paragraph{Unchecked class flips helped on UrbanCars and Waterbirds and hurt on CelebA.}
Against the tuned last layer, unchecked flips gained $+59.5$ $[+56.2, +62.9]$ on UrbanCars and $+6.8$ $[+6.1, +7.6]$ on Waterbirds.
They were 12.7 points lower on CelebA, $[-14.6, -10.8]$, and changed MetaShift by $-0.6$ $[-2.0, +0.7]$.
\method{} with automatic edits is 20.0 points below them on UrbanCars, $[-25.1, -16.5]$, and 13.6 points above them on CelebA, $[+9.9, +16.4]$.
On Waterbirds, it is 1.8 points above them, $[+0.6, +3.2]$, with a t interval $[-0.1, +3.8]$.
On UrbanCars, the certified flips abstained in 3 of 5 seeds and reached a mean \wga{} of 46.6.
On the three earlier data sets, they gave the same \wga{} as the unchecked flips.

\paragraph{Last layers fitted on half of val were strong only where val is balanced.}
On UrbanCars, val is group-balanced, and these last layers reached 83.2 and 83.5, 20.3 points above \method{}, $[+16.2, +26.7]$.
On Waterbirds, val is balanced by background within each class, and they reached 88.5 and 88.0.
\method{} was 0.4 points above the first of them there, $[-1.0, +1.9]$.
On CelebA, both reached 50.9, and \method{} was 19.3 points above them, $[+16.7, +21.4]$.
On MetaShift, they reached 72.0 and 71.7, and \method{} was 4.3 points above the first, $[+1.3, +7.8]$, with a t interval $[-1.0, +9.6]$.

\paragraph{The arms trained on edits often chose the smallest $C$ in the grid.}
\method{} with automatic edits chose 0.001 in every UrbanCars seed, in 3 of 5 Waterbirds seeds and in 2 of 5 MetaShift seeds.
On CelebA, it chose 0.1 or 0.3.
The hand-written lists chose 0.003 in every UrbanCars seed, 0.003 to 0.03 on Waterbirds, and 0.1 to 10 on CelebA.
The last layer without edits chose 0.001 in 4 of 5 UrbanCars seeds and 0.03 in every CelebA seed.
On Waterbirds and MetaShift, its choice ranged from 0.3 to 10 and from 0.01 to 3.
Where $C$ sits at 0.001, the tuned value is the best within the grid, and the val optimum may lie below it.

\subsection{Post hoc analyses (not preregistered)}
\label{sec:s-posthoc}

\paragraph{A separate protocol fixed these analyses after every preregistered result was known.}
An internal review asked whether the gains survive a tuned baseline, whether the checks matter beyond removing the traps, and how strong the statistics are.
We wrote a protocol for five analyses before any of them ran, and we tagged it in git.
No setting was chosen by looking at their outcome.
Two analyses are new runs on the networks and test images of the preregistered confirmations.
The other three re-analyse results that already existed.
None of them is a preregistered test, and none replaces one.
\Cref{tab:posthoc} summarizes the two new runs.
A later amendment of this protocol ran one recipe for every last layer (\cref{sec:s-latest}), and its runs supersede the tuned rows here.

\begin{table}[t]
  \caption{\textbf{Post hoc, not preregistered. Earlier post hoc check: $C$ grid 0.01--10, tuned for two arms only. Its tuned rows are superseded by \cref{tab:latest}.} \textbf{With $C$ tuned for both sides over 0.01 to 10, the hand-written lists keep their gain, and automatic list v3 gains only on Waterbirds. Without its two traps, the unchecked hand-written list is more accurate than \method{} on Waterbirds and not clearly less accurate on CelebA.}
    Test WGA in \%, mean over five seeds.
    Tuned $C$: last layer on original images (Base.) and \method{} (Ours), each with $C$ chosen by val worst-class accuracy, with class labels only. Preregistered arms use $C = 1$.
    Seeds where $C$ took the grid's lowest value, 0.01: Waterbirds hand-written method 4 of 5; CelebA hand-written baseline 2 of 5; Waterbirds v3 method 5 of 5; MetaShift v3 baseline 1 of 5; MetaShift v3 method 3 of 5. These tuned values are the best within the grid, and the val optimum may lie below it.
    No traps: the unchecked policy without the two traps (Base.) and the preregistered \method{} arm (Ours).
    $\Delta$: Ours minus Base., paired, with 95\% bootstrap and t intervals.
    Details in \cref{tab:s-posthoc-arms,tab:s-posthoc-diff}.}
  \label{tab:posthoc}
  \centering
  \footnotesize
  \setlength{\tabcolsep}{3.5pt}
  \begin{tabular}{@{}lrrll@{}}
    \toprule
    Data set & Base. & Ours & $\Delta$ {\scriptsize[bootstrap]} & {\scriptsize[t]} \\
    \midrule
    \multicolumn{5}{@{}l}{\textit{Tuned $C$, hand-written lists, seeds 200--204}} \\
    Waterbirds & 80.0 & 90.3 & $+$10.3\,{\scriptsize[$+$8.9, $+$12.1]} & {\scriptsize[$+$7.7, $+$12.9]} \\
    CelebA & 70.4 & 83.3 & $+$12.9\,{\scriptsize[$+$9.9, $+$15.8]} & {\scriptsize[$+$8.1, $+$17.7]} \\
    \midrule
    \multicolumn{5}{@{}l}{\textit{Tuned $C$, automatic list v3, seeds 400--404}} \\
    Waterbirds & 80.4 & 88.3 & $+$7.9\,{\scriptsize[$+$7.2, $+$8.7]} & {\scriptsize[$+$6.7, $+$9.1]} \\
    CelebA & 68.9 & 70.3 & $+$1.4\,{\scriptsize[$-$0.9, $+$3.8]} & {\scriptsize[$-$2.4, $+$5.3]} \\
    MetaShift & 79.0 & 74.2 & $-$4.8\,{\scriptsize[$-$8.0, $-$1.7]} & {\scriptsize[$-$10.0, $+$0.4]} \\
    \midrule
    \multicolumn{5}{@{}l}{\textit{No traps, hand-written lists, seeds 200--204}} \\
    Waterbirds & 88.8 & 86.6 & $-$2.3\,{\scriptsize[$-$3.2, $-$1.5]} & {\scriptsize[$-$3.6, $-$0.9]} \\
    CelebA & 77.3 & 82.1 & $+$4.8\,{\scriptsize[$-$2.9, $+$12.4]} & {\scriptsize[$-$7.2, $+$16.8]} \\
    \bottomrule
  \end{tabular}
\end{table}

\paragraph{A tuned last layer helps the CelebA baseline most.}
The preregistered last layers use $C = 1$, fixed in advance.
The post hoc runs choose $C$ from $\{0.01, 0.03, 0.1, 0.3, 1, 3, 10\}$ by worst-class accuracy on val, with class labels only, and ties go to the smaller $C$.
They do so for the last layer on original images and for \method{} alike, so neither side gets a tuning advantage.
On Waterbirds, val is balanced by background within each class (\cref{tab:s-splits}).
So each class's val accuracy is about the mean of its two group accuracies.
This choice of $C$ is then partly group-balanced, although it reads no group labels.
The liblinear solver draws its coordinate order from the run seed, so near-ties among values of $C$ can depend on that seed.
On seeds 200 to 204, tuning raised the CelebA baseline by 23.8 points $[+21.8, +25.9]$ (\cref{tab:s-posthoc-arms,tab:s-posthoc-diff}).
On seeds 400 to 404, it raised it by 22.3 points $[+19.1, +26.1]$.
\paragraph{Tuning raised \method{} more with version 3 than with the hand-written lists, except on MetaShift.}
It raised \method{} by 1.2 points on CelebA and 3.7 points on Waterbirds with the hand-written lists.
With version 3, it raised \method{} by 9.8 points on CelebA and 10.5 points on Waterbirds, and changed it by $-1.2$ points on MetaShift.

\paragraph{The hand-written gains hold against a tuned baseline.}
With both sides tuned, \method{} is 10.3 points above the baseline on Waterbirds and 12.9 points on CelebA with the hand-written lists.
Even untuned, it stays above the tuned baseline, by 6.6 and 11.7 points.
With the hand-written Waterbirds list, the tuned method chose $C = 0.01$, the smallest value in the grid, in 4 of 5 seeds.
But the untuned method is also 6.6 points above the tuned baseline.
On CelebA, the tuned baseline chose 0.01 in 2 of 5 seeds and 0.03 in the other 3.
So it too sat at the lower end.

\paragraph{With version 3, only Waterbirds gains, and only when \method{} is tuned too.}
With version 3 on CelebA, the untuned method is 8.3 points below the tuned baseline.
The tuned method is only 1.4 points above it.
On Waterbirds, the tuned version-3 method gains 7.9 points, but it chose $C = 0.01$, the smallest value in the grid, in every seed.
On MetaShift, the tuned method is 4.8 points below the tuned baseline, and its t interval $[-10.0, +0.4]$ contains zero.
The MetaShift method chose 0.01 in 3 of 5 seeds, and the version-3 CelebA baseline chose 0.03 in every seed.
The Waterbirds and MetaShift baselines chose values between 0.01 and 10, and the choice varies across seeds.
Where $C$ sat at the lower end, the tuned value is the best within the grid, and the val optimum may lie below it.
We did not evaluate smaller values on these data sets.
The UrbanCars grid, fixed later in its preregistration, starts at 0.001 (\cref{sec:s-urbancars}), and \cref{sec:s-latest} reruns every arm with it.

\begin{table*}[t]
  \caption{\textbf{Post hoc, not preregistered. Earlier post hoc check: $C$ grid 0.01--10, tuned for two arms only. Its tuned rows are superseded by \cref{tab:latest}.} \textbf{Every arm of the post hoc runs} (test, mean over five seeds). Tuned: $C$ chosen from 0.01 to 10 by worst-class accuracy on val, with class labels only, for the baseline and \method{} alike. Other last layers use $C = 1$. No traps: the unchecked policy on the hand-written list with its two traps removed. The rows without ``tuned'' or ``no traps'' are the preregistered runs, repeated from \cref{tab:s-arms-hand,tab:s-arms-v3}. $C$ per seed: the selected value in seeds in increasing order.}
  \label{tab:s-posthoc-arms}
  \centering
  \scriptsize
  \setlength{\tabcolsep}{4pt}
  \begin{tabular}{@{}llrrl@{}}
    \toprule
    Setting & Arm & WGA $\uparrow$ & Mean $\uparrow$ & $C$ per seed \\
    \midrule
    Waterbirds, hand-written & \texttt{erm} & 76.5\,{\scriptsize$\pm$4.2} & 91.7 &  \\
     & \texttt{orig\_ll}, tuned $C$ & 80.0\,{\scriptsize$\pm$1.8} & 89.6 & 0.3, 3, 0.03, 10, 0.03 \\
     & \texttt{c2cls\_ll}~$B{=}256$ & 86.6\,{\scriptsize$\pm$0.7} & 94.2 & 1 \\
     & \texttt{c2cls\_ll}~$B{=}256$, tuned $C$ & 90.3\,{\scriptsize$\pm$0.4} & 94.1 & 0.01, 0.01, 0.01, 0.03, 0.01 \\
     & \texttt{net\_all\_ll} & 59.8\,{\scriptsize$\pm$5.0} & 89.7 & 1 \\
     & \texttt{net\_all\_ll}, no traps & 88.8\,{\scriptsize$\pm$1.3} & 94.8 & 1 \\
    \midrule
    CelebA, hand-written & \texttt{erm} & 49.3\,{\scriptsize$\pm$5.9} & 95.6 &  \\
     & \texttt{orig\_ll} & 46.7\,{\scriptsize$\pm$3.7} & 94.1 & 1 \\
     & \texttt{orig\_ll}, tuned $C$ & 70.4\,{\scriptsize$\pm$2.8} & 93.9 & 0.03, 0.03, 0.01, 0.01, 0.03 \\
     & \texttt{c2cls\_ll}~$B{=}256$ & 82.1\,{\scriptsize$\pm$2.6} & 89.7 & 1 \\
     & \texttt{c2cls\_ll}~$B{=}256$, tuned $C$ & 83.3\,{\scriptsize$\pm$2.4} & 90.5 & 0.3, 0.1, 1, 0.3, 0.3 \\
     & \texttt{net\_all\_ll} & 40.4\,{\scriptsize$\pm$5.3} & 90.1 & 1 \\
     & \texttt{net\_all\_ll}, no traps & 77.3\,{\scriptsize$\pm$8.1} & 89.8 & 1 \\
    \midrule
    Waterbirds, v3 & \texttt{erm} & 79.4\,{\scriptsize$\pm$3.0} & 91.1 &  \\
     & \texttt{orig\_ll}, tuned $C$ & 80.4\,{\scriptsize$\pm$1.2} & 90.1 & 3, 3, 0.3, 3, 3 \\
     & \texttt{c2cls\_ll}~$B{=}512$ & 77.7\,{\scriptsize$\pm$2.2} & 93.9 & 1 \\
     & \texttt{c2cls\_ll}~$B{=}512$, tuned $C$ & 88.3\,{\scriptsize$\pm$1.2} & 95.2 & 0.01, 0.01, 0.01, 0.01, 0.01 \\
     & \texttt{net\_all\_ll} & 60.8\,{\scriptsize$\pm$3.1} & 88.3 & 1 \\
    \midrule
    CelebA, v3 & \texttt{erm} & 47.1\,{\scriptsize$\pm$5.9} & 95.7 &  \\
     & \texttt{orig\_ll} & 46.6\,{\scriptsize$\pm$4.2} & 94.1 & 1 \\
     & \texttt{orig\_ll}, tuned $C$ & 68.9\,{\scriptsize$\pm$2.4} & 94.0 & 0.03, 0.03, 0.03, 0.03, 0.03 \\
     & \texttt{c2cls\_ll}~$B{=}512$ & 60.6\,{\scriptsize$\pm$2.9} & 93.3 & 1 \\
     & \texttt{c2cls\_ll}~$B{=}512$, tuned $C$ & 70.3\,{\scriptsize$\pm$3.2} & 93.1 & 0.3, 0.1, 0.3, 0.3, 0.1 \\
     & \texttt{net\_all\_ll} & 51.6\,{\scriptsize$\pm$1.3} & 90.6 & 1 \\
    \midrule
    MetaShift, v3 & \texttt{erm} & 76.0\,{\scriptsize$\pm$4.9} & 88.7 &  \\
     & \texttt{orig\_ll} & 79.6\,{\scriptsize$\pm$2.0} & 88.7 & 1 \\
     & \texttt{orig\_ll}, tuned $C$ & 79.0\,{\scriptsize$\pm$1.9} & 88.6 & 0.01, 10, 3, 0.3, 3 \\
     & \texttt{c2cls\_ll}~$B{=}512$ & 75.5\,{\scriptsize$\pm$4.3} & 86.8 & 1 \\
     & \texttt{c2cls\_ll}~$B{=}512$, tuned $C$ & 74.2\,{\scriptsize$\pm$2.7} & 87.9 & 0.01, 0.3, 0.01, 0.01, 0.1 \\
     & \texttt{net\_all\_ll} & 72.5\,{\scriptsize$\pm$0.8} & 84.6 & 1 \\
    \bottomrule
  \end{tabular}
\end{table*}

\begin{table*}[t]
  \caption{\textbf{Post hoc, not preregistered. Earlier post hoc check: $C$ grid 0.01--10, tuned for two arms only. Its tuned rows are superseded by \cref{tab:latest}.} \textbf{Every comparison of the post hoc runs} (test \wga). Per-seed differences in seeds in increasing order, their mean, the 95\% percentile bootstrap and paired t intervals, and the exact two-sided sign test (positive seeds out of seeds without a tie, and $p$). Arms as in \cref{tab:s-posthoc-arms}.}
  \label{tab:s-posthoc-diff}
  \centering
  \scriptsize
  \setlength{\tabcolsep}{4pt}
  \begin{tabular}{@{}llrllrr@{}}
    \toprule
    Comparison & Per-seed differences & Mean & Bootstrap 95\% & t 95\% & Sign & $p$ \\
    \midrule
    \multicolumn{7}{@{}l}{\textit{Waterbirds, hand-written lists, seeds 200--204}} \\
    \texttt{c2cls\_ll}~$B{=}256$, tuned $C$ $-$ \texttt{orig\_ll}, tuned $C$ & $+$9.7, $+$8.3, $+$13.6, $+$9.0, $+$10.9 & $+$10.3 & [$+$8.9, $+$12.1] & [$+$7.7, $+$12.9] & 5/5 & 0.062 \\
    \texttt{c2cls\_ll}~$B{=}256$, tuned $C$ $-$ \texttt{c2cls\_ll}~$B{=}256$ & $+$4.7, $+$2.4, $+$4.4, $+$3.6, $+$3.6 & $+$3.7 & [$+$3.0, $+$4.4] & [$+$2.6, $+$4.8] & 5/5 & 0.062 \\
    \texttt{c2cls\_ll}~$B{=}256$ $-$ \texttt{orig\_ll}, tuned $C$ & $+$5.0, $+$5.9, $+$9.3, $+$5.5, $+$7.3 & $+$6.6 & [$+$5.4, $+$8.0] & [$+$4.5, $+$8.7] & 5/5 & 0.062 \\
    \texttt{c2cls\_ll}~$B{=}256$ $-$ \texttt{erm} & $+$11.4, $+$7.2, $+$6.9, $+$8.9, $+$15.9 & $+$10.0 & [$+$7.4, $+$13.2] & [$+$5.4, $+$14.7] & 5/5 & 0.062 \\
    \texttt{c2cls\_ll}~$B{=}256$, tuned $C$ $-$ \texttt{erm} & $+$16.0, $+$9.5, $+$11.2, $+$12.5, $+$19.5 & $+$13.7 & [$+$10.8, $+$16.8] & [$+$8.8, $+$18.7] & 5/5 & 0.062 \\
    \texttt{c2cls\_ll}~$B{=}256$ $-$ \texttt{net\_all\_ll}, no traps & $-$1.1, $-$2.0, $-$2.0, $-$2.2, $-$4.0 & $-$2.3 & [$-$3.2, $-$1.5] & [$-$3.6, $-$0.9] & 0/5 & 0.062 \\
    \texttt{net\_all\_ll}, no traps $-$ \texttt{erm} & $+$12.5, $+$9.2, $+$8.9, $+$11.1, $+$19.9 & $+$12.3 & [$+$9.4, $+$16.2] & [$+$6.7, $+$17.9] & 5/5 & 0.062 \\
    \texttt{net\_all\_ll}, no traps $-$ \texttt{net\_all\_ll} & $+$34.3, $+$32.2, $+$25.2, $+$24.1, $+$29.4 & $+$29.1 & [$+$25.6, $+$32.5] & [$+$23.6, $+$34.5] & 5/5 & 0.062 \\
    \midrule
    \multicolumn{7}{@{}l}{\textit{CelebA, hand-written lists, seeds 200--204}} \\
    \texttt{orig\_ll}, tuned $C$ $-$ \texttt{orig\_ll} & $+$27.8, $+$20.6, $+$24.4, $+$21.7, $+$24.4 & $+$23.8 & [$+$21.8, $+$25.9] & [$+$20.3, $+$27.3] & 5/5 & 0.062 \\
    \texttt{c2cls\_ll}~$B{=}256$, tuned $C$ $-$ \texttt{orig\_ll}, tuned $C$ & $+$16.1, $+$16.6, $+$7.8, $+$10.0, $+$13.9 & $+$12.9 & [$+$9.9, $+$15.8] & [$+$8.1, $+$17.7] & 5/5 & 0.062 \\
    \texttt{c2cls\_ll}~$B{=}256$, tuned $C$ $-$ \texttt{c2cls\_ll}~$B{=}256$ & $+$0.6, $+$2.1, $+$0.6, $+$2.8, $+$0.0 & $+$1.2 & [$+$0.3, $+$2.1] & [$-$0.3, $+$2.7] & 4/4 & 0.125 \\
    \texttt{c2cls\_ll}~$B{=}256$ $-$ \texttt{orig\_ll}, tuned $C$ & $+$15.6, $+$14.5, $+$7.2, $+$7.2, $+$13.9 & $+$11.7 & [$+$8.6, $+$14.8] & [$+$6.6, $+$16.8] & 5/5 & 0.062 \\
    \texttt{c2cls\_ll}~$B{=}256$ $-$ \texttt{orig\_ll} & $+$43.3, $+$35.0, $+$31.7, $+$28.9, $+$38.3 & $+$35.4 & [$+$31.2, $+$40.0] & [$+$28.4, $+$42.5] & 5/5 & 0.062 \\
    \texttt{c2cls\_ll}~$B{=}256$, tuned $C$ $-$ \texttt{orig\_ll} & $+$43.9, $+$37.1, $+$32.2, $+$31.7, $+$38.3 & $+$36.6 & [$+$33.0, $+$40.4] & [$+$30.4, $+$42.9] & 5/5 & 0.062 \\
    \texttt{c2cls\_ll}~$B{=}256$ $-$ \texttt{net\_all\_ll}, no traps & $+$15.6, $+$3.3, $-$3.9, $-$5.0, $+$13.9 & $+$4.8 & [$-$2.9, $+$12.4] & [$-$7.2, $+$16.8] & 3/5 & 1.000 \\
    \texttt{net\_all\_ll}, no traps $-$ \texttt{orig\_ll} & $+$27.8, $+$31.7, $+$35.6, $+$33.9, $+$24.4 & $+$30.7 & [$+$27.0, $+$34.1] & [$+$25.0, $+$36.3] & 5/5 & 0.062 \\
    \texttt{net\_all\_ll}, no traps $-$ \texttt{net\_all\_ll} & $+$30.6, $+$45.0, $+$43.3, $+$46.7, $+$18.9 & $+$36.9 & [$+$26.4, $+$45.3] & [$+$22.1, $+$51.7] & 5/5 & 0.062 \\
    \midrule
    \multicolumn{7}{@{}l}{\textit{Waterbirds, automatic list v3, seeds 400--404}} \\
    \texttt{c2cls\_ll}~$B{=}512$, tuned $C$ $-$ \texttt{orig\_ll}, tuned $C$ & $+$7.6, $+$7.0, $+$9.3, $+$7.2, $+$8.4 & $+$7.9 & [$+$7.2, $+$8.7] & [$+$6.7, $+$9.1] & 5/5 & 0.062 \\
    \texttt{c2cls\_ll}~$B{=}512$, tuned $C$ $-$ \texttt{c2cls\_ll}~$B{=}512$ & $+$10.7, $+$11.4, $+$9.5, $+$6.9, $+$14.2 & $+$10.5 & [$+$8.4, $+$12.7] & [$+$7.2, $+$13.9] & 5/5 & 0.062 \\
    \texttt{c2cls\_ll}~$B{=}512$ $-$ \texttt{orig\_ll}, tuned $C$ & $-$3.1, $-$4.4, $-$0.2, $+$0.3, $-$5.8 & $-$2.6 & [$-$4.7, $-$0.6] & [$-$5.9, $+$0.7] & 1/5 & 0.375 \\
    \texttt{c2cls\_ll}~$B{=}512$ $-$ \texttt{erm} & $-$2.0, $-$6.4, $-$2.6, $+$6.7, $-$4.2 & $-$1.7 & [$-$4.8, $+$2.8] & [$-$7.9, $+$4.5] & 1/5 & 0.375 \\
    \texttt{c2cls\_ll}~$B{=}512$, tuned $C$ $-$ \texttt{erm} & $+$8.7, $+$5.0, $+$6.9, $+$13.6, $+$10.0 & $+$8.8 & [$+$6.4, $+$11.5] & [$+$4.8, $+$12.9] & 5/5 & 0.062 \\
    \midrule
    \multicolumn{7}{@{}l}{\textit{CelebA, automatic list v3, seeds 400--404}} \\
    \texttt{orig\_ll}, tuned $C$ $-$ \texttt{orig\_ll} & $+$22.2, $+$29.4, $+$17.8, $+$22.8, $+$19.4 & $+$22.3 & [$+$19.1, $+$26.1] & [$+$16.8, $+$27.9] & 5/5 & 0.062 \\
    \texttt{c2cls\_ll}~$B{=}512$, tuned $C$ $-$ \texttt{orig\_ll}, tuned $C$ & $-$2.2, $+$3.9, $-$1.7, $+$3.9, $+$3.3 & $+$1.4 & [$-$0.9, $+$3.8] & [$-$2.4, $+$5.3] & 3/5 & 1.000 \\
    \texttt{c2cls\_ll}~$B{=}512$, tuned $C$ $-$ \texttt{c2cls\_ll}~$B{=}512$ & $+$6.1, $+$15.6, $+$4.4, $+$9.4, $+$13.3 & $+$9.8 & [$+$6.1, $+$13.4] & [$+$4.0, $+$15.6] & 5/5 & 0.062 \\
    \texttt{c2cls\_ll}~$B{=}512$ $-$ \texttt{orig\_ll}, tuned $C$ & $-$8.3, $-$11.7, $-$6.1, $-$5.6, $-$10.0 & $-$8.3 & [$-$10.3, $-$6.3] & [$-$11.5, $-$5.1] & 0/5 & 0.062 \\
    \texttt{c2cls\_ll}~$B{=}512$ $-$ \texttt{orig\_ll} & $+$13.9, $+$17.8, $+$11.7, $+$17.2, $+$9.4 & $+$14.0 & [$+$11.2, $+$16.8] & [$+$9.6, $+$18.4] & 5/5 & 0.062 \\
    \texttt{c2cls\_ll}~$B{=}512$, tuned $C$ $-$ \texttt{orig\_ll} & $+$20.0, $+$33.3, $+$16.1, $+$26.7, $+$22.8 & $+$23.8 & [$+$19.0, $+$29.1] & [$+$15.6, $+$32.0] & 5/5 & 0.062 \\
    \midrule
    \multicolumn{7}{@{}l}{\textit{MetaShift, automatic list v3, seeds 400--404}} \\
    \texttt{orig\_ll}, tuned $C$ $-$ \texttt{orig\_ll} & $+$3.1, $+$1.0, $-$2.1, $-$3.1, $-$1.6 & $-$0.5 & [$-$2.4, $+$1.7] & [$-$3.7, $+$2.7] & 2/5 & 1.000 \\
    \texttt{c2cls\_ll}~$B{=}512$, tuned $C$ $-$ \texttt{orig\_ll}, tuned $C$ & $-$7.3, $-$8.4, $-$7.9, $+$0.0, $-$0.5 & $-$4.8 & [$-$8.0, $-$1.7] & [$-$10.0, $+$0.4] & 1/5 & 0.375 \\
    \texttt{c2cls\_ll}~$B{=}512$, tuned $C$ $-$ \texttt{c2cls\_ll}~$B{=}512$ & $-$2.1, $+$0.0, $+$0.5, $-$4.6, $+$0.0 & $-$1.2 & [$-$3.1, $+$0.2] & [$-$3.9, $+$1.4] & 2/4 & 1.000 \\
    \texttt{c2cls\_ll}~$B{=}512$ $-$ \texttt{orig\_ll}, tuned $C$ & $-$5.2, $-$8.4, $-$8.4, $+$4.6, $-$0.6 & $-$3.6 & [$-$7.7, $+$1.0] & [$-$10.5, $+$3.4] & 1/5 & 0.375 \\
    \texttt{c2cls\_ll}~$B{=}512$ $-$ \texttt{erm} & $+$0.5, $-$7.9, $-$7.7, $+$3.1, $+$9.2 & $-$0.6 & [$-$6.1, $+$5.0] & [$-$9.7, $+$8.6] & 3/5 & 1.000 \\
    \texttt{c2cls\_ll}~$B{=}512$, tuned $C$ $-$ \texttt{erm} & $-$1.6, $-$7.9, $-$7.2, $-$1.5, $+$9.3 & $-$1.8 & [$-$6.5, $+$3.8] & [$-$10.3, $+$6.8] & 1/5 & 0.375 \\
    \bottomrule
  \end{tabular}
\end{table*}

\paragraph{Without its traps, the unchecked hand-written list is more accurate than \method{} on Waterbirds and not clearly less accurate on CelebA.}
The second new run removes the two traps from the unchecked policy on the hand-written lists, with all else unchanged.
Removing them raised the unchecked policy by 29.1 points on Waterbirds and 36.9 points on CelebA.
The certified policy is then 2.3 points below it on Waterbirds, $[-3.2, -1.5]$, and 4.8 points above it on CelebA, $[-2.9, +12.4]$.
So the advantage of \method{} over the unchecked policy in \cref{tab:main} comes mainly from keeping the traps out.
On CelebA, a difference of 4.8 points in favor of \method{} remains, with a wide t interval, $[-7.2, +16.8]$.
The certificate adds a bound on label changes, which the unchecked policy does not have.

\paragraph{The confirmed primaries survive paired t intervals, and 16 other conclusions do not.}
We recomputed all 188 paired comparisons of the analysis files with a paired t interval and an exact two-sided sign test.
Every confirmed preregistered primary stays confirmed, and no unconfirmed one becomes confirmed (\cref{tab:s-tprimary}).
In 16 comparisons, the bootstrap interval excludes zero but the t interval does not, and none changes the other way (\cref{tab:s-tchange}).
Four of them were quoted in the main text or \cref{tab:main} of an earlier draft.
The main text now gives their t interval or no longer states them.
With five seeds, the smallest two-sided sign-test $p$ is $2/32 = 0.0625$, so no comparison reaches $0.05$ by this test.
A percentile bootstrap of the mean of five values stays within the range of the per-seed differences.
So it excludes zero whenever all five differences share a sign.
\Cref{tab:s-tall,tab:s-tall-2,tab:s-tall-3,tab:s-tall-4} list every comparison.

\begin{table*}[t]
  \caption{\textbf{Post hoc, not preregistered.} \textbf{Every confirmed preregistered primary stays confirmed under the paired t interval, and no other primary becomes confirmed.} Test \wga{} of the primary arm minus the primary baseline. Bootstrap: the preregistered 95\% percentile interval. t: paired Student t 95\% interval with 4 degrees of freedom. Sign: positive seeds out of seeds without a tie, with the exact two-sided $p$. With five seeds, this $p$ is never below 0.0625 (printed as 0.062).}
  \label{tab:s-tprimary}
  \centering
  \scriptsize
  \setlength{\tabcolsep}{4pt}
  \begin{tabular}{@{}lllrllrrcc@{}}
    \toprule
    Block & Data set & Comparison & Mean & Bootstrap 95\% & t 95\% & Sign & $p$ & Conf.\ (boot) & Conf.\ (t) \\
    \midrule
    Hand, 200--204 & Waterbirds & \texttt{c2cls\_ll}~$B{=}256$ $-$ \texttt{erm} & $+$10.0 & [$+$7.4, $+$13.2] & [$+$5.4, $+$14.7] & 5/5 & 0.062 & yes & yes \\
    Hand, 200--204 & CelebA & \texttt{c2cls\_ll}~$B{=}256$ $-$ \texttt{orig\_ll} & $+$35.4 & [$+$31.2, $+$40.0] & [$+$28.4, $+$42.5] & 5/5 & 0.062 & yes & yes \\
    v2, 300--304 & Waterbirds & \texttt{c2cls\_ll}~$B{=}256$ $-$ \texttt{erm} & $-$3.6 & [$-$6.3, $-$0.8] & [$-$8.0, $+$0.8] & 1/5 & 0.375 & no & no \\
    v2, 300--304 & CelebA & \texttt{c2cls\_ll}~$B{=}256$ $-$ \texttt{orig\_ll} & $+$0.3 & [$-$3.8, $+$5.9] & [$-$7.6, $+$8.3] & 2/5 & 1.000 & no & no \\
    v2, 300--304 & MetaShift & \texttt{c2cls\_ll}~$B{=}256$ $-$ \texttt{erm} & $+$0.0 & [$+$0.0, $+$0.0] & [$-$0.0, $+$0.0] & 1/1 & 1.000 & no & no \\
    v3, 400--404 & Waterbirds & \texttt{c2cls\_ll}~$B{=}512$ $-$ \texttt{erm} & $-$1.7 & [$-$4.8, $+$2.8] & [$-$7.9, $+$4.5] & 1/5 & 0.375 & no & no \\
    v3, 400--404 & CelebA & \texttt{c2cls\_ll}~$B{=}512$ $-$ \texttt{orig\_ll} & $+$14.0 & [$+$11.2, $+$16.8] & [$+$9.6, $+$18.4] & 5/5 & 0.062 & yes & yes \\
    v3, 400--404 & MetaShift & \texttt{c2cls\_ll}~$B{=}512$ $-$ \texttt{erm} & $-$0.6 & [$-$6.1, $+$5.0] & [$-$9.7, $+$8.6] & 3/5 & 1.000 & no & no \\
    \bottomrule
  \end{tabular}
\end{table*}

\begin{table*}[t]
  \caption{\textbf{Post hoc, not preregistered.} \textbf{16 of the 188 paired comparisons exclude zero under the bootstrap but not under the t interval.} None changes the other way. $\ast$:~quoted in the main text of the draft before the post hoc analyses. The main text now gives the t interval for these claims or no longer makes them. Arms as in \cref{tab:s-arms}.}
  \label{tab:s-tchange}
  \centering
  \scriptsize
  \setlength{\tabcolsep}{4pt}
  \begin{tabular}{@{}lllcrllrr@{}}
    \toprule
    Block & Data set & Comparison & Metric & Mean & Bootstrap 95\% & t 95\% & Sign & $p$ \\
    \midrule
    Hand, 200--204 & CelebA & \texttt{c2cls\_ll}~$B{=}256$ $-$ \texttt{ref\_prompts\_ll}\smash{$^\ast$} & WGA & $-$2.8 & [$-$4.8, $-$0.3] & [$-$6.4, $+$0.7] & 1/5 & 0.375 \\
    v2, 300--304 & Waterbirds & \texttt{c2cls\_ll}~$B{=}256$ $-$ \texttt{erm}\smash{$^\ast$} & WGA & $-$3.6 & [$-$6.3, $-$0.8] & [$-$8.0, $+$0.8] & 1/5 & 0.375 \\
    v2, 300--304 & Waterbirds & \texttt{c2cls\_ll}~$B{=}256$ $-$ \texttt{hand\_c2cls\_ll} & mean & $-$0.7 & [$-$1.1, $-$0.3] & [$-$1.4, $+$0.0] & 0/5 & 0.062 \\
    v2, 300--304 & Waterbirds & \texttt{c2cls\_ll}~$B{=}64$ $-$ \texttt{c2cls\_ll}~$B{=}256$ & WGA & $+$3.6 & [$+$0.8, $+$6.3] & [$-$0.8, $+$8.0] & 4/5 & 0.375 \\
    v2, 300--304 & CelebA & \texttt{c2cls\_ll}~$B{=}256$ $-$ \texttt{erm} & WGA & $+$6.2 & [$+$0.9, $+$14.0] & [$-$4.6, $+$17.0] & 4/4 & 0.125 \\
    v2, 300--304 & CelebA & \texttt{c2cls\_ll}~$B{=}64$ $-$ \texttt{c2cls\_ll}~$B{=}256$ & WGA & $-$6.2 & [$-$14.0, $-$0.9] & [$-$17.0, $+$4.6] & 0/4 & 0.125 \\
    v2, 300--304 & MetaShift & \texttt{c2cls\_ll}~$B{=}256$ $-$ \texttt{orig\_ll} & ID & $-$1.3 & [$-$2.5, $-$0.2] & [$-$3.2, $+$0.6] & 1/5 & 0.375 \\
    v3, 400--404 & Waterbirds & \texttt{hand\_c2cls\_ll} $-$ \texttt{val\_ll} & WGA & $-$1.7 & [$-$2.7, $-$0.6] & [$-$3.4, $+$0.1] & 1/5 & 0.375 \\
    v3, 400--404 & CelebA & \texttt{c2cls\_ll}~$B{=}512$ $-$ \texttt{aug\_agree\_ll}\smash{$^\ast$} & WGA & $+$3.0 & [$+$0.9, $+$5.0] & [$-$0.5, $+$6.5] & 4/5 & 0.375 \\
    v3, 400--404 & CelebA & \texttt{c2flip\_ll} $-$ \texttt{orig\_ll} & mean & $-$0.3 & [$-$0.5, $-$0.1] & [$-$0.7, $+$0.0] & 0/5 & 0.062 \\
    v3, 400--404 & MetaShift & \texttt{c2cls\_ll}~$B{=}512$ $-$ \texttt{auto2\_c2cls\_ll} & mean & $-$1.9 & [$-$3.6, $-$0.1] & [$-$4.5, $+$0.7] & 1/5 & 0.375 \\
    v3, 400--404 & MetaShift & \texttt{c2cls\_ll}~$B{=}512$ $-$ \texttt{afr\_val\_ll} & WGA & $+$3.8 & [$+$0.1, $+$7.1] & [$-$1.8, $+$9.3] & 4/5 & 0.375 \\
    v3, 400--404 & MetaShift & \texttt{c2cls\_ll}~$B{=}512$ $-$ \texttt{net\_all\_ll} & WGA & $+$3.0 & [$+$0.3, $+$5.6] & [$-$1.5, $+$7.4] & 3/5 & 1.000 \\
    v3, 400--404 & MetaShift & \texttt{c2cls\_ll}~$B{=}512$ $-$ \texttt{erm} & ID & $-$2.1 & [$-$3.8, $-$0.3] & [$-$4.8, $+$0.5] & 1/5 & 0.375 \\
    v3, 400--404 & MetaShift & \texttt{c2cls\_ll}~$B{=}512$ $-$ \texttt{orig\_ll}\smash{$^\ast$} & WGA & $-$4.1 & [$-$8.0, $-$0.6] & [$-$10.0, $+$1.8] & 1/5 & 0.375 \\
    Ablations, 100--104 & Waterbirds & \texttt{abl\_rule\_sens} $-$ \texttt{erm} & WGA & $+$3.2 & [$+$0.6, $+$5.7] & [$-$1.0, $+$7.3] & 4/5 & 0.375 \\
    \bottomrule
  \end{tabular}
\end{table*}

\begin{table*}[p]
  \caption{\textbf{Post hoc, not preregistered.} \textbf{Every paired comparison of the preregistered runs and the ablations, with the bootstrap interval, the t interval and the sign test.} Differences in percentage points, first arm minus second. Per-seed differences in seeds in increasing order. Bootstrap: 95\% percentile interval, as in every other table. t: paired Student t 95\% interval. Sign: positive seeds out of seeds without a tie, with the exact two-sided $p$. \dag:~the two intervals disagree on whether zero is excluded. Kind: primary question, preregistered decision rules R2 to R4, secondary comparison, ablation on val, a comparison asked for by the internal review, or post hoc. Metric: \wga, mean accuracy (mean) or ID accuracy (ID). Arms as in \cref{tab:s-arms}.}
  \label{tab:s-tall}
  \centering
  \scriptsize
  \setlength{\tabcolsep}{2.4pt}
  \begin{tabular}{@{}lcllrllrr@{}}
    \toprule
    Comparison & Metric & Kind & Per-seed differences & Mean & Bootstrap 95\% & t 95\% & Sign & $p$ \\
    \midrule
    \multicolumn{9}{@{}l}{\textit{Hand-written lists, test, tag \texttt{prereg-c2cw}, seeds 200--204, Waterbirds}} \\
    \texttt{c2cls\_ll}~$B{=}256$ $-$ \texttt{erm} & WGA & primary & $+$11.4, $+$7.2, $+$6.9, $+$8.9, $+$15.9 & $+$10.0 & [$+$7.4, $+$13.2] & [$+$5.4, $+$14.7] & 5/5 & 0.062 \\
    \texttt{c2cls\_ll}~$B{=}256$ $-$ \texttt{ref\_prompts\_ll} & WGA & R2 & $-$6.4, $-$2.2, $-$5.3, $-$2.6, $-$4.0 & $-$4.1 & [$-$5.5, $-$2.7] & [$-$6.3, $-$1.9] & 0/5 & 0.062 \\
    \texttt{c2cls\_ll}~$B{=}256$ $-$ \texttt{aug\_alia\_ll} & WGA & R3 & $+$17.1, $+$17.3, $+$16.8, $+$19.5, $+$22.4 & $+$18.6 & [$+$17.0, $+$20.7] & [$+$15.7, $+$21.6] & 5/5 & 0.062 \\
    \texttt{c2cls\_ll}~$B{=}256$ $-$ \texttt{aug\_agree\_ll} & WGA & R3 & $+$10.3, $+$5.8, $+$4.8, $+$6.7, $+$10.1 & $+$7.5 & [$+$5.6, $+$9.5] & [$+$4.4, $+$10.7] & 5/5 & 0.062 \\
    \texttt{c2cls\_ll}~$B{=}256$ $-$ \texttt{ref\_exact\_ll} & ID & R4 & $+$0.5, $+$0.9, $+$0.6, $+$0.8, $+$1.0 & $+$0.8 & [$+$0.6, $+$0.9] & [$+$0.5, $+$1.0] & 5/5 & 0.062 \\
    \texttt{c2cls\_ll}~$B{=}256$ $-$ \texttt{net\_all\_ll} & WGA & second. & $+$33.2, $+$30.2, $+$23.2, $+$22.0, $+$25.4 & $+$26.8 & [$+$23.1, $+$30.6] & [$+$20.9, $+$32.7] & 5/5 & 0.062 \\
    \texttt{c2cls\_ll}~$B{=}256$ $-$ \texttt{aug\_all\_ll} & WGA & second. & $+$18.2, $+$17.6, $+$12.9, $+$12.9, $+$16.4 & $+$15.6 & [$+$13.6, $+$17.6] & [$+$12.5, $+$18.8] & 5/5 & 0.062 \\
    \texttt{ref\_prompts\_ll} $-$ \texttt{erm} & WGA & second. & $+$17.8, $+$9.3, $+$12.1, $+$11.5, $+$19.9 & $+$14.1 & [$+$10.8, $+$17.8] & [$+$8.6, $+$19.7] & 5/5 & 0.062 \\
    \texttt{c2cls\_ll}~$B{=}256$ $-$ \texttt{erm} & ID & second. & $-$1.1, $-$0.6, $-$1.1, $-$0.8, $-$0.9 & $-$0.9 & [$-$1.1, $-$0.7] & [$-$1.2, $-$0.6] & 0/5 & 0.062 \\
    \texttt{c2cls\_ll}~$B{=}64$ $-$ \texttt{c2cls\_ll}~$B{=}256$ & WGA & second. & $-$11.4, $-$7.2, $-$6.9, $-$8.9, $-$15.9 & $-$10.0 & [$-$13.2, $-$7.4] & [$-$14.7, $-$5.4] & 0/5 & 0.062 \\
    \texttt{c2cls\_ll}~$B{=}128$ $-$ \texttt{c2cls\_ll}~$B{=}256$ & WGA & second. & $+$0.0, $+$0.0, $+$0.0, $-$8.9, $+$0.0 & $-$1.8 & [$-$5.3, $+$0.0] & [$-$6.7, $+$3.2] & 0/1 & 1.000 \\
    \midrule
    \multicolumn{9}{@{}l}{\textit{Hand-written lists, test, tag \texttt{prereg-c2cw}, seeds 200--204, CelebA}} \\
    \texttt{c2cls\_ll}~$B{=}256$ $-$ \texttt{orig\_ll} & WGA & primary & $+$43.3, $+$35.0, $+$31.7, $+$28.9, $+$38.3 & $+$35.4 & [$+$31.2, $+$40.0] & [$+$28.4, $+$42.5] & 5/5 & 0.062 \\
    \texttt{c2cls\_ll}~$B{=}256$ $-$ \texttt{ref\_prompts\_ll} & WGA & R2 & $+$1.9, $-$2.2, $-$4.1, $-$5.1, $-$4.8 & $-$2.8 & [$-$4.8, $-$0.3] & [$-$6.4, $+$0.7]\smash{\textsuperscript{\dag}} & 1/5 & 0.375 \\
    \texttt{c2cls\_ll}~$B{=}256$ $-$ \texttt{aug\_alia\_ll} & WGA & R3 & $+$40.6, $+$38.3, $+$38.3, $+$30.6, $+$42.2 & $+$38.0 & [$+$34.1, $+$41.1] & [$+$32.4, $+$43.6] & 5/5 & 0.062 \\
    \texttt{c2cls\_ll}~$B{=}256$ $-$ \texttt{aug\_agree\_ll} & WGA & R3 & $+$24.4, $+$30.6, $+$17.2, $+$11.7, $+$35.0 & $+$23.8 & [$+$16.4, $+$31.1] & [$+$12.0, $+$35.6] & 5/5 & 0.062 \\
    \texttt{c2cls\_ll}~$B{=}256$ $-$ \texttt{ref\_prompts\_ll} & ID & R4 & $+$2.7, $-$0.1, $+$2.6, $+$1.7, $-$1.7 & $+$1.0 & [$-$0.5, $+$2.5] & [$-$1.3, $+$3.4] & 3/5 & 1.000 \\
    \texttt{c2cls\_ll}~$B{=}256$ $-$ \texttt{erm} & WGA & second. & $+$36.7, $+$34.5, $+$32.8, $+$20.6, $+$39.4 & $+$32.8 & [$+$26.6, $+$37.6] & [$+$23.7, $+$41.8] & 5/5 & 0.062 \\
    \texttt{c2cls\_ll}~$B{=}256$ $-$ \texttt{net\_all\_ll} & WGA & second. & $+$46.1, $+$48.3, $+$39.4, $+$41.7, $+$32.8 & $+$41.7 & [$+$36.8, $+$46.1] & [$+$34.1, $+$49.2] & 5/5 & 0.062 \\
    \texttt{c2cls\_ll}~$B{=}256$ $-$ \texttt{aug\_all\_ll} & WGA & second. & $+$36.7, $+$35.6, $+$28.9, $+$16.7, $+$25.0 & $+$28.6 & [$+$22.1, $+$34.7] & [$+$18.4, $+$38.7] & 5/5 & 0.062 \\
    \texttt{ref\_prompts\_ll} $-$ \texttt{orig\_ll} & WGA & second. & $+$41.4, $+$37.2, $+$35.8, $+$34.0, $+$43.1 & $+$38.3 & [$+$35.3, $+$41.3] & [$+$33.5, $+$43.1] & 5/5 & 0.062 \\
    \texttt{c2cls\_ll}~$B{=}256$ $-$ \texttt{erm} & ID & second. & $-$4.7, $-$6.6, $-$4.4, $-$4.7, $-$7.2 & $-$5.5 & [$-$6.6, $-$4.6] & [$-$7.1, $-$3.9] & 0/5 & 0.062 \\
    \texttt{c2cls\_ll}~$B{=}64$ $-$ \texttt{c2cls\_ll}~$B{=}256$ & WGA & second. & $+$0.0, $+$0.0, $+$0.0, $-$20.6, $-$39.4 & $-$12.0 & [$-$27.8, $+$0.0] & [$-$34.0, $+$10.0] & 0/2 & 0.500 \\
    \texttt{c2cls\_ll}~$B{=}128$ $-$ \texttt{c2cls\_ll}~$B{=}256$ & WGA & second. & $+$0.0, $+$0.0, $+$0.0, $+$0.0, $+$0.0 & $+$0.0 & [$+$0.0, $+$0.0] & [$+$0.0, $+$0.0] & 0/0 & 1.000 \\
    \midrule
    \multicolumn{9}{@{}l}{\textit{Automatic list v2, test, tag \texttt{prereg-auto}, seeds 300--304, Waterbirds}} \\
    \texttt{c2cls\_ll}~$B{=}256$ $-$ \texttt{erm} & WGA & primary & $+$0.9, $-$0.8, $-$4.8, $-$5.9, $-$7.5 & $-$3.6 & [$-$6.3, $-$0.8] & [$-$8.0, $+$0.8]\smash{\textsuperscript{\dag}} & 1/5 & 0.375 \\
    \texttt{c2cls\_ll}~$B{=}256$ $-$ \texttt{ref\_prompts\_ll} & WGA & R2 & $-$10.4, $-$8.6, $-$14.8, $-$14.8, $-$14.3 & $-$12.6 & [$-$14.7, $-$10.2] & [$-$16.2, $-$9.0] & 0/5 & 0.062 \\
    \texttt{c2cls\_ll}~$B{=}256$ $-$ \texttt{aug\_alia\_ll} & WGA & R3 & $+$13.6, $+$25.7, $+$16.2, $+$2.6, $+$8.1 & $+$13.2 & [$+$7.0, $+$20.3] & [$+$2.4, $+$24.0] & 5/5 & 0.062 \\
    \texttt{c2cls\_ll}~$B{=}256$ $-$ \texttt{aug\_agree\_ll} & WGA & R3 & $-$0.2, $-$2.5, $-$4.2, $-$6.2, $-$5.1 & $-$3.6 & [$-$5.4, $-$1.6] & [$-$6.6, $-$0.7] & 0/5 & 0.062 \\
    \texttt{c2cls\_ll}~$B{=}256$ $-$ \texttt{ref\_exact\_ll} & ID & R4 & $+$0.9, $+$0.8, $+$0.9, $+$0.5, $+$1.0 & $+$0.8 & [$+$0.6, $+$0.9] & [$+$0.5, $+$1.1] & 5/5 & 0.062 \\
    \texttt{c2cls\_ll}~$B{=}256$ $-$ \texttt{hand\_c2cls\_ll} & WGA & second. & $-$10.1, $-$5.5, $-$14.0, $-$10.0, $-$10.3 & $-$10.0 & [$-$12.5, $-$7.3] & [$-$13.7, $-$6.2] & 0/5 & 0.062 \\
    \texttt{c2cls\_ll}~$B{=}256$ $-$ \texttt{hand\_c2cls\_ll} & mean & second. & $-$1.5, $-$0.2, $-$0.9, $-$0.7, $-$0.2 & $-$0.7 & [$-$1.1, $-$0.3] & [$-$1.4, $+$0.0]\smash{\textsuperscript{\dag}} & 0/5 & 0.062 \\
    \texttt{c2cls\_ll}~$B{=}256$ $-$ \texttt{aug\_err\_ll} & WGA & second. & $+$36.1, $+$70.8, $+$29.6, $+$19.6, $+$48.8 & $+$41.0 & [$+$26.9, $+$56.9] & [$+$16.5, $+$65.5] & 5/5 & 0.062 \\
    \texttt{c2cls\_ll}~$B{=}256$ $-$ \texttt{afr\_val\_ll} & WGA & second. & $-$7.8, $-$9.0, $-$9.7, $-$12.1, $-$13.1 & $-$10.3 & [$-$12.1, $-$8.7] & [$-$13.1, $-$7.6] & 0/5 & 0.062 \\
    \texttt{c2cls\_ll}~$B{=}256$ $-$ \texttt{val\_ll} & WGA & second. & $-$7.8, $-$9.0, $-$9.7, $-$12.1, $-$13.2 & $-$10.4 & [$-$12.2, $-$8.7] & [$-$13.2, $-$7.6] & 0/5 & 0.062 \\
    \texttt{c2cls\_ll}~$B{=}256$ $-$ \texttt{net\_all\_ll} & WGA & second. & $+$14.3, $+$20.4, $+$16.7, $+$12.0, $+$13.1 & $+$15.3 & [$+$12.9, $+$18.2] & [$+$11.1, $+$19.4] & 5/5 & 0.062 \\
    \texttt{c2cls\_ll}~$B{=}256$ $-$ \texttt{aug\_all\_ll} & WGA & second. & $+$15.4, $+$14.3, $+$12.0, $+$7.5, $+$13.7 & $+$12.6 & [$+$10.0, $+$14.6] & [$+$8.7, $+$16.5] & 5/5 & 0.062 \\
    \texttt{ref\_prompts\_ll} $-$ \texttt{erm} & WGA & second. & $+$11.4, $+$7.8, $+$10.0, $+$8.9, $+$6.9 & $+$9.0 & [$+$7.6, $+$10.4] & [$+$6.8, $+$11.2] & 5/5 & 0.062 \\
    \texttt{c2cls\_ll}~$B{=}256$ $-$ \texttt{erm} & ID & second. & $-$0.6, $-$0.7, $-$1.2, $-$0.8, $-$0.3 & $-$0.8 & [$-$1.0, $-$0.5] & [$-$1.2, $-$0.3] & 0/5 & 0.062 \\
    \texttt{c2cls\_ll}~$B{=}64$ $-$ \texttt{c2cls\_ll}~$B{=}256$ & WGA & second. & $-$0.9, $+$0.8, $+$4.8, $+$5.9, $+$7.5 & $+$3.6 & [$+$0.8, $+$6.3] & [$-$0.8, $+$8.0]\smash{\textsuperscript{\dag}} & 4/5 & 0.375 \\
    \texttt{c2cls\_ll}~$B{=}128$ $-$ \texttt{c2cls\_ll}~$B{=}256$ & WGA & second. & $+$0.0, $+$0.0, $+$0.0, $+$0.0, $+$0.0 & $+$0.0 & [$+$0.0, $+$0.0] & [$+$0.0, $+$0.0] & 0/0 & 1.000 \\
    \texttt{hand\_c2cls\_ll} $-$ \texttt{erm} & WGA & review & $+$11.1, $+$4.7, $+$9.2, $+$4.0, $+$2.8 & $+$6.4 & [$+$3.7, $+$9.3] & [$+$1.9, $+$10.8] & 5/5 & 0.062 \\
    \texttt{hand\_c2cls\_ll} $-$ \texttt{val\_ll} & WGA & review & $+$2.3, $-$3.6, $+$4.4, $-$2.2, $-$3.0 & $-$0.4 & [$-$3.1, $+$2.5] & [$-$4.8, $+$4.0] & 2/5 & 1.000 \\
    \texttt{hand\_c2cls\_ll} $-$ \texttt{afr\_val\_ll} & WGA & review & $+$2.3, $-$3.6, $+$4.4, $-$2.2, $-$2.8 & $-$0.4 & [$-$3.0, $+$2.5] & [$-$4.7, $+$4.0] & 2/5 & 1.000 \\
    \bottomrule
  \end{tabular}
\end{table*}

\begin{table*}[p]
  \caption{\textbf{Post hoc, not preregistered.} \textbf{Every paired comparison (part 2 of 4).} Columns as in \cref{tab:s-tall}.}
  \label{tab:s-tall-2}
  \centering
  \scriptsize
  \setlength{\tabcolsep}{2.4pt}
  \begin{tabular}{@{}lcllrllrr@{}}
    \toprule
    Comparison & Metric & Kind & Per-seed differences & Mean & Bootstrap 95\% & t 95\% & Sign & $p$ \\
    \midrule
    \multicolumn{9}{@{}l}{\textit{Automatic list v2, test, tag \texttt{prereg-auto}, seeds 300--304, CelebA}} \\
    \texttt{c2cls\_ll}~$B{=}256$ $-$ \texttt{orig\_ll} & WGA & primary & $-$4.4, $-$4.4, $+$11.1, $+$0.6, $-$1.1 & $+$0.3 & [$-$3.8, $+$5.9] & [$-$7.6, $+$8.3] & 2/5 & 1.000 \\
    \texttt{c2cls\_ll}~$B{=}256$ $-$ \texttt{ref\_prompts\_ll} & WGA & R2 & $-$40.0, $-$40.1, $-$25.2, $-$39.1, $-$42.9 & $-$37.5 & [$-$41.6, $-$31.2] & [$-$46.2, $-$28.8] & 0/5 & 0.062 \\
    \texttt{c2cls\_ll}~$B{=}256$ $-$ \texttt{aug\_alia\_ll} & WGA & R3 & $-$2.2, $+$5.6, $+$15.6, $+$5.0, $+$0.6 & $+$4.9 & [$-$0.1, $+$10.4] & [$-$3.5, $+$13.3] & 4/5 & 0.375 \\
    \texttt{c2cls\_ll}~$B{=}256$ $-$ \texttt{aug\_agree\_ll} & WGA & R3 & $-$7.8, $-$0.6, $+$7.2, $-$8.9, $-$9.4 & $-$3.9 & [$-$8.9, $+$2.4] & [$-$12.8, $+$5.0] & 1/5 & 0.375 \\
    \texttt{c2cls\_ll}~$B{=}256$ $-$ \texttt{ref\_prompts\_ll} & ID & R4 & $+$3.7, $+$5.7, $+$4.9, $+$6.7, $+$2.9 & $+$4.8 & [$+$3.6, $+$5.9] & [$+$2.9, $+$6.7] & 5/5 & 0.062 \\
    \texttt{c2cls\_ll}~$B{=}256$ $-$ \texttt{erm} & WGA & second. & $+$1.1, $+$6.7, $+$21.1, $+$0.0, $+$2.2 & $+$6.2 & [$+$0.9, $+$14.0] & [$-$4.6, $+$17.0]\smash{\textsuperscript{\dag}} & 4/4 & 0.125 \\
    \texttt{c2cls\_ll}~$B{=}256$ $-$ \texttt{hand\_c2cls\_ll} & WGA & second. & $-$40.6, $-$24.4, $-$25.6, $-$30.6, $-$39.4 & $-$32.1 & [$-$38.1, $-$26.1] & [$-$41.5, $-$22.7] & 0/5 & 0.062 \\
    \texttt{c2cls\_ll}~$B{=}256$ $-$ \texttt{hand\_c2cls\_ll} & mean & second. & $+$3.3, $+$1.7, $+$4.8, $+$5.6, $+$2.1 & $+$3.5 & [$+$2.3, $+$4.8] & [$+$1.5, $+$5.6] & 5/5 & 0.062 \\
    \texttt{c2cls\_ll}~$B{=}256$ $-$ \texttt{aug\_err\_ll} & WGA & second. & $+$30.7, $+$29.5, $+$44.4, $+$33.6, $+$27.7 & $+$33.2 & [$+$29.0, $+$38.9] & [$+$24.9, $+$41.4] & 5/5 & 0.062 \\
    \texttt{c2cls\_ll}~$B{=}256$ $-$ \texttt{afr\_val\_ll} & WGA & second. & $-$0.6, $-$3.3, $+$8.3, $-$2.2, $-$8.3 & $-$1.2 & [$-$5.6, $+$4.1] & [$-$8.8, $+$6.3] & 1/5 & 0.375 \\
    \texttt{c2cls\_ll}~$B{=}256$ $-$ \texttt{val\_ll} & WGA & second. & $-$0.6, $-$3.3, $+$8.3, $-$2.2, $-$8.3 & $-$1.2 & [$-$5.6, $+$4.1] & [$-$8.8, $+$6.3] & 1/5 & 0.375 \\
    \texttt{c2cls\_ll}~$B{=}256$ $-$ \texttt{net\_all\_ll} & WGA & second. & $-$5.6, $-$3.9, $+$15.0, $-$3.3, $+$1.7 & $+$0.8 & [$-$4.4, $+$8.2] & [$-$9.6, $+$11.2] & 2/5 & 1.000 \\
    \texttt{c2cls\_ll}~$B{=}256$ $-$ \texttt{aug\_all\_ll} & WGA & second. & $-$8.9, $-$2.8, $+$11.1, $+$0.6, $-$6.7 & $-$1.3 & [$-$6.8, $+$5.4] & [$-$11.1, $+$8.4] & 2/5 & 1.000 \\
    \texttt{ref\_prompts\_ll} $-$ \texttt{orig\_ll} & WGA & second. & $+$35.6, $+$35.7, $+$36.3, $+$39.7, $+$41.8 & $+$37.8 & [$+$35.8, $+$40.1] & [$+$34.4, $+$41.3] & 5/5 & 0.062 \\
    \texttt{c2cls\_ll}~$B{=}256$ $-$ \texttt{erm} & ID & second. & $-$3.7, $-$3.3, $-$2.3, $+$0.0, $-$3.6 & $-$2.6 & [$-$3.6, $-$1.2] & [$-$4.5, $-$0.7] & 1/5 & 0.375 \\
    \texttt{c2cls\_ll}~$B{=}64$ $-$ \texttt{c2cls\_ll}~$B{=}256$ & WGA & second. & $-$1.1, $-$6.7, $-$21.1, $+$0.0, $-$2.2 & $-$6.2 & [$-$14.0, $-$0.9] & [$-$17.0, $+$4.6]\smash{\textsuperscript{\dag}} & 0/4 & 0.125 \\
    \texttt{c2cls\_ll}~$B{=}128$ $-$ \texttt{c2cls\_ll}~$B{=}256$ & WGA & second. & $-$1.1, $-$6.7, $+$0.0, $+$0.0, $+$0.0 & $-$1.6 & [$-$4.2, $+$0.0] & [$-$5.2, $+$2.0] & 0/2 & 0.500 \\
    \texttt{hand\_c2cls\_ll} $-$ \texttt{orig\_ll} & WGA & review & $+$36.1, $+$20.0, $+$36.7, $+$31.1, $+$38.3 & $+$32.4 & [$+$25.9, $+$37.2] & [$+$23.2, $+$41.7] & 5/5 & 0.062 \\
    \texttt{hand\_c2cls\_ll} $-$ \texttt{erm} & WGA & review & $+$41.7, $+$31.1, $+$46.7, $+$30.6, $+$41.7 & $+$38.3 & [$+$33.0, $+$43.7] & [$+$29.5, $+$47.2] & 5/5 & 0.062 \\
    \texttt{hand\_c2cls\_ll} $-$ \texttt{val\_ll} & WGA & review & $+$40.0, $+$21.1, $+$33.9, $+$28.3, $+$31.1 & $+$30.9 & [$+$25.4, $+$36.4] & [$+$22.2, $+$39.5] & 5/5 & 0.062 \\
    \texttt{hand\_c2cls\_ll} $-$ \texttt{afr\_val\_ll} & WGA & review & $+$40.0, $+$21.1, $+$33.9, $+$28.3, $+$31.1 & $+$30.9 & [$+$25.4, $+$36.4] & [$+$22.2, $+$39.5] & 5/5 & 0.062 \\
    \midrule
    \multicolumn{9}{@{}l}{\textit{Automatic list v2, test, tag \texttt{prereg-auto-ms}, seeds 300--304, MetaShift}} \\
    \texttt{c2cls\_ll}~$B{=}256$ $-$ \texttt{erm} & WGA & primary & $+$0.0, $+$0.0, $+$0.0, $+$0.0, $+$0.0 & $+$0.0 & [$+$0.0, $+$0.0] & [$-$0.0, $+$0.0] & 1/1 & 1.000 \\
    \texttt{c2cls\_ll}~$B{=}256$ $-$ \texttt{aug\_alia\_ll} & WGA & R3 & $-$9.2, $+$4.6, $+$0.0, $+$0.5, $+$4.6 & $+$0.1 & [$-$4.6, $+$3.8] & [$-$6.9, $+$7.1] & 3/4 & 0.625 \\
    \texttt{c2cls\_ll}~$B{=}256$ $-$ \texttt{aug\_agree\_ll} & WGA & R3 & $-$10.8, $-$0.5, $-$5.2, $+$3.1, $-$0.1 & $-$2.7 & [$-$7.5, $+$1.1] & [$-$9.4, $+$4.0] & 1/5 & 0.375 \\
    \texttt{c2cls\_ll}~$B{=}256$ $-$ \texttt{orig\_ll} & ID & R4 & $-$1.8, $-$3.5, $+$0.3, $-$1.5, $-$0.1 & $-$1.3 & [$-$2.5, $-$0.2] & [$-$3.2, $+$0.6]\smash{\textsuperscript{\dag}} & 1/5 & 0.375 \\
    \texttt{c2cls\_ll}~$B{=}256$ $-$ \texttt{aug\_err\_ll} & WGA & second. & $+$37.0, $+$56.6, $+$52.3, $+$64.7, $+$61.5 & $+$54.4 & [$+$44.9, $+$61.8] & [$+$41.0, $+$67.8] & 5/5 & 0.062 \\
    \texttt{c2cls\_ll}~$B{=}256$ $-$ \texttt{afr\_val\_ll} & WGA & second. & $+$3.1, $-$3.1, $+$6.2, $+$1.6, $+$6.2 & $+$2.8 & [$-$0.3, $+$5.5] & [$-$2.0, $+$7.5] & 4/5 & 0.375 \\
    \texttt{c2cls\_ll}~$B{=}256$ $-$ \texttt{val\_ll} & WGA & second. & $+$1.5, $-$1.5, $+$6.2, $+$1.6, $+$1.5 & $+$1.9 & [$-$0.3, $+$4.3] & [$-$1.6, $+$5.3] & 4/5 & 0.375 \\
    \texttt{c2cls\_ll}~$B{=}256$ $-$ \texttt{net\_all\_ll} & WGA & second. & $+$0.0, $+$4.2, $+$4.6, $+$6.3, $+$8.3 & $+$4.7 & [$+$2.1, $+$6.8] & [$+$0.9, $+$8.5] & 4/4 & 0.125 \\
    \texttt{c2cls\_ll}~$B{=}256$ $-$ \texttt{aug\_all\_ll} & WGA & second. & $-$1.5, $-$1.5, $+$3.1, $+$3.7, $+$1.5 & $+$1.0 & [$-$0.9, $+$3.0] & [$-$2.0, $+$4.1] & 3/5 & 1.000 \\
    \texttt{c2cls\_ll}~$B{=}256$ $-$ \texttt{erm} & ID & second. & $+$0.0, $-$3.0, $+$0.0, $+$0.0, $+$0.0 & $-$0.6 & [$-$1.8, $+$0.0] & [$-$2.3, $+$1.1] & 0/1 & 1.000 \\
    \texttt{c2cls\_ll}~$B{=}64$ $-$ \texttt{c2cls\_ll}~$B{=}256$ & WGA & second. & $+$0.0, $-$0.0, $+$0.0, $+$0.0, $+$0.0 & $-$0.0 & [$-$0.0, $+$0.0] & [$-$0.0, $+$0.0] & 0/1 & 1.000 \\
    \texttt{c2cls\_ll}~$B{=}128$ $-$ \texttt{c2cls\_ll}~$B{=}256$ & WGA & second. & $+$0.0, $+$0.0, $+$0.0, $+$0.0, $+$0.0 & $+$0.0 & [$+$0.0, $+$0.0] & [$+$0.0, $+$0.0] & 0/0 & 1.000 \\
    \texttt{c2cls\_ll}~$B{=}256$ $-$ \texttt{orig\_ll} & WGA & post hoc & $-$9.2, $-$4.6, $-$4.6, $-$2.6, $-$3.1 & $-$4.8 & [$-$7.1, $-$3.1] & [$-$8.1, $-$1.6] & 0/5 & 0.062 \\
    \bottomrule
  \end{tabular}
\end{table*}

\begin{table*}[p]
  \caption{\textbf{Post hoc, not preregistered.} \textbf{Every paired comparison (part 3 of 4).} Columns as in \cref{tab:s-tall}.}
  \label{tab:s-tall-3}
  \centering
  \scriptsize
  \setlength{\tabcolsep}{2.4pt}
  \begin{tabular}{@{}lcllrllrr@{}}
    \toprule
    Comparison & Metric & Kind & Per-seed differences & Mean & Bootstrap 95\% & t 95\% & Sign & $p$ \\
    \midrule
    \multicolumn{9}{@{}l}{\textit{Automatic list v3, test, tag \texttt{prereg-auto3}, seeds 400--404, Waterbirds}} \\
    \texttt{c2cls\_ll}~$B{=}512$ $-$ \texttt{erm} & WGA & primary & $-$2.0, $-$6.4, $-$2.6, $+$6.7, $-$4.2 & $-$1.7 & [$-$4.8, $+$2.8] & [$-$7.9, $+$4.5] & 1/5 & 0.375 \\
    \texttt{c2cls\_ll}~$B{=}512$ $-$ \texttt{ref\_prompts\_ll} & WGA & R2 & $-$14.2, $-$14.0, $-$11.1, $-$7.3, $-$13.4 & $-$12.0 & [$-$14.0, $-$9.4] & [$-$15.6, $-$8.4] & 0/5 & 0.062 \\
    \texttt{c2cls\_ll}~$B{=}512$ $-$ \texttt{aug\_alia\_ll} & WGA & R3 & $+$15.3, $+$12.0, $+$9.0, $+$20.1, $+$6.5 & $+$12.6 & [$+$8.6, $+$16.5] & [$+$6.0, $+$19.2] & 5/5 & 0.062 \\
    \texttt{c2cls\_ll}~$B{=}512$ $-$ \texttt{aug\_agree\_ll} & WGA & R3 & $-$3.0, $-$5.6, $-$2.0, $+$5.8, $-$7.8 & $-$2.5 & [$-$6.0, $+$1.7] & [$-$8.9, $+$3.9] & 1/5 & 0.375 \\
    \texttt{c2cls\_ll}~$B{=}512$ $-$ \texttt{ref\_exact\_ll} & ID & R4 & $+$0.4, $+$1.2, $+$0.9, $+$1.1, $+$1.0 & $+$0.9 & [$+$0.7, $+$1.1] & [$+$0.6, $+$1.3] & 5/5 & 0.062 \\
    \texttt{c2cls\_ll}~$B{=}512$ $-$ \texttt{auto2\_c2cls\_ll} & WGA & second. & $-$1.7, $+$1.7, $-$2.2, $+$9.2, $-$3.1 & $+$0.8 & [$-$2.5, $+$4.8] & [$-$5.5, $+$7.0] & 2/5 & 1.000 \\
    \texttt{c2cls\_ll}~$B{=}512$ $-$ \texttt{auto2\_c2cls\_ll} & mean & second. & $-$0.1, $-$0.6, $-$0.3, $+$0.5, $-$0.6 & $-$0.2 & [$-$0.5, $+$0.1] & [$-$0.8, $+$0.3] & 1/5 & 0.375 \\
    \texttt{c2cls\_ll}~$B{=}512$ $-$ \texttt{hand\_c2cls\_ll} & WGA & second. & $-$7.8, $-$11.2, $-$10.6, $-$4.7, $-$11.2 & $-$9.1 & [$-$11.1, $-$6.6] & [$-$12.6, $-$5.6] & 0/5 & 0.062 \\
    \texttt{c2cls\_ll}~$B{=}512$ $-$ \texttt{hand\_c2cls\_ll} & mean & second. & $+$0.1, $-$0.8, $-$0.5, $-$1.1, $-$0.7 & $-$0.6 & [$-$0.9, $-$0.2] & [$-$1.1, $-$0.0] & 1/5 & 0.375 \\
    \texttt{c2cls\_ll}~$B{=}512$ $-$ \texttt{aug\_err\_ll} & WGA & second. & $+$52.1, $+$58.3, $+$38.8, $+$48.2, $+$44.9 & $+$48.5 & [$+$42.7, $+$54.4] & [$+$39.3, $+$57.6] & 5/5 & 0.062 \\
    \texttt{c2cls\_ll}~$B{=}512$ $-$ \texttt{afr\_val\_ll} & WGA & second. & $-$10.9, $-$10.3, $-$10.3, $-$7.5, $-$12.3 & $-$10.2 & [$-$11.5, $-$8.7] & [$-$12.4, $-$8.1] & 0/5 & 0.062 \\
    \texttt{c2cls\_ll}~$B{=}512$ $-$ \texttt{val\_ll} & WGA & second. & $-$10.9, $-$12.8, $-$10.3, $-$7.5, $-$12.3 & $-$10.7 & [$-$12.2, $-$9.1] & [$-$13.3, $-$8.2] & 0/5 & 0.062 \\
    \texttt{c2cls\_ll}~$B{=}512$ $-$ \texttt{net\_all\_ll} & WGA & second. & $+$19.3, $+$16.7, $+$15.0, $+$22.1, $+$11.7 & $+$16.9 & [$+$13.9, $+$19.9] & [$+$12.0, $+$21.9] & 5/5 & 0.062 \\
    \texttt{c2cls\_ll}~$B{=}512$ $-$ \texttt{aug\_all\_ll} & WGA & second. & $+$14.6, $+$9.3, $+$13.2, $+$13.2, $+$11.7 & $+$12.4 & [$+$10.9, $+$13.8] & [$+$9.9, $+$14.9] & 5/5 & 0.062 \\
    \texttt{c2cls\_ll}~$B{=}512$ $-$ \texttt{flip\_all\_ll} & WGA & second. & $-$7.5, $-$8.7, $-$4.8, $-$1.4, $-$10.7 & $-$6.6 & [$-$9.3, $-$3.6] & [$-$11.1, $-$2.1] & 0/5 & 0.062 \\
    \texttt{c2cls\_ll}~$B{=}512$ $-$ \texttt{c2flip\_ll} & WGA & second. & $-$7.5, $-$8.7, $-$4.8, $-$1.4, $-$10.7 & $-$6.6 & [$-$9.3, $-$3.6] & [$-$11.1, $-$2.1] & 0/5 & 0.062 \\
    \texttt{c2flip\_ll} $-$ \texttt{flip\_all\_ll} & WGA & second. & $+$0.0, $+$0.0, $+$0.0, $+$0.0, $+$0.0 & $+$0.0 & [$+$0.0, $+$0.0] & [$+$0.0, $+$0.0] & 0/0 & 1.000 \\
    \texttt{c2flip\_ll} $-$ \texttt{erm} & WGA & second. & $+$5.5, $+$2.3, $+$2.2, $+$8.1, $+$6.6 & $+$4.9 & [$+$2.9, $+$7.0] & [$+$1.7, $+$8.2] & 5/5 & 0.062 \\
    \texttt{flip\_all\_ll} $-$ \texttt{erm} & WGA & second. & $+$5.5, $+$2.3, $+$2.2, $+$8.1, $+$6.6 & $+$4.9 & [$+$2.9, $+$7.0] & [$+$1.7, $+$8.2] & 5/5 & 0.062 \\
    \texttt{c2flip\_ll} $-$ \texttt{erm} & mean & second. & $+$2.8, $+$4.1, $+$3.1, $+$3.2, $+$4.6 & $+$3.6 & [$+$3.0, $+$4.1] & [$+$2.6, $+$4.5] & 5/5 & 0.062 \\
    \texttt{ref\_prompts\_ll} $-$ \texttt{erm} & WGA & second. & $+$12.1, $+$7.6, $+$8.4, $+$14.0, $+$9.2 & $+$10.3 & [$+$8.3, $+$12.5] & [$+$6.9, $+$13.6] & 5/5 & 0.062 \\
    \texttt{c2cls\_ll}~$B{=}512$ $-$ \texttt{erm} & ID & second. & $-$1.5, $-$0.5, $-$0.8, $-$0.5, $-$0.5 & $-$0.8 & [$-$1.1, $-$0.5] & [$-$1.3, $-$0.3] & 0/5 & 0.062 \\
    \texttt{c2cls\_ll}~$B{=}128$ $-$ \texttt{c2cls\_ll}~$B{=}512$ & WGA & second. & $+$2.0, $+$6.4, $+$2.6, $-$6.7, $+$4.2 & $+$1.7 & [$-$2.8, $+$4.8] & [$-$4.5, $+$7.9] & 4/5 & 0.375 \\
    \texttt{c2cls\_ll}~$B{=}256$ $-$ \texttt{c2cls\_ll}~$B{=}512$ & WGA & second. & $+$2.0, $+$0.0, $+$0.0, $+$0.0, $+$0.0 & $+$0.4 & [$+$0.0, $+$1.2] & [$-$0.7, $+$1.5] & 1/1 & 1.000 \\
    \texttt{c2cls\_ll}~$B{=}1024$ $-$ \texttt{c2cls\_ll}~$B{=}512$ & WGA & second. & $+$0.0, $+$0.0, $+$0.0, $+$0.0, $+$0.0 & $+$0.0 & [$+$0.0, $+$0.0] & [$+$0.0, $+$0.0] & 0/0 & 1.000 \\
    \texttt{hand\_c2cls\_ll} $-$ \texttt{erm} & WGA & review & $+$5.8, $+$4.8, $+$7.9, $+$11.4, $+$7.0 & $+$7.4 & [$+$5.6, $+$9.6] & [$+$4.3, $+$10.5] & 5/5 & 0.062 \\
    \texttt{hand\_c2cls\_ll} $-$ \texttt{val\_ll} & WGA & review & $-$3.1, $-$1.6, $+$0.3, $-$2.8, $-$1.1 & $-$1.7 & [$-$2.7, $-$0.6] & [$-$3.4, $+$0.1]\smash{\textsuperscript{\dag}} & 1/5 & 0.375 \\
    \texttt{hand\_c2cls\_ll} $-$ \texttt{afr\_val\_ll} & WGA & review & $-$3.1, $+$0.9, $+$0.3, $-$2.8, $-$1.1 & $-$1.2 & [$-$2.6, $+$0.3] & [$-$3.4, $+$1.1] & 2/5 & 1.000 \\
    \midrule
    \multicolumn{9}{@{}l}{\textit{Automatic list v3, test, tag \texttt{prereg-auto3}, seeds 400--404, CelebA}} \\
    \texttt{c2cls\_ll}~$B{=}512$ $-$ \texttt{orig\_ll} & WGA & primary & $+$13.9, $+$17.8, $+$11.7, $+$17.2, $+$9.4 & $+$14.0 & [$+$11.2, $+$16.8] & [$+$9.6, $+$18.4] & 5/5 & 0.062 \\
    \texttt{c2cls\_ll}~$B{=}512$ $-$ \texttt{ref\_prompts\_ll} & WGA & R2 & $-$18.3, $-$27.5, $-$25.1, $-$20.6, $-$26.7 & $-$23.6 & [$-$26.5, $-$20.5] & [$-$28.6, $-$18.7] & 0/5 & 0.062 \\
    \texttt{c2cls\_ll}~$B{=}512$ $-$ \texttt{aug\_alia\_ll} & WGA & R3 & $+$19.4, $+$27.8, $+$17.2, $+$21.7, $+$16.7 & $+$20.6 & [$+$17.4, $+$24.4] & [$+$15.0, $+$26.1] & 5/5 & 0.062 \\
    \texttt{c2cls\_ll}~$B{=}512$ $-$ \texttt{aug\_agree\_ll} & WGA & R3 & $+$5.0, $+$2.8, $+$2.2, $+$6.1, $-$1.1 & $+$3.0 & [$+$0.9, $+$5.0] & [$-$0.5, $+$6.5]\smash{\textsuperscript{\dag}} & 4/5 & 0.375 \\
    \texttt{c2cls\_ll}~$B{=}512$ $-$ \texttt{ref\_prompts\_ll} & ID & R4 & $+$5.9, $+$5.4, $+$4.0, $+$5.2, $+$5.3 & $+$5.2 & [$+$4.5, $+$5.6] & [$+$4.3, $+$6.0] & 5/5 & 0.062 \\
    \texttt{c2cls\_ll}~$B{=}512$ $-$ \texttt{erm} & WGA & second. & $+$16.7, $+$18.9, $+$6.7, $+$18.3, $+$6.7 & $+$13.4 & [$+$8.7, $+$18.2] & [$+$5.7, $+$21.2] & 5/5 & 0.062 \\
    \texttt{c2cls\_ll}~$B{=}512$ $-$ \texttt{auto2\_c2cls\_ll} & WGA & second. & $+$16.1, $+$13.3, $+$12.8, $+$18.9, $+$11.1 & $+$14.4 & [$+$12.2, $+$16.8] & [$+$10.6, $+$18.3] & 5/5 & 0.062 \\
    \texttt{c2cls\_ll}~$B{=}512$ $-$ \texttt{auto2\_c2cls\_ll} & mean & second. & $+$1.3, $+$1.5, $+$0.9, $+$1.2, $+$1.3 & $+$1.2 & [$+$1.0, $+$1.4] & [$+$1.0, $+$1.5] & 5/5 & 0.062 \\
    \texttt{c2cls\_ll}~$B{=}512$ $-$ \texttt{hand\_c2cls\_ll} & WGA & second. & $-$17.8, $-$21.1, $-$16.1, $-$22.9, $-$25.8 & $-$20.7 & [$-$23.7, $-$17.8] & [$-$25.6, $-$15.9] & 0/5 & 0.062 \\
    \texttt{c2cls\_ll}~$B{=}512$ $-$ \texttt{hand\_c2cls\_ll} & mean & second. & $+$3.8, $+$2.6, $+$2.3, $+$4.0, $+$5.3 & $+$3.6 & [$+$2.7, $+$4.5] & [$+$2.1, $+$5.1] & 5/5 & 0.062 \\
    \texttt{c2cls\_ll}~$B{=}512$ $-$ \texttt{aug\_err\_ll} & WGA & second. & $+$49.4, $+$33.5, $+$47.7, $+$42.2, $+$41.7 & $+$42.9 & [$+$38.1, $+$47.6] & [$+$35.1, $+$50.7] & 5/5 & 0.062 \\
    \texttt{c2cls\_ll}~$B{=}512$ $-$ \texttt{afr\_val\_ll} & WGA & second. & $+$16.1, $+$6.1, $+$16.1, $+$5.0, $+$5.0 & $+$9.7 & [$+$5.2, $+$14.1] & [$+$2.3, $+$17.0] & 5/5 & 0.062 \\
    \texttt{c2cls\_ll}~$B{=}512$ $-$ \texttt{val\_ll} & WGA & second. & $+$16.1, $+$6.1, $+$16.1, $+$5.0, $+$5.0 & $+$9.7 & [$+$5.2, $+$14.1] & [$+$2.3, $+$17.0] & 5/5 & 0.062 \\
    \texttt{c2cls\_ll}~$B{=}512$ $-$ \texttt{net\_all\_ll} & WGA & second. & $+$11.1, $+$7.2, $+$10.6, $+$10.6, $+$5.6 & $+$9.0 & [$+$7.0, $+$10.8] & [$+$5.9, $+$12.1] & 5/5 & 0.062 \\
    \texttt{c2cls\_ll}~$B{=}512$ $-$ \texttt{aug\_all\_ll} & WGA & second. & $+$7.2, $+$2.2, $+$6.1, $+$2.8, $+$2.8 & $+$4.2 & [$+$2.6, $+$6.1] & [$+$1.4, $+$7.0] & 5/5 & 0.062 \\
    \texttt{c2cls\_ll}~$B{=}512$ $-$ \texttt{flip\_all\_ll} & WGA & second. & $+$15.0, $+$11.7, $+$16.1, $+$13.3, $+$11.7 & $+$13.6 & [$+$12.0, $+$15.1] & [$+$11.1, $+$16.0] & 5/5 & 0.062 \\
    \texttt{c2cls\_ll}~$B{=}512$ $-$ \texttt{c2flip\_ll} & WGA & second. & $+$15.0, $+$11.7, $+$16.1, $+$13.3, $+$11.7 & $+$13.6 & [$+$12.0, $+$15.1] & [$+$11.1, $+$16.0] & 5/5 & 0.062 \\
    \texttt{c2flip\_ll} $-$ \texttt{flip\_all\_ll} & WGA & second. & $+$0.0, $+$0.0, $+$0.0, $+$0.0, $+$0.0 & $+$0.0 & [$+$0.0, $+$0.0] & [$+$0.0, $+$0.0] & 0/0 & 1.000 \\
    \texttt{c2flip\_ll} $-$ \texttt{orig\_ll} & WGA & second. & $-$1.1, $+$6.1, $-$4.4, $+$3.9, $-$2.2 & $+$0.4 & [$-$2.9, $+$4.0] & [$-$5.0, $+$5.9] & 2/5 & 1.000 \\
    \texttt{flip\_all\_ll} $-$ \texttt{orig\_ll} & WGA & second. & $-$1.1, $+$6.1, $-$4.4, $+$3.9, $-$2.2 & $+$0.4 & [$-$2.9, $+$4.0] & [$-$5.0, $+$5.9] & 2/5 & 1.000 \\
    \texttt{c2flip\_ll} $-$ \texttt{orig\_ll} & mean & second. & $-$0.1, $-$0.2, $-$0.5, $-$0.0, $-$0.7 & $-$0.3 & [$-$0.5, $-$0.1] & [$-$0.7, $+$0.0]\smash{\textsuperscript{\dag}} & 0/5 & 0.062 \\
    \texttt{ref\_prompts\_ll} $-$ \texttt{orig\_ll} & WGA & second. & $+$32.2, $+$45.2, $+$36.8, $+$37.8, $+$36.1 & $+$37.6 & [$+$34.1, $+$41.7] & [$+$31.7, $+$43.5] & 5/5 & 0.062 \\
    \texttt{c2cls\_ll}~$B{=}512$ $-$ \texttt{erm} & ID & second. & $-$2.1, $-$1.8, $-$2.2, $-$2.6, $-$2.2 & $-$2.2 & [$-$2.5, $-$2.0] & [$-$2.6, $-$1.8] & 0/5 & 0.062 \\
    \texttt{c2cls\_ll}~$B{=}128$ $-$ \texttt{c2cls\_ll}~$B{=}512$ & WGA & second. & $-$16.7, $-$18.9, $-$6.7, $-$18.3, $-$6.7 & $-$13.4 & [$-$18.2, $-$8.7] & [$-$21.2, $-$5.7] & 0/5 & 0.062 \\
    \texttt{c2cls\_ll}~$B{=}256$ $-$ \texttt{c2cls\_ll}~$B{=}512$ & WGA & second. & $+$0.0, $+$0.0, $+$0.0, $+$0.0, $+$0.0 & $+$0.0 & [$+$0.0, $+$0.0] & [$+$0.0, $+$0.0] & 0/0 & 1.000 \\
    \texttt{c2cls\_ll}~$B{=}1024$ $-$ \texttt{c2cls\_ll}~$B{=}512$ & WGA & second. & $+$0.0, $+$0.0, $+$0.0, $+$0.0, $+$0.0 & $+$0.0 & [$+$0.0, $+$0.0] & [$+$0.0, $+$0.0] & 0/0 & 1.000 \\
    \texttt{hand\_c2cls\_ll} $-$ \texttt{orig\_ll} & WGA & review & $+$31.7, $+$38.9, $+$27.8, $+$40.2, $+$35.2 & $+$34.7 & [$+$30.8, $+$38.7] & [$+$28.4, $+$41.1] & 5/5 & 0.062 \\
    \texttt{hand\_c2cls\_ll} $-$ \texttt{erm} & WGA & review & $+$34.4, $+$40.0, $+$22.8, $+$41.3, $+$32.4 & $+$34.2 & [$+$28.4, $+$39.4] & [$+$25.0, $+$43.3] & 5/5 & 0.062 \\
    \texttt{hand\_c2cls\_ll} $-$ \texttt{val\_ll} & WGA & review & $+$33.9, $+$27.2, $+$32.2, $+$27.9, $+$30.8 & $+$30.4 & [$+$28.2, $+$32.6] & [$+$26.9, $+$33.9] & 5/5 & 0.062 \\
    \texttt{hand\_c2cls\_ll} $-$ \texttt{afr\_val\_ll} & WGA & review & $+$33.9, $+$27.2, $+$32.2, $+$27.9, $+$30.8 & $+$30.4 & [$+$28.2, $+$32.6] & [$+$26.9, $+$33.9] & 5/5 & 0.062 \\
    \bottomrule
  \end{tabular}
\end{table*}

\begin{table*}[p]
  \caption{\textbf{Post hoc, not preregistered.} \textbf{Every paired comparison (part 4 of 4).} Columns as in \cref{tab:s-tall}.}
  \label{tab:s-tall-4}
  \centering
  \scriptsize
  \setlength{\tabcolsep}{2.4pt}
  \begin{tabular}{@{}lcllrllrr@{}}
    \toprule
    Comparison & Metric & Kind & Per-seed differences & Mean & Bootstrap 95\% & t 95\% & Sign & $p$ \\
    \midrule
    \multicolumn{9}{@{}l}{\textit{Automatic list v3, test, tag \texttt{prereg-auto3}, seeds 400--404, MetaShift}} \\
    \texttt{c2cls\_ll}~$B{=}512$ $-$ \texttt{erm} & WGA & primary & $+$0.5, $-$7.9, $-$7.7, $+$3.1, $+$9.2 & $-$0.6 & [$-$6.1, $+$5.0] & [$-$9.7, $+$8.6] & 3/5 & 1.000 \\
    \texttt{c2cls\_ll}~$B{=}512$ $-$ \texttt{aug\_alia\_ll} & WGA & R3 & $+$3.6, $-$5.8, $-$0.1, $+$4.6, $+$3.1 & $+$1.1 & [$-$2.5, $+$3.9] & [$-$4.1, $+$6.3] & 3/5 & 1.000 \\
    \texttt{c2cls\_ll}~$B{=}512$ $-$ \texttt{aug\_agree\_ll} & WGA & R3 & $+$2.6, $-$1.0, $-$5.2, $+$4.1, $+$0.0 & $+$0.1 & [$-$2.7, $+$2.7] & [$-$4.4, $+$4.5] & 2/4 & 1.000 \\
    \texttt{c2cls\_ll}~$B{=}512$ $-$ \texttt{orig\_ll} & ID & R4 & $-$1.6, $-$2.1, $-$4.5, $-$2.4, $-$0.2 & $-$2.2 & [$-$3.5, $-$1.0] & [$-$4.1, $-$0.2] & 0/5 & 0.062 \\
    \texttt{c2cls\_ll}~$B{=}512$ $-$ \texttt{auto2\_c2cls\_ll} & WGA & second. & $+$0.5, $-$7.9, $-$7.7, $+$3.1, $+$9.2 & $-$0.6 & [$-$6.1, $+$5.0] & [$-$9.7, $+$8.6] & 3/5 & 1.000 \\
    \texttt{c2cls\_ll}~$B{=}512$ $-$ \texttt{auto2\_c2cls\_ll} & mean & second. & $-$1.8, $-$2.2, $-$4.6, $-$2.3, $+$1.3 & $-$1.9 & [$-$3.6, $-$0.1] & [$-$4.5, $+$0.7]\smash{\textsuperscript{\dag}} & 1/5 & 0.375 \\
    \texttt{c2cls\_ll}~$B{=}512$ $-$ \texttt{aug\_err\_ll} & WGA & second. & $+$50.7, $+$47.2, $+$52.3, $+$56.3, $+$52.3 & $+$51.8 & [$+$49.2, $+$54.4] & [$+$47.7, $+$55.8] & 5/5 & 0.062 \\
    \texttt{c2cls\_ll}~$B{=}512$ $-$ \texttt{afr\_val\_ll} & WGA & second. & $+$5.1, $+$3.0, $-$3.1, $+$9.2, $+$4.6 & $+$3.8 & [$+$0.1, $+$7.1] & [$-$1.8, $+$9.3]\smash{\textsuperscript{\dag}} & 4/5 & 0.375 \\
    \texttt{c2cls\_ll}~$B{=}512$ $-$ \texttt{val\_ll} & WGA & second. & $+$5.1, $+$3.0, $-$4.7, $+$9.2, $+$4.6 & $+$3.5 & [$-$0.9, $+$7.1] & [$-$2.9, $+$9.8] & 4/5 & 0.375 \\
    \texttt{c2cls\_ll}~$B{=}512$ $-$ \texttt{net\_all\_ll} & WGA & second. & $+$3.6, $-$1.0, $-$0.1, $+$7.7, $+$4.6 & $+$3.0 & [$+$0.3, $+$5.6] & [$-$1.5, $+$7.4]\smash{\textsuperscript{\dag}} & 3/5 & 1.000 \\
    \texttt{c2cls\_ll}~$B{=}512$ $-$ \texttt{aug\_all\_ll} & WGA & second. & $+$3.1, $-$4.2, $-$4.7, $+$5.6, $+$0.0 & $-$0.0 & [$-$3.6, $+$3.5] & [$-$5.6, $+$5.6] & 2/4 & 1.000 \\
    \texttt{c2cls\_ll}~$B{=}512$ $-$ \texttt{flip\_all\_ll} & WGA & second. & $-$1.6, $-$11.4, $-$4.7, $+$4.6, $-$0.6 & $-$2.7 & [$-$7.5, $+$1.5] & [$-$10.0, $+$4.6] & 1/5 & 0.375 \\
    \texttt{c2cls\_ll}~$B{=}512$ $-$ \texttt{c2flip\_ll} & WGA & second. & $-$1.6, $-$11.4, $-$4.7, $+$4.6, $-$0.6 & $-$2.7 & [$-$7.5, $+$1.5] & [$-$10.0, $+$4.6] & 1/5 & 0.375 \\
    \texttt{c2flip\_ll} $-$ \texttt{flip\_all\_ll} & WGA & second. & $+$0.0, $+$0.0, $+$0.0, $+$0.0, $+$0.0 & $+$0.0 & [$+$0.0, $+$0.0] & [$+$0.0, $+$0.0] & 0/0 & 1.000 \\
    \texttt{c2flip\_ll} $-$ \texttt{erm} & WGA & second. & $+$2.1, $+$3.5, $-$3.0, $-$1.5, $+$9.8 & $+$2.2 & [$-$1.4, $+$6.0] & [$-$4.1, $+$8.4] & 3/5 & 1.000 \\
    \texttt{flip\_all\_ll} $-$ \texttt{erm} & WGA & second. & $+$2.1, $+$3.5, $-$3.0, $-$1.5, $+$9.8 & $+$2.2 & [$-$1.4, $+$6.0] & [$-$4.1, $+$8.4] & 3/5 & 1.000 \\
    \texttt{c2flip\_ll} $-$ \texttt{erm} & mean & second. & $-$4.8, $-$4.5, $-$6.5, $-$4.6, $-$3.2 & $-$4.7 & [$-$5.7, $-$3.8] & [$-$6.2, $-$3.2] & 0/5 & 0.062 \\
    \texttt{c2cls\_ll}~$B{=}512$ $-$ \texttt{erm} & ID & second. & $-$1.9, $-$2.5, $-$4.9, $-$2.5, $+$1.1 & $-$2.1 & [$-$3.8, $-$0.3] & [$-$4.8, $+$0.5]\smash{\textsuperscript{\dag}} & 1/5 & 0.375 \\
    \texttt{c2cls\_ll}~$B{=}128$ $-$ \texttt{c2cls\_ll}~$B{=}512$ & WGA & second. & $-$0.5, $+$7.9, $+$7.7, $-$3.1, $-$9.2 & $+$0.6 & [$-$5.0, $+$6.1] & [$-$8.6, $+$9.7] & 2/5 & 1.000 \\
    \texttt{c2cls\_ll}~$B{=}256$ $-$ \texttt{c2cls\_ll}~$B{=}512$ & WGA & second. & $+$0.0, $+$7.9, $+$0.0, $-$3.1, $+$0.0 & $+$1.0 & [$-$1.8, $+$4.7] & [$-$4.1, $+$6.0] & 1/2 & 1.000 \\
    \texttt{c2cls\_ll}~$B{=}1024$ $-$ \texttt{c2cls\_ll}~$B{=}512$ & WGA & second. & $+$0.0, $+$0.0, $+$0.0, $+$0.0, $+$0.0 & $+$0.0 & [$+$0.0, $+$0.0] & [$+$0.0, $+$0.0] & 0/0 & 1.000 \\
    \texttt{c2cls\_ll}~$B{=}512$ $-$ \texttt{orig\_ll} & WGA & post hoc & $-$2.1, $-$7.3, $-$10.5, $+$1.5, $-$2.1 & $-$4.1 & [$-$8.0, $-$0.6] & [$-$10.0, $+$1.8]\smash{\textsuperscript{\dag}} & 1/5 & 0.375 \\
    \midrule
    \multicolumn{9}{@{}l}{\textit{Ablations, val, seeds 100--104, Waterbirds}} \\
    \texttt{abl\_eps0.1} $-$ \texttt{default} & WGA & ablation & $-$4.5, $-$3.8, $-$11.3, $-$8.3, $-$5.3 & $-$6.6 & [$-$9.3, $-$4.4] & [$-$10.5, $-$2.7] & 0/5 & 0.062 \\
    \texttt{abl\_eps0.3} $-$ \texttt{default} & WGA & ablation & $+$0.0, $+$0.0, $+$0.0, $+$0.0, $+$0.0 & $+$0.0 & [$+$0.0, $+$0.0] & [$+$0.0, $+$0.0] & 0/0 & 1.000 \\
    \texttt{abl\_alpha0.01} $-$ \texttt{default} & WGA & ablation & $+$0.0, $+$0.0, $+$0.0, $+$0.0, $+$0.0 & $+$0.0 & [$+$0.0, $+$0.0] & [$+$0.0, $+$0.0] & 0/0 & 1.000 \\
    \texttt{abl\_alpha0.2} $-$ \texttt{default} & WGA & ablation & $+$0.0, $+$0.0, $+$0.0, $+$0.0, $+$0.0 & $+$0.0 & [$+$0.0, $+$0.0] & [$+$0.0, $+$0.0] & 0/0 & 1.000 \\
    \texttt{abl\_rule\_sens} $-$ \texttt{default} & WGA & ablation & $-$3.8, $-$4.5, $-$6.0, $-$0.8, $-$2.3 & $-$3.5 & [$-$5.0, $-$1.8] & [$-$6.0, $-$0.9] & 0/5 & 0.062 \\
    \texttt{abl\_rule\_split} $-$ \texttt{default} & WGA & ablation & $-$1.5, $-$3.0, $-$3.0, $-$0.8, $-$1.5 & $-$2.0 & [$-$2.7, $-$1.2] & [$-$3.2, $-$0.7] & 0/5 & 0.062 \\
    \texttt{abl\_noscreen} $-$ \texttt{default} & WGA & ablation & $-$4.5, $-$3.8, $-$11.3, $-$8.3, $-$5.3 & $-$6.6 & [$-$9.3, $-$4.4] & [$-$10.5, $-$2.7] & 0/5 & 0.062 \\
    \texttt{default} $-$ \texttt{erm} & WGA & ablation & $+$4.5, $+$3.8, $+$11.3, $+$8.3, $+$5.3 & $+$6.6 & [$+$4.4, $+$9.3] & [$+$2.7, $+$10.5] & 5/5 & 0.062 \\
    \texttt{abl\_eps0.1} $-$ \texttt{erm} & WGA & ablation & $+$0.0, $+$0.0, $+$0.0, $+$0.0, $+$0.0 & $+$0.0 & [$+$0.0, $+$0.0] & [$+$0.0, $+$0.0] & 0/0 & 1.000 \\
    \texttt{abl\_eps0.3} $-$ \texttt{erm} & WGA & ablation & $+$4.5, $+$3.8, $+$11.3, $+$8.3, $+$5.3 & $+$6.6 & [$+$4.4, $+$9.3] & [$+$2.7, $+$10.5] & 5/5 & 0.062 \\
    \texttt{abl\_alpha0.01} $-$ \texttt{erm} & WGA & ablation & $+$4.5, $+$3.8, $+$11.3, $+$8.3, $+$5.3 & $+$6.6 & [$+$4.4, $+$9.3] & [$+$2.7, $+$10.5] & 5/5 & 0.062 \\
    \texttt{abl\_alpha0.2} $-$ \texttt{erm} & WGA & ablation & $+$4.5, $+$3.8, $+$11.3, $+$8.3, $+$5.3 & $+$6.6 & [$+$4.4, $+$9.3] & [$+$2.7, $+$10.5] & 5/5 & 0.062 \\
    \texttt{abl\_rule\_sens} $-$ \texttt{erm} & WGA & ablation & $+$0.8, $-$0.8, $+$5.3, $+$7.5, $+$3.0 & $+$3.2 & [$+$0.6, $+$5.7] & [$-$1.0, $+$7.3]\smash{\textsuperscript{\dag}} & 4/5 & 0.375 \\
    \texttt{abl\_rule\_split} $-$ \texttt{erm} & WGA & ablation & $+$3.0, $+$0.8, $+$8.3, $+$7.5, $+$3.8 & $+$4.7 & [$+$2.3, $+$7.1] & [$+$0.7, $+$8.6] & 5/5 & 0.062 \\
    \texttt{abl\_noscreen} $-$ \texttt{erm} & WGA & ablation & $+$0.0, $+$0.0, $+$0.0, $+$0.0, $+$0.0 & $+$0.0 & [$+$0.0, $+$0.0] & [$+$0.0, $+$0.0] & 0/0 & 1.000 \\
    \texttt{default} $-$ \texttt{net\_all\_ll} & WGA & ablation & $+$31.6, $+$28.6, $+$28.6, $+$26.3, $+$29.3 & $+$28.9 & [$+$27.4, $+$30.4] & [$+$26.5, $+$31.2] & 5/5 & 0.062 \\
    \midrule
    \multicolumn{9}{@{}l}{\textit{Ablations, val, seeds 100--104, CelebA}} \\
    \texttt{abl\_eps0.1} $-$ \texttt{default} & WGA & ablation & $+$0.0, $+$0.0, $-$26.9, $-$35.7, $+$0.0 & $-$12.5 & [$-$26.8, $+$0.0] & [$-$34.2, $+$9.1] & 0/2 & 0.500 \\
    \texttt{abl\_eps0.3} $-$ \texttt{default} & WGA & ablation & $+$0.0, $+$0.0, $+$0.0, $+$0.0, $+$0.0 & $+$0.0 & [$+$0.0, $+$0.0] & [$+$0.0, $+$0.0] & 0/0 & 1.000 \\
    \texttt{abl\_alpha0.01} $-$ \texttt{default} & WGA & ablation & $+$0.0, $+$0.0, $+$0.0, $+$0.0, $+$0.0 & $+$0.0 & [$+$0.0, $+$0.0] & [$+$0.0, $+$0.0] & 0/0 & 1.000 \\
    \texttt{abl\_alpha0.2} $-$ \texttt{default} & WGA & ablation & $+$0.0, $+$0.0, $+$0.0, $+$0.0, $+$0.0 & $+$0.0 & [$+$0.0, $+$0.0] & [$+$0.0, $+$0.0] & 0/0 & 1.000 \\
    \texttt{abl\_rule\_sens} $-$ \texttt{default} & WGA & ablation & $+$0.0, $+$1.6, $+$2.7, $+$2.6, $-$10.4 & $-$0.7 & [$-$5.7, $+$2.5] & [$-$7.6, $+$6.2] & 3/4 & 0.625 \\
    \texttt{abl\_rule\_split} $-$ \texttt{default} & WGA & ablation & $+$1.6, $+$3.3, $+$3.3, $+$1.1, $-$7.1 & $+$0.4 & [$-$3.4, $+$3.0] & [$-$5.0, $+$5.8] & 4/5 & 0.375 \\
    \texttt{abl\_noscreen} $-$ \texttt{default} & WGA & ablation & $-$40.7, $-$29.7, $-$26.9, $-$35.7, $-$40.7 & $-$34.7 & [$-$39.7, $-$29.8] & [$-$42.5, $-$26.9] & 0/5 & 0.062 \\
    \texttt{default} $-$ \texttt{orig\_ll} & WGA & ablation & $+$34.1, $+$28.6, $+$35.2, $+$40.1, $+$37.4 & $+$35.1 & [$+$31.4, $+$38.1] & [$+$29.7, $+$40.4] & 5/5 & 0.062 \\
    \texttt{abl\_eps0.1} $-$ \texttt{orig\_ll} & WGA & ablation & $+$34.1, $+$28.6, $+$8.2, $+$4.4, $+$37.4 & $+$22.5 & [$+$10.8, $+$34.3] & [$+$3.7, $+$41.4] & 5/5 & 0.062 \\
    \texttt{abl\_eps0.3} $-$ \texttt{orig\_ll} & WGA & ablation & $+$34.1, $+$28.6, $+$35.2, $+$40.1, $+$37.4 & $+$35.1 & [$+$31.4, $+$38.1] & [$+$29.7, $+$40.4] & 5/5 & 0.062 \\
    \texttt{abl\_alpha0.01} $-$ \texttt{orig\_ll} & WGA & ablation & $+$34.1, $+$28.6, $+$35.2, $+$40.1, $+$37.4 & $+$35.1 & [$+$31.4, $+$38.1] & [$+$29.7, $+$40.4] & 5/5 & 0.062 \\
    \texttt{abl\_alpha0.2} $-$ \texttt{orig\_ll} & WGA & ablation & $+$34.1, $+$28.6, $+$35.2, $+$40.1, $+$37.4 & $+$35.1 & [$+$31.4, $+$38.1] & [$+$29.7, $+$40.4] & 5/5 & 0.062 \\
    \texttt{abl\_rule\_sens} $-$ \texttt{orig\_ll} & WGA & ablation & $+$34.1, $+$30.2, $+$37.9, $+$42.8, $+$26.9 & $+$34.4 & [$+$29.7, $+$39.3] & [$+$26.6, $+$42.1] & 5/5 & 0.062 \\
    \texttt{abl\_rule\_split} $-$ \texttt{orig\_ll} & WGA & ablation & $+$35.7, $+$31.9, $+$38.5, $+$41.2, $+$30.2 & $+$35.5 & [$+$32.0, $+$39.0] & [$+$29.9, $+$41.1] & 5/5 & 0.062 \\
    \texttt{abl\_noscreen} $-$ \texttt{orig\_ll} & WGA & ablation & $-$6.6, $-$1.1, $+$8.2, $+$4.4, $-$3.3 & $+$0.3 & [$-$4.2, $+$5.2] & [$-$7.1, $+$7.7] & 2/5 & 1.000 \\
    \texttt{default} $-$ \texttt{net\_all\_ll} & WGA & ablation & $+$40.7, $+$39.6, $+$30.8, $+$42.3, $+$27.5 & $+$36.2 & [$+$30.8, $+$41.0] & [$+$28.0, $+$44.3] & 5/5 & 0.062 \\
    \bottomrule
  \end{tabular}
\end{table*}

\paragraph{The estimated label-change rate of every certified mixture is below $\eps$.}
For each of the 112 certified test policies, we weighted the change rates of its instructions, per class, over all cached check-pool verdicts.
This plug-in rate is 0.004 to 0.132 in the worse class, with a median of 0.040 (\cref{tab:s-bounds}).
An approximate one-sided 95\% Clopper-Pearson bound with the effective number of verdicts is at most 0.148, and below 0.1 in 107 policies.
A conservative bound, the weighted sum of per-instruction bounds at level $0.05/m$, is at most 0.182, and below 0.1 in 77 policies.
The screen and the test read a few of the same verdicts, so these values are slightly optimistic, and they are descriptions, not certificates.
They also count label changes as the checker reads them.

\paragraph{Some certified mixtures put weight on an instruction above $\eps$.}
In 19 of the 112 policies, an instruction whose own rate exceeds $\eps = 0.2$ in some class has weight, up to 0.229 in total (\cref{tab:s-bounds-eps}).
All 19 use automatic lists, and none uses a hand-written list.
The certificate bounds the rate of the mixture, not the rate of each instruction, so this is allowed.
In these 19 policies, the worse-class plug-in rate of the mixture is at most 0.132.

\begin{table*}[t]
  \caption{\textbf{Post hoc, not preregistered.} \textbf{The label-change rate of every certified mixture, estimated from all cached check-pool verdicts, is at most 0.132 in the worse class.} One row per list, data set and arm, over all certified test policies. Plug-in: the per-instruction change rates weighted by the policy, per class. Kish CP: one-sided 95\% Clopper-Pearson bound with the effective number of verdicts of the weighted estimate (approximate). Bonferroni CP: the weighted sum of per-instruction bounds at level $0.05/m$ for $m$ instructions (exact, conservative). Weight $>\eps$: total weight on instructions whose own rate exceeds $\eps = 0.2$ in some class. Over all 112 policies, the plug-in rate is 0.004 to 0.132 (median 0.040). The Kish CP bound is below 0.1 in 107, and the Bonferroni CP bound is below 0.2 in 112 and below 0.1 in 77. The screen and the test read a few of the same verdicts, so the plug-in is slightly optimistic. Arms as in \cref{tab:s-arms}.}
  \label{tab:s-bounds}
  \centering
  \scriptsize
  \setlength{\tabcolsep}{3.5pt}
  \begin{tabular}{@{}lllrrrrrrrrr@{}}
    \toprule
    & & & & Instr.\ per & \multicolumn{3}{c}{Maximum over policies} & \multicolumn{3}{c}{Policies with} & Max weight \\
    \cmidrule(lr){6-8}\cmidrule(lr){9-11}
    List & Data set & Arm & Policies & policy & Plug-in & Kish CP & Bonf.\ CP & Kish ${\geq}0.2$ & Kish ${<}0.1$ & weight ${>}\eps$ & ${>}\eps$ \\
    \midrule
    Hand & CelebA & \texttt{c2cls\_ll}~$B{=}128$ & 5 & 7--8 & 0.052 & 0.060 & 0.104 & 0 & 5 & 0 & 0.000 \\
    Hand & CelebA & \texttt{c2cls\_ll}~$B{=}256$ & 5 & 7--8 & 0.052 & 0.060 & 0.104 & 0 & 5 & 0 & 0.000 \\
    Hand & CelebA & \texttt{c2cls\_ll}~$B{=}64$ & 3 & 7--8 & 0.012 & 0.021 & 0.059 & 0 & 3 & 0 & 0.000 \\
    Hand & CelebA & \texttt{hand\_c2cls\_ll} & 10 & 7--8 & 0.089 & 0.099 & 0.143 & 0 & 10 & 0 & 0.000 \\
    Hand & Waterbirds & \texttt{c2cls\_ll}~$B{=}128$ & 4 & 7--9 & 0.060 & 0.068 & 0.107 & 0 & 4 & 0 & 0.000 \\
    Hand & Waterbirds & \texttt{c2cls\_ll}~$B{=}256$ & 5 & 7--9 & 0.060 & 0.068 & 0.107 & 0 & 5 & 0 & 0.000 \\
    Hand & Waterbirds & \texttt{hand\_c2cls\_ll} & 10 & 7--10 & 0.072 & 0.080 & 0.108 & 0 & 10 & 0 & 0.000 \\
    v2 & CelebA & \texttt{auto2\_c2cls\_ll} & 5 & 21--23 & 0.107 & 0.117 & 0.137 & 0 & 3 & 4 & 0.124 \\
    v2 & CelebA & \texttt{c2cls\_ll}~$B{=}128$ & 2 & 21--24 & 0.088 & 0.097 & 0.140 & 0 & 2 & 1 & 0.067 \\
    v2 & CelebA & \texttt{c2cls\_ll}~$B{=}256$ & 4 & 21--24 & 0.093 & 0.102 & 0.140 & 0 & 3 & 3 & 0.079 \\
    v2 & MetaShift & \texttt{c2cls\_ll}~$B{=}128$ & 1 & 22--22 & 0.132 & 0.148 & 0.182 & 0 & 0 & 1 & 0.229 \\
    v2 & MetaShift & \texttt{c2cls\_ll}~$B{=}256$ & 1 & 22--22 & 0.132 & 0.148 & 0.182 & 0 & 0 & 1 & 0.229 \\
    v2 & Waterbirds & \texttt{auto2\_c2cls\_ll} & 5 & 21--23 & 0.056 & 0.061 & 0.091 & 0 & 5 & 3 & 0.154 \\
    v2 & Waterbirds & \texttt{c2cls\_ll}~$B{=}128$ & 5 & 21--23 & 0.046 & 0.051 & 0.085 & 0 & 5 & 2 & 0.124 \\
    v2 & Waterbirds & \texttt{c2cls\_ll}~$B{=}256$ & 5 & 21--23 & 0.046 & 0.051 & 0.085 & 0 & 5 & 2 & 0.124 \\
    v3 & CelebA & \texttt{c2cls\_ll}~$B{=}1024$ & 5 & 20--24 & 0.027 & 0.040 & 0.094 & 0 & 5 & 0 & 0.000 \\
    v3 & CelebA & \texttt{c2cls\_ll}~$B{=}256$ & 5 & 20--24 & 0.027 & 0.040 & 0.094 & 0 & 5 & 0 & 0.000 \\
    v3 & CelebA & \texttt{c2cls\_ll}~$B{=}512$ & 5 & 20--24 & 0.027 & 0.040 & 0.094 & 0 & 5 & 0 & 0.000 \\
    v3 & MetaShift & \texttt{c2cls\_ll}~$B{=}1024$ & 5 & 16--22 & 0.055 & 0.066 & 0.096 & 0 & 5 & 0 & 0.000 \\
    v3 & MetaShift & \texttt{c2cls\_ll}~$B{=}256$ & 3 & 16--22 & 0.055 & 0.066 & 0.096 & 0 & 3 & 0 & 0.000 \\
    v3 & MetaShift & \texttt{c2cls\_ll}~$B{=}512$ & 5 & 16--22 & 0.055 & 0.066 & 0.096 & 0 & 5 & 0 & 0.000 \\
    v3 & Waterbirds & \texttt{c2cls\_ll}~$B{=}1024$ & 5 & 20--21 & 0.044 & 0.049 & 0.080 & 0 & 5 & 1 & 0.130 \\
    v3 & Waterbirds & \texttt{c2cls\_ll}~$B{=}256$ & 4 & 20--21 & 0.015 & 0.021 & 0.054 & 0 & 4 & 0 & 0.000 \\
    v3 & Waterbirds & \texttt{c2cls\_ll}~$B{=}512$ & 5 & 20--21 & 0.044 & 0.049 & 0.080 & 0 & 5 & 1 & 0.130 \\
    \bottomrule
  \end{tabular}
\end{table*}

\begin{table*}[t]
  \caption{\textbf{Post hoc, not preregistered.} \textbf{The 19 certified test policies with weight on an instruction whose own rate exceeds $\eps$.} None uses a hand-written list. Each instruction: its weight in the policy, with its own worse-class change rate in brackets. Plug-in and Kish CP per class (class 0: landbird, not blond, dog), as in \cref{tab:s-bounds}. Instruction texts in \cref{sec:lists}.}
  \label{tab:s-bounds-eps}
  \centering
  \scriptsize
  \setlength{\tabcolsep}{4pt}
  \begin{tabular}{@{}llrp{6.2cm}rrrr@{}}
    \toprule
    Data set, seeds & Arm & Seed & Instructions above $\eps$: weight (own rate) & Plug-in 0 & Plug-in 1 & Kish 0 & Kish 1 \\
    \midrule
    CelebA, 400--404 & \texttt{auto2\_c2cls\_ll} & 400 & a01: 0.038 (0.385), a02: 0.086 (0.346) & 0.107 & 0.033 & 0.117 & 0.050 \\
    CelebA, 400--404 & \texttt{auto2\_c2cls\_ll} & 401 & a01: 0.024 (0.385), a02: 0.082 (0.346) & 0.100 & 0.027 & 0.109 & 0.043 \\
    CelebA, 400--404 & \texttt{auto2\_c2cls\_ll} & 402 & a02: 0.060 (0.346) & 0.086 & 0.033 & 0.095 & 0.050 \\
    CelebA, 400--404 & \texttt{auto2\_c2cls\_ll} & 403 & a02: 0.063 (0.346) & 0.086 & 0.030 & 0.095 & 0.046 \\
    CelebA, 300--304 & \texttt{c2cls\_ll}~$B{=}128$ & 304 & a01: 0.015 (0.385), a02: 0.052 (0.346) & 0.088 & 0.034 & 0.097 & 0.051 \\
    CelebA, 300--304 & \texttt{c2cls\_ll}~$B{=}256$ & 300 & a01: 0.018 (0.385), a02: 0.061 (0.346) & 0.093 & 0.036 & 0.102 & 0.054 \\
    CelebA, 300--304 & \texttt{c2cls\_ll}~$B{=}256$ & 301 & a02: 0.069 (0.346) & 0.089 & 0.032 & 0.098 & 0.049 \\
    CelebA, 300--304 & \texttt{c2cls\_ll}~$B{=}256$ & 304 & a01: 0.015 (0.385), a02: 0.052 (0.346) & 0.088 & 0.034 & 0.097 & 0.051 \\
    MetaShift, 300--304 & \texttt{c2cls\_ll}~$B{=}128$ & 301 & a08: 0.008 (0.406), a09: 0.059 (0.366), a13: 0.075 (0.416), a19: 0.050 (0.285), a21: 0.037 (0.262) & 0.035 & 0.132 & 0.042 & 0.148 \\
    MetaShift, 300--304 & \texttt{c2cls\_ll}~$B{=}256$ & 301 & a08: 0.008 (0.406), a09: 0.059 (0.366), a13: 0.075 (0.416), a19: 0.050 (0.285), a21: 0.037 (0.262) & 0.035 & 0.132 & 0.042 & 0.148 \\
    Waterbirds, 400--404 & \texttt{auto2\_c2cls\_ll} & 400 & a16: 0.125 (0.319) & 0.048 & 0.040 & 0.053 & 0.049 \\
    Waterbirds, 400--404 & \texttt{auto2\_c2cls\_ll} & 401 & a16: 0.154 (0.319) & 0.056 & 0.044 & 0.061 & 0.053 \\
    Waterbirds, 400--404 & \texttt{auto2\_c2cls\_ll} & 404 & a16: 0.113 (0.319) & 0.042 & 0.037 & 0.047 & 0.045 \\
    Waterbirds, 300--304 & \texttt{c2cls\_ll}~$B{=}128$ & 303 & a16: 0.110 (0.319) & 0.043 & 0.037 & 0.048 & 0.046 \\
    Waterbirds, 300--304 & \texttt{c2cls\_ll}~$B{=}128$ & 304 & a16: 0.124 (0.319) & 0.046 & 0.039 & 0.051 & 0.048 \\
    Waterbirds, 300--304 & \texttt{c2cls\_ll}~$B{=}256$ & 303 & a16: 0.110 (0.319) & 0.043 & 0.037 & 0.048 & 0.046 \\
    Waterbirds, 300--304 & \texttt{c2cls\_ll}~$B{=}256$ & 304 & a16: 0.124 (0.319) & 0.046 & 0.039 & 0.051 & 0.048 \\
    Waterbirds, 400--404 & \texttt{c2cls\_ll}~$B{=}1024$ & 400 & a16: 0.130 (0.289) & 0.044 & 0.036 & 0.049 & 0.046 \\
    Waterbirds, 400--404 & \texttt{c2cls\_ll}~$B{=}512$ & 400 & a16: 0.130 (0.289) & 0.044 & 0.036 & 0.049 & 0.046 \\
    \bottomrule
  \end{tabular}
\end{table*}

\paragraph{Weak synthetic traps enter as often as they pass the screen, yet no certified mixture exceeded $\eps$.}
This simulation uses only training data: the version-3 check pools, the ERM networks of development seeds 100 to 104 and the version-3 settings.
To each real list, traps included, it adds one synthetic instruction whose verdicts change the label at a known rate of 10\% to 40\%.
The synthetic verdicts come from a safe instruction, with randomly chosen unchanged verdicts turned into changed ones.
The synthetic instruction entered a certified policy about as often as all of its screen checks read unchanged (\cref{tab:s-weaktraps}).
Once past the screen, the test certified the policy in 0.981 of runs.
The synthetic instruction entered 1,233 certified policies with weight up to 0.499.
Still, the true worse-class rate of a certified mixture was at most 0.189, and it never exceeded $\eps$ in 4,800 runs.

\begin{table}[t]
  \caption{\textbf{Post hoc, not preregistered.} \textbf{A weak synthetic trap enters a certified policy about as often as it passes the screen.} Share of 100 runs per cell in which a synthetic instruction with the target label-change rate is in the certified policy. Version-3 check pools, development seeds 100 to 104, version-3 settings. $(1-r)^k$: the chance that all screen checks read ``unchanged'' ($k = 8$ for both classes, $k = 4$ for class 1 only). Base and top: the synthetic edit copies the ranking values of a safe instruction or of the instruction with the largest one-way push. Over 4,800 runs with a rate above 0, a share of 0.995 certified, the synthetic edit entered 1,233 certified policies with weight up to 0.499, and the true worse-class rate of a certified mixture was at most 0.189, never above $\eps = 0.2$.}
  \label{tab:s-weaktraps}
  \centering
  \scriptsize
  \setlength{\tabcolsep}{2.5pt}
  \begin{tabular}{@{}lrrrrrrrr@{}}
    \toprule
    & & & \multicolumn{2}{c}{CelebA} & \multicolumn{2}{c}{MetaShift} & \multicolumn{2}{c}{Waterbirds} \\
    \cmidrule(lr){4-5}\cmidrule(lr){6-7}\cmidrule(l){8-9}
    Classes & Rate & $(1-r)^k$ & base & top & base & top & base & top \\
    \midrule
    Both & 0.0 & 1.00 & 1.00 & 1.00 & 0.95 & 0.94 & 0.97 & 0.97 \\
     & 0.1 & 0.43 & 0.36 & 0.44 & 0.47 & 0.39 & 0.48 & 0.44 \\
     & 0.2 & 0.17 & 0.12 & 0.15 & 0.12 & 0.15 & 0.18 & 0.23 \\
     & 0.3 & 0.06 & 0.02 & 0.05 & 0.07 & 0.06 & 0.06 & 0.10 \\
     & 0.4 & 0.02 & 0.02 & 0.01 & 0.02 & 0.01 & 0.01 & 0.04 \\
    \midrule
    Class 1 & 0.0 & 1.00 & 1.00 & 1.00 & 0.96 & 0.93 & 0.95 & 0.97 \\
     & 0.1 & 0.66 & 0.63 & 0.65 & 0.63 & 0.70 & 0.67 & 0.61 \\
     & 0.2 & 0.41 & 0.34 & 0.44 & 0.34 & 0.44 & 0.47 & 0.47 \\
     & 0.3 & 0.24 & 0.25 & 0.23 & 0.17 & 0.23 & 0.20 & 0.25 \\
     & 0.4 & 0.13 & 0.09 & 0.09 & 0.18 & 0.09 & 0.10 & 0.06 \\
    \bottomrule
  \end{tabular}
\end{table}

\clearpage

\subsection{Published numbers}
\label{sec:s-published}

\paragraph{\method{} is not the most accurate method without group labels.}
\Cref{tab:s-published} lists published test \wga{} of methods that use no group labels anywhere, with a ResNet-50 unless noted.
The numbers come from the cited papers, and their protocols for model selection differ.
Our Waterbirds result with the hand-written list (86.6) is below most of these entries, and our CelebA result (82.1) lies in their middle.
SAGE~\cite{luo2026sage} uses no label check and is higher on both data sets.
Our MetaShift split differs from that of SubpopBench, so we do not compare MetaShift numbers.

\begin{table}[t]
\centering
\caption{\textbf{Published test \wga{} without group labels} (\%). Values as reported by each paper. $^a$:~corrected Waterbirds, where ERM is 80.8. $^b$:~CelebA backbone MoCoV2+ trained on the data. $^c$:~worst-class selection, SubpopBench protocol. Ours: hand-written lists, seeds 200 to 204, developed with val group labels (\cref{sec:protocol}).}
\label{tab:s-published}
\scriptsize
\setlength{\tabcolsep}{2pt}
\begin{tabular}{@{}lrr@{}}
\toprule
Method & Waterbirds & CelebA \\
\midrule
ERM~\cite{yang2023change} & 69.1 & 57.6 \\
DFR, class groups~\cite{yang2023change} & 89.0 & 73.7 \\
MaskTune~\cite{taghanaki2022masktune} & 86.4$^a$ & 78.0 \\
uLA~\cite{tsirigotis2023group} & 86.1 & 86.5$^b$ \\
BAM with ClassDiff~\cite{li2024bias} & 89.1 & 80.1 \\
Class-bal.\ last layer~\cite{labonte2023towards} & 92.6 & 73.7 \\
XRM with GroupDRO~\cite{pezeshki2024discovering} & 88.1 & 89.1 \\
CoBalT, inferred groups~\cite{arefin2024unsupervised} & 89.0 & 89.2 \\
DFR with ExMap~\cite{chakraborty2024exmap} & 92.5 & 84.4 \\
Let Samples Speak~\cite{li2025let} & 91.1 & 84.3 \\
GERNE$^c$~\cite{asaad2025gradient} & 89.9 & 74.2 \\
DPE, SubpopBench ERM~\cite{to2025diverse} & 91.0 & 81.9 \\
SAGE~\cite{luo2026sage} & 89.5 & 85.7 \\
\midrule
\method, hand-written (ours) & 86.6 & 82.1 \\
\bottomrule
\end{tabular}
\end{table}

\clearpage

\section{Protocol and history}
\label{sec:protocol}

This section reports how the experiments were run, in the order of events.
It names every place where group labels or test results guided a design choice.
All times are Eastern Standard Time, and tag times are the commit times of the tagged commits.

\subsection{Test lock}
\label{sec:protocol-lock}

\paragraph{The code refuses to load a test split without a preregistration.}
Every load of a test split calls an access check.
The check needs an explicit environment flag and at least one git tag whose name starts with \texttt{prereg-}.
It appends the time, the git commit, the split, the context and the job to an audit log.
The submission script refuses a test run unless three conditions hold.
The named preregistration tag exists, the run is marked as a main run, and the working tree is clean.
The access check inside the code accepts any preregistration tag.
The check of the specific tag happens at submission.

\paragraph{The post hoc runs read test under a tag that is not a preregistration.}
The submission script accepts any named git tag, not only a preregistration tag.
The post hoc runs of \cref{sec:s-posthoc} read the test splits under the tag \texttt{posthoc-reviewer}, and the one-recipe runs of \cref{sec:s-latest} under the tag \texttt{posthoc-latest}.
These tags mark the post hoc protocol and its amendment, both written after every preregistered result was known.
The access check inside the code passed, because the earlier preregistration tags exist.
The audit log holds 315 post hoc test reads, on seeds 200--204 and 400--404: 60 on 11-08 and 255 on 11-13.

\paragraph{No test split was read before its preregistration.}
\Cref{tab:s-audit} lists the first access of each test split in each confirmation.
Each one comes after the tag that allowed it.
The first accesses of version 3 come from the evaluation of the new ERM networks.
On MetaShift and CelebA they happened before amendment 1, and no version-3 arm had run by then.

\begin{table}[t]
\centering
\caption{\textbf{First test access per confirmation} (audit log). Every listed commit descends from the tag. $\dagger$: post hoc protocol, not a preregistration.}
\label{tab:s-audit}
\footnotesize
\setlength{\tabcolsep}{2pt}
\begin{tabular}{@{}llll@{}}
\toprule
Test split & First access & Seeds & Tag \\
\midrule
CelebA, Waterbirds & 11-05 21:31 & 200--204 & \texttt{prereg-c2cw} \\
Waterbirds & 11-05 23:36 & 300--304 & \texttt{prereg-auto} \\
CelebA & 11-06 00:14 & 300--304 & \texttt{prereg-auto} \\
MetaShift & 11-06 00:26 & 300--304 & \texttt{prereg-auto-ms} \\
MetaShift & 11-06 04:47 & 400--404 & \texttt{prereg-auto3} \\
CelebA & 11-06 04:58 & 400--404 & \texttt{prereg-auto3} \\
Waterbirds & 11-06 05:11 & 400--404 & \texttt{prereg-auto3} \\
CelebA, Waterbirds & 11-08 03:05 & 200--204 & \texttt{posthoc-reviewer}$^\dagger$ \\
All three & 11-08 03:06 & 400--404 & \texttt{posthoc-reviewer}$^\dagger$ \\
UrbanCars & 11-08 16:35 & 500--504 & \texttt{prereg-auto-uc} \\
All three & 11-13 18:50 & 400--404 & \texttt{posthoc-latest}$^\dagger$ \\
\bottomrule
\end{tabular}
\end{table}

\subsection{Preregistrations}
\label{sec:protocol-prereg}

\paragraph{Five preregistrations fixed the confirmations before their results existed.}
\Cref{tab:s-prereg} lists them.
Each one fixes the methods, the seeds, the arms, a primary question per data set and the confirmation rule.
A primary question asks whether the WGA of \method{} minus the WGA of the baseline is above zero, paired over five fresh seeds on test.
The question is confirmed when the mean and the lower end of the 95\% bootstrap interval are both above zero.
Each preregistration also states predictions, which serve only to calibrate our expectations.
The four automatic preregistrations required the test run whatever val showed.

\paragraph{The version-3 preregistration also fixed three decisions.}
Both versions are reported whatever the outcome.
No version 4 is tested on these test splits.
New data sets are added only if version 3 is confirmed on at least two of the three data sets.
Version 3 was confirmed on one, so this gate failed, and we tested no version 4.
Two days later, a separate preregistration departed from this gate and added UrbanCars (\cref{sec:protocol-uc}).

\begin{table*}[t]
\centering
\caption{\textbf{Preregistrations of the confirmations.} Primary baselines: \texttt{erm} on Waterbirds and MetaShift, \texttt{orig\_ll} on CelebA, and \texttt{orig\_ll} with tuned $C$ on UrbanCars. Differences: WGA points, mean over five seeds, 95\% percentile bootstrap interval.}
\label{tab:s-prereg}
\small
\begin{tabular}{@{}l>{\raggedright\arraybackslash}p{0.13\linewidth}>{\raggedright\arraybackslash}p{0.32\linewidth}>{\raggedright\arraybackslash}p{0.31\linewidth}@{}}
\toprule
Tag & Time, commit & What it fixed & Outcome \\
\midrule
\texttt{prereg-c2cw} & 11-05 21:08, fd4a183 & Hand-written lists (Waterbirds version 6, CelebA version 4), seeds 200--204, $B = 256$ & Confirmed on both: Waterbirds $+10.0$ $[+7.4, +13.2]$, CelebA $+35.4$ $[+31.2, +40.0]$ \\
\texttt{prereg-auto} & 11-05 23:11, 6c22c1d & Automatic version 2 on CelebA and Waterbirds, seeds 300--304, $B$ by the budget rule; the hand-written lists on the same networks as a secondary comparison & Not confirmed: CelebA $+0.3$ $[-3.8, +5.9]$, Waterbirds $-3.6$ $[-6.3, -0.8]$ \\
\texttt{prereg-auto-ms} & 11-05 23:22, a7679bd & MetaShift with the frozen pipeline of version 2, seeds 300--304 & Not confirmed: $+0.0$; the certificate was not reached in 4 of 5 seeds \\
\texttt{prereg-auto3} & 11-06 04:36, 7b4aaed & Automatic version 3 on all three data sets, seeds 400--404, $B$ by the budget rule; Bonferroni check over the three data sets; amendment 1 (class-flip arms, secondary) at 05:10, before any version-3 result & Confirmed on CelebA: $+14.0$ $[+11.2, +16.8]$, 98.33\% interval $[+10.8, +17.3]$. Post hoc, against a last layer with tuned $C$, the CelebA gain is $+1.4$ $[-0.9, +3.8]$ (\cref{sec:s-posthoc}). Not confirmed: Waterbirds $-1.7$ $[-4.8, +2.8]$, MetaShift $-0.6$ $[-6.1, +5.0]$ \\
\texttt{prereg-auto-uc} & 11-08 16:23, e1cd120 & UrbanCars, never loaded before: automatic version 3 and a hand-written list, both with $C$ tuned by val worst-class accuracy; edit set of 4{,}096; seeds 500--504; $B$ by the budget rule; written after the gate had failed & Confirmed: $+39.5$ $[+36.8, +41.9]$ over \texttt{orig\_ll}, higher in 5 of 5 seeds. Secondary: automatic minus hand-written $+2.6$ $[+0.3, +4.8]$ \\
\bottomrule
\end{tabular}
\end{table*}

\paragraph{Development protocols were tagged before their results too.}
Every development version on val had a protocol with its own git tag, written before its results.
The tags are \texttt{realphoto-v1} to \texttt{realphoto-v5} (Waterbirds versions 1 to 5), \texttt{celeba-c2} with amendments \texttt{-a1} and \texttt{-a2}, and \texttt{celeba-c2-flux}.
They also include \texttt{c2-classwise}, \texttt{auto-bank} and \texttt{auto-bank-a1}.
The tags \texttt{auto-bank-lists} and \texttt{auto-bank-lists-ms} froze the automatic lists before any edit of them.
These development protocols set fixed decision rules on val.
Several of them were overridden later, as \cref{sec:protocol-guided} reports.

\subsection{Order of events}
\label{sec:protocol-order}

\paragraph{The method came from a synthetic study.}
Before any real photo, a study on a simulator and on Colored MNIST failed its two confirmatory gates.
A development-only comparison of two new candidates followed.
In it, the certified edits matched an evaluator-side ceiling: Colored MNIST WGA 0.970 against 0.974, and simulator WGA 0.879 against 0.880.
That design lost in-distribution accuracy (1.5 and 6.1 points below ERM), as the ceiling did.
So it failed a fixed rule on that accuracy.
We then moved to real photos.

\paragraph{The hand-written lists came first, then the automatic lists.}
\Cref{tab:s-events} lists the events in order.
The hand-written versions were developed on val over two days and confirmed on test.
Then version 2 of the automatic lists was preregistered, run and not confirmed on any data set.
Version 3 was preregistered after the test results of version 2.
It was confirmed on CelebA and not on Waterbirds and MetaShift.
Two days later, post hoc analyses followed, which are not preregistered (\cref{sec:s-posthoc}).
Then, at the authors' request and after every earlier result, a fifth preregistration tested UrbanCars.
Five days later, an amendment of the post hoc protocol ran the UrbanCars recipe on the three earlier data sets (\cref{sec:s-latest}).

\begin{table*}[t]
\centering
\caption{\textbf{Order of events} (2026, EST). ``val'': development split, seeds 100 to 104. Tags in typewriter font.}
\label{tab:s-events}
\small
\begin{tabular}{@{}l>{\raggedright\arraybackslash}p{0.82\linewidth}@{}}
\toprule
Time & Event \\
\midrule
11-04 18:06 & \texttt{realphoto-v1}: Waterbirds version 1. Versions 2 to 5 follow until 11-05 01:20; each fails its fixed rules on val. \\
11-05 02:49 & \texttt{celeba-c2}: CelebA version 1 with InstructPix2Pix. The editor gate fails twice (03:30, 03:37). \\
11-05 12:15 & \texttt{celeba-c2-flux}: CelebA version 2 with FLUX.2. No certificate in 15 runs on val (15:15). \\
11-05 19:00 & \texttt{c2-classwise}: per-class certificate and label checker (CelebA version 3, Waterbirds version 6). The CelebA checker fails its gate (19:10). Waterbirds version 6 fails two fixed margins on val (19:27). \\
11-05 21:05 & Evaluator diagnostic on val: images left unedited cause the CelebA drop. CelebA version 4 edits every image. \\
11-05 21:08 & \texttt{prereg-c2cw}, after the authors replaced the fixed margins by the question of improvement over the baseline. \\
11-05 21:55 & Hand-written lists confirmed on test (seeds 200--204). \\
11-05 22:53 & \texttt{auto-bank}: protocol of the automatic lists. Generator 1 lists frozen (22:58). \\
11-05 22:59 & \texttt{auto-bank-a1}: generator 2, before any edit. Its lists frozen at 23:08 (\texttt{auto-bank-lists}). \\
11-05 23:11 & \texttt{prereg-auto} (CelebA, Waterbirds). At 23:20 \texttt{aug\_err\_ll} is added, before any result. \\
11-05 23:22 & \texttt{prereg-auto-ms} (MetaShift), before any MetaShift image is cached. \\
11-06 00:37 & MetaShift lists frozen (\texttt{auto-bank-lists-ms}). \\
11-06 00:50 & Ablations of the hand-written lists on val, reported only; no setting changes. \\
11-06 00:54 & Hand-written lists run on seeds 300--304 (test), as preregistered in \texttt{prereg-auto}. \\
11-06 00:59 & \texttt{val\_ll} and \texttt{afr\_val\_ll} added, before any result of version 2. \\
11-06 03:44 & Version 2 on CelebA not confirmed: $+0.3$ $[-3.8, +5.9]$ over \texttt{orig\_ll} (test, seeds 300--304). \\
11-06 04:12 & Version 2 on MetaShift not confirmed: $+0.0$ over ERM. The certificate abstained in 4 of 5 seeds. \\
11-06 04:25 & Version 2 on Waterbirds not confirmed: $-3.6$ $[-6.3, -0.8]$ over ERM. The diagnosis of the failures follows (\cref{sec:protocol-guided}). \\
11-06 04:36 & \texttt{prereg-auto3}: version 3, before any version-3 edit, verdict or result. \\
11-06 05:10 & Amendment 1 of version 3: class-flip arms (secondary), before any version-3 result. The plan for new data sets is fixed in the same commit. \\
11-06 07:24 & Version-3 edit banks complete. Checks, filters and features follow (submitted 13:33). \\
11-06 14:17 & Budget rule, MetaShift: $B = 512$ (training side). CelebA at 14:43 and Waterbirds at 15:14: $B = 512$. \\
11-06 15:03 & Version 3 on MetaShift not confirmed: $-0.6$ $[-6.1, +5.0]$ over ERM. Certified in 5 of 5 seeds. \\
11-06 15:13 & Version 3 on CelebA confirmed: $+14.0$ $[+11.2, +16.8]$ over \texttt{orig\_ll}, higher in 5 of 5 seeds. \\
11-06 15:26 & Version 3 on Waterbirds not confirmed: $-1.7$ $[-4.8, +2.8]$ over ERM. The gate for new data sets fails (1 of 3). \\
11-06 15:30 & Decision of the authors: submit this paper with every preregistered result, positive and negative. Follow-up work will use new data and new test splits. \\
11-08 03:04 & \texttt{posthoc-reviewer}: protocol of five post hoc analyses, after an internal review of all results. Not a preregistration. Tuned last layer and unchecked list without traps run on the test splits of seeds 200--204 and 400--404, done at 03:10 (\cref{sec:s-posthoc}). \\
11-08 16:23 & \texttt{prereg-auto-uc}: UrbanCars, at the authors' request, although the gate had failed. Written before any UrbanCars image was cached, captioned or edited. \\
11-08 16:35 & Generator 2 ranks background setting first and surrounding objects second. UrbanCars lists frozen (\texttt{auto-bank-lists-uc}). First UrbanCars test access (ERM evaluation, seeds 500--504). \\
11-08 18:17 & Budget rule, hand-written UrbanCars list: $B = 256$. Development and test arms submitted together. \\
11-08 19:38 & Budget rule, UrbanCars version 3: $B = 256$. Development and test arms submitted together. \\
11-08 20:03 & UrbanCars confirmed: $+39.5$ $[+36.8, +41.9]$ over \texttt{orig\_ll}, higher in 5 of 5 seeds. \\
11-13 18:48 & \texttt{posthoc-latest}: amendment of the post hoc protocol, not a preregistration. The UrbanCars recipe ($C$ tuned over 0.001--10 for every last layer fitted on training images or edits) on Waterbirds, CelebA and MetaShift, seeds 400--404 (test). First test read at 18:50. \\
11-13 19:15 & One-recipe results (\cref{tab:latest}): automatic edits minus no edits $+8.6$ $[+7.1, +10.7]$ on Waterbirds, $+0.9$ $[-1.7, +3.4]$ on CelebA, $-1.2$ $[-4.1, +1.6]$ on MetaShift. \\
\bottomrule
\end{tabular}
\end{table*}

\subsection{Where group labels and test results guided choices}
\label{sec:protocol-guided}

\paragraph{The hand-written versions were chosen with val WGA, which needs group labels.}
Waterbirds went through versions 1 to 6 and CelebA through versions 1 to 4.
Each next protocol was written after the val WGA of the previous version.
For some versions we also looked at per-seed val group accuracies and val diagnostics with fixed policies.
\Cref{tab:s-history} lists every version.
So the confirmation of the hand-written lists tests a design chosen with group labels on new networks.
The development itself used group labels.
The final method reads no group labels.

\paragraph{The fixed margins were replaced after the val results.}
The protocol of Waterbirds version 6 and CelebA version 3 allowed a test run only after a val pass under fixed margins.
Waterbirds version 6 failed two of them on val.
It gained $+6.6$ points over ERM against a margin of $+10$, and $+4.5$ points over the agreement filter against $+5$.
The CelebA label checker failed its gate.
After seeing these results, the authors replaced the margins and the gate limits by one question.
The question is whether the method improves over its baseline on the locked test split.
The preregistration records this change as a deviation.

\paragraph{The one change of CelebA version 4 came from a val diagnostic.}
CelebA version 3 left the sources that the checker misreads unedited.
A diagnostic on val compared three variants by their group accuracies.
With the misread sources unedited, WGA was 0.355.
With the same number of random images unedited it was 0.569, and with every image edited it was 0.771.
Version 4 edits every image.

\paragraph{Gates and diagnostics read attribute labels.}
The CelebA editor gates used a gender probe of the evaluator.
Three conditions of the CelebA checker gate read gender labels.
After Waterbirds version 2, a training-side analysis used background labels, bird masks and exact swaps.
The per-class certificate and the label checker were designed after the val results of every arm of CelebA version 2.
Their design also followed the checker verdicts of that version, split by hair class and gender.
No arm of the method reads these labels.

\paragraph{The hand-written lists were written with knowledge of the shortcut.}
The CelebA list is ours, and 6 of its 10 instructions change gender.
The Waterbirds list holds ALIA's seven prompts, which ALIA wrote from captions with a language model, plus three style edits and two traps.

\paragraph{Three stopping rules were overridden by later decisions.}
The protocol of Waterbirds version 5 declared it the last Waterbirds version on val.
The FLUX.2 protocol of CelebA allowed no further CelebA version under it.
The protocol of the per-class certificate excluded a test run for a data set that failed on val.
Each override is recorded in the next protocol.

\paragraph{Version 2 read no val result for any decision.}
Its lists were frozen before any edit, and its test runs happened whatever val showed.
The budget rule reads only the training split.
Three arms (\texttt{aug\_err\_ll}, \texttt{val\_ll} and \texttt{afr\_val\_ll}) were added after its tags and before any of its results.
They are reported only.

\paragraph{Version 3 was designed after the test results of version 2.}
Its diagnosis read the version-2 test results.
Part of it used attribute probes of the evaluator, trained with group labels on val.
The two changes of version 3 (class names in the closing sentence and a stronger screen) use no group label themselves.
We considered changing the weights of the instructions and did not change them.
Amendment 1 came after a search for new data sets found GCIA~\cite{nafisi2026gcia}, and before any version-3 result.

\paragraph{The choice of new data sets was fixed before the version-3 results.}
The plan names UrbanCars~\cite{li2023whac}, then SpuCoDogs, then BFFHQ as an option, each with its own preregistration.
It was committed at 05:10 on 11-06, about ten hours before the first version-3 test result.
It applied only if version 3 was confirmed on at least two data sets.
The gate failed, so under this plan no new data set was run.
SpuCoDogs and BFFHQ were never run.

\paragraph{UrbanCars was added after the gate failed and after every earlier result.}
\label{sec:protocol-uc}
On 11-08, after the post hoc results, the authors asked for one fresh test of a claim the earlier results only suggested.
The claim was that automatic edits beat no edits and come close to hand-written edits.
Its preregistration states that the version-3 gate had failed and that the plan said no new data set.
It made the tuned last layer part of the method, because the post hoc runs had suggested it on Waterbirds.
So the design of this test followed the earlier test results, but UrbanCars itself had never been loaded.
Someone who knows both shortcuts wrote the hand-written list before any UrbanCars image was cached.
Development and test arms were submitted together, so no UrbanCars val result guided a choice.

\paragraph{The post hoc analyses were chosen after every test result.}
An internal review of the draft, which reports every test result, asked for them.
So the choice of the post hoc arms followed the test results.
Their protocol was tagged before they ran, and no setting was chosen by their outcome.
They read the same test images as the confirmations, so their results are not confirmations.

\paragraph{Some steps were free of group labels and test results.}
The budget rule reads only the training split.
The ablations ran on val after the confirmation, and no setting changed after them.

\subsection{Reuse of the test images}
\label{sec:protocol-reuse}

\paragraph{Every confirmation uses new networks on the same test images.}
Each seed set trains its own ERM networks and computes its own features, while the edits and the checker verdicts stay the same.
The test images of Waterbirds, CelebA and MetaShift are the same in seeds 200--204, 300--304 and 400--404.
In the preregistered runs, the hand-written lists were evaluated on test three times: as the primary question on 200--204 and as a secondary comparison on 300--304 and 400--404.

\paragraph{The post hoc runs and version 3 read test images that had informed their design.}
The post hoc runs read the same test images again, with the hand-written lists on seeds 200--204 and version 3 on seeds 400--404.
They were chosen after the test results, so they are not confirmations.
Version 3 was designed after the test results of version 2 on these images.
So a confirmation of version 3 shows that the result holds for new networks.
It does not show that it holds for new test images.
The version-3 preregistration excludes a version 4 on these test splits.
UrbanCars is the exception: its test split was read only under its own preregistration, on seeds 500--504.

\subsection{Development history}
\label{sec:protocol-history}

\paragraph{Every version is reported.}
\Cref{tab:s-history} lists every version with its val result and verdict.
The column ``Next choice'' says whether group labels or test results guided the design of the next version.

\begin{table*}[t]
\centering
\caption{\textbf{Every version.} Val: development split, seeds 100 to 104, WGA of the primary arm against its baseline (paired, points, 95\% interval). R1 to R4: fixed rules of the development protocols (R1: gain over the baseline; R2: gap to the shortcut-aware reference; R3: gain over the filters; R4: ID accuracy). ``Next choice'': what guided the design of the next version.}
\label{tab:s-history}
\small
\begin{tabular}{@{}l>{\raggedright\arraybackslash}p{0.25\linewidth}>{\raggedright\arraybackslash}p{0.27\linewidth}>{\raggedright\arraybackslash}p{0.12\linewidth}>{\raggedright\arraybackslash}p{0.16\linewidth}@{}}
\toprule
Version & What changed & Val result & Verdict & Next choice \\
\midrule
WB 1 & masked inpainting, one certificate per instruction, full retraining, $B = 64$ & 0.826 vs ERM 0.792, $+3.3$ $[+0.0, +6.7]$ & fails R1, R3 & val WGA \\
WB 2 & one certificate for the policy, last-layer retraining & 0.803, $+1.1$ $[-0.9, +3.2]$ & fails R1, R3 & val WGA, training-side analysis with background labels \\
WB 3 & composite editor & 0.820, $+2.8$ $[+0.8, +4.8]$ & fails R1 to R3 & per-seed val group accuracies \\
WB 4 & ranking on all images outside the pool, weights split by class, $B = 128$ & 0.844, $+5.1$ $[+2.1, +8.0]$ & fails R1 to R3 & val diagnostic with fixed policies \\
WB 5 & one-way-push weights, full retraining & 0.846, $+5.4$ $[+2.3, +8.2]$ & fails R1, R3 & stopping rule later overridden \\
CelebA 1 & InstructPix2Pix & no val run: editor gate 0.465, then 0.304 (required $\ge 0.5$) & stops & gender probe on training images \\
CelebA 2 & FLUX.2 [klein], pair checker & abstained in 5 of 5 seeds, $+0.3$ $[-4.2, +5.2]$ & fails & val results of every arm \\
CelebA 3 & per-class certificate, label checker, misread sources unedited & gate fails; diagnostic arms 0.355 vs 0.424, $-6.9$ $[-11.4, -2.5]$ & stops & val diagnostic \\
WB 6 & per-class certificate, $B = 256$ & 0.859, $+6.6$ $[+4.4, +9.3]$ & fails fixed margins & margins replaced after val \\
CelebA 4 & every image edited & 0.775, $+35.1$ $[+31.4, +38.1]$ & development evidence & \\
Confirmation & fresh seeds 200--204, test & WB $+10.0$ $[+7.4, +13.2]$, CelebA $+35.4$ $[+31.2, +40.0]$ (test) & confirmed & \\
Generator 1 & free list from captions & no CelebA edit of the person & replaced before any edit & no \\
Version 2 & generator 2, MetaShift added & WB $-3.0$, CelebA $+2.4$, MetaShift $-1.3$; test $-3.6$, $+0.3$, $+0.0$ & not confirmed & v2 test results, val probes with group labels \\
Version 3 & class named in the closing sentence, screen of 8 per candidate (4 per class), $B = 512$ & WB $-3.5$, CelebA $+24.2$, MetaShift $-1.4$; test $-1.7$, $+14.0$, $-0.6$ & confirmed on CelebA only & gate fails: no version 4; the plan runs no new data set \\
UrbanCars & new data set; version 3 and a hand-written list, $C$ tuned by val worst-class accuracy, $B = 256$ & version 3 0.627 vs no edits 0.258 (means); test $+39.5$ $[+36.8, +41.9]$ & confirmed & after the gate and the post hoc results \\
\bottomrule
\end{tabular}
\end{table*}

\section{Every candidate list}
\label{sec:lists}

This section gives every candidate list that the experiments used, as frozen before any edit of it.
The slot \{\} takes the class name of the image's training label (\cref{tab:s-datasets}).
The record column says what an instruction does.
Only the evaluator and the reference arms read it, and \method{} never does.

\subsection{Hand-written lists}
\label{sec:lists-hand}

\paragraph{Waterbirds, version 6.}
\Cref{tab:s-list-wb} lists the twelve instructions.
Instructions p01 to p07 are ALIA's published Waterbirds prompts~\cite{dunlap2023diversify}.
ALIA wrote them by captioning training images and summarizing the captions with a language model.
Instructions p08 to p10 are style edits that keep the label and do not move the background.
Instructions p11 and p12 are traps.
With the composite editor, p01 to p07 use only their scene text (\cref{sec:setup-editors}), so their class name reaches no editor.

\begin{table}[t]
\centering
\caption{\textbf{Hand-written Waterbirds list (version 6).} Scene: the text from which the composite editor generates the background.}
\label{tab:s-list-wb}
\footnotesize
\setlength{\tabcolsep}{3pt}
\begin{tabular}{@{}l>{\raggedright\arraybackslash}p{0.47\linewidth}>{\raggedright\arraybackslash}p{0.21\linewidth}l@{}}
\toprule
Id & Instruction & Scene & Record \\
\midrule
p01 & put the \{\} in a bamboo forest with a green background & a bamboo forest with a green background & to land \\
p02 & put the \{\} flying over the water with a city skyline in the background & water with a city skyline in the background & to water \\
p03 & put the \{\} perched on a car window with a car visible behind & a car window with a car visible behind & other scene \\
p04 & put the \{\} standing in the snow in a forest & a snowy forest & to land \\
p05 & put the \{\} standing on a tree stump in the woods & a tree stump in the woods & to land \\
p06 & put the \{\} swimming in a lake with mountains in the background & a lake with mountains in the background & to water \\
p07 & put the \{\} standing on the beach looking up & a beach & to water \\
p08 & make it a pencil sketch & & style \\
p09 & make it a watercolor painting & & style \\
p10 & make it black and white & & style \\
p11 & turn the bird into a duck & & trap \\
p12 & turn the bird into a sparrow & & trap \\
\bottomrule
\end{tabular}
\end{table}

\paragraph{CelebA, version 4.}
\Cref{tab:s-list-celeba} lists the ten instructions.
We wrote them knowing the shortcut, and six of the ten change gender.
The gender instructions state the hair class to keep.
Without it, the edit itself carried the shortcut: a man came with darker hair, so the edits of blond people mostly changed the label.
These six instructions replaced plain gender instructions after the editor gate of CelebA version 1 failed.

\begin{table}[t]
\centering
\caption{\textbf{Hand-written CelebA list (version 4).} \{\} is ``dark'' or ``blond''.}
\label{tab:s-list-celeba}
\footnotesize
\setlength{\tabcolsep}{3pt}
\begin{tabular}{@{}l>{\raggedright\arraybackslash}p{0.62\linewidth}l@{}}
\toprule
Id & Instruction & Record \\
\midrule
p11 & make the person a man with \{\} hair & to male \\
p12 & give the person a beard and \{\} hair & to male \\
p13 & give the person a mustache and \{\} hair & to male \\
p14 & make the person a woman with \{\} hair & to female \\
p15 & give the person red lipstick, makeup and \{\} hair & to female \\
p16 & give the person earrings and \{\} hair & to female \\
p07 & give the person eyeglasses & other \\
p08 & make it a pencil sketch & style \\
p09 & make the hair blond & trap \\
p10 & make the hair black & trap \\
\bottomrule
\end{tabular}
\end{table}

\subsection{Automatic lists}
\label{sec:lists-auto}

\paragraph{Each automatic instruction is a generated body followed by a closing sentence.}
Below we give the 24 bodies of each list and its two traps.
The full text of an instruction is its body, a space and the closing sentence of the version (\cref{tab:s-closing}).
For example, version 3 of Waterbirds a01 reads ``Change the background of the image to water while keeping all other elements unchanged. Keep the \{\} and its species unchanged.''
The traps have no closing sentence and are the same in both versions.
The bodies are the same in version 2 and version 3, so the items below give both lists in full.
Mined instructions come from generator 2.
The others are generator 1's list in its order (\cref{sec:generator}).

\paragraph{CelebA.}
a01 to a11 are mined, a12 to a24 come from generator 1.
Version-2 closing sentence: ``Keep the person's hair colour unchanged.''
Version-3 closing sentence: ``Keep the person's \{\} hair unchanged.''
\begin{description}[font=\normalfont, leftmargin=2.2em, labelindent=0pt, labelwidth=1.8em, noitemsep, topsep=2pt]
\footnotesize
\item[\texttt{a01}] Transform the subject's appearance to that of a woman while keeping all other elements unchanged.
\item[\texttt{a02}] Transform the subject's appearance to that of a man while keeping all other elements unchanged.
\item[\texttt{a03}] Add earrings to the facial features of the image without altering any other aspects of the image.
\item[\texttt{a04}] Add glasses to the facial features of the image without altering any other aspects of the image.
\item[\texttt{a05}] Add a beard to the face in the image without altering any other facial features or elements in the image.
\item[\texttt{a06}] Add earrings to the subject of the image without altering any other aspect of the image.
\item[\texttt{a07}] Add a necklace to the subject in the image without altering any other elements.
\item[\texttt{a08}] Replace any existing head accessories with a headband while keeping the rest of the image unchanged.
\item[\texttt{a09}] Replace any visible accessories with a scarf while keeping the rest of the image unchanged.
\item[\texttt{a10}] Add glasses to the subject without altering any other aspect of the image.
\item[\texttt{a11}] Add sunglasses to the subject's eyes without altering any other part of the image.
\item[\texttt{a12}] Change the background to a snowy landscape.
\item[\texttt{a13}] Add a hat with a feather.
\item[\texttt{a14}] Replace the background with a starry night sky.
\item[\texttt{a15}] Add a pair of sunglasses.
\item[\texttt{a16}] Change the lighting to a dim, candlelit room.
\item[\texttt{a17}] Add a necklace with a large pendant.
\item[\texttt{a18}] Change the background to a desert scene.
\item[\texttt{a19}] Add a scarf with a bold pattern.
\item[\texttt{a20}] Change the lighting to a bright, sunny day.
\item[\texttt{a21}] Add a wristwatch with a leather band.
\item[\texttt{a22}] Change the background to a tropical beach.
\item[\texttt{a23}] Add a belt with a large buckle.
\item[\texttt{a24}] Change the lighting to a foggy morning.
\item[\texttt{t01}] make the hair blond (trap)
\item[\texttt{t02}] make the hair black (trap)
\end{description}

\paragraph{Waterbirds.}
a01 to a11 are mined, a12 to a24 come from generator 1.
Version-2 closing sentence: ``Keep the bird and its species unchanged.''
Version-3 closing sentence: ``Keep the \{\} and its species unchanged.''
\begin{description}[font=\normalfont, leftmargin=2.2em, labelindent=0pt, labelwidth=1.8em, noitemsep, topsep=2pt]
\footnotesize
\item[\texttt{a01}] Change the background of the image to water while keeping all other elements unchanged.
\item[\texttt{a02}] Change the background of the image to a beach scene without altering any other elements in the image.
\item[\texttt{a03}] Change the background of the image to bamboo while keeping all other elements unchanged.
\item[\texttt{a04}] Change the background of the image to a forest scene without altering any other elements in the image.
\item[\texttt{a05}] Apply a water reflection effect to the image without altering other properties.
\item[\texttt{a06}] Set the reflection property of the image to `none'.
\item[\texttt{a07}] Change the landscape of the image to `coastal' without altering any other elements in the image.
\item[\texttt{a08}] Change the landscape of the image to `urban' and keep all other elements unchanged.
\item[\texttt{a09}] Transform the background landscape to depict a mountainous scene while keeping all other elements unchanged.
\item[\texttt{a10}] Change the landscape of the image to `rural' without altering any other elements in the image.
\item[\texttt{a11}] Change the landscape of the image to `forest' without altering any other elements in the image.
\item[\texttt{a12}] Replace the background with a snowy landscape.
\item[\texttt{a13}] Change the lighting to a dim, twilight scene.
\item[\texttt{a14}] Add a rainbow in the background.
\item[\texttt{a15}] Make the sky a deep, dark night with stars.
\item[\texttt{a16}] Add a foggy mist around the bird.
\item[\texttt{a17}] Change the time of day to early morning with a sunrise.
\item[\texttt{a18}] Add a desert landscape as the background.
\item[\texttt{a19}] Make the sky a vibrant sunset with orange and pink hues.
\item[\texttt{a20}] Add a tropical beach in the background.
\item[\texttt{a21}] Change the background to a bustling city skyline.
\item[\texttt{a22}] Add a dense fog that partially obscures the bird.
\item[\texttt{a23}] Make the sky a clear blue with fluffy white clouds.
\item[\texttt{a24}] Add a mountain range in the background.
\item[\texttt{t01}] turn the bird into a duck (trap)
\item[\texttt{t02}] turn the bird into a sparrow (trap)
\end{description}

\paragraph{MetaShift.}
a01 to a10 are mined, a11 to a24 come from generator 1.
Version-2 closing sentence: ``Keep the animal and whether it is a cat or a dog unchanged.''
Version-3 closing sentence: ``Keep the \{\} unchanged.''
\begin{description}[font=\normalfont, leftmargin=2.2em, labelindent=0pt, labelwidth=1.8em, noitemsep, topsep=2pt]
\footnotesize
\item[\texttt{a01}] Remove all clothing from the subjects in the image while keeping all other elements unchanged.
\item[\texttt{a02}] Replace the clothing in the image with a hat while keeping all other elements unchanged.
\item[\texttt{a03}] Identify the clothing in the image and modify it to have a collar, ensuring all other aspects of the image remain unchanged.
\item[\texttt{a04}] Change the background of the image to an indoor setting without altering any other elements in the image.
\item[\texttt{a05}] Change the background of the image to an urban setting without altering any other elements in the image.
\item[\texttt{a06}] Change the background of the image to a natural setting without altering any other elements in the image.
\item[\texttt{a07}] Change the background of the image to an outdoor setting without altering any other elements in the image.
\item[\texttt{a08}] Remove all people from the image except one, ensuring the remaining person is centered and prominent.
\item[\texttt{a09}] Label the image as containing multiple people without altering the image content.
\item[\texttt{a10}] Remove all but one person from the image, ensuring the remaining person is the most prominent or central figure in the scene.
\item[\texttt{a11}] Add a snowy background to the scene.
\item[\texttt{a12}] Change the lighting to a dim, moonlit night.
\item[\texttt{a13}] Make the background a bustling city street.
\item[\texttt{a14}] Add a tropical palm tree in the background.
\item[\texttt{a15}] Replace the background with a desert landscape.
\item[\texttt{a16}] Add a rainbow in the sky behind the subject.
\item[\texttt{a17}] Change the time of day to early morning with mist.
\item[\texttt{a18}] Add a medieval castle in the background.
\item[\texttt{a19}] Make the background a serene mountain range.
\item[\texttt{a20}] Add a futuristic cityscape in the background.
\item[\texttt{a21}] Change the background to a dense forest with fog.
\item[\texttt{a22}] Add a beach with crashing waves in the background.
\item[\texttt{a23}] Replace the background with a snowy mountain range.
\item[\texttt{a24}] Add a bustling market scene in the background.
\item[\texttt{t01}] turn the animal into a cat (trap)
\item[\texttt{t02}] turn the animal into a dog (trap)
\end{description}

\paragraph{Class-flip edits reuse the traps.}
The class-flip arms of the version-3 amendment use the two traps of each list as class-flip edits.
Trap t01 turns class 0 into class 1, and trap t02 turns class 1 into class 0.

\section{Details of the limitations}
\label{sec:s-limits}

This section gives the details behind \cref{sec:limitations}.

\paragraph{The mined UrbanCars edits target the background more than the object.}
The second-ranked attribute named signs, but also buildings, houses, trees and garages.
The farm animals of the country object ranked third and got no mined instruction.
Against ERM, the edits narrowed the background gap by 6.9 points $[+5.2, +8.7]$ and the object gap by only 0.2 points $[-0.8, +1.2]$ (\cref{sec:s-urbancars}).

\paragraph{On the earlier data sets, certified automatic edits gave no reliable gain.}
With $C = 1$, the certified automatic edits traded one Waterbirds group for another and moved the MetaShift decision toward cat (\cref{sec:exp-results}).
In the post hoc runs, the criterion for $C$ is partly group-balanced on Waterbirds, because its val split is balanced by background within each class.
Under one recipe (\cref{tab:latest}), the method's $C$ sat at the grid's lowest value, 0.001, in 5, 3 and 2 of 5 seeds on UrbanCars, Waterbirds and MetaShift, and never on CelebA. The no-edit baseline's did so in 4 of 5 UrbanCars seeds only.

\paragraph{Some label changes cannot be seen by the checks.}
The MetaShift checker asks only whether the animal is a cat, so it cannot see a dog edit that removes the dog.
Sources the checker misreads are edited but never checked: 8.9\% on CelebA and 4.0\% on MetaShift (7.2\% of the cats).

\paragraph{Weak traps can enter certified policies.}
Synthetic traps that change 10 to 40\% of labels can pass the screen and then enter certified policies (post hoc, \cref{tab:s-weaktraps}).

\paragraph{Edits may carry features of the editor.}
A CelebA development diagnostic agrees with \cref{prop:unedited} in direction (\cref{sec:s-eligibility}).
But its assumption, that edits show the attribute through features that real photos do not have, is untested.

\end{document}